%% file: main.tex
\documentclass[10pt]{article}
\usepackage{geometry}
\usepackage[numbers,sort&compress]{natbib}
\makeatletter
\renewcommand{\section}{\@startsection{section}{1}{\z@}{-8pt plus -2pt minus -1pt}{4pt plus 1pt}{\sectionfont}}
\renewcommand{\subsection}{\@startsection{subsection}{2}{\z@}{-7pt plus -2pt minus -1pt}{4pt plus 1pt}{\subsectionfont}}
\makeatother
\providecommand{\tnote}[1]{#1}

\usepackage{graphicx,booktabs,amsmath,amssymb,xcolor}
\usepackage{multicol,fancyhdr,array,ragged2e}
\usepackage{newtxtext,newtxmath}
\usepackage{iftex}
\ifPDFTeX
  \usepackage[scaled=.91]{helvet}
\else
\fi
\usepackage[unicode]{hyperref}
\definecolor{ink}{HTML}{000000}
\definecolor{blueink}{HTML}{000000}
\definecolor{rulegrey}{HTML}{A1B3BD}
\definecolor{greyink}{HTML}{000000}
\hypersetup{pdftitle={General-purpose multimodal LLMs directly tackle diverse spatiotemporal transcriptomics tasks},pdfauthor={Yinbo Liu, Handi Gao, Shun Chen, Xiaodi Yan, Peiting Shi, Ningfeng Que, Kun Qian, Shigui Li, Hong Wang, Wen Zhang},pdfsubject={Single-cell and spatial biology},colorlinks=true,linkcolor=blueink,citecolor=blueink,urlcolor=ink,bookmarksopen=true,bookmarksdepth=1}

\setcitestyle{super,sort&compress,comma,open={},close={}}
\newcommand{\raisednumber}[1]{\leavevmode\raise.423em\hbox{\fontsize{\dimexpr.717em\relax}{\dimexpr.815em\relax}\selectfont\color{blueink}#1}}
\newcommand{\citationnumber}[1]{\leavevmode\raise.278em\hbox{\fontsize{\dimexpr.717em\relax}{\dimexpr.815em\relax}\selectfont\color{blueink}#1}}
\AtBeginDocument{\let\textsuperscript\raisednumber}
\makeatletter
\def\sectionfont{\normalfont\bfseries\sffamily\fontsize{13.2}{15.3}\selectfont\raggedright\color{black}}
\def\subsectionfont{\normalfont\bfseries\sffamily\fontsize{10.4}{12.4}\selectfont\raggedright\color{black}}
\def\Titlefont{\normalfont\bfseries\fontsize{21.3}{23.4}\selectfont\color{ink}\centering}
\renewcommand{\@maketitle}{{\parindent0pt\Titlefont\@title\par}\vspace{2.4mm}}
\makeatother
\newcommand{\projectlinks}{%
  {\par\centering\sffamily\bfseries\fontsize{10.7}{12.2}\selectfont
  \href{https://code2bioinformatics.github.io/LLM2Bio/}{\textcolor[HTML]{005D8F}{Project}}%
  \hspace{1.0em}\textcolor{rulegrey}{\textbar}\hspace{1.0em}%
  \href{https://github.com/Code2Bioinformatics/LLM2Bio}{\textcolor[HTML]{005D8F}{GitHub}}\par}
  \vspace{2.45mm}}
\newcommand{\running}{Single-cell and spatiotemporal analysis}
\newcommand{\partstamp}{LLM2Bio\hspace{.6em}\textbar\hspace{.6em}Preprint}
\newcommand{\foliofont}{\sffamily\bfseries\fontsize{10.03}{11.0}\selectfont\color{black}\hypersetup{linkcolor=black}}
\fancypagestyle{paper}{
\fancyhf{}
\fancyhead[L]{\foliofont \partstamp}
\fancyhead[R]{\foliofont \running}
\fancyfoot[L]{\foliofont \hyperlink{Ssheet1}{Supplementary Information}\enspace\textbar\enspace\hyperlink{Esheet1}{Further analyses}\enspace\textbar\enspace\hyperlink{datarecords}{Data sources}}
\fancyfoot[R]{\foliofont \thepage}
\renewcommand{\headrulewidth}{.4pt}
\renewcommand{\headrule}{\hbox to\headwidth{\color{black!35}\leaders\hrule height \headrulewidth\hfill}}}
\newcommand{\textstart}{\fontsize{10.05}{11.62}\selectfont\begin{multicols}{2}\raggedcolumns}
\newcommand{\textend}{\end{multicols}}
\newcommand{\figref}[2][]{\hyperref[fig:#2]{Fig.~#2#1}}
\newcommand{\si}[1]{Supplementary Information,~pp.~#1}
\newcommand{\SIpage}[1]{Supplementary Information,~p.~#1}
\newcommand{\extra}[1]{Further analyses,~#1}
\newcommand{\mt}[1]{\par\vspace{3.4pt}\noindent\textbf{\color{black}#1.}\enspace\ignorespaces}
\newcommand{\startfigures}{%
\clearpage

  \newgeometry{left=26mm,right=26mm,top=37.7mm,bottom=35.5mm,headheight=23pt,headsep=1.8mm,footskip=6mm,asymmetric}%

\setlength{\headwidth}{\textwidth}\begingroup\def\baselinestretch{1}%
\setlength{\multicolsep}{0pt}\setlength{\columnsep}{4.8mm}%
\fontsize{10.03}{11.12}\selectfont}
\newcommand{\finishfigures}{\clearpage\endgroup\restoregeometry\setlength{\headwidth}{\textwidth}}
\newcommand{\mainfig}[4]{%
  \clearpage\def\partstamp{Figure #1}\thispagestyle{paper}%
  \phantomsection\pdfbookmark[1]{Fig. #1. #2}{plate#1}\refstepcounter{figure}\label{fig:#1}%
  \noindent\makebox[\linewidth][c]{\panelart}\par
  \vspace{\ifnum#1=4 1.4mm\else .63mm\fi}\nointerlineskip
  \noindent\begin{minipage}{\linewidth}
  {\sffamily\bfseries\color{ink}\fontsize{10.03}{11.48}\selectfont Fig.~#1~\textbar~#2.\par}%
  \vspace{.58mm}\nointerlineskip
  \noindent\begin{minipage}[t]{.4875\linewidth}\fontsize{10.03}{11.12}\selectfont\noindent #3\par\end{minipage}\hfill
  \begin{minipage}[t]{.4875\linewidth}\fontsize{10.03}{11.12}\selectfont\noindent #4\par\end{minipage}%
  \end{minipage}\par}
\hypersetup{plainpages=false}
\begin{document}
\ifPDFTeX\pdfminorversion=7\else\fi
\title{General-purpose multimodal LLMs directly tackle\\diverse spatiotemporal transcriptomics tasks}
\par\vspace*{-7.0mm}\nointerlineskip\noindent\makebox[\linewidth][c]{\includegraphics[width=127.5mm]{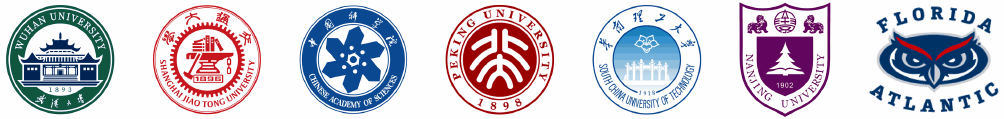}}\par\vspace{2.1mm}
\makeatletter\@maketitle\makeatother
\input{authors.tex}
\let\textsuperscript\citationnumber
\pdfbookmark[0]{Article}{article}\hypertarget{front}{}
\pagestyle{paper}
\thispagestyle{paper}
\projectlinks

\begingroup\fontsize{11.45}{13.95}\selectfont
\noindent
% SUMMARY
Can one model tell where a brain section belongs and which of two living cells will divide within an hour? We tested a general-purpose multimodal large language model on 38 tasks in single-cell, spatial and spatiotemporal transcriptomics. Working offline, it refined its own prompts and answered directly from figures and tables. From density maps of 147 shuffled mouse brain sections, it placed 99.5\% of section pairs in the correct anatomical order. In human cortex, it chose molecular landmarks and used four of them to align tissue sections. With four hormone genes hidden, it identified 95 of 96 human islet cells from 32 published markers. In mouse pancreas, restoring gene names to otherwise identical RNA tables improved predictions of expression differences between progenitors and nearby endocrine cells. Adding microscopy images to motion records helped it identify which cell in a pair would divide. These predictions required no additional training, specialized biological foundation model, dedicated bioinformatics agent or hand-crafted expert prompts.
% END SUMMARY
\par\endgroup

\par\vspace{2.8mm}\noindent\includegraphics[page=1,width=\linewidth]{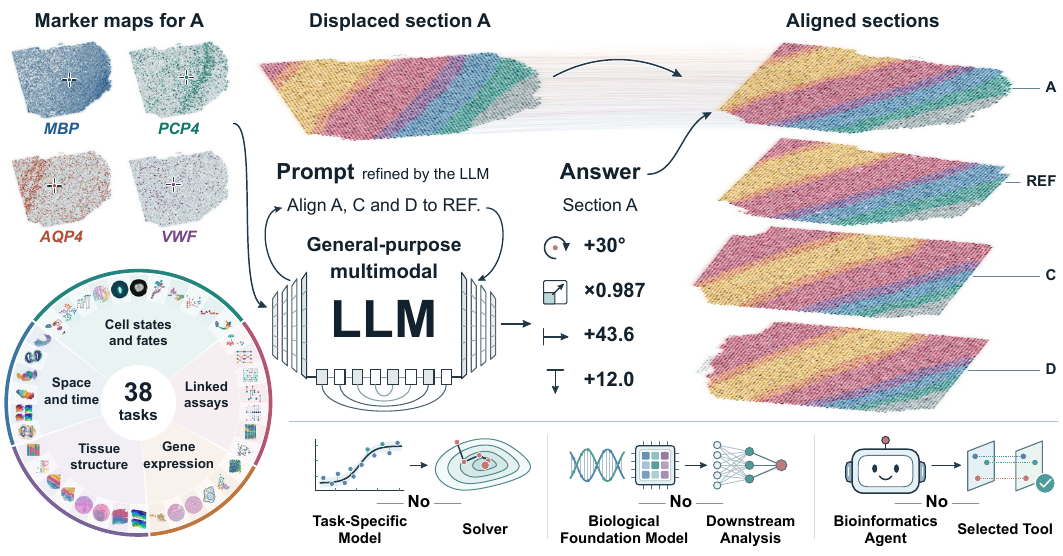}\par
\vspace{.70mm}\noindent{\color{greyink}\fontsize{10.03}{11.8}\selectfont
\textbf{\color{ink}Graphical abstract~\textbar~Aligning sections of human cortex.}
The model ranked 12 genes. We mapped the first four detected in at least 1\% of tissue spots. Crosshairs mark expression-weighted centers. In a fresh session the model gave all three transformations to the reference (REF) in one reply. We show a shortened translation of the prompt and the answer for A. Shifts use a 0--1,000 scale (\hyperlink{Esheet45}{E45}). A rotates 30° clockwise in its plane before projection. Lines join matching spots. We added layer colors after scoring.\par}
\clearpage

\textstart
% MAIN TEXT
\section{Main}
\noindent
We displaced three sections of human cortex and left a fourth in place. To align section A with its neighbor, a general-purpose multimodal large language model (LLM) proposed a $30^\circ$ clockwise turn, a scale factor of 0.987 and two shifts (graphical abstract). It had also chosen the molecular landmarks.

Spatial transcriptomics can map thousands of genes in one section.\cite{stahl,merfish,zhang} Before seeing any measurements, the model nominated 12 genes. It ranked the gene for myelin basic protein (\textit{MBP}) first. Its RNA traced a band of white matter. In a fresh session we supplied the section order, the location of the wider gap, and maps and expression-weighted centers for the four leading genes. The model returned all three transformations in one reply.

Using the hidden layer labels, we counted spots whose nearest labeled neighbor in the fixed section lay in the same layer and within two spot spacings. In A, the count rose from 1,410 to 3,623 of 4,221 labeled spots (\extra{\hyperlink{Esheet45}{E45}}).

Registration algorithms estimate these transformations by matching tissue shapes and gene expression patterns.\cite{paste,stalign,gpsa,alignbench} Biological foundation models learn relationships among genes and cells.\cite{geneformer,scgpt,scfoundation,uce,scimilarity} Some also learn how cells are arranged in tissue.\cite{nicheformer,novae,fusemap} Bioinformatics agents select tools and write code to run them.\cite{voyager,biomni} Coding agents have been tested on section alignment.\cite{aligngap} In CASSIA, several agents identify cell types and assess confidence.\cite{cassia} General-purpose LLMs can infer a gene set's shared function\cite{genesetllm} and identify cells from marker lists,\cite{gpt,anndictionary} sometimes aided by a protein measurement.\cite{celllens}

How far can a general-purpose model go on its own? Across 38 tasks in LLM2Bio, it supplied answers ranging from cell identities to tissue coordinates (\figref[a]{1}). Working offline, it refined its own prompts and read figures and tables, sometimes with biological cues or labeled examples. We used no additional training, biological foundation model, dedicated bioinformatics agent or expert-written prompts. How much anatomy could the model recover from cell positions alone?

\section{Putting a brain back in order}

We shuffled 147 coronal half-sections from one mouse brain. The atlas records the positions and RNA profiles of 2.85 million cells by multiplexed error-robust fluorescence in situ hybridization (MERFISH).\cite{zhang,yao} The model ordered sections from front to back using only cell density maps at a common scale and orientation (\figref[b]{1}).

Maps 8 and 9 appeared side by side. The model placed them near opposite ends of the brain, at their exact ranks of 137 and 6. It ordered 99.5\% of 10,731 pairs correctly (Kendall's $\tau=0.990$). Reshuffling gave $\tau=0.988$. Two shuffles of 66 sections from a second mouse gave 0.991 and 0.993 (\figref[c]{1}).

Every reversed pair lay within eight ranks. With 15 sections spaced about 1\,mm apart per mouse, the model recovered the full order in all six shuffles (\figref[d]{1}). In the first full stack, 94 of 147 sections returned to their exact ranks (\figref[e]{1}). Of 146 consecutive pairs, 122 kept their order and 83 also stayed together.

Ordering by image similarity gave $\tau=0.891$ in one mouse and 0.178 in the other. Changing the normalization and distance measure reversed the pattern. From cortical expression maps, the model identified both adjacent pairs in each of two human donors. Allowing for reversal, it recovered one sequence exactly and swapped two neighbors in the other (\figref[f]{1}, \si{\hyperlink{Ssheet9}{S9}--\hyperlink{Ssheet11}{S11}}).

Could cell positions also reveal time since injury? In axolotl telencephalon,\cite{wei} the model ordered days 2, 5, 10, 15 and 20 correctly in three shuffles (\figref[g]{1}). Cell counts alone gave the same order. With 6,500 cells per section at a common scale, the model still ordered 45 of 50 day pairs correctly (\SIpage{\hyperlink{Ssheet8}{S8}} and \extra{\hyperlink{Esheet2}{E2} and \hyperlink{Esheet42}{E42}}).

With section order fixed, we rotated, shifted and rescaled 32 mouse brain sections. From density maps and coordinate summaries, the model moved 31 closer to their original positions. Mean position error fell from 0.885 to 0.232\,mm. Normalized cross-correlation gave 0.220\,mm (\figref[h]{1} and \extra{\hyperlink{Esheet23}{E23}}).

In a separate comparison, five general-purpose models each read the same short RNA profiles ten times (\figref[i]{1}). All distinguished gray from white matter in eight regions every time. Of 50 six-stage endoderm sequences, 24 were exact and 26 swapped only the 72- and 96-hour samples. With hormone genes visible, 394 of 400 islet labels were correct. One of eight cells accounted for all six errors (\extra{\hyperlink{Esheet69}{E69}--\hyperlink{Esheet70}{E70}}).

\section{Recognizing cells from RNA profiles}

Could the model recognize islet cells without their hormone genes? We hid \textit{GCG}, \textit{INS}, \textit{SST} and \textit{PPY} in 96 human islet cells, 24 per type.\cite{xin} From each cell's 20 most abundant remaining transcripts, it identified 24 $\alpha$ cells, 22 $\beta$ cells, five $\delta$ cells and two pancreatic polypeptide (PP) cells (\figref[a]{2}).

SingleR and CellTypist distinguish cells by patterns across genes.\cite{singler,celltypist} With 32 markers from the islet literature,\cite{seg,vangurp} the model recognized every $\delta$ and PP cell. Correct assignments rose from 53 to 95. Shuffling markers and removing group names and means left every assignment unchanged. The model and a nearest-centroid classifier trained on other donors made the same error. Both classified an $\alpha$ cell rich in \textit{SPOCK1} and \textit{SLC6A4} as a PP cell (\SIpage{\hyperlink{Ssheet12}{S12}}).

In purified human blood cells,\cite{pbmc} 255 of 256 assignments matched the source library. One cell from the natural killer cell library expressed both \textit{NKG7} and \textit{CD3E}. The model classified it as a helper T cell (\SIpage{\hyperlink{Ssheet13}{S13}}).

In mouse lymph nodes, the model used 12 RNA markers to identify events positive for both T-cell receptor $\beta$ and CD11c. It ranked the double positive above its single-positive control in 22 of 24 pairs in each of two replicates. With both control types, the model had a higher area under the receiver operating characteristic curve (AUROC) than Scrublet\cite{scrublet} and DoubletFinder.\cite{doubletfinder} With only T-cell receptor $\beta$ controls, DoubletFinder scored highest (\extra{\hyperlink{Esheet51}{E51} and \hyperlink{Esheet54}{E54}}).

Given pooled RNA and reference profiles for four blood cell types, the model recovered all four counts in 27 of 60 eight-cell pools and 12 of 60 twenty-cell pools (\SIpage{\hyperlink{Ssheet53}{S53}}).

In mouse somatosensory cortex,\cite{osm} we pooled 2,724 cells into 120 squares and hid their coordinates. From 33 gene totals, cell counts and reference profiles, the model estimated five cell class fractions per square. Restoring coordinates revealed oligodendrocyte lineage cells concentrated on one side and pyramidal cells on the other. Root mean squared error was 0.102 for the model and 0.197 for nonnegative least squares (\extra{\hyperlink{Esheet26}{E26}--\hyperlink{Esheet27}{E27}}).

\section{Cell identity links RNA to surface proteins}

CITE-seq measures RNA and surface proteins in the same cell.\cite{citeprotein} Models can integrate these measurements\cite{stuart,hao,totalvi,maxfuse} or predict protein abundance from RNA alone.\cite{spider} Only two of 96 blood cells had detectable \textit{CD19} RNA. Could other transcripts reveal surface CD19?

CD19 protein was concentrated in cells with B-cell RNA profiles. Eight paired examples from another library raised Spearman's $\rho$ between predicted and measured CD19 from 0.105 to 0.531. Across eight proteins, mean $\rho$ reached 0.503 overall but only 0.061 within RNA classes (\SIpage{\hyperlink{Ssheet54}{S54}}). The effect of adding reference distributions reversed when we regrouped the cells (\extra{\hyperlink{Esheet64}{E64}}).

We shuffled antibody profiles among 96 other blood cells in groups of four. Without examples, the model matched all 48 RNA profiles to the correct antibody profiles in groups spanning four classes. Within classes it matched 26 of 48, with 12 expected by chance. Ridge regression trained on 4,158 paired profiles gave the same totals. Each method found six matches the other missed (\SIpage{\hyperlink{Ssheet55}{S55}} and \extra{\hyperlink{Esheet49}{E49}}).

Other assays pair RNA with chromatin accessibility.\cite{shareseq} MultiVI integrates both measurements.\cite{multivi} From accessibility alone, the model ranked groups of 12 blood cell nuclei by RNA abundance (mean $\rho$ across eight genes, 0.594). In a second donor, replacing gene codes with names in the same table raised mean $\rho$ from 0.417 to 0.513 (\SIpage{\hyperlink{Ssheet56}{S56}} and \extra{\hyperlink{Esheet40}{E40}}).

Which cells showed a more positive expression change after interferon-$\beta$ treatment?\cite{kang} With genes anonymized, the model answered correctly in 58 of 64 within-donor comparisons of monocytes and CD4 T cells. On separate panels it estimated changes more accurately than gene-wise ridge regression. Using the same cell type in reference donors gave the smallest errors.

In the Open Problems training data, the model matched perturbation responses in three cell types to their CD4 T-cell counterparts. Plotting the tabulated values as curves with strips showing their signs raised correct matches from 65 to 70 of 80. After shuffling, both displays gave 68 matches. Averaging the three cell types gave 71 (\si{\hyperlink{Ssheet57}{S57}--\hyperlink{Ssheet58}{S58}} and \extra{\hyperlink{Esheet64}{E64}}).

\section{How close is a cell to division?}

We compared cell-cycle phase inferred from RNA with measurements from two fluorescent reporters.\cite{fucciorigin,cyclum} In 96 human induced pluripotent stem cells,\cite{fucci} eight phase-labeled RNA profiles from other donors reduced mean absolute circular error from 0.1747 to 0.1536 turns. Adding a dial gave 0.1534 turns. In 144 other cells, adding references to a 21-gene panel reduced error in all six donors (\figref[b]{2} and \extra{\hyperlink{Esheet41}{E41} and \hyperlink{Esheet63}{E63}}).

Live imaging revealed the time between divisions.\cite{salati,leger} From brightfield images, the model placed one rounded RPE1 cell 98\% through its cycle. With histone H2B fluorescence it estimated 99\%, close to the measured 99.6\% (\figref[b]{2}). Across 96 tracks, adding nuclear fluorescence reduced mean absolute error from 18.93 to 13.55 percentage points (\SIpage{\hyperlink{Ssheet15}{S15}} and \extra{\hyperlink{Esheet63}{E63}}).

In one MCF7 experiment, the model predicted Cdt1 and Geminin fluorescence more accurately than linear extrapolation for tracks selected for complete follow-up, but less accurately for cells selected by past observations alone (\extra{\hyperlink{Esheet53}{E53}--\hyperlink{Esheet54}{E54}}).

\section{Resolving consecutive days of differentiation}

RNA profiles trace a cell's progress toward endoderm.\cite{monocle,trajectory,palantir} We hid collection times and asked the model to score each cell from 0 to 100. Among 11 inputs tested in 180 human embryonic stem cells,\cite{chu} the most accurate grouped 32 markers into four modules for pluripotency, primitive streak, mesendoderm and endoderm. Each combined expression averaged over similar cells with the fraction of markers detected in the cell itself.

In the remaining 578 cells, Kendall's $\tau_b$ with collection time rose from 0.727 with bars for 16 individual markers to 0.850 with modules. For 72 versus 96 hours, the ordering score rose from 62\% to 81\%, counting ties as half correct (\extra{\hyperlink{Esheet4}{E4}}).

For independent validation in human induced pluripotent stem cells,\cite{cuomo} we prespecified the change in $\tau_b$ between these inputs. Both showed the same 384 cells from 32 donors in identical shuffled order (\si{\hyperlink{Ssheet16}{S16}--\hyperlink{Ssheet17}{S17}}). Modules improved agreement with collection day in six of eight experiments. Pooled $\tau_b$ rose from 0.729 to 0.767 (gain 0.038, 95\% confidence interval 0.018--0.062 by paired bootstrap of experiments).

Cells from days 2 and 3 overlapped where \textit{SOX17} and \textit{CXCR4} expression rose. Pairs spanning these days accounted for 96\% of the net gain in pairwise ordering. Their score rose from 66.0\% to 77.8\%. Adding measurements for 32 genes and daily averages from 32 other donors raised this score to 82.4\% and pooled $\tau_b$ to 0.784 (\figref[c]{2} and \extra{\hyperlink{Esheet63}{E63}}). Diffusion pseudotime\cite{dpt} scored 54.9\% with the same eight module values and 83.8\% with highly variable genes from 1,536 cells (\extra{\hyperlink{Esheet37}{E37}}).

In two mouse embryo studies, agreement across five stages was similar ($\tau_b=0.802$ and 0.809).\cite{goolam,deng} Yet the model scored 30.0\% on 30 morula--blastocyst pairs in one study and 99.9\% on 6,650 in the other (\si{\hyperlink{Ssheet16}{S16}--\hyperlink{Ssheet18}{S18}}).

Which genes tracked human differentiation across donors? From single-cell summaries by day the model ranked two panels of 96 unnamed genes by the fraction of expression variance explained by day. Spearman correlations with the corresponding ranks in 32 other donors were 0.868 and 0.844 (\extra{\hyperlink{Esheet5}{E5} and \hyperlink{Esheet64}{E64}}). With donor averages, the model ranked \textit{THYN1} first, as did the validation data. Expression peaked on day 0 in all 32 validation donors. The model's second choice, \textit{SERINC5}, peaked on day 3 in 28 (\figref[d]{2} and \SIpage{\hyperlink{Ssheet20}{S20}}).

\section{What does early RNA reveal about cell fate?}

Chen et al.\ used Live-seq to sample mouse adipose progenitors before and two days after induction of adipogenesis.\cite{liveseq} Of nine complete pairs, eight had barcode confirmation. With gene names hidden, the model identified all nine later profiles from either heatmaps or tables of shuffled pairs. Matching to stage means gave the same answers (\SIpage{\hyperlink{Ssheet19}{S19}}).

Heritable barcodes let us follow a cell's relatives through differentiation.\cite{scgestalt,clonal} In 96 clones of mouse blood progenitors,\cite{weinreb} could 14 markers on day 2 predict the monocyte fraction among monocytes and neutrophils on days 4 and 6? Spearman's $\rho$ between predicted and observed fractions was 0.434 with one early cell per clone and 0.444 with summaries of all early cells. Among the 29 clones with multiple early cells, $\rho$ rose from 0.478 to 0.559 (\figref[e,f]{2} and \SIpage{\hyperlink{Ssheet22}{S22}}).

We also predicted future RNA levels in 96 clones, 11 shared with the fate analysis. None had detectable \textit{Ngp} on day 2. By day 6, 47 expressed this neutrophil marker. From 32-gene profiles on day 2 and day-6 distributions in 664 reference clones, the model predicted day-6 \textit{Ngp} with Pearson's $r=0.442$. Across eight genes, the model reduced squared error relative to reference means by 15.9\%, up from 6.5\% with summaries of 14 early markers (\SIpage{\hyperlink{Ssheet23}{S23}} and \extra{\hyperlink{Esheet63}{E63}}).

RNA velocity estimates short-term changes in expression from spliced and unspliced RNA,\cite{velocity,scvelo,velovi} helping trace paths toward differentiated states.\cite{dynamo,cellrank} We scored eight predicted changes by their cosine with the reference vector (1 for perfect alignment). Given an equilibrium profile, the model and a calibrated residual each recovered 343 of 384 derivative signs in 48 simulated cells (\SIpage{\hyperlink{Ssheet24}{S24}} and \extra{\hyperlink{Esheet59}{E59}}).

In mouse pancreas,\cite{pancreas} we compared cells sampled at the same age, embryonic day 15.5. The reference pointed from each pre-endocrine cell toward mean expression in nearby $\alpha$ or $\beta$ cells, whichever type predominated.

For 145 cells, the eight target genes defined the neighborhoods. On identical tables of anonymous spliced and unspliced RNA, the model and scVelo both scored about 0.178 (\SIpage{\hyperlink{Ssheet25}{S25}}). Given spliced RNA for eight named targets and eight markers, the model scored 0.290. Adding an unlabeled expression atlas of 3,392 other cells raised this to 0.447. Rescaled scVelo using both RNA fractions in all 3,696 cells scored 0.351 (\extra{\hyperlink{Esheet63}{E63} and \hyperlink{Esheet67}{E67}}).

For 159 other pre-endocrine cells, we chose neighbors using a separate gene set. In an ablation, masking 16 gene names at fixed spliced RNA values lowered mean cosine from 0.568 to 0.218 (\extra{\hyperlink{Esheet39}{E39}}). With gene names, endocrine stage cues and the atlas, mean cosine reached 0.674. Adding unspliced RNA and phase plots lowered scores in both groups (\extra{\hyperlink{Esheet67}{E67}}).

We randomly split molecules between prediction and scoring for these 159 cells and rebuilt the neighborhoods. With spliced RNA and stage cues but no atlas, mean cosine fell from 0.5918 to 0.5810. For rescaled scVelo using both RNA fractions, it fell from 0.6041 to 0.5155 (\figref[g,h]{2} and \extra{\hyperlink{Esheet60}{E60}}).

In human RPE1 cells, fluorescence provided an independent measure of cell-cycle phase.\cite{battich} We fit expression curves in 472 other cells and read their slopes at each test cell's hidden phase. From spliced and unspliced RNA, the model came closer to those slopes than deterministic scVelo in 70 of 96 cells (mean cosine 0.3710 versus 0.1165). In the fourth of six equal intervals, the \textit{AURKB} slope was positive in all 31 cells. The model predicted a rise in 24 and scVelo in five (\figref[i]{2} and \extra{\hyperlink{Esheet57}{E57}}).

With eight reference profiles around the cycle, mean cosine reached 0.634 for the model and 0.687 for Gaussian weighting of the same profiles (\extra{\hyperlink{Esheet46}{E46}}). In 96 mouse embryonic stem cells, three mouse profiles raised mean cosine from 0.070 to 0.207, with gains confined to G1 (\extra{\hyperlink{Esheet47}{E47} and \hyperlink{Esheet58}{E58}}).

\section{How far can we follow a cortical layer?}

Spatial clustering uses gene expression and proximity to delineate tissue domains.\cite{bayesspace,spagcn,stagate,graphst} In human dorsolateral prefrontal cortex,\cite{maynard} \textit{MBP} marks white matter, while \textit{CUX2} and \textit{PCP4} trace bands at different depths in gray matter. Given expression maps, a coordinate grid and the names of the layers present, the model returned the vertices of a polygon for each layer (\figref[a]{3}).

We compared these partitions with annotations for 33,086 spots in eight sections from two donors. Mean adjusted Rand index\cite{ari} was 0.619 for the model, 0.475 for $k$-means on the displayed features and 0.545 for spatially constrained Ward clustering with smoothing (\figref[b]{3}). The model exceeded Ward clustering in seven sections. In the eighth, it drew layer 4 entirely within layer 2/3 and assigned all 245 layer 4 spots to layer 5 (\SIpage{\hyperlink{Ssheet27}{S27}}).

How much tissue does the model need to see to place one spot? In a third donor, eight markers and their local averages gave 56 correct layer assignments out of 112. Coordinates and marker group scores brought the count to 72, and whole-section maps to 80 (\SIpage{\hyperlink{Ssheet29}{S29}}).

In a map ablation on 192 spots from the first two donors, we held tables, row order and instructions fixed. Adding maps raised correct assignments from 129 to 156 and mean macro F1 from 0.674 to 0.804 (\figref[c,d]{3}). Layers 4 and 5 accounted for 14 of the 27 additional correct assignments. All 36 remaining errors placed a spot just one layer or compartment away (\SIpage{\hyperlink{Ssheet30}{S30}}).

In section 151509, the map raised correct assignments from 13 to 25 of 28. Could the model follow those layers across a $300\,\mu$m gap to the preceding section?\cite{staligner,stgears,spacel} Guided by four marker maps, it shifted the section upward and rotated it $10.5^\circ$ counterclockwise. The fraction of spots sharing a layer with their nearest labeled partner rose from 11\% to 70\%. Grid search gave 38\% (\figref[e]{3}).

Across six pairs, mean layer agreement was 83.9\% for the model and 81.4\% for multiscale normalized cross-correlation (NCC). The difference came from two wider gaps. NCC scored slightly higher on the four adjacent pairs. Spatially initialized PASTE on pooled profiles gave about 70\% with four or 256 genes (\SIpage{\hyperlink{Ssheet32}{S32}} and \extra{\hyperlink{Esheet38}{E38}}).

Using its top four markers, \textit{MBP}, \textit{PCP4}, \textit{AQP4} and \textit{VWF}, the model aligned three sections to a fourth in one reply per donor (graphical abstract).

We assessed all six pairs in both directions, requiring a same-layer match within two spot spacings. Mean agreement across three donors rose from 36.8\% to 71.1\%. Separate alignments by NCC with the same genes gave 69.2\%. The model scored higher in Br5292 (61.4\% versus 48.0\%) and NCC in the other two donors (\extra{\hyperlink{Esheet38}{E38} and \hyperlink{Esheet45}{E45}}).

L-STAR uses a visual LLM to rank domain maps and combines the leading maps into a consensus.\cite{lstar} Given two layer maps of nearly equal smoothness, our model chose the one closer to the reference in 13 of 16 comparisons (\figref[f]{3}).

Which genes best distinguish cortical layers?\cite{spark,prost} We paired 128 anonymous genes by abundance and detection rate in one donor. We showed their maps alongside six marker maps and total RNA. In 49 of 64 pairs, the model chose the gene with the larger average layer effect in two other donors (\figref[g]{3}). Moran's $I$ also identified 49, with different choices in 14 pairs (\extra{\hyperlink{Esheet64}{E64}}).

\section{Locating immune signals in tissue images}

In breast tumor P02, darkly stained nuclei cluster near the upper right of the section (window 2 in \figref[a--c]{4}). From hematoxylin and eosin (H\&E) images alone, the model ranked this window first among 16 for both the leukocyte marker \textit{PTPRC} and the T cell marker \textit{CD3D}. Visium measurements confirmed both peaks.

Models trained on paired images and RNA maps can estimate expression from histology.\cite{stnet,ghist,hisbench,omiclip} GPT-4V can classify colorectal tissue types from a few labeled images.\cite{ferberpath} Our model estimated relative expression of eight genes across 16 windows in each of six breast tumors (GSE351843). Predictions correlated positively with measurements in 46 of 48 gene--patient pairs. In an ablation of image detail, downsampling the fields to $25\times25$ pixels reduced mean Pearson $r$ from 0.575 to 0.476. Extremely randomized trees trained on image features from the other five patients gave 0.485 (\extra{\hyperlink{Esheet7}{E7}}).

We grouped markers into pairs for epithelium, stroma, immune cells and adipose tissue. On average, each signal correlated most strongly with the prediction for its own pair. The immune markers showed the closest agreement ($r=0.695$). The measured immune peak ranked first in three sections and tied for first in a fourth (\figref[b,e]{4}).

A row of pale spaces crosses window 5 in P02. Two of four candidate RNA profiles shared 14 of their 15 most abundant genes. The correct profile had a stronger adipose signal and a weaker stromal signal. It ranked last with the gene lists and first with eight expression module scores (\figref[d]{4}). Across 96 windows, modules raised correct matches from 36 to 54 (\SIpage{\hyperlink{Ssheet37}{S37}}).

Could the model distinguish tertiary lymphoid structures (TLS) from other lymphoid aggregates? We sampled 37 Visium spots in TLS and 37 in other aggregates across four tumors annotated by van der Leij and Swarbrick.\cite{tls} Mean AUROC was 0.663 with RNA alone and 0.677 with RNA and H\&E (\figref[f]{4}). With both inputs it ranged from 0.184 in P32 to 0.960 in P30.

We then asked the model to search six whole sections without candidate sites. In P02 (\figref[a]{4}), adding histology to RNA maps narrowed the selection from 22 tiles to eight while retaining 24 of 25 TLS spots. Both searches covered at least half the spots in the same 10 of 13 foci and missed all seven TLS spots in P32 (\extra{\hyperlink{Esheet24}{E24}--\hyperlink{Esheet25}{E25}}).

In a human tonsil section studied by Wang et al.,\cite{tonsil} the model ranked blocks by abundance of CD3E, CD20 and CD11c. With block RNA measurements, histology and multiscale tissue maps, mean Spearman correlation reached 0.625 across eight regions. The corresponding transcripts alone gave 0.666 (\extra{\hyperlink{Esheet64}{E64}}).

Within cells, RNA can cluster along the cell edge or nuclear boundary. We illustrated these and three other patterns in a guide based on the categories of Mah et al.\cite{bento} Across 380 MERFISH and seqFISH+ cell--gene maps (\figref[g]{4}), adding the guide raised macro F1 from 0.656 to 0.702 and exact matches to human annotations from 202 to 228. The gain persisted after reshuffling (\si{\hyperlink{Ssheet40}{S40}--\hyperlink{Ssheet41}{S41}} and \extra{\hyperlink{Esheet64}{E64}}).

\section{Reconstructing missing sections and days}

Could the model reconstruct a missing brain section from its position and its neighbors?

Serial sections reveal three-dimensional anatomy at cellular resolution.\cite{coda,spacemap,spateo} We retained 17 coronal planes 0.8\,mm apart in the Allen mouse brain atlas.\cite{allen} In each gap the model drew the midpoint and three planes on either side (\figref[a,b]{5}). Across 112 withheld planes, Dice overlap reached 0.968 for the brain outline. The model captured the shape of the cerebellum but missed some fine folds.

Across five internal regions, mean Dice was 0.858 for the model and 0.850 or 0.858 for signed-distance interpolation, depending on how we treated absent regions. Keeping the model's 16 midpoints and interpolating the other 96 planes gave 0.867 (\si{\hyperlink{Ssheet42}{S42}--\hyperlink{Ssheet43}{S43}} and \extra{\hyperlink{Esheet49}{E49}}).

We withheld all 10,442 cells in the MERFISH section the model had correctly placed sixth (\figref[b]{1}). Given its position and flanking maps, the model estimated cell counts in 0.5-mm squares (\figref[c]{5}). Linear interpolation better matched the distribution here. Across two mice, the model gave a smaller Jensen--Shannon distance between predicted and measured cell fractions in 24 of 30 sections. Total counts could still be far off. In section 56 of the second mouse, the model predicted 23,660 cells where MERFISH recorded 12,602 (\si{\hyperlink{Ssheet44}{S44}--\hyperlink{Ssheet45}{S45}}).

Transport models link cell populations across time,\cite{wot,moscot,tigon} and stVCR models their spatial dynamics.\cite{peng} Could the LLM locate a stress response between sampling dates? In regenerating axolotl telencephalon,\cite{wei} we supplied maps for days 2 and 20 after injury and withheld days 5, 10 and 15. On day 5, the injured half contained 46.7\% of the cells and 64.3\% of the signal from \textit{ATF3}, \textit{TNC} and \textit{S100A10}. The model predicted 48.8\% and 66.2\%, respectively. The predicted share of stress signal peaked on day 5 and the measured share on day 10.

Across 12 density and expression maps, mean Jensen--Shannon distance was about 0.284 for both the model and the endpoint average, and 0.281 for a discrete Schrödinger bridge (\SIpage{\hyperlink{Ssheet46}{S46}} and \extra{\hyperlink{Esheet43}{E43}}). With one day withheld at a time, the model came closer than local linear interpolation on 10 of 12 maps. Averaging the four available dates gave the lowest mean distance (\extra{\hyperlink{Esheet30}{E30}}).

Would cell counts help locate RNA? From days 2 and 20, the model estimated expression per cell on a $16\times8$ grid for the three intervening days (\figref[d,e]{5}). In an ablation, showing counts reduced mean distance from 0.152 to 0.136 across three runs per condition. We multiplied both sets of estimates by measured counts for scoring. The largest gain came from \textit{SOX2}, \textit{NES} and \textit{SLC1A3}, with closer estimates on all three days.

Cell positions and histology can guide estimates at finer scales.\cite{thor,finest} Given the RNA total for a square of axolotl brain, the model divided it among four quadrants. Adding quadrant cell counts raised the mean reduction in squared error relative to an equal split from 17.2\% to 39.4\% (\SIpage{\hyperlink{Ssheet50}{S50}}). In five lung specimens, cell area and immunofluorescence helped refine estimates based on cell counts. Keratins accounted for 94\% of the gain (\extra{\hyperlink{Esheet31}{E31}--\hyperlink{Esheet32}{E32}}).

In mouse somatosensory cortex, we pooled four cells in each of 217 squares. The model used maps of 29 genes and summaries from 302 reference cells to divide known transcript totals among the four cells. Across four target genes, squared error fell by 57.6\% on average relative to an equal split. With totals hidden, mean AUROC for detecting at least one transcript per cell was 0.812 (\figref[f]{5} and \extra{\hyperlink{Esheet66}{E66}}).

On day 5 after injury in mice, inflammatory gene expression peaked in the outermost radial quarter of the infarcted heart and the innermost quarter of the injured tibialis anterior muscle.\cite{heart,muscle} Given the flanking days, the model located both peaks. Across five Visium studies, it recovered 72.9\% of the four strongest regions per map, compared with 69.2\% for linear interpolation. In two studies with two dates withheld, predicted changes averaged only 26\% of the measured amplitude across six gene sets (\extra{\hyperlink{Esheet21}{E21}--\hyperlink{Esheet22}{E22}}).

For an animation linking all five independently sampled axolotl sections, the model proposed displacements every 0.1 day and individual paths in two moving windows (\figref[g,h]{5}). Elsewhere we paired nearby points after displacement. At the outer rim, one proposed path branches on day 3.1, connecting a measured position on day 2 to two on day 5 (\si{\hyperlink{Ssheet48}{S48}--\hyperlink{Ssheet49}{S49}} and \extra{\hyperlink{Esheet28}{E28}}).

\section{Which clues change a prediction?}

Thirty minutes before a U87 glioblastoma cell divided, its fluorescent nucleus narrowed to a short bar.\cite{lfctdata} Could the model tell which of two cells would divide within the hour? Given motion records, it chose correctly in 31 of 60 pairs. Adding three microscopy frames raised the count to 51 (\figref[a]{6} and \SIpage{\hyperlink{Ssheet59}{S59}}).

In the mouse pancreas, only the gene labels changed. Given the same RNA values for 159 pre-endocrine cells, the model predicted rising \textit{Ins2} in eight cells with names hidden and 108 with names restored. The reference indicated 132 rises (\figref[b]{6}).

In fly embryos, \textit{Obp99a} RNA fell in 34 of 36 regions across nine tissues between 7--8 and 8--9 hours. The model predicted the direction correctly in 13 regions from a table and 31 with maps. For the other nine genes combined, maps yielded three fewer correct calls (\figref[c]{6} and \extra{\hyperlink{Esheet61}{E61}}).

Which side of a tonsil boundary was richer in PD-L1 relative to PD-1? The model identified the correct side in 95 of 128 windows from RNA maps alone and in 100 after adding a table and histology. Seurat identified 98. The two methods disagreed in 26 windows (\figref[d]{6} and \extra{\hyperlink{Esheet52}{E52} and \hyperlink{Esheet65}{E65}}).

In mouse brain, the model used RNA to locate the stronger ion signal in 61 pairs of neighboring blocks (\figref[e]{6}). Across three peaks chosen by ridge regression, mean balanced accuracy was 0.595 with a table of RNA--ion associations and 0.648 with 73 reference pairs. Tangram\cite{tangram} scored 0.631. Reference pairs gave no average gain across four kidney tumors (\extra{\hyperlink{Esheet55}{E55} and \hyperlink{Esheet65}{E65}}).

\section{Discussion}

What does a gene name add to a table of numbers? One group of blood cell nuclei had no detectable chromatin accessibility near the \textit{LST1} transcription start site, yet ranked second among 16 groups for \textit{LST1} RNA. The model placed it last when the genes were anonymous and second when we restored their names. Open chromatin near \textit{S100A8} and \textit{FCER1G} suggested a myeloid identity, a possible clue to the abundance of \textit{LST1} RNA (\extra{\hyperlink{Esheet40}{E40}}).

An image can change how a model reads the data or how much it sees (Supplementary Tables~1 and 2, \hyperlink{Esheet48}{E48}). Plotting the same expression changes helped match perturbation responses in one arrangement of the samples. In stem cells, labeled examples accounted for nearly all the improvement in cell-cycle phase estimates. A dial added little. In cortex, thousands of surrounding spots revealed how layers curved around each target. Of the 17 spots in layers 4 and 5 that the maps helped place correctly, the model had initially placed 13 one layer too deep (\SIpage{\hyperlink{Ssheet30}{S30}}).

CAPTAIN learns from paired RNA and protein measurements and EpiAgent from chromatin accessibility.\cite{captain,epiagent} CellWhisperer pairs transcriptomes with text to answer questions about gene expression.\cite{cellwhisperer} Bioinformatics agents can assemble workflows,\cite{biomni,biomedagent} propose experiments\cite{robin} and curate datasets.\cite{scbasecount} With LLM2Bio, a model prediction could guide a conventional analysis. Adding 16 predicted midpoints to the mouse brain atlas raised mean regional Dice overlap for signed-distance interpolation from 0.854 to 0.874 on the other 96 hidden planes (\SIpage{\hyperlink{Ssheet43}{S43}}).

When might a general-purpose model take on work that usually calls for a specialist? On questions requiring both images and text in Humanity's Last Exam, Gemini 1.5 Pro scored 5.0\% and Gemini 2.5 Pro scored 19.0\%. The questions were public before the later model appeared.\cite{hle2026} In a blinded evaluation of answers to 100 questions from physicians, clinicians rated three general-purpose models more highly than two dedicated clinical tools.\cite{vishwanath2026} In neuroimaging, errors in key findings were about half as frequent with NeuroVFM-LLaVA, which read three-dimensional scans, as with GPT-5, which received two-dimensional views.\cite{kondepudi2026}

In spatial transcriptomics, we could test successive models on the same flanking maps from an unpublished tissue series and compare their predictions with the intervening sections. As general-purpose models improve, we expect researchers to answer many such questions without training a model for each task, pretraining a biological foundation model or building a dedicated bioinformatics agent. A biologist tracing a thin cortical layer could ask where it tapers, which transcript best reveals its edge and which section to stain next to test the prediction.
% END MAIN TEXT
\textend

% FIGURES
\startfigures
\def\panelart{\includegraphics[page=2,width=.957\linewidth]{Art/Plates.pdf}}
\mainfig{1}{Cell density reveals the anatomical order of mouse brain sections}{%
\textbf{a,}~The 38 tasks grouped by biological question. Numbers identify tasks in \hyperlink{Esheet68}{E68}. LLM, large language model.
\textbf{b,}~Among the first nine shuffled sections from mouse 1, images 9 and 8 came from opposite ends of the brain. The model placed both correctly at ranks 6 and 137. Sections in \textbf{b,c} are scaled to fit.
\textbf{c,}~Largest shifts between predicted (Slot) and recorded (Rank) positions. Kendall's $\tau$ was 0.990 for 147 sections in mouse 1 and 0.991 for 66 in mouse 2.
\textbf{d,}~The model recovered the order of all 15 sections spaced 1\,mm apart. Letters identify sections. Axial spacing is expanded. We colored \textbf{d,e} by recorded position after scoring.}{%
\textbf{e,}~Mouse 1 sections in shuffled, predicted and recorded order. Strips show 147 sections at 150 possible positions. Scale bars in \textbf{b,e}, 1\,mm.
\textbf{f,}~Cortical pairs in model order, numbered by position within each donor.
\textbf{g,}~Axolotl brain sections before and after ordering. We added the dates after scoring.
\textbf{h,}~32 displaced sections aligned to eight fixed references (\hyperlink{Esheet23}{E23}).
\textbf{i,}~Five models each read the same RNA profiles ten times (\hyperlink{Esheet69}{E69}). Each dot scores one answer labeling eight islet cells, classifying eight regions as gray or white matter, or ordering six endoderm stages. Filled dots mark exact answers. Open dots mark one cell error or a swap of the 72- and 96-h samples.}

\def\panelart{\includegraphics[page=3,width=.945\linewidth]{Art/Plates.pdf}}
\mainfig{2}{RNA markers distinguish islet cells and trace progress through differentiation}{%
\textbf{a,}~96 islet cells on principal components (PCs) of 32 markers. We hid four hormone genes. PP, pancreatic polypeptide. Rings mark errors. Darker dots in \textbf{a,c} show higher expression.
\textbf{b,}~FUCCI phase (outer ring) and RNA estimates (inner ring) for 96 stem cells with eight reference profiles and a phase dial. Center, mean absolute error in turns. FUCCI, fluorescent ubiquitination-based cell cycle indicator. Right, RPE1 cycle progress at 0\,min. BF, brightfield. Scale bar, 10\,$\mu$m. Frames from Leger et al.\cite{leger} (CC BY 4.0), cropped and rescaled, with H2B in cyan.
\textbf{c,}~384 cells colored by day or by progress (0--100) estimated from marker bars or RNA profiles with daily references. Gray, 1,152 other cells.
\textbf{d,}~Daily profiles on discovery PCs, colored relative to each donor's mean. Bars mark medians across 32 donors.}{%
\textbf{e,f,}~Day-2 markers and the monocyte fraction among later monocytes and neutrophils. Dots represent clones ($n=96$) in \textbf{e} and cells in \textbf{f}.
\textbf{g,}~We split pancreatic RNA counts at random. Half A supplied inputs and projection. Half B defined the reference. Insets show smoothed directions for 159 pre-endocrine cells (gold). EP, endocrine progenitor. Scores in \textbf{g,i} are mean cosines with eight-gene reference vectors before projection (\hyperlink{Esheet62}{E62}).
\textbf{h,}~Spliced (S) and unspliced (U) RNA in half A with scVelo fits. Below, reference signs and predictions from S and stage cues.
\textbf{i,}~96 RPE1 cells on PCs of S. Teal marks higher LLM scores, orange higher scVelo scores. Dots compare predicted and reference signs for \textit{AURKB} in six FUCCI intervals.}

\def\panelart{\includegraphics[page=4,width=.941\linewidth]{Art/Plates.pdf}}
\mainfig{3}{Whole-section maps improve cortical layer assignments at individual spots}{%
\textbf{a,}~Four sections of human prefrontal cortex per donor. Stack spacing is schematic. Maps show Visium spots in each donor's first section. PC1--3, first three principal components. Red, green and blue (RGB) encode \textit{MBP}, \textit{CUX2} and \textit{PCP4}, respectively. Blue marks assignments shallower than the reference, orange deeper ones. L3* denotes L2/3 in Br5595. WM, white matter. Scale bars, ten spot spacings.
\textbf{b,}~The adjusted Rand index (ARI) measures agreement with reference layers in each section (33,086 spots in total). Cluster colors maximize overlap. Ward clustering used spatial adjacency and smoothing. In section 151671, the model assigned all 245 layer 4 spots to layer 5. Rings mark one example.}{%
\textbf{c,}~Macro F1 averages classes within sections. Adding a map to the table corrected 35 of 192 calls (teal dots) and introduced eight errors (orange crosses). Open circles mark 28 errors with both inputs.
\textbf{d,}~Rings mark the first corrected layer 4 or 5 call per section shown. Single-gene maps and reference labels are for display.
\textbf{e,}~Contours trace layers on the moving section. Scores give nearest-spot layer agreement across the gap.
\textbf{f,}~The model chose the map with higher ARI in 13 pairs (teal outlines) and lower ARI in three (orange).
\textbf{g,}~Maps from Br8100. $\eta^2$ is the fraction of variance explained by layers, averaged over Br5292 and Br5595. This pair ranks 32nd of 64 by absolute difference in $\eta^2$. With marker maps, the model chose the larger effect in 49 pairs.}

\def\panelart{\includegraphics[page=5,width=.957\linewidth]{Art/Plates.pdf}}
\mainfig{4}{Breast tumor histology reveals local differences in immune gene expression}{%
\textbf{a,}~Sixteen windows on a hematoxylin and eosin (H\&E) section from patient P02. Circles in \textbf{b--e} enlarge window centers.
\textbf{b,}~Windows with the highest measured mean expression of each marker pair in three tumors. Black rings mark measured and predicted peaks in P02.
\textbf{c,}~Measured and predicted expression of both \textit{PTPRC} and \textit{CD3D} peaks in window 2. Filled dots mark correct matches among four RNA profiles.
\textbf{d,}~For window 5, the correct profile (D) ranked fourth with the top 15 genes and first with eight modules (two shown). We added source images after scoring. In \textbf{b,c,e}, we standardized measurements and predictions separately within each section ($z$ scores capped at $\pm2$).}{%
\textbf{e,}~Magenta and blue frame the highest and lowest measured immune signals. Rings mark peaks, including a tie in the predictions for P32.
\textbf{f,}~37 spots in tertiary lymphoid structures (TLS, teal circles) and 37 in other lymphoid aggregates (orange squares). Gold marks the center, teal the six nearest spots and purple the next 12. TLS scores (0--100) use RNA alone (gray) or with H\&E (blue).
\textbf{g,}~RNA positions in 15 cells per assay. Blue shading marks nuclei. Orange indicates dual labels. Rings locate enlargements. For each assay and pattern we show the singly labeled cell--gene pair with the most transcripts. Cyan numbers show model scores (0--100) with the visual guide.}

\def\panelart{\includegraphics[page=6,width=.957\linewidth]{Art/Plates.pdf}}
\mainfig{5}{Cell counts help locate RNA during axolotl brain regeneration}{%
\textbf{a,}~Ticks mark 17 input planes (dark blue), 16 predicted midpoints (orange) and 96 other predictions (light blue). Dots sample 100-$\mu$m voxel centers. Ventral views isolate three regions. Scale bars in \textbf{a,c}, 2\,mm.
\textbf{b,}~Mean Dice overlap across five regions on 112 hidden planes. The hybrid keeps model midpoints and interpolates signed distances. For absent regions we used the negative of the image diagonal (\hyperlink{Ssheet43}{S43}). Green marks anteroposterior (AP) positions 59--65.
\textbf{c,}~MERFISH cells shaded by density. Maps interpolate counts between centers of 0.5-mm squares. The model gave a lower Jensen--Shannon (JS) distance than linear interpolation on 24 of 30 sections.}{%
\textbf{d,}~Axolotl gene expression per cell, scaled to each row's 98th percentile.
\textbf{e,}~Mean expression per cell on a $16\times8$ grid, shown at measured positions. Both predictions average three runs using days 2 and 20. The bottom row adds intermediate cell counts (\hyperlink{Ssheet47}{S47}).
\textbf{f,}~For 868 cortical cells, the model estimated counts (log scale, capped at 32) with totals given and detection scores P(+) with totals hidden. Both used 302 osmFISH reference cells (\hyperlink{Esheet66}{E66}). Scale bar, 1\,mm.
\textbf{g,}~Measured sections (blue dates) and frames from the 0.1-day sequence (orange). Colors identify cell groups. Boxes mark the outer rim.
\textbf{h,}~The proposed branch on day 3.1 links one point on day 2 to two on day 5 in independent samples (\hyperlink{Ssheet49}{S49}).}

% FIGURE SIX
\def\panelart{\includegraphics[width=.95745\linewidth]{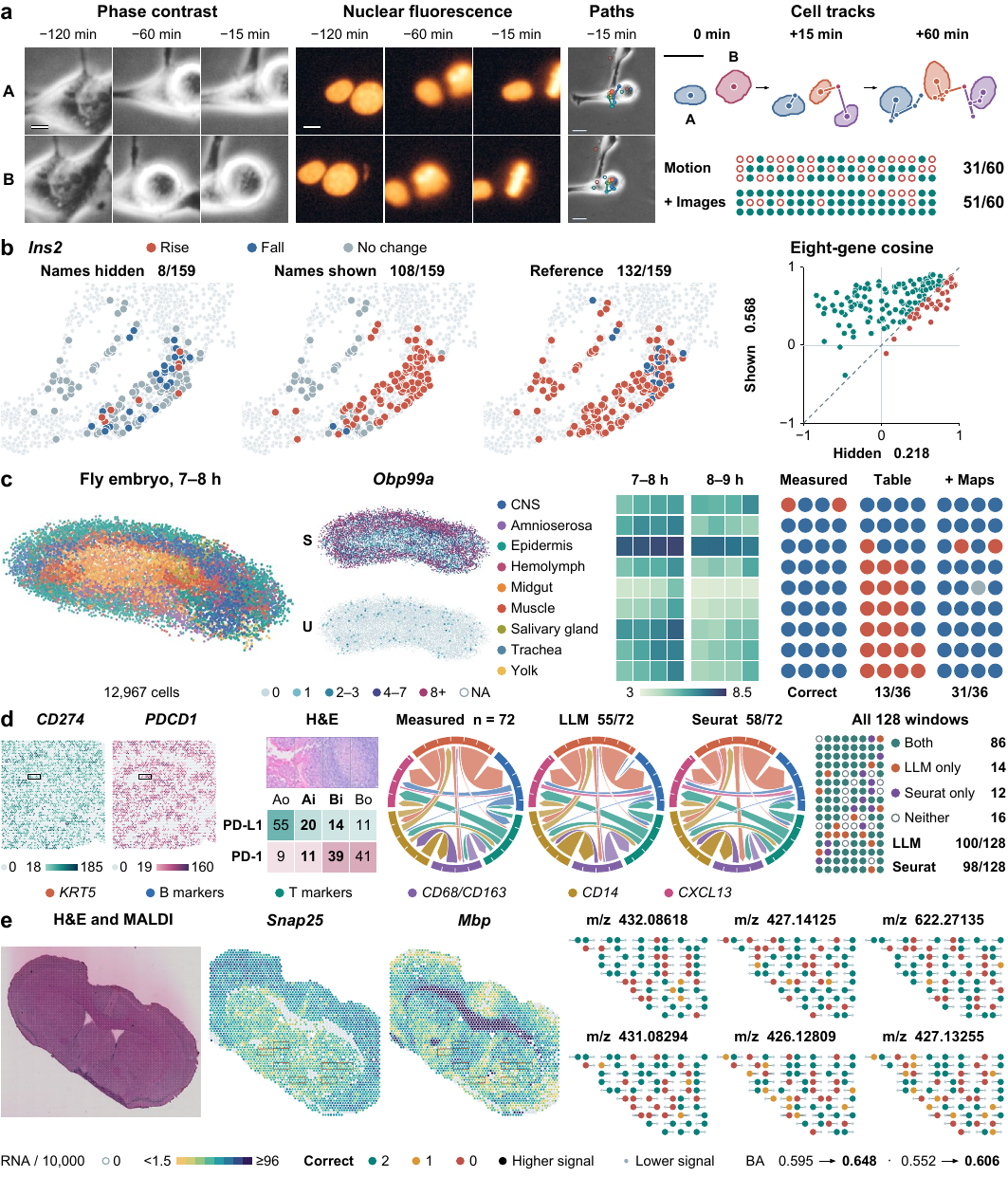}}
\mainfig{6}{Images, gene names and reference examples shape biological predictions}{%
\textbf{a,}~U87 cell B divided at $+15$ min. Paths from $-120$ to 0 min overlie the $-15$ min image. Filled dots mark correct choices (\hyperlink{Ssheet59}{S59}). Scale bars, 25 pixels (close-ups) and 50 pixels (paths and tracks). Cropped from Gachloo et al.\cite{lfctdata} (CC~BY~4.0), with nuclei in gold.
\textbf{b,}~Predicted and reference changes in \textit{Ins2} in 159 mouse pre-endocrine cells. Dots compare eight-gene cosines per cell. Axes give means. Teal marks higher cosine with names (\hyperlink{Esheet39}{E39}).
\textbf{c,}~Spliced (S) and unspliced (U) \textit{Obp99a} counts per cell at 7--8 h\cite{spateo} (NA, empty library). Tiles show spliced RNA (log$_2$[1 + counts per 10,000]) in held-out early cells and a second embryo. Each row spans four bands, inner to outer. Dots show directions as in \textbf{b} (first reading, \hyperlink{Esheet61}{E61}).}{%
\textbf{d,}~Tonsil RNA maps (counts per million, log scale). Boxes locate the H\&E window. Numbers give protein shares by strip (\%). Ribbons count the 72 windows with distinct RNA profiles. Color marks the PD-L1 side and the tip the PD-1 side of the larger cross-product. Dots mark which methods were correct in each of 128 windows (\hyperlink{Esheet52}{E52}). Adapted from 10x Genomics (\href{https://www.10xgenomics.com/datasets/gene-protein-expression-library-of-human-tonsil-cytassist-ffpe-2-standard}{standard} and \href{https://www.10xgenomics.com/datasets/visium-cytassist-gene-and-protein-expression-library-of-human-tonsil-with-add-on-antibodies-h-e-6-5-mm-ffpe-2-standard}{add-on}, CC~BY~4.0).
\textbf{e,}~At each ion peak, lines join 61 mouse brain block pairs. Larger dots mark the stronger signal. Color counts correct calls in two readings with 73 reference pairs. Balanced accuracy (BA) compares a summary table with 73 examples for peaks selected by ridge regression (top) or reliability (bottom, \hyperlink{Esheet55}{E55}). Cropped from \href{https://doi.org/10.5281/zenodo.17246900}{Causer, SpaMTP} (CC~BY~4.0).}

\finishfigures

% METHODS
\def\partstamp{Methods}
\textstart
\fontsize{10.03}{11.72}\selectfont
\section{Methods}
\mt{Prediction and scoring} In all 38 tasks, the model answered independently without seeing reference answers or other methods' predictions. Once the model submitted its predictions, we matched them to references by identifier for scoring (\hyperlink{Ssheet5}{S5}--\hyperlink{Ssheet7}{S7}). The model received no feedback on whether individual answers were correct.

\mt{Model and instructions} We used \mbox{GPT-6.3-Astra} as our primary model in OpenAI Codex (\hyperlink{Ssheet5}{S5}). The authors directed AI assistants in preparing figures and tables with general tools for data processing, statistics and visualization. Given a biological question, a key to the display and an answer format, the model refined its own prompts and returned predictions directly. We used no additional training, dedicated bioinformatics agent or expert-written prompts.

The model worked offline. Most tasks allowed basic calculations and plotting. We prohibited external searches, access to source datasets, calls to other models including biological foundation models, and use of specialist software or existing open-source code to solve the task. We ran comparison methods separately. Their access to genes, labels and tissue context varied (\hyperlink{Esheet33}{E33}--\hyperlink{Esheet36}{E36}, \hyperlink{Esheet54}{E54}, \hyperlink{Esheet65}{E65}).

\mt{Input representations} We varied how we displayed the same data or added measurements, tissue context or labeled examples (\hyperlink{Esheet63}{E63}--\hyperlink{Esheet64}{E64}). We scored each input separately on the same targets with the same metric. For each task, \hyperlink{Esheet68}{E68} reports the best score among the input conditions listed for that sample. Allocating a known RNA total and detecting transcripts with the total hidden were separate tasks (\hyperlink{Esheet66}{E66}).

\mt{Serial sections} We drew unlabeled density maps of 147 and 66 mouse brain sections,\cite{zhang} fixing scale and orientation within each brain. We randomized order and identifiers twice per full stack and three times per widely spaced subset. For $n$ sections and $I$ inverted pairs, Kendall's $\tau=1-4I/[n(n-1)]$. We counted neighboring pairs still in order and those also still adjacent. We minimized path length in image space exactly for 15 sections and by segment reversal from several starting orders for larger stacks (\hyperlink{Ssheet9}{S9}--\hyperlink{Ssheet11}{S11}). For axolotl brain we tested ordering by day after injury with all cells or 6,500 per section (\hyperlink{Ssheet8}{S8}, \hyperlink{Esheet2}{E2}).

\mt{Cell identity and composition} We hid four hormone genes in 24 islet cells per endocrine type and scored labels against study annotations. We also shuffled 32 markers and hid group means. Blood cell labels came from enrichment libraries. We summed counts in disjoint pools of eight or twenty cells and scored all four fractions together (\hyperlink{Ssheet12}{S12}--\hyperlink{Ssheet13}{S13}, \hyperlink{Ssheet53}{S53}). In cortex, 120 squares of side 125\,$\mu$m each held at least six cells and lay at least 125\,$\mu$m from the reference area. Root mean squared error weighted all 600 fractions equally (\hyperlink{Esheet26}{E26}--\hyperlink{Esheet27}{E27}).

In 217 four-cell squares, we measured the fractional reduction in summed squared error per gene relative to equal RNA shares. The Brier score measured mean squared error for detection of at least one molecule (\hyperlink{Ssheet51}{S51}--\hyperlink{Ssheet52}{S52}). For quadrants of 72-$\mu$m lung squares, we averaged error reduction over five specimens and three gene groups (\hyperlink{Esheet31}{E31}--\hyperlink{Esheet32}{E32}).

\mt{Linked measurements} We paired four shuffled antibody profiles with RNA profiles one to one and tested protein predictions in other cells. From chromatin accessibility, the model ranked RNA abundance across 16 groups of 12 nuclei per page. We compared signed responses to perturbations within donors or matched four anonymous signatures at a time. With candidates hidden, the model predicted eight scores per signature, each equal to $-\log_{10}(P)$ times the sign of the log fold change (\hyperlink{Ssheet54}{S54}--\hyperlink{Ssheet58}{S58}).

\mt{Cell cycles and division} Phase error was the shorter arc on a fluorescence clock of unit circumference. In the RPE1 channel ablation, we predicted the fraction of time elapsed between divisions from brightfield images 120, 60 and 0 minutes before the query. We paired errors with and without H2B fluorescence within eight sets of 12 tracks (\hyperlink{Ssheet14}{S14}--\hyperlink{Ssheet15}{S15}). In four U87 fields, one track per pair branched within an hour. The model saw two hours of movement and frames taken 120, 60 and 15 minutes before the cutoff (\hyperlink{Ssheet59}{S59}).

\mt{Development and lineage} We compared displays in 180 human embryonic stem cells and tested them in 578 others. In an independent study, 32 donors supplied gene summaries and 32 more supplied 1,536 cells for neighborhood calculations. Three cells per donor per day gave 384 targets from eight experiments. Before scoring, we chose the change in Kendall's $\tau_b$ to compare displays. Correct cross-day rankings earned one point and ties half a point. We ran diffusion pseudotime in Scanpy\cite{scanpy} on graphs of 384 or 1,536 cells (\hyperlink{Esheet37}{E37}). We evaluated predicted effects of day on gene expression in the second donor group (\hyperlink{Ssheet16}{S16}--\hyperlink{Ssheet20}{S20}). We scored all nine complete Live-seq pairs, eight confirmed by barcode.\cite{liveseq}

In mouse blood,\cite{weinreb} barcodes linked day-2 progenitors to monocytes and neutrophils sampled on days 4 and 6. We predicted the monocyte fraction among these descendants. For 96 clones, 11 shared with the fate analysis, we also predicted day-6 means for eight genes and measured the reduction in squared error relative to means from 664 reference clones (\hyperlink{Ssheet21}{S21}--\hyperlink{Ssheet23}{S23}, \hyperlink{Esheet63}{E63}).

\mt{RNA velocity and direction} We averaged cosine similarities to reference directions in eight-gene space before projection. Zero vectors scored zero. The calibrated simulation supplied an equilibrium profile and allowed continuous predictions. Predictions ranged from $-2$ to $+2$ in pancreas and $-4$ to $+4$ for the cell cycle.

For 145 pancreatic cells we identified $\alpha$ and $\beta$ cells among the 30 nearest neighbors in eight-gene space (\hyperlink{Ssheet24}{S24}--\hyperlink{Ssheet25}{S25}). For 159 others we used the ten nearest $\alpha$ or $\beta$ cells in a separate principal component space (\figref[g,h]{2}). The reference pointed from the query to the mean of the more common local type, choosing $\alpha$ in ties. We used smoothed spliced RNA standardized by gene. The unlabeled atlas included all 234 reference cells and excluded all 304 queries.

In a separate test, we randomly split molecules between input and scoring. We smoothed each cell with 14 neighbors from its own pool (pre-endocrine or other), chosen using full counts with displayed genes excluded. On the uniform manifold approximation and projection (UMAP) embedding, we weighted unit steps toward neighbors by centered cosine similarity. We fit deterministic scVelo to both RNA layers in 3,696 cells.\cite{scvelo} We divided each component by the gene's standard deviation in spliced expression.

For RPE1, we fit periodic curves to 472 other cells and averaged their slopes at each query's FUCCI phase. The model saw eight targets and four summaries of 16 markers. We fit scVelo with 24 genes and 30 neighbors in 96 cells, rescaled residuals to standardized log expression (\hyperlink{Esheet57}{E57}) and projected both methods' arrows onto the first two principal components of spliced RNA for the eight genes. Streamlines followed local means of unit vectors with the same Gaussian weights across methods in each tissue. Pancreatic arrows use split (\hyperlink{Esheet62}{E62}) or original counts (\hyperlink{Esheet67}{E67}). Mouse stem-cell references used three DNA-content gates. \hyperlink{Esheet39}{E39}, \hyperlink{Esheet46}{E46}--\hyperlink{Esheet47}{E47} and \hyperlink{Esheet56}{E56}--\hyperlink{Esheet60}{E60} detail the comparisons.

\mt{Cortical layers and registration} We supplied layer names, assigned each Visium spot to the polygon containing its center and scored partitions by adjusted Rand index. For 192 spots with identical tables across inputs, we averaged F1 over layers within sections, then over sections. We applied predicted rotations, scales and shifts directly, scoring distances to original positions in transformed mouse sections and layer agreement at nearest labeled spots in human cortex. For quartets we used the first four nominated genes detected in at least 1\% of tissue spots and required matches within two target spot spacings. We averaged agreement over 12 ordered pairs per quartet and then over three donors. We ranked genes by the fraction of expression variance explained by layer in validation donors (\hyperlink{Ssheet27}{S27}--\hyperlink{Ssheet35}{S35}, \hyperlink{Esheet23}{E23}, \hyperlink{Esheet38}{E38}, \hyperlink{Esheet45}{E45}).

\mt{Histology and RNA location} We aligned breast tumor images to spots and calculated Pearson correlations across 16 windows per gene and patient, averaging over eight genes and six patients. We averaged AUROC for candidate lymphoid sites across four patients. For whole sections the model rated tiles on a $24\times24$ grid from 0 to 9. We measured average precision at immune-labeled spots and counted a focus as detected if tiles scoring at least 5 covered half or more of its annotated spots (\hyperlink{Ssheet36}{S36}--\hyperlink{Ssheet38}{S38}, \hyperlink{Esheet24}{E24}--\hyperlink{Esheet25}{E25}). Within cells, we compared RNA patterns scoring at least 50 out of 100 with human labels, with and without a five-pattern guide (\hyperlink{Ssheet39}{S39}--\hyperlink{Ssheet41}{S41}, \hyperlink{Esheet64}{E64}).

\mt{Tonsil boundaries} For each pair of eight-spot strips, we multiplied mean PD-L1 on one side by mean PD-1 on the other. We compared the two orientations at each boundary. Separately, we summed both products per pair and compared inner with outer pairs. We scored all 128 windows, giving ties half credit (\hyperlink{Esheet65}{E65}). For display (\hyperlink{Esheet52}{E52}), we standardized $\log(1+x)$ RNA values per gene across 256 strips. We assigned strips by the highest mean marker score among \textit{KRT5}, \textit{MS4A1/CD79A}, \textit{CD3D/CD4/TRAC}, \textit{CD68/CD163}, \textit{CD14} and \textit{CXCL13}. Ribbons show the 72 boundaries between different profiles.

\mt{Spatial reconstruction} We retained 17 coronal planes at 0.8-mm intervals in the Allen reference volume.\cite{allen} We encoded half-sections as intervals on a $20\times57$ grid, expanded predicted intervals, reflected them across the midline and cropped regional masks to the predicted outline. Dice scores pooled hidden voxels per mask. We also combined predicted midpoints with signed-distance interpolation. For mouse cell density we held out 15 sections per animal, normalized each map to sum to one and calculated the square root of the base-2 Jensen--Shannon divergence (\hyperlink{Ssheet42}{S42}--\hyperlink{Ssheet45}{S45}).

\mt{Prediction across time} From axolotl days 2 and 20, the model mapped cell density and three RNA groups onto a $16\times8$ grid for days 5, 10 and 15. We also requested per-cell rates relative to section means, three times per RNA group with and without intermediate cell counts. In both conditions we multiplied rates by measured counts, normalized maps and averaged scores (\hyperlink{Ssheet46}{S46}--\hyperlink{Ssheet47}{S47}). A third test supplied four dates and withheld one (\hyperlink{Esheet30}{E30}). Across five equally weighted Visium studies we compared 16 regional means defined by radius and depth from the sampling edge. For two hidden dates, amplitude was the standard deviation across 16 regional changes (\hyperlink{Esheet21}{E21}--\hyperlink{Esheet22}{E22}).

\mt{Connecting sampled sections} The animation used all five ARTISTA dates and the 0.1-day step in the stVCR video code.\cite{peng} For each frame the model supplied progress $q(t)$ and cumulative displacements at 12 sites. Gaussian weighting gave displacement $D(t)$ at starting point $X$. Outside two moving windows we paired points by distance after displacement, allowing different labels. For a point continuing to $Y$ on day $b$, its position was
\[
 P(t)=X+D(t)+q(t)\,[Y-X-D(b)].
\]
Inside the windows the model specified 658 links, 102 branches and 64 exits. The full display includes 29,679 links, 8,842 branches and 5,194 exits. Each branch starts on a moving point. The renderer scheduled branches and exits outside the windows and color changes throughout. The 181 frames connect five independent samples through 176 proposed intermediate views (\hyperlink{Ssheet48}{S48}--\hyperlink{Ssheet49}{S49}, \hyperlink{Esheet20}{E20}, \hyperlink{Esheet28}{E28}).

\mt{Statistical analysis} We paired predictions by target. For endoderm differentiation (\hyperlink{Ssheet17}{S17}), we resampled eight experiments with replacement 5,000 times. The 2.5th and 97.5th percentiles of the differences in pooled $\tau_b$ define the interval. We specify resampling units and draws for other intervals.

\section{Data availability}
We simulated RNA profiles and reanalyzed published measurements, images and annotations (\hyperlink{datarecords}{D1--D4}). Data providers specify reuse terms. The project repository provides \href{https://github.com/Code2Bioinformatics/LLM2Bio/blob/f98732e6bec8cfdbc85f6fc57d3275bf41614066/src/llm2bio/data/selected.json}{scores for all 38 tasks} and their \href{https://github.com/Code2Bioinformatics/LLM2Bio/tree/f98732e6bec8cfdbc85f6fc57d3275bf41614066/src/llm2bio/data/evidence}{components}. For \figref[i]{1}, the accompanying data include the prompts, recorded answers, reported counts of identical replies and scores for five models (\hyperlink{Esheet69}{E69}--\hyperlink{Esheet70}{E70}).

\section{Code availability}
The \href{https://github.com/Code2Bioinformatics/LLM2Bio}{LLM2Bio repository} provides example inputs and scripts to verify scores and replay selected tasks. The English instructions adapt the study prompts. The \href{https://code2bioinformatics.github.io/LLM2Bio/}{project website} shows the \href{https://code2bioinformatics.github.io/LLM2Bio/\#whole}{whole-section animation} and enlargements of the \href{https://code2bioinformatics.github.io/LLM2Bio/\#wall}{medial wall} and \href{https://code2bioinformatics.github.io/LLM2Bio/\#rim}{outer rim}.

\section{Use of artificial intelligence}
The authors conceived the study and directed multiple AI agents in OpenAI Codex to write code and run the experiments. After the authors reviewed the results, a large language model drafted the manuscript and prepared the figures. The authors revised the manuscript. An LLM then checked the results throughout the manuscript against the experimental records.
\textend

\clearpage
\def\partstamp{References}
\phantomsection\pdfbookmark[1]{References}{artrefs}

  \begin{multicols}{2}
  \def\bibfont{\normalfont\fontsize{10.03}{11.98}\selectfont}
  \setlength{\bibsep}{1.25pt}

\interlinepenalty=10000\relax
\renewcommand{\bibnumfmt}[1]{#1.}
\renewcommand{\bibsection}{\noindent{\sffamily\bfseries\color{ink}\fontsize{12.3}{14.5}\selectfont References\par}\vspace{5pt}}

\end{multicols}

\let\textsuperscript\raisednumber
\input{supplement.tex}
\input{further.tex}
\input{dataindex.tex}
\end{document}

%% file: authors.tex
\begingroup
\centering\color{ink}
{\sffamily\bfseries\fontsize{12.0}{14.1}\selectfont
Yinbo~Liu\textsuperscript{1,*}\quad Handi~Gao\textsuperscript{2,3}\quad Shun~Chen\textsuperscript{4}\quad Xiaodi~Yan\textsuperscript{5}\quad Peiting~Shi\textsuperscript{6}\\[1pt]
Ningfeng~Que\textsuperscript{6}\quad Kun~Qian\textsuperscript{7}\quad Shigui~Li\textsuperscript{8}\quad Hong~Wang\textsuperscript{9}\quad Wen~Zhang\textsuperscript{10,11,*}\par}
\vspace{1.7mm}
{\fontsize{10.03}{11.6}\selectfont\color{greyink}
\textsuperscript{1}School of Computer Science, Wuhan University.\enspace
\textsuperscript{2}School of Mathematics and Statistics, Wuhan University.\enspace
\textsuperscript{3}School of Materials Science and Engineering, Shanghai Jiao Tong University.\enspace
\textsuperscript{4}School of Artificial Intelligence, Wuhan University.\enspace
\textsuperscript{5}Institute of Zoology, Chinese Academy of Sciences, and University of Chinese Academy of Sciences.\enspace
\textsuperscript{6}College of Future Technology, Peking University.\enspace
\textsuperscript{7}School of Mathematical Sciences, Peking University.\enspace
\textsuperscript{8}School of Mathematics, South China University of Technology.\enspace
\textsuperscript{9}School of Biomedical Engineering, Nanjing University.\enspace
\textsuperscript{10}Department of Electrical Engineering and Computer Science, Florida Atlantic University.\enspace
\textsuperscript{11}Center for Omics Technologies and Data Engineering, Florida Atlantic University.\par}
\vspace{1mm}
{\fontsize{10.2}{11.8}\selectfont\textsuperscript{*}\textbf{Correspondence to} Yinbo~Liu (\href{mailto:yinboliu@whu.edu.cn}{\textcolor{blueink}{yinboliu@whu.edu.cn}}) and Wen~Zhang (\href{mailto:zhangw@fau.edu}{\textcolor{blueink}{zhangw@fau.edu}}).\par}
\vspace{1.7mm}
\endgroup

%% file: supplement.tex
\clearpage
\begingroup
\normalfont\normalsize
\setcounter{page}{1}
\setlength{\multicolsep}{12pt plus 4pt minus 3pt}
\setlength{\columnsep}{10pt}
\newgeometry{left=30.5mm,right=30.5mm,top=44.5mm,bottom=43.5mm,headheight=22pt,headsep=5mm,footskip=10mm}
\definecolor{ink}{HTML}{000000}
\definecolor{acc}{HTML}{000000}
\definecolor{faint}{HTML}{BDCDD0}
\definecolor{note}{HTML}{000000}
\definecolor{wine}{HTML}{000000}
\hypersetup{linkcolor=acc,urlcolor=acc}
\setlength{\parindent}{0pt}
\setlength{\parskip}{1.65mm}
\setlength{\emergencystretch}{1.7em}
\widowpenalty=8000
\clubpenalty=8000
\hyphenpenalty=320
\raggedbottom
\newcommand{\parttag}{}
\newcommand{\thepartname}{}
\renewcommand{\thepage}{S\arabic{page}}
\setlength{\headwidth}{\textwidth}\pagestyle{fancy}
\fancyhf{}
\fancyhead[L]{\foliofont Supplementary Information}
\fancyhead[R]{\foliofont \thepartname}
\fancyfoot[L]{\foliofont \hyperlink{front}{Article}\quad \hyperlink{Ssheet2}{Task index}\quad \hyperlink{Esheet1}{Further analyses}\quad\hyperlink{datarecords}{Data sources}}
\fancyfoot[R]{\foliofont \thepage}
\renewcommand{\headrulewidth}{.48pt}
\renewcommand{\headrule}{\hbox to\headwidth{\color{black!28}\leaders\hrule height \headrulewidth\hfill}}
\newcommand{\spage}[3]{%
\clearpage\def\parttag{#2}%
\ifnum#1<5\def\thepartname{Task index}\else
\ifnum#1<8\def\thepartname{Study design}\else
\ifnum#1<12\def\thepartname{Ordering sections}\else
\ifnum#1<16\def\thepartname{Cell identity and phase}\else
\ifnum#1<20\def\thepartname{Development and time}\else
\ifnum#1<27\def\thepartname{Clonal fate and RNA dynamics}\else
\ifnum#1<36\def\thepartname{Cortical organization}\else
\ifnum#1<42\def\thepartname{Tissue and subcellular structure}\else
\ifnum#1<46\def\thepartname{Spatial reconstruction}\else
\ifnum#1<50\def\thepartname{Tissue across time}\else
\ifnum#1<54\def\thepartname{Resolution and composition}\else
\ifnum#1<59\def\thepartname{Linked molecular measurements}\else
\ifnum#1<60\def\thepartname{Cell division}\else
\ifnum#1<62\def\thepartname{Data sources}\else
\fi\fi\fi\fi\fi\fi\fi\fi\fi\fi\fi\fi\fi\fi
\typeout{SI-SOURCE-#1-PAGE-\arabic{page}}%
\pdfbookmark[1]{S#1. #3}{Sentry#1}\hypertarget{Ssheet#1}{}%
\setlength{\parskip}{1.4mm}%
{\sffamily\bfseries\color{black}\fontsize{16}{19.4}\selectfont #3\hfill
{\color{black}\bfseries\itshape\fontsize{10.03}{11.0}\selectfont #2}\par}%
\vspace{.55mm}%
\color{ink}\fontsize{11.25}{15.43}\selectfont\ignorespaces}
% Keep each plate at its natural aspect ratio. Local optical adjustments move
% its empty border into the surrounding glue without masking any image or type.
\newcommand{\platewidth}{179mm}
\newcommand{\beforeplate}{0pt}
\newcommand{\afterplate}{0pt}
\newcommand{\fitplate}[3]{\ifdim#1>\linewidth\renewcommand{\platewidth}{\linewidth}\else\renewcommand{\platewidth}{#1}\fi\renewcommand{\beforeplate}{#2}\renewcommand{\afterplate}{#3}}
\newcommand{\artfig}[1]{\par\nobreak\vspace{\beforeplate}\noindent\makebox[\linewidth][c]{#1}\par\nobreak\vspace{\afterplate}}
\newcommand{\captext}[1]{\par\begingroup\fontsize{10.35}{13.35}\selectfont #1\par\endgroup\vspace{.6mm}{\color{faint}\hrule height .35pt}\relax\vspace{.65mm}}
\newcommand{\para}[1]{\par\noindent\textbf{\color{black}#1.}\enspace\ignorespaces}
\newcommand{\subhead}[1]{\par\addvspace{1.5mm}{\sffamily\bfseries\color{black}\fontsize{10.8}{13.1}\selectfont #1\par}\nopagebreak}
\newcommand{\callout}[1]{\par\addvspace{2.7mm}{\fontsize{11.8}{14.6}\selectfont\bfseries\color{black}#1\par}\addvspace{2.1mm}}
\newcommand{\doi}[2]{\href{https://doi.org/#1}{#2}}
\newcommand{\mini}[1]{\par\begingroup\fontsize{10.03}{12.4}\selectfont\color{note}#1\par\endgroup}
\renewcommand{\tnote}[1]{\mini{#1}}
\newcommand{\tablabel}[1]{{\bfseries\color{black}\fontsize{10.03}{11.82}\selectfont #1}}
\newcommand{\tabstart}[1]{\par\addvspace{.9mm}\begingroup\small\sffamily\fontsize{10.03}{11.82}\selectfont\renewcommand{\arraystretch}{1.135}\setlength{\tabcolsep}{1.75pt}\arrayrulecoloraux\noindent\begin{tabular*}{\linewidth}{@{\extracolsep{\fill}}#1@{}}\toprule}
\newcommand{\arrayrulecoloraux}{}
\newcommand{\tabend}{\bottomrule\end{tabular*}\par\endgroup}
\newcommand{\sgoto}[1]{\hyperlink{Ssheet#1}{S#1}}
\newcommand{\contentslineitem}[3]{\noindent\hyperlink{Ssheet#1}{{\sffamily\bfseries\color{black}#2}}\hfill #3\par}

\pdfbookmark[0]{Supplementary Information}{volumeS}

% --- S1 ---
\spage{1}{LLM2Bio}{Supplementary Notes}
\newcommand{\sanalysis}[1]{\hyperlink{Esheet#1}{E#1}}
\newcommand{\sindexscore}[2]{\hyperlink{Esheet#1}{\textcolor{ink}{#2}}}
{\raggedright\fontsize{20.2}{22.6}\selectfont\bfseries General-purpose multimodal LLMs directly tackle\\diverse spatiotemporal transcriptomics tasks\par}
\smallskip
\fitplate{179mm}{-6.26bp}{-5.15bp}
\artfig{\includegraphics[page=7,width=\platewidth]{Art/Plates.pdf}}
\mini{Five sections of the regenerating axolotl brain pose three questions. In what order were they collected (\sgoto{8})? What did the tissue look like between the first and last samples (\sgoto{46})? Which paths could connect cell positions across days (\sgoto{48})? Each dot marks one of 46,189 cells, colored by cell group. From left to right, the sections contain 7,668, 8,106, 9,436, 9,663 and 11,316 cells.}
\subhead{Guide by topic}
{\setlength{\parskip}{2.6mm}
\newcommand{\notetopic}[4]{\noindent\hyperlink{#2}{{\sffamily\bfseries\color{black}\makebox[1.75em][l]{#1}#3}}\hfill #4\par}
\notetopic{1}{Ssheet2}{Study design and task index}{\sgoto{2}--\sgoto{4}\quad\sgoto{5}--\sgoto{7}\quad\sanalysis{1}}
\notetopic{2}{Esheet48}{How data representation shapes the answer}{\sgoto{5}\quad\sanalysis{44}\quad\sanalysis{48}\quad\sanalysis{63}--\sanalysis{64}}
\notetopic{3}{Ssheet12}{Cell identity, composition and the cell cycle}{\sgoto{12}--\sgoto{15}\quad\sgoto{53}\quad\sgoto{59}\quad\sanalysis{26}--\sanalysis{27}\quad\sanalysis{51}}
\notetopic{4}{Ssheet16}{Differentiation, clonal fate and RNA dynamics}{\sgoto{16}--\sgoto{26}\quad\sanalysis{10}--\sanalysis{16}\quad\sanalysis{56}--\sanalysis{60}\quad\sanalysis{67}}
\notetopic{5}{Ssheet27}{Spatial organization within cells and tissues}{\sgoto{11}\quad\sgoto{27}--\sgoto{35}\quad\sgoto{40}--\sgoto{41}\quad\sgoto{50}--\sgoto{52}\quad\sanalysis{66}}
\notetopic{6}{Ssheet36}{Tumor pathology and lymphoid tissue}{\sgoto{36}--\sgoto{39}\quad\sanalysis{24}--\sanalysis{25}\quad\sanalysis{52}}
\notetopic{7}{Ssheet54}{Linking RNA to proteins, chromatin and ions}{\sgoto{54}--\sgoto{58}\quad\sanalysis{40}\quad\sanalysis{55}}
\notetopic{8}{Ssheet9}{Section order and 3D brain reconstruction}{\sgoto{9}--\sgoto{10}\quad\sgoto{42}--\sgoto{45}\quad\sanalysis{23}}
\notetopic{9}{Ssheet46}{Cell and tissue dynamics in space and time}{\sgoto{8}\quad\sgoto{46}--\sgoto{49}\quad\sanalysis{21}--\sanalysis{22}\quad\sanalysis{53}\quad\sanalysis{61}}
\notetopic{10}{Ssheet6}{Generalization across donors and studies}{\sgoto{6}\quad\sgoto{17}--\sgoto{18}\quad\sgoto{35}\quad\sanalysis{5}\quad\sanalysis{40}}
\notetopic{11}{Esheet68}{Comparisons with other methods and models}{\sanalysis{68}\quad\sanalysis{33}--\sanalysis{36}\quad\sanalysis{54}\quad\sanalysis{65}\quad\sanalysis{69}--\sanalysis{70}}
\notetopic{12}{Ssheet7}{Data sources and evaluation}{\sgoto{7}\quad\sgoto{60}--\sgoto{61}\quad\sanalysis{17}--\sanalysis{20}\quad\sanalysis{29}\quad\hyperlink{Dsheet1}{D1}--\hyperlink{Dsheet4}{D4}}
}
\subhead{How to read the task index}
Each score in the index (\sgoto{2}--\sgoto{4}) links to the corresponding analysis. The Compare column links to other methods (\sanalysis{33}--\sanalysis{36}). \sanalysis{68} explains how we summarized the 38 tasks. Examples may show other inputs.

% --- S2 ---
\spage{2}{Task index}{Reading a cell, a clone, or a tissue section}
Can the model recognize an insulin-producing cell when \textit{INS} is hidden? With four hormone genes masked, it identified all 24 $\beta$ cells. Its only error was an $\alpha$ cell that strongly expressed markers of pancreatic polypeptide cells (\sgoto{12}).

\fitplate{179mm}{-2.48bp}{-10.15bp}
\artfig{\includegraphics[page=8,width=\platewidth]{Art/Plates.pdf}}
\subhead{From tissue order to RNA dynamics}
\tabstart{lllll}
\tablabel{Task} & \tablabel{Analysis} & \tablabel{Model result} & \tablabel{Compare} & \tablabel{Examples}\\
\midrule
T01 & Order five brain sections from density maps & \sindexscore{63}{3/3 shuffles correct} & \sanalysis{33} & \sgoto{8}\\
T02 & Order 384 cells along the path to endoderm & \sindexscore{63}{Kendall $\tau_b=0.7841$} & \sanalysis{34} & \sgoto{16}--\sgoto{18}\\
T03 & Align six pairs of cortical sections & \sindexscore{33}{83.94\% layer agreement} & \sanalysis{33} & \sgoto{31}--\sgoto{32}\\
T04 & Trace cortical layers across eight sections & \sindexscore{33}{Adjusted Rand index 0.6192} & \sanalysis{33} & \sgoto{27}\\
T05 & Match a tumor image to one of four RNA profiles & \sindexscore{35}{54/96 windows correct} & \sanalysis{35} & \sgoto{37}\\
T06 & Identify four endocrine cell types from markers & \sindexscore{48}{95/96 cells correct} & \sanalysis{34} & \sgoto{12}\\
T07 & Estimate cell-cycle phase from RNA & \sindexscore{63}{Mean error 0.1534 turns} & \sanalysis{34} & \sgoto{14}\\
T08 & Recognize tertiary lymphoid structures at 74 sites & \sindexscore{35}{Mean AUROC 0.6772} & \sanalysis{35} & \sgoto{38}\\
T09 & Predict the monocyte fraction in 96 clones & \sindexscore{63}{Spearman $\rho=0.4442$} & \sanalysis{34} & \sgoto{21}--\sgoto{22}\\
T10 & Infer RNA direction in 145 pancreatic cells & \sindexscore{67}{Mean cosine 0.4470} & \sanalysis{34} & \sgoto{24}--\sgoto{25}\\
\tabend
\tnote{T07 measures the shorter distance around the cell-cycle clock. T08 combines RNA and histology. We averaged the area under the receiver operating characteristic curve (AUROC) across four patients, weighting each equally.}

\subhead{How the choice of measurements shapes the answer}
\para{Choosing markers} The model identified 53 of 96 islet cells from each cell's 20 most abundant remaining transcripts. A panel of 32 markers corrected 43 errors and introduced one. Of the corrections, 41 involved $\delta$ cells or pancreatic polypeptide cells. A separate panel identified 255 of 256 purified blood cells by source library (\sgoto{13}).

\para{Two kinds of time} For cells collected on days 2 and 3, the model earned 66.0\% of the possible pairwise points with marker bars and 77.8\% with gene summaries (\sgoto{17}). Adding a 32-gene profile and daily averages from other donors brought the score to 82.4\% (\sanalysis{63}). Ties earned half credit. The T07 clock joins each cell's measured fluorescence phase (outer ring) to its estimate (inner ring). Phases 0 and 1 coincide.

\para{Following a clone} A barcode links blood progenitors to their descendants. Using all day-2 progenitors in each clone instead of one raised the rank correlation for monocyte fractions from 0.434 to 0.444 across 96 clones (\sgoto{22}, \sanalysis{63}).

\para{Reading RNA direction} In T10, the reference points toward nearby differentiated cells in expression space. We used different rules to choose neighbors for the 145 cells here and the 159 on \sanalysis{60} (\sanalysis{67}). In the placenta we asked how well unspliced RNA patterns agreed between two random halves of the counts (\sgoto{26}).

% --- S3 ---
\spage{3}{Task index}{From RNA locations to a whole brain}
How often do neighboring brain sections stay together? In one shuffle of 147 sections, the model recovered the relative order of 99.5\% of all pairs. Of 146 neighboring pairs, 83 remained adjacent in the correct order (\sgoto{9}--\sgoto{10}).

\fitplate{179mm}{-2.48bp}{-10.12bp}
\artfig{\includegraphics[page=9,width=\platewidth]{Art/Plates.pdf}}
\subhead{Gene patterns, tissue organization and reconstruction}
\tabstart{lllll}
\tablabel{Task} & \tablabel{Analysis} & \tablabel{Model result} & \tablabel{Compare} & \tablabel{Examples}\\
\midrule
T11 & Pick the gene that varies more by cortical layer & \sindexscore{64}{49/64 pairs correct} & \sanalysis{35} & \sgoto{34}--\sgoto{35}\\
T12 & Rank 96 genes in panel 2 by day effect & \sindexscore{64}{Spearman $\rho=0.8539$} & \sanalysis{35} & \sgoto{20}\\
T13 & Identify five patterns of RNA localization & \sindexscore{64}{Macro F1 of 0.7016} & \sanalysis{35} & \sgoto{40}--\sgoto{41}\\
T14 & Assign cortical layers to 192 spots & \sindexscore{33}{Mean macro F1 of 0.8043} & \sanalysis{33} & \sgoto{28}--\sgoto{30}\\
T15 & Find both adjacent pairs among four sections & \sindexscore{33}{2/2 series correct} & \sanalysis{33} & \sgoto{11}\\
T16 & Choose the more accurate of two cortical maps & \sindexscore{33}{13/16 choices correct} & \sanalysis{33} & \sgoto{33}\\
T17 & Predict relative RNA levels from tumor histology & \sindexscore{35}{Mean Pearson $r=0.5754$} & \sanalysis{35} & \sgoto{36}\\
T18 & Reconstruct five brain regions in 112 planes & \sindexscore{33}{Mean Dice 0.8583} & \sanalysis{33} & \sgoto{42}--\sgoto{45}\\
T19 & Predict tissue maps on three days of regeneration & \sindexscore{35}{Mean JS distance 0.2842} & \sanalysis{35} & \sgoto{46}--\sgoto{49}\\
T20 & Order 147 and 66 sections from two mouse brains & \sindexscore{33}{Mean Kendall $\tau=0.9903$} & \sanalysis{33} & \sgoto{9}--\sgoto{10}\\
\tabend
\tnote{The T13 image shows 1,279 RNA locations in one MERFISH cell. Scores average five patterns in T13 and eight sections in T14. Dice measures overlap. Smaller Jensen--Shannon (JS) distances indicate closer matches. In T20 we averaged two runs per mouse, then weighted both mice equally.}

\subhead{What does a map add?}
\para{Anatomical landmarks} In T11 the model chose the gene with a stronger layer association in 47 of 64 pairs using maps and smoothing curves (\sgoto{35}). With six anatomical markers and total RNA to locate the genes in the cortex, it chose correctly in 49 pairs (\sanalysis{64}). We measured layer associations in two other donors.

\para{A wider field} Adding a section map to the same table in T14 raised correct layer assignments from 129 to 156 of 192. The map helped the model correct 35 errors and introduced eight new errors. Layers 4 and 5 accounted for 14 of the 27 additional correct calls (\sgoto{30}).

\para{Position and order} For T18, we supplied 17 sections and the positions of 112 missing planes. Dice averaged 0.858 across five internal regions and reached 0.968 for the whole brain (\sgoto{43}). For T20, we hid the positions and asked the model to infer section order from density maps.

\para{Time between sections} In T19, the model saw axolotl tissue on days 2 and 20 and predicted maps for days 5, 10 and 15. Mean JS distance across 12 maps was 0.28415 for the model and 0.28386 for the endpoint average (\sgoto{46}). The paths on \sgoto{48}--\sgoto{49} connect observations from all five days.

% --- S4 ---
\spage{4}{Task index}{From a pooled count to the same cell over time}
Can the model match an antibody profile to the right blood cell? It recovered all 48 matches in groups of four cells from different RNA classes and 26 of 48 when all four belonged to the same class (\sgoto{55}).

\fitplate{179mm}{-2.48bp}{-5.25bp}
\artfig{\includegraphics[page=10,width=\platewidth]{Art/Plates.pdf}}
\mini{The tonsil image comes from 10x Genomics (\sgoto{39}) and the brightfield and cyan H2B frames from Leger et al. (\sgoto{15}). We cropped and annotated both under \href{https://creativecommons.org/licenses/by/4.0/}{CC BY 4.0}.}
\subhead{Allocating molecules to cells}
\tabstart{lllll}
\tablabel{Task} & \tablabel{Analysis} & \tablabel{Model result} & \tablabel{Compare} & \tablabel{Examples}\\
\midrule
T21 & Divide known RNA totals among four cells & \sindexscore{66}{SSE reduction 57.60\%} & \sanalysis{36} & \sgoto{51}\\
T22 & Detect RNA in cells with gene totals hidden & \sindexscore{66}{Mean AUROC 0.8116} & \sanalysis{36} & \sgoto{52}\\
T23 & Estimate four cell fractions in 120 blood pools & \sindexscore{36}{Fraction RMSE 0.0689} & \sanalysis{36} & \sgoto{53}\\
\tabend
\tnote{T21 and T22 use maps of 29 genes and summaries from 302 other cells. T21 measures the reduction in the sum of squared errors (SSE) relative to equal shares. In T22 a single detected molecule counts as positive.}
\subhead{Molecular partners, responses, and cell histories}
\tabstart{lllll}
\tablabel{Task} & \tablabel{Analysis} & \tablabel{Model result} & \tablabel{Compare} & \tablabel{Examples}\\
\midrule
T24 & Estimate eight surface proteins from RNA & \sindexscore{64}{Mean $\rho=0.5253$} & \sanalysis{36} & \sgoto{54}\\
T25 & Match RNA and proteins without paired examples & \sindexscore{36}{74/96 correct} & \sanalysis{36} & \sgoto{55}\\
T26 & Rank RNA by chromatin accessibility, donor 1 & \sindexscore{36}{Mean $\rho=0.5935$} & \sanalysis{36} & \sgoto{56}\\
T27 & Estimate 640 expression changes in eight donors & \sindexscore{36}{Pooled RMSE 0.1337} & \sanalysis{36} & \sgoto{57}\\
T28 & Match responses across cell types without examples & \sindexscore{64}{70/80 correct} & \sanalysis{36} & \sgoto{58}\\
T29 & Predict day 6 RNA from day 2 cells in each clone & \sindexscore{63}{SSE reduction 15.94\%} & \sanalysis{34} & \sgoto{23}\\
T30 & Rank tonsil proteins from RNA and histology & \sindexscore{64}{Mean $\rho=0.6250$} & \sanalysis{35} & \sgoto{39}\\
T31 & Predict which U87 track branches within one hour & \sindexscore{63}{51/60 pairs correct} & \sanalysis{34} & \sgoto{59}\\
T32 & Estimate cycle progress from images and radial profiles & \sindexscore{63}{MAE 13.0395 points} & \sanalysis{34} & \sgoto{15}\\
T33 & Select the later RNA profile in each Live-seq pair & \sindexscore{34}{9/9 pairs correct} & \sanalysis{34} & \sgoto{19}\\
\tabend
\tnote{RMSE is root mean squared error and $\rho$ is Spearman rank correlation. T29 measures SSE reduction relative to gene means from 664 reference clones. T31 combines microscopy and motion. T32 adds radial profiles from 25 frames to both imaging channels. Mean absolute error (MAE) is in percentage points.}

\subhead{Cell behavior and molecular gradients}
\tabstart{lllll}
\tablabel{Task} & \tablabel{Analysis} & \tablabel{Model result} & \tablabel{Compare} & \tablabel{Details}\\
\midrule
T34 & Predict RNA changes in 36 fly embryo regions & \sindexscore{61}{Mean cosine 0.3348} & \sanalysis{35} & \sanalysis{54}\\
T35 & Recognize double-positive sorting events & \sindexscore{51}{AUROC 0.8932} & \sanalysis{36} & \sanalysis{54}\\
T36 & Orient protein signals at 128 tonsil boundaries & \sindexscore{52}{100/128 correct} & \sanalysis{35} & \sanalysis{65}\\
T37 & Forecast fluorescence in 32 MCF7 cell tracks & \sindexscore{68}{Scaled MAE 94.7917} & \sanalysis{34} & \sanalysis{53}\\
T39 & Infer three ion gradients from mouse brain RNA & \sindexscore{55}{Balanced accuracy 0.6481} & \sanalysis{33} & \sanalysis{65}\\
\tabend
\tnote{T34 uses the first reading with maps and T35 uses replicate 4. In T37 we used complete tracks from acquisition 233 and multiplied mean nuclear fluorescence by 10,000.}

% --- S5 ---
\spage{5}{Reading protocol}{From a biological question to a prediction}
\para{Preparing the question} The authors directed AI assistants in preparing the images and tables. Each question specified the biological target, the scales and orientation, any labeled examples and the answer format. We kept the target labels and the outputs of comparison methods separate from the model's input.

\para{Making a prediction} The general-purpose multimodal model refined its own prompts and answered directly, without task-specific training, handcrafted specialist prompts or a dedicated bioinformatics agent. It worked offline. Most tasks allowed general calculations and plots using the supplied data. We prohibited external searches, access to source datasets, other models including biological foundation models, specialist software and existing analysis pipelines.

\subhead{Ordering brain sections from images alone}
For the first mouse (\sgoto{9}), we used these instructions, translated here into English.

{\leftskip=6mm\rightskip=5mm\color{note}\itshape
These are coronal MERFISH sections of one adult mouse brain hemisphere. Orientation and display scale are fixed. The dorsal side is at the top and the midline is toward the right. Cell density increases from cyan to orange. Arrange all 147 sections in anatomical order from anterior to posterior. The numbers are random display identifiers. The pages are unordered. Sort across all pages together. Use each number from 1 to 147 exactly once. Return an integer array without leading zeros. View only the assigned images. Do not use the internet, access other files, or run analysis programs.\par}

\fitplate{179mm}{-0.90bp}{-4.16bp}
\artfig{\includegraphics[page=11,width=\platewidth]{Art/Plates.pdf}}
\mini{This row from the first input page shows random labels 6--10. Images 8 and 9 reappear in Fig.~1b.}
\subhead{Examples of inputs, answers and withheld measurements}
\tabstart{llll}
\tablabel{Task} & \tablabel{Model input} & \tablabel{Answer format} & \tablabel{Held for scoring}\\
\midrule
T20 & Oriented density maps & One ordered list & Section ranks\\
T06 & Islet expression table & One of four types & Source labels\\
T02 & Developmental markers & Progress from 0 to 100 & Collection day\\
T10 & Spliced and unspliced RNA & Eight signed changes & Reference direction\\
T13 & RNA and two outlines & Five confidence scores & Human consensus\\
T18A & Coronal planes and positions & Intervals on a grid & Atlas regions\\
\tabend
\tnote{For pancreatic RNA (\sgoto{24}--\sgoto{25}), the model graded each change from $-2$ to $+2$. For subcellular localization (\sgoto{40}), we included every pattern scoring at least 50 out of 100, allowing multiple labels.}

\para{Biological clues} We anchored the differentiation scale at pluripotency near 0, primitive streak near 30, mesendoderm near 55 and endoderm at 80--100. For RNA direction, we explained that more unspliced RNA at similar spliced levels could signal an increase. For islet cells, we named four populations and allowed repeated labels.

\para{Scoring} Separate programs matched answers to targets by identifier, scored them and ran comparison methods. We added reference colors to the figures after prediction.

\mini{Session records identify GPT-6.3-Astra in OpenAI Codex. The exact model version was unavailable for some predictions, including RNA direction estimates.}

% --- S6 ---
\spage{6}{Study design}{Which observations did we hold out?}
Each islet donor contributed different cells to two tests. In the cortex, we asked whether a pattern seen in one person also occurred in two others. For endoderm differentiation, we took a display chosen in one study and tested it in another.

\fitplate{179mm}{-3.27bp}{-7.51bp}
\artfig{\includegraphics[page=12,width=\platewidth]{Art/Plates.pdf}}
\captext{\textbf{a,}~Each set of 96 islet cells came from the same 17 donors. Dot color marks cell type. Axes compare mean marker scores. \textbf{b,}~One of 64 gene pairs in two discovery sections. Darker spots show higher expression. Colors mark layers in eight sections from two other donors. \textbf{c,}~Each study has its own expression map on the first two principal components (PC1, PC2). Orange cells helped us choose the display. Gray cells contributed to the projection.}

\tabstart{lll}
\tablabel{Task} & \tablabel{Test sample} & \tablabel{Information held out}\\
\midrule
T02 & 384 cells from 32 donors & Collection day in a second study\\
T06 & 96 islet cells & Identity of new cells from the same donors\\
T07 & 96 cells from six donors & Fluorescence phase of each new cell\\
T09 & 96 blood cell clones & Descendant counts in new clones\\
T11 & 64 gene pairs & Layer effects in two other donors\\
T12 & 96 genes & Day effects in 32 other donors\\
T14 & 192 spots on eight sections & Layer labels in two other donors\\
T20 & 147 and 66 brain sections & Physical order within each mouse\\
\tabend
\tnote{See \sgoto{60}--\sgoto{61} for the studies, sample sizes and data records.}

\para{Transferring a display} In the H9 study, we used 30 cells at each of six time points to choose a display and reserved 578 for testing (\sanalysis{4}). We compared the chosen gene summaries with marker bars in a separate study of induced pluripotent stem cells (\sgoto{17}). The 32 discovery donors and 32 validation donors came from different experiments. Within the validation set, we used all 12 cells per donor per day to define neighborhoods without labels. The model scored three cells per donor per day over four days.

\para{Changing the question} The same breast tumor image could support two tasks. In T17 the model estimated the expression of eight genes from histology alone. In T05 it chose one of four RNA profiles. In mouse brain, T20 hid section order. For reconstruction in T18, we supplied the positions and hid measurements at selected planes.

\para{Changing the information} In T06, a rule chose the largest of four marker averages. A nearest-centroid classifier used labels from other donors (\sgoto{12}). In T14, we sampled four spots per available layer in each section and withheld these quotas. Keeping the same targets, instructions and tables let us isolate the effect of showing the surrounding tissue (\sgoto{28}--\sgoto{30}).

% --- S7 ---
\spage{7}{Study design}{How did we score predictions?}
\para{Order and adjacency} The 147 sections from the first mouse form 10,731 pairs. The model reversed 53 in one ordering, giving Kendall's $\tau=1-2(53/10{,}731)=0.9901$. Of the 146 pairs adjacent in the brain, 122 retained their relative order. Of those, 83 also remained adjacent (\sgoto{10}).

\fitplate{179mm}{-4.06bp}{-16.94bp}
\artfig{\includegraphics[page=13,width=\platewidth]{Art/Plates.pdf}}
\captext{Six sections from the first ordering of mouse 1. Each dot marks a MERFISH cell shaded by local density. Numbers identify the recorded sections. Swapping 88 and 89 separates 87 from 88. Of 15 pairs, 14 retained their order. Two of five neighboring pairs remained adjacent in the correct order.}

\tabstart{lll}
\tablabel{Measure} & \tablabel{Calculation} & \tablabel{Better score}\\
\midrule
Pairwise order & Fraction correct, with half credit for tied predictions & Higher\\
Spearman correlation & Pearson correlation of ranks, assigning average ranks to ties & Higher\\
Circular error & Shorter arc between measured and predicted phases, in turns & Lower\\
Cosine & Dot product of unit direction vectors & Higher\\
Adjusted Rand index & Pairwise cluster agreement adjusted for chance & Higher\\
Macro F1 & Unweighted mean of F1 across classes or patterns & Higher\\
Dice coefficient & Twice the overlap divided by the sum of the two mask sizes & Higher\\
Jensen--Shannon distance & Square root of the base-2 Jensen--Shannon divergence & Lower\\
\tabend
\tnote{For each class, F1 is twice the number of true positives divided by the sum of predicted and actual positives. We assigned a cosine of zero to a zero prediction vector.}

\para{Developmental time} We compared each cell with every cell collected on a later day. A correct order earned one point and a tie half a point. Kendall's $\tau_b$ accounts separately for ties in collection time and model score. Before scoring the independent human study, we chose the change in $\tau_b$ to compare marker bars with gene summaries (\sgoto{17}).

\para{Averaging across patients and regions} In T17 we calculated Pearson's $r$ across 16 windows for each gene in each patient, then averaged over eight genes and six patients. In T08 we ranked lymphoid sites within each patient and averaged the four areas under the receiver operating characteristic curve. In T18 we pooled voxels across hidden planes, calculated Dice for each brain region and averaged over five regions.

\para{Uncertainty and replication} In T02 each of 5,000 bootstrap samples contained eight experiments drawn with replacement. We kept each cell's two predictions together and recalculated both pooled rank correlations. The 2.5th and 97.5th percentiles of their paired differences give the 95\% interval. In T20, reshuffling sections tested sensitivity to presentation order. A second mouse tested generalization to another brain.

% --- S8 ---
\spage{8}{T01}{Dating the regenerating axolotl brain}
\fitplate{179mm}{-3.80bp}{-12.59bp}
\artfig{\includegraphics[page=14,width=\platewidth]{Art/Plates.pdf}}
\captext{\textbf{a,}~Axolotl telencephalon at 2, 5, 10, 15, and 20 days after injury, with the injured side on the right. The top row shows all 46,189 cells, with 7,668, 8,106, 9,436, 9,663, and 11,316 dots from left to right. The next two rows show the same 6,500 cells per section at a common scale and with widths and heights matched. Each silhouette covers 38,000 pixels. Colors identify sampling days. Filled circles mark complete sequences in the correct order. \textbf{b,}~Each dot represents one pair of days in one shuffle. Orange marks a reversal. \textbf{c,}~All five shuffles of the silhouettes gave the same sequence, with days 2 and 5 exchanged.}

\para{The last section} In the ARTISTA series of \doi{10.1126/science.abp9444}{Wei et al.}, the day 20 section was the widest and contained the most cells. Cell count alone ordered all five dates correctly, as did the model in three shuffles of the full maps. After sampling 6,500 cells per section and rescaling the outlines, we obtained silhouettes of identical width, height, and area for days 5 and 20 (\hyperlink{Esheet2}{E2}). The model still distinguished these days. It placed day 20 last in all 24 orderings across six inputs.

\para{The early days} Seven expression maps summarized 24 genes, including \textit{ATF3} in the stress group and \textit{SOX2} in the progenitor group. From these maps the model ordered 27 of 30 pairs correctly and recovered one complete sequence in three shuffles. All three reversals involved day 2 or day 5 (\hyperlink{Esheet42}{E42}). A table summarized each gene group by mean expression and fraction of positive cells on each side, the difference in means, and the Wasserstein distance between distributions. With these summaries, the model ordered 15 of 30 pairs correctly and missed all three sequences. Spectral ordering recovered 9 of 30 pairs from the maps and 21 of 30 from the table.

% --- S9 ---
\spage{9}{T20}{Local shifts in two reconstructed mouse brains}
\fitplate{179mm}{-3.27bp}{-11.54bp}
\artfig{\includegraphics[page=15,width=\platewidth]{Art/Plates.pdf}}
\captext{\textbf{a,}~Oblique and dorsal views of 147 coronal half-sections from mouse 1 and 66 from mouse 2 in the model's first predicted order. Each dot retains the measured position of a cell within its section. Both brains share a physical scale. Color gives the recorded section number along the anterior--posterior axis, added after ordering. \textbf{b,}~Dorsal views colored by predicted rank minus recorded rank. Blue marks shifts toward the front of the brain, yellow and red toward the back, and gray an exact match. \textbf{c,}~Each curve links the recorded and predicted ranks of one section near the largest shifts. The rows use different scales. All scale bars, 1~mm.}

\para{From cell density to anatomy} The model ordered shuffled maps of cell density from the MERFISH atlas of \doi{10.1038/s41586-023-06808-9}{Zhang et al.} from anterior to posterior. We placed the measured cells in that order at the available section positions, retaining gaps for three missing sections in mouse 1 and seven in mouse 2. At spacings of 100 and 200~$\mu$m, the two stacks contain 2,846,908 and 1,227,408 cells, respectively. The model placed 94 of 147 sections and 51 of 66 at their recorded ranks (\sgoto{10}).

\para{Neighbors that moved together} In mouse 1, the three sections at ranks 13--15 kept their order but moved back three places as a group. The section at rank 20 moved ahead of all three to rank 13. In mouse 2, two shifts of three ranks covered different distances. Moving from rank 55 to 52 spanned 0.6~mm. Moving from rank 59 to 62 spanned 0.8~mm, from section 63 to 67, because section 64 was missing.

% --- S10 ---
\spage{10}{T20}{Brain sections trade places over short distances}

\para{Widely spaced sections} The model ordered 15 density maps correctly in all three shuffles per mouse. We took every tenth section from 6 to 146 in mouse 1 and rounded 15 evenly spaced positions between ranks 3 and 64 in mouse 2. We also tested silhouettes once for mouse 2.

\tabstart{lrrrrrr}
 & \multicolumn{3}{c}{\tablabel{Mouse 1, 15 sections}} & \multicolumn{3}{c}{\tablabel{Mouse 2, 15 sections}}\\
\cmidrule(lr){2-4}\cmidrule(lr){5-7}
\tablabel{Ordering} & \tablabel{$\tau$} & \tablabel{Pairs} & \tablabel{Rank MAE} & \tablabel{$\tau$} & \tablabel{Pairs} & \tablabel{Rank MAE}\\
\midrule
LLM, each of three shuffles & 1.0000 & 105 & 0.00 & 1.0000 & 105 & 0.00\\
LLM, silhouettes & --- & --- & --- & 0.6952 & 89 & 1.87\\
Tissue area & 0.3143 & 69 & 3.47 & 0.2762 & 67 & 3.60\\
Cell count & 0.2000 & 63 & 4.27 & 0.3524 & 71 & 3.07\\
First principal component & 0.2000 & 63 & 4.13 & 0.1619 & 61 & 3.87\\
Density path & 0.2190 & 64 & 4.27 & 0.1810 & 62 & 4.00\\
Ordered reference mouse & --- & --- & --- & 0.7143 & 90 & 1.87\\
\tabend
\tnote{Each Pairs column gives the number of anterior--posterior pairs ordered correctly out of 105. Kendall's $\tau$ scores the order as returned. MAE denotes mean absolute error. Dashes mark comparisons confined to mouse 2.}

\subhead{Ordering all available sections}
\tabstart{llrrrrrrrr}
\tablabel{Mouse} & \tablabel{Ordering} & \tablabel{$\tau$} & \tablabel{Inversions} & \tablabel{Rank MAE} & \tablabel{Axial MAE} & \tablabel{Max.} & \tablabel{Order} & \tablabel{Joined} & \tablabel{Exact}\\
\midrule
1 & LLM 1 & 0.9901 & 53 & 0.612 & 0.0612 & 7 & 122 & 83 & 94\\
  & LLM 2 & 0.9879 & 65 & 0.735 & 0.0735 & 6 & 118 & 79 & 89\\
  & Area & 0.2709 & 3,912 & 34.653 & 3.6014 & 114 & 77 & 11 & 5\\
  & Count & 0.2278 & 4,143 & 37.279 & 3.8680 & 134 & 71 & 5 & 0\\
  & PC1 & 0.2431 & 4,061 & 36.721 & 3.8150 & 132 & 74 & 8 & 5\\
  & Path & 0.8906 & 587 & 5.442 & 0.5565 & 101 & 99 & 45 & 25\\
  & Reference & 0.7704 & 1,232 & 10.068 & 1.0408 & 98 & 79 & 16 & 13\\
\addlinespace
2 & LLM 1 & 0.9907 & 10 & 0.303 & 0.0667 & 3 & 60 & 51 & 51\\
  & LLM 2 & 0.9925 & 8 & 0.242 & 0.0545 & 3 & 60 & 52 & 53\\
  & Area & 0.2625 & 791 & 15.939 & 3.5394 & 46 & 38 & 16 & 12\\
  & Count & 0.2541 & 800 & 16.091 & 3.5455 & 51 & 35 & 3 & 0\\
  & PC1 & 0.2019 & 856 & 16.727 & 3.7030 & 51 & 38 & 5 & 3\\
  & Path & 0.1776 & 882 & 17.727 & 3.9636 & 46 & 41 & 19 & 10\\
  & Reference & 0.7231 & 297 & 7.182 & 1.6182 & 37 & 42 & 15 & 16\\
\tabend
\tnote{LLM 1 and 2 denote shuffles. Inversions count reversed pairs out of 10,731 and 2,145. Axial MAE uses recorded positions in mm. Max. gives the largest rank error. Of 146 and 65 neighboring pairs, Order counts those still in order and Joined those also adjacent. Exact counts sections at their recorded ranks out of 147 and 66.}

\para{Near neighbors} All reversals spanned at most eight ranks. In mouse 1, the first shuffle gave 122 correct orders for 146 neighboring pairs, 132 of 145 pairs with one intervening section, and 140 of 142 with four.

\para{Repeatability} Across shuffles, 93 sections in mouse 1 and 59 in mouse 2 kept their ranks ($\tau=0.9899$ and $0.9963$). Against recorded ranks, mean $\tau$ across mice and shuffles was 0.9903.

\para{Image similarity} PC1 and Path start at the smaller end section and use square roots of smoothed densities. We solved the shortest Euclidean path exactly for 15 maps. For full stacks we followed nearest neighbors from several starts and reversed segments to shorten paths. Reference uses cosine similarity to the other mouse's ordered maps. On $80\times90$ grids, a path through cell fraction maps gave $\tau=0.5764$ and $0.8900$ (mean 0.7332). Nearest-neighbor matching to the other mouse using unnormalized maps gave 0.8125 and 0.6876 (mean 0.7501, \hyperlink{Esheet33}{E33}).

% --- S11 ---
\spage{11}{T15}{Matching neighboring sections of human cortex}
\fitplate{179mm}{-4.33bp}{-10.22bp}
\artfig{\includegraphics[page=16,width=\platewidth]{Art/Plates.pdf}}
\captext{\textbf{a,}~Unsmoothed \textit{PCP4} expression in the first shuffle of each donor. We show the other three markers for section A of Br5595. Each gene shares a color scale across sections. The black bar spans ten spot spacings. \textbf{b,}~Colors link each input to its place in the model's sequence and in the tissue. We added section numbers after scoring and display the earlier pair on the left. \textbf{c,}~Letters denote positions within each shuffle. The model reported two pairs and a four-section sequence separately. A sequence and its reverse receive the same score.}

\para{A bend in the cortex} In donor Br5595, the band of \textit{PCP4} expression arches across sections A and B. In C and D, it runs closer to the lower edge. The model paired A with B and C with D. In the prefrontal cortex atlas of \doi{10.1038/s41593-020-00787-0}{Maynard et al.}, each pair comprises consecutive $10\,\mu$m sections. About $300\,\mu$m separates the pairs. We centered each section independently and hid its identity.

\para{Order within a pair} Four sections allow three pairings and 12 sequences up to reversal. Across three shuffles per donor, the model recovered both pairs in Br5292 and Br5595. It also recovered the full sequence in Br5292. In Br5595 it consistently exchanged just the two neighbors 151669 and 151670. Registering the images (\sgoto{32}), finding the closest disjoint pairs, and joining them by the shortest link gave the same sequences (\hyperlink{Esheet49}{E49}). In a separate series from Br8100, the model recovered both pairs in all four shuffles and the full sequence in two.

% --- S12 ---
\spage{12}{T06}{Islet cell identity without four hormone genes}
\fitplate{179mm}{-2.75bp}{-5bp}
\artfig{\includegraphics[page=17,width=\platewidth]{Art/Plates.pdf}}
\captext{\textbf{a,}~Expression $z$ scores for 32 markers in 96 human islet cells from 17 donors, with 24 cells per reference type. Each column represents one cell and each row one gene. Strips show model labels from the 20 most abundant remaining transcripts or the marker panel. The outlined cell appears in \textbf{d}. \textbf{b,}~Ribbon widths count cells, colored by the reference labels in the middle column. \textbf{c,}~Each dot represents one cell. The axes contrast mean marker scores for $\alpha$ and pancreatic polypeptide (PP) cells and for $\beta$ and $\delta$ cells. \textbf{d,}~Marker scores for the circled $\alpha$ cell, GSM2159444.}

\para{Recognizing PP and $\delta$ cells} With \textit{GCG}, \textit{INS}, \textit{SST}, and \textit{PPY} hidden, the model recognized just two PP and five $\delta$ cells from the 20 most abundant transcripts in each cell. With eight markers per type, it recognized all 48. The panel also corrected two $\beta$ cell calls. With 43 corrections and one new error, the total rose from 53 to 95 correct calls.

\para{An $\alpha$ cell with a PP profile} In GSM2159444, strong \textit{SPOCK1} and \textit{SLC6A4} expression accompanied a mean PP marker score of $+0.758$, compared with $-0.105$ for $\alpha$ markers. Both the model and a nearest-centroid classifier trained on other donors called this cell PP. They agreed on every cell (\hyperlink{Esheet49}{E49}).

\para{Marker panel} We used cells from \doi{10.1016/j.cmet.2016.08.018}{Xin et al.} (GSE81608) and based the panel on markers from \doi{10.1038/s41467-022-29588-8}{van Gurp et al.} We standardized log expression per gene across 1,600 unlabeled cells and clipped scores at $\pm3$. Shuffling the 32 columns and removing group names and means left all 96 answers unchanged.

% --- S13 ---
\spage{13}{T06B}{A helper T cell call in the natural killer cell library}
\fitplate{179mm}{-4.48bp}{-6.27bp}
\artfig{\includegraphics[page=18,width=\platewidth]{Art/Plates.pdf}}
\captext{\textbf{a,}~Each of four purified human blood libraries contributes 64 cells, sorted by total counts across 23 markers (top, square-root scale). Dot height gives $\log(1+\mathrm{count})$ relative to each gene's maximum. Only positive counts appear. Raw maxima are at right and model calls below. \textbf{b,}~The ten unique molecular identifiers (UMIs) detected in the marker panel for one cell from the natural killer (NK) library. \textbf{c,}~Counts of \textit{LTB} and \textit{NKG7} in 128 helper T and NK cells. On square-root axes, dot area shows how many cells share each count pair. The ring marks the cell in \textbf{b}. \textbf{d,}~The 29 cells for which at least one method disagreed with the source library. Gray marks agreement.}

\para{Four molecules of each marker} Every sampled cell from the NK library had at least three \textit{NKG7} UMIs. None of the 64 cells from the helper T library had any. The circled cell had four, alongside four \textit{LTB}, one \textit{CD3E}, and one \textit{CD37} UMI. Both \textit{LTB} and \textit{CD3E} were common in the helper T library. All five methods assigned this cell to that library.

\para{Identifying the source} For the libraries of \doi{10.1038/ncomms14049}{Zheng et al.}, the model saw only shuffled raw counts for 23 named markers and the four possible sources (B cells, monocytes, helper T cells, and NK cells). The circled cell accounted for its only discrepancy in 256 assignments (255 matches, macro F1 of 0.996). Cosine similarity and logistic regression used a separate reference set of 512 cells per library and matched 247 and 254 assignments, respectively.

% --- S14 ---
\spage{14}{T07}{Reading cell cycle phase across the G1 boundary}
\fitplate{179mm}{-2.75bp}{-10bp}
\artfig{\includegraphics[page=19,width=\platewidth]{Art/Plates.pdf}}
\captext{\textbf{a,}~Each radial strip represents one human induced pluripotent stem cell, ordered clockwise by measured phase. Five outer rings show gene expression and four inner rings show module means. The rim marks approximate stages, with 35 cells in G1, 18 in S, and 43 in G2/M. \textbf{b,}~The same 96 cells at their measured mCherry and EGFP intensities (adjusted $\log_{10}$ fluorescence). Colors show phase measured by the fluorescent ubiquitination-based cell cycle indicator (FUCCI), the RNA panel estimate, and the estimate with examples from other donors. Rings mark the cell in \textbf{c}. \textbf{c,}~Ticks mark the 96 FUCCI phases. The arc crosses phase zero. \textbf{d,}~For each donor, lines connect FUCCI phase (outer ring) to the RNA panel estimate (inner ring). Numbers give mean absolute circular errors in turns.}

\para{Just across the boundary} In cell 20170921-B03, fluorescence placed the cell near the end of one cycle, at phase 0.931. The RNA panel placed it just inside the next, at 0.015. With zero near the start of G1, the two phases lie only $0.069+0.015=0.084$ turns apart.

\para{RNA and fluorescence in the same cell} From 888 paired observations by \doi{10.1101/gr.247759.118}{Hsiao et al.} (GSE121265), we sampled 16 cells per donor. The model saw RNA without cell or donor identifiers or fluorescence. Five genes, \textit{CDK1}, \textit{UBE2C}, \textit{TOP2A}, \textit{H4C5}, and \textit{H4C3}, placed 40 cells within a tenth of a turn. For each of four groups of eight markers, the expanded panel added the mean of gene $z$ scores clipped at $\pm3$ and the fraction detected. This placed 43 cells within a tenth of a turn, although mean error rose from 0.171 to 0.175. Eight phase-labeled profiles from other donors reduced it to 0.154 (\hyperlink{Esheet3}{E3}).

% --- S15 ---
\spage{15}{T32}{Two nuclei minutes from division}
\fitplate{179mm}{-3.01bp}{-5bp}
\artfig{\includegraphics[page=20,width=\platewidth]{Art/Plates.pdf}}
\captext{\textbf{a,}~Human RPE1 cells at $-120$, $-60$, and 0~min. Numbers give the fraction of time between divisions elapsed at 0~min and estimates from brightfield (BF) alone or with histone H2B fluorescence. Scale bar, 10~$\mu$m. \textbf{b,}~Central nuclei at 0~min for all 96 tracks, sorted by measured progress. Strips align measurements and estimates. \textbf{c,}~Each dot marks one track. Dashed lines mark equality. \textbf{d,}~Mean absolute error (MAE) in percentage points (pp) for eight matched sets of 12 tracks. \textbf{e,}~Labels count examples shown to the model or training tracks for other methods. Trees used the last frame or all three. We selected and rearranged frames from \doi{10.5281/zenodo.14774038}{Leger et al.} under \href{https://creativecommons.org/licenses/by/4.0/}{CC BY 4.0}. We fixed intensity ranges and colored H2B cyan for display. The model saw grayscale images.}

\para{A broad nucleus and a compact one} The last two cells in \textbf{a} were 10 and 5 minutes from the ends of their tracks. The first still had a broad nucleus at 98.9\% of its cycle. The model estimated 54\% from brightfield and 67\% with H2B. The next cell had rounded up and its chromatin formed a compact bar. Here the estimates were 98\% and 99\%, close to the measured 99.6\%.

\para{Ablation of the H2B image channel} With six labeled examples, omitting the nuclear images increased the model's error in all eight sets, from 13.55 to 18.93 percentage points overall. The paired increase was 5.39 points (95\% bootstrap interval, 3.15--7.69). With both channels, ridge regression gave 18.46 points using the same six examples and 15.86 using 262 training tracks. Extra Trees trained on those tracks gave 18.58 points with brightfield alone and 12.71 with both channels.

% --- S16 ---
\spage{16}{T02}{From pluripotency to endoderm in single cells}
\fitplate{179mm}{-3.01bp}{-12.59bp}
\artfig{\includegraphics[page=21,width=\platewidth]{Art/Plates.pdf}}
\captext{\textbf{a,}~From left, 384 human induced pluripotent stem (iPS) cells, 578 held-out human H9 cells, and 123 and 255 mouse embryo cells. For each study, the same two principal components (PCs) show collection time or stage above and the model's score from marker groups below. Gray dots mark other cells in the projection. Strips align both sets of predictions with collection time, sorted by module score. Kendall's $\tau_b$ measures agreement with the recorded order. In mice, 2C, 4C, and 8C denote cleavage stages, M the morula, and B the blastocyst. \textbf{b,}~Twelve markers in 1,536 human iPS cells from 32 donors. Each scale ends at the gene's 99th percentile. Dots below show cells by day and black lines mark means.}

\para{The bend in the human trajectory} In the first column, cells rich in \textit{SOX2} and \textit{NANOG} cluster on the left. Near the bend, the primitive streak marker \textit{T} reaches its highest daily mean on day 1. Farther along the arc, \textit{SOX17} and \textit{CXCR4} expression rises. The two latest collections overlap here. Their separation accounts for most of the difference between the two RNA inputs (\sgoto{17}).

\para{Placing a cell in time} The model read shuffled rows of marker bars or numerical summaries and assigned each cell an integer from 0 to 100, allowing ties. We mapped the scores onto the projections after prediction. With the summaries, daily medians in human iPS cells rose from 2 to 33, 67.5, and 90. On the same scale, the model ordered H9 cells across six sampling times ($\tau_b=0.850$, \hyperlink{Esheet4}{E4}) and mouse cells across five stages ($\tau_b=0.802$ and 0.809, \sgoto{18}).

% --- S17 ---
\spage{17}{T02}{Separating days 2 and 3 of endoderm differentiation}
\para{Two views of the same cells} In the iPS cell study of \doi{10.1038/s41467-020-14457-z}{Cuomo et al.}, we compared marker bars with the smoothed modules selected in H9 cells (\hyperlink{Esheet4}{E4}). For each of four marker groups, the module table gave a smoothed mean percentile and the fraction detected in that cell. We retained 12 cells per donor per day on days 0--3. Of 64 donors, 32 contributed to gene discovery (\sgoto{20}). The other 32 supplied 1,536 cells to define expression neighborhoods. We sampled three cells per donor per day at random and showed the same 384 cells in the same shuffled order, without donor, day, or experiment identifiers.

\para{Across eight experiments} Kendall's $\tau_b$ with collection day rose from 0.729 to 0.767. The gain persisted when we omitted any one experiment, although two experiments favored the bars.

\tabstart{lrrrrrr}
\tablabel{Experiment} & \tablabel{Donors} & \tablabel{Cells} & \tablabel{Bars} & \tablabel{Modules} & \tablabel{Change} & \tablabel{Change if omitted}\\
\midrule
29 & 4 & 48 & 0.733 & 0.859 & $+0.125$ & $+0.032$\\
31 & 4 & 48 & 0.760 & 0.854 & $+0.093$ & $+0.033$\\
33 & 3 & 36 & 0.761 & 0.784 & $+0.023$ & $+0.040$\\
34 & 5 & 60 & 0.568 & 0.637 & $+0.068$ & $+0.035$\\
38 & 4 & 48 & 0.720 & 0.700 & $-0.020$ & $+0.042$\\
39 & 1 & 12 & 0.771 & 0.737 & $-0.034$ & $+0.040$\\
41 & 6 & 72 & 0.793 & 0.829 & $+0.036$ & $+0.044$\\
45 & 5 & 60 & 0.803 & 0.854 & $+0.052$ & $+0.039$\\
\tabend
\tnote{We calculated changes before rounding. The last column gives the pooled difference without that experiment. Paired resampling of whole experiments gave a 95\% interval of 0.018--0.062 for the gain. Resampling donors gave 0.019--0.058 (5,000 draws each).}

\fitplate{170mm}{0.50bp}{-4.08bp}
\artfig{\includegraphics[page=22,width=\platewidth]{Art/Plates.pdf}}
\mini{Axes show mean marker percentiles. Color gives each cell's score against the other day's 96 cells. At right, one dot per donor.}
\para{The last day} Both inputs scored above 99\% for days 0 and 3. For days 2 and 3, the score rose from 66.04\% with bars to 77.76\% with modules. Each day contributed 96 cells, giving $96\times96=9{,}216$ pairs per comparison.

\tabstart{lrrrrr}
\tablabel{Days} & \tablabel{Bar points} & \tablabel{Module points} & \tablabel{Difference} & \tablabel{Bars (\%)} & \tablabel{Modules (\%)}\\
\midrule
0 and 1 & 9,118 & 9,120 & $+2$ & 98.94 & 98.96\\
0 and 2 & 9,054 & 9,137.5 & $+83.5$ & 98.24 & 99.15\\
0 and 3 & 9,158.5 & 9,153 & $-5.5$ & 99.38 & 99.32\\
1 and 2 & 8,603.5 & 8,575 & $-28.5$ & 93.35 & 93.04\\
1 and 3 & 8,718 & 8,708.5 & $-9.5$ & 94.60 & 94.49\\
2 and 3 & 6,086 & 7,166.5 & $+1{,}080.5$ & 66.04 & 77.76\\
\midrule
All 55,296 pairs & 50,738 & 51,860.5 & $+1{,}122.5$ & 91.76 & 93.79\\
\tabend
\tnote{Ties earn half a point. Comparing days 2 and 3 accounted for 1,080.5 of the 1,122.5 extra points (96.3\%). This gain refers to pair scores. Kendall's $\tau_b$ adjusts separately for ties.}

\para{Within a donor} Each donor contributed nine pairs across days 2 and 3. Scores rose for 18 donors, held steady for ten, and fell for four. Across these 288 pairs, the bars earned 189 points and the modules 232. Among 1,296 pairs from the same experiment, the corresponding scores were 847.5 and 1,036.5.

% --- S18 ---
\spage{18}{T02}{Distinguishing morula from blastocyst}
\para{Five stages} We hid each cell's stage and named five marker groups with reference scores of 0, 25, 50, 75, and 100. Bars showed four genes per group. The standardized modules gave a mean gene $z$ score and detection fraction per group, using 40 markers in Goolam and 36 in Deng.

\fitplate{170mm}{0.50bp}{-4.24bp}
\artfig{\includegraphics[page=23,width=\platewidth]{Art/Plates.pdf}}
\mini{Dots show model scores colored by stage. The matrix compares all 30 morula--blastocyst pairs in Goolam. Ties earn half credit.}
\tabstart{lrrrrrr}
 & \multicolumn{3}{c}{\tablabel{Goolam et al.}} & \multicolumn{3}{c}{\tablabel{Deng et al.}}\\
\cmidrule(lr){2-4}\cmidrule(lr){5-7}
\tablabel{Stage} & \tablabel{Cells} & \tablabel{Embryos} & \tablabel{Median score} & \tablabel{Cells} & \tablabel{Embryos} & \tablabel{Median score}\\
\midrule
Two-cell & 16 & 8 & 1.5 & 30 & 15 & 2\\
Four-cell & 64 & 16 & 36.5 & 14 & 4 & 24\\
Eight-cell & 32 & 4 & 74.5 & 28 & 4 & 48.5\\
Morula & 6 & --- & 99.5 & 50 & 4 & 65.5\\
Blastocyst & 5 & --- & 97 & 133 & 8 & 96\\
\tabend
\tnote{Medians use the standardized modules on \sgoto{16}. We treated the 16-cell and 32-cell samples of \doi{10.1016/j.cell.2016.01.047}{Goolam et al.} as morula and blastocyst, respectively. Embryo IDs are unresolved for those samples. In \doi{10.1126/science.1245316}{Deng et al.}, we excluded four zygotes and pooled early, middle, and late samples within the two-cell and blastocyst stages.}

\para{Two stages at the top of the scale} In Goolam, all 11 late cells scored between 96 and 100 with the standardized modules. The model placed the morula first in six pairs and tied six more, earning nine points out of 30. These pairs contributed little to the score of 99.53\% across 4,846 cross-stage pairs. In Deng, the same comparison accounted for 6,650 pairs. The model ordered 6,645 correctly and tied two.

\tabstart{llrrrr}
\tablabel{Study} & \tablabel{Method} & \tablabel{$\tau_b$} & \tablabel{All pairs} & \tablabel{Adjacent} & \tablabel{Final pair}\\
\midrule
Goolam & Model, marker bars & 0.794 & 99.02 & 82.61 & 31.67\\
& Model, standardized modules & 0.802 & 99.53 & 82.47 & 30.00\\
 & Model, smoothed modules & 0.791 & 98.85 & 93.80 & 83.33\\
 & Stage-weighted rule, smoothed & 0.805 & 99.96 & 98.33 & 93.33\\
& Diffusion pseudotime, 15 neighbors & 0.790 & 99.17 & 86.74 & 60.00\\
\midrule
Deng & Model, marker bars & 0.802 & 98.53 & 95.14 & 99.21\\
& Model, standardized modules & 0.809 & 98.90 & 94.60 & 99.94\\
 & Model, smoothed modules & 0.810 & 99.01 & 97.04 & 99.87\\
 & Stage-weighted rule, smoothed & 0.792 & 98.52 & 85.57 & 100.00\\
& Diffusion pseudotime, 30 neighbors & 0.801 & 99.20 & 97.29 & 100.00\\
\tabend
\tnote{Pair scores are percentages (\hyperlink{Esheet4}{E4}). Adjacent gives equal weight to the four successive stage comparisons. Final pair compares morula with blastocyst. Deng supplied 21,478 cross-stage pairs, including 6,650 in the last comparison. With 15 neighbors, the Deng diffusion graph left 133 cells disconnected from the root. With 30, all cells were reachable.}

\para{Smoothing among similar cells} We explored the smoothing method from the human study in both mouse series, keeping markers and row order fixed. In Goolam, the model ordered 23 of the 30 late pairs correctly and tied four. The score across all pairs fell to 98.85\%. In Deng, the late score stayed above 99\%.

% --- S19 ---
\spage{19}{T33}{Reading the response to adipogenic induction}
\fitplate{179mm}{-3.01bp}{-4.96bp}
\artfig{\includegraphics[page=24,width=\platewidth]{Art/Plates.pdf}}
\captext{\textbf{a,}~Each dot shows one gene's change in RNA score from before adipogenic induction to day 2 in a pair of Live-seq records from mouse adipose progenitors. In 25 reference profiles, 21 genes had higher mean expression before induction (blue) and 27 on day 2 (orange). \textbf{b,}~We selected these 48 genes by standardized differences between 12 early and 13 late references. Each color step spans half a reference standard deviation. The model saw the two columns in random order. Here the earlier record appears first. \textbf{c,}~Each point gives one sample's means for the two gene groups. Lines connect records with the same pair ID. \textbf{d,}~The three largest reference differences in each direction. Magenta marks pair 06 in \textbf{c,d}. \textbf{e,}~Letters identify the column each method chose as day 2. \textbf{f,}~Model confidence in each choice.}

\para{Three early markers in pair 06} Among genes more abundant before induction in the references, G23 rose from $-2$ to $+1$, G13 stayed at zero, and G39 fell from $-2$ to $-4$. The three late markers G09, G16, and G32 all rose. The model identified A as day 2 with its lowest confidence among the nine pairs, 84\% for the heatmap and 86\% for the integer table.

\para{Two ways to display the same RNA scores} With gene names hidden, the model identified the day 2 record in all nine pairs from either display. Matching to the two stage centroids from 25 references gave the same answers, as did ridge regression and nearest neighbors ($k=1,5$). Total reads alone gave six correct choices and the number of detected genes gave three.

\para{Paired records} \doi{10.1038/s41586-022-05046-9}{Chen et al.} confirmed eight same-cell pairs by barcode. We scored the recorded order for all nine complete pair IDs because the public tables do not specify which eight were confirmed (\hyperlink{Esheet18}{E18}).

% --- S20 ---
\spage{20}{T12}{Which genes track differentiation across donors?}
\fitplate{179mm}{-2.48bp}{-5bp}
\artfig{\includegraphics[page=25,width=\platewidth]{Art/Plates.pdf}}
\captext{\textbf{a,}~Each row follows one gene over days 0--3 of human endoderm differentiation in 32 discovery and 32 validation donors. Colors show mean deviations from each donor's four-day average. Rows follow the model's ranking. Bars show its score divided by 100 and the fraction of variation explained by day in validation. The line marks the top ten predictions. \textbf{b,}~Each point represents 12 cells pooled from one donor on one day. We fitted principal components to donor-centered expression of 96 genes in discovery and projected validation profiles onto the same axes. \textbf{c,}~The model's top ten genes on the validation map, each on its own scale. Green dots mark genes in the validation top ten. \textbf{d,}~Pooled expression before centering. Each dot marks one donor and black bars mark medians.}

\para{Peaks at opposite ends of the time course} The model ranked \textit{THYN1} first and \textit{SERINC5} second with gene names hidden. In validation, \textit{THYN1} peaked on day 0 in all 32 donors and \textit{SERINC5} on day 3 in 28. Day explained 82.4\% and 63.9\% of their respective variation after centering within donors.

\para{Ranking 96 genes} We summed counts by donor and day, normalized to 10,000 and took $\log(1+x)$. From daily means and standard deviations after centering within donors, the model recovered nine of the ten strongest day effects in validation (Spearman's $\rho=0.832$ across all genes).

\para{Single-cell summaries across two panels} We mixed these genes with 96 others and supplied daily means, standard deviations and detection rates across cells. This gave $\rho=0.868$ for the genes shown and $\rho=0.8437$ for the second panel, with eight of the top ten in each. On the second panel, adding curves of mean expression and detection gave $\rho=0.8539$ and seven of the top ten. Ranking by the fraction of cell-level variance explained by day gave $\rho=0.8521$ (E5, E35 and E64).

% --- S21 ---
\spage{21}{T09}{Can early RNA predict a clone's monocyte fraction?}
\fitplate{170mm}{-2.98bp}{-9.72bp}
\artfig{\includegraphics[page=26,width=\platewidth]{Art/Plates.pdf}}
\captext{\textbf{a,}~Each of three mouse blood progenitor clones contributed five undifferentiated cells on day~2. For the eight markers detected, rows give $\log(1+x)$ in one cell or the mean across five cells, where $x$ is normalized expression. Dashes mark zeros. The LLM column gives the predicted monocyte percentage. The last columns give monocyte and neutrophil counts on days 4 and 6 combined and the observed percentage. \textbf{b,}~The 96 clones run from lowest to highest observed monocyte fraction. Purple outlines identify the examples in \textbf{a}. Dot area shows mean day-2 expression on the same log scale. Strips compare predictions from one or all early cells with the observed percentage. In 30 clones all 14 marker means were zero and both predictions were 50\% (white). \textbf{c,}~Each dot represents one cell, in clone order from \textbf{b}. We sampled one early cell in 67 clones and two to five in the other 29.}

\para{Two blood cell fates} \doi{10.1126/science.aaw3381}{Weinreb et al.} tracked cultured mouse blood progenitors by barcode. For each barcode we asked what fraction of the monocytes and neutrophils recovered on days 4 and 6 would be monocytes. The model estimated each fraction from day-2 cells.

\para{Three clones with five early cells each} Clone 2550 had the strongest early \textit{Elane} signal of the three. All 11 later cells counted were neutrophils. In clones 3531 and 4088, monocytes accounted for seven of 39 and eight of nine cells, respectively. Using all five early cells, the model ranked the clones correctly, predicting 7\%, 48\% and 54\% monocytes. It put the last two just six percentage points apart. The observed gap was 71 points.

\para{One progenitor and 143 relatives} For clone 1262 the model predicted 22\% monocytes from one early cell. We observed 21\% (30 monocytes and 113 neutrophils). Across the 96 clones, 31 yielded only neutrophils among these two lineages, 29 only monocytes and 36 both (\sgoto{22}).

% --- S22 ---
\spage{22}{T09}{How much can we learn from a clone's other cells?}
\para{Clones with several progenitors} Among the 29 clones with two to five undifferentiated cells on day~2, the rank correlation between predicted and observed monocyte fractions rose from 0.478 with one cell to 0.559 with all early cells. The other 67 clones each contributed a single early cell.

\fitplate{170mm}{-0.25bp}{-3.91bp}
\artfig{\includegraphics[page=27,width=\platewidth]{Art/Plates.pdf}}
\mini{In 29 clones, \textbf{One} uses the dark purple cell in each column. \textbf{All} adds 45 cells in pale purple.}
\subhead{Early cell sampling and later lineage counts}
\tabstart{lrrrrrrr}
\tablabel{Early cells per clone} & \tablabel{Clones} & \tablabel{Day 2} & \tablabel{Monocytes} & \tablabel{Neutrophils} & \tablabel{One} & \tablabel{All} & \tablabel{$\Delta\rho$}\\
\midrule
One & 67 & 67 & 525 & 696 & 0.413 & 0.412 & $-0.001$\\
Two to five & 29 & 74 & 174 & 242 & 0.478 & 0.559 & $+0.081$\\
All clones & 96 & 141 & 699 & 938 & 0.434 & 0.444 & $+0.010$\\
\tabend
\tnote{Day 2 counts progenitors. One and All give Spearman's $\rho$ for a single cell and a clone summary, respectively. We calculated $\Delta\rho$ (All minus One) before rounding.}

\para{Sampling by barcode} We required a day-2 progenitor and at least five monocytes and neutrophils combined on days 4 and 6. Of 371 eligible clones, 72 belonged to a separate study set. We sampled 96 others at random without replacement and weighted them equally.

\para{Two marker groups} Both inputs named monocyte markers (\textit{Csf1r}, \textit{Irf8}, \textit{Klf4}, \textit{Ly86}, \textit{Fcgr1}, \textit{Ctss}, \textit{Cx3cr1}) and neutrophil markers (\textit{Csf3r}, \textit{Gfi1}, \textit{Elane}, \textit{Mpo}, \textit{Prtn3}, \textit{Cebpe}, \textit{Ngp}). We used $\log(1+x)$ for normalized expression $x$ from SPRING. We showed one cell's values or the clone means, cell count and percentage of nonzero entries per group. For 67 clones the 14 expression values were unchanged.

\subhead{Ranking clones and identifying the predominant lineage}
\tabstart{llrrr}
\tablabel{Early input} & \tablabel{Method} & \tablabel{Spearman's $\rho$} & \tablabel{95\% interval for $\rho$} & \tablabel{AUROC}\\
\midrule
One cell & Language model & 0.434 & 0.260--0.589 & 0.706\\
& Mean expression difference & 0.355 & 0.164--0.528 & 0.669\\
& Detection difference & 0.391 & 0.203--0.560 & 0.681\\
& Ridge regression & 0.401 & 0.220--0.562 & 0.697\\
\addlinespace
Clone summary & Language model & 0.444 & 0.268--0.600 & 0.704\\
& Mean expression difference & 0.357 & 0.161--0.533 & 0.675\\
& Detection difference & 0.385 & 0.196--0.558 & 0.683\\
& Ridge regression & 0.364 & 0.170--0.543 & 0.673\\
\tabend
\tnote{The model returned one percentage per clone. We averaged tied ranks across 96 clones. The area under the receiver operating characteristic curve (AUROC) treats a monocyte majority as positive and excludes two evenly split clones.}

\para{Comparisons} We subtracted the neutrophil mean or detection rate from the monocyte value. For detection, subtracting counts before division preserved ties (E19). We fitted ridge regression on the remaining 203 clones with standardized predictors and penalty 10. Clone summaries added both detection rates and the log of one plus the day-2 count. In 5,000 paired bootstrap samples of 96 clones drawn with replacement, the 95\% percentile interval for the model's $\Delta\rho$ was $-0.050$ to $+0.069$.

% --- S23 ---
\spage{23}{T29}{Can day-2 RNA predict expression four days later?}
\fitplate{179mm}{-1.96bp}{-5.75bp}
\artfig{\includegraphics[page=28,width=\platewidth]{Art/Plates.pdf}}
\captext{\textbf{a,}~Each line joins measured and predicted mean log expression of \textit{Ngp} on day~6 for one clone. Predictions use the means of 14 markers across day-2 cells. \textbf{b,}~Pearson correlations across clones using one random early cell or the mean of all early cells. \textbf{c,}~We centered measurements and predictions separately by gene. Each plot shows 768 gene--clone pairs. Dashed lines mark equality. \textbf{d,}~Reduction in summed squared errors relative to gene means from 664 reference clones. Bars give 95\% intervals from 5,000 stratified bootstrap samples of clones. \textbf{e,}~As in \textbf{c}, subtracting each clone's day-2 mean from both axes. \textbf{f,}~As in \textbf{d}, removing the first principal component of day-6 expression in reference clones.}

\para{The emergence of \textit{Ngp}} Barcodes from \doi{10.1126/science.aaw3381}{Weinreb et al.} linked 160 mouse blood progenitors to 1,154 relatives in 96 clones, 11 shared with T09. None of the 96 had detectable \textit{Ngp} on day~2. By day~6, 47 did. With marker means, clone size and reference summaries, the model predicted day-6 \textit{Ngp} levels with $r=0.407$, the strongest correlation of the eight genes. For \textit{Mpo}, the correlation was close to zero.

\para{Eight genes in each clone} With 14 markers, squared error fell by 5.11\% for one early cell and 6.54\% for all (95\% interval, $-5.2$\% to 18.8\%). Ridge regression gave 8.52\% and 9.39\%, respectively. Averaging the 25 nearest neighbors gave 6.37\% with all early cells. For centered levels, $r$ was 0.280 for the model and 0.319 for ridge. For changes since day~2, reference means gave $r=0.509$ and the model gave 0.552.

\para{Individual profiles} Showing the same 14 genes for each progenitor alongside day-6 distributions from 664 reference clones reduced squared error by 8.17\%. With 32 genes per cell, the reduction reached 15.94\% and $r$ for \textit{Ngp} reached 0.442 (E63).

% --- S24 ---
\spage{24}{T10}{Which genes are rising and which are falling?}
\fitplate{179mm}{-4.59bp}{-10.65bp}
\artfig{\includegraphics[page=29,width=\platewidth]{Art/Plates.pdf}}
\captext{\textbf{a,}~Gray curves and arrows trace spliced RNA for two simulated genes (G1 and G2). Colored arrows show predictions at 12 states per cycle. Color gives the cosine between the eight predicted changes and the analytic derivative. Means from left to right were 0.562, 0.695, 0.586 and 0.593. \textbf{b,}~Directions for 145 mouse pancreatic pre-endocrine cells. Color gives the eight-gene cosine with the reference shift. Rings mark zero predictions for both genes shown. \textbf{c,}~Symbols show predictions from percentiles for these 145 cells against smoothed spliced and unspliced RNA in all 3,696 cells. \textbf{d,}~Cosine differences (scaled minus percentile). Scores rose in 12 of 48 states and 112 of 145 cells. Black lines mark means. \textbf{e,}~Mean cosines with each reference.}

\para{Four simulated cycles} From noisy spliced and unspliced RNA expressed as percentiles, the model predicted a direction with positive cosine at all 48 states. Mean cosine fell from 0.609 to 0.486 with a table that scaled each gene to its mean and changed the accompanying fields and definitions.

\para{The pancreatic endocrine branch} For each of the 145 cells, we used the eight target genes to find 30 neighbors. Among these neighbors, we counted $\alpha$ and $\beta$ cells. The reference pointed toward the mean spliced RNA profile of the more common type. All cells came from embryonic day 15.5. Mean cosine rose from $-0.015$ with percentiles to 0.178 with the scaled table. Least-squares residuals fitted across all 3,696 cells gave 0.244.

\para{A known equilibrium} In a separate simulation each page showed 12 noisy cells and one exact equilibrium profile. Across 48 cells, mean cosine with known derivatives was 0.9175 for the model and 0.9205 for the calibrated residual. Both recovered 343 of 384 signs (E59).

% --- S25 ---
\spage{25}{T10}{RNA changes along the pancreatic endocrine branch}
\fitplate{179mm}{-3.01bp}{-2.55bp}
\artfig{\includegraphics[page=30,width=\platewidth]{Art/Plates.pdf}}
\fitplate{179mm}{-1.55bp}{-5.55bp}
\artfig{\includegraphics[page=31,width=\platewidth]{Art/Plates.pdf}}
\captext{\textbf{a,}~Deterministic \doi{10.1038/s41587-020-0591-3}{scVelo} fit to 3,696 mouse pancreatic cells. EP, endocrine progenitor. \textbf{b,c,}~Gold marks 145 pre-endocrine cells. On the same rounded S and U values with gene names hidden, mean cosine was 0.1776 for scVelo fitted per page and 0.1781 for the model. We scored predictions before projection against eight-gene shifts toward nearby $\alpha$ or $\beta$ cells (\sgoto{24}). \textbf{d,}~Gold marks the same cells. Dashed lines show full-library fits. \textbf{e,}~Smoothed spliced (S) and unspliced (U) RNA scaled to each map's maximum. Gray marks the other 3,551 cells on the prediction maps. \textbf{f,}~The model predicted rising \textit{Ins2} in 119 cells and falling \textit{Gcg} in 107. For these 145 cells, S with names and an atlas of 3,392 other cells gave 0.4470. Full-library scVelo gave 0.2958 before and 0.3509 after rescaling (E60). For 159 other cells, E67 uses separate genes to select ten $\alpha$ or $\beta$ neighbors.}

% --- S26 ---
\spage{26}{T10C}{Where is unspliced RNA enriched in the placenta?}
\fitplate{179mm}{-3.54bp}{-8.12bp}
\artfig{\includegraphics[page=32,width=\platewidth]{Art/Plates.pdf}}
\captext{\textbf{a,}~Spliced plus unspliced RNA at 13,631 positions in a mouse placenta at embryonic day 8.5. Each gene has its own color scale. \textbf{b,}~We sampled 24 tiles in each of four bands. Scale bars in \textbf{a,b} span 40 grid steps. \textbf{c,}~The outer maps show standardized excess unspliced \textit{Jarid2} RNA in two random halves of the counts. The center map shows predictions from the first half. Gray marks untested tiles. Strips show all 96 sampled tiles in band order. \textbf{d,}~Spearman correlations across tiles with the excess in the held-out half, by gene and method.}

\para{A signal along the placental rim} Each position averaged just 1.57 counts for \textit{Jarid2}. In both halves of the counts, unspliced \textit{Jarid2} RNA was enriched along the rim and depleted across much of the interior. Of the eight genes, \textit{Jarid2} showed the strongest agreement between predictions from counts and held-out measurements ($\rho=0.668$). For \textit{S100a6}, with 81.1 counts per position, $\rho$ was 0.141.

\para{Testing the pattern with separate counts} We assigned each count in section E8.5 S1 from \doi{10.1038/s41421-024-00740-6}{Wu et al.} to either half with equal probability. For each gene, we compared the unspliced count $U$ in a tile with the expectation $pt$ from its total count $t$ and the gene's section-wide unspliced fraction $p$. We used the residual $(U-pt)/\sqrt{p(1-p)t}$, setting it to zero for $t=0$.

\para{Agreement across genes} The model scored each unnamed gene from $-2$ to $+2$ per tile. The mean cosine with the eight held-out residuals was 0.504 from counts and 0.494 from scaled fractions. Using the first half's residuals directly gave 0.550.

% --- S27 ---
\spage{27}{T04}{Can expression maps trace the layers of the cortex?}
\fitplate{179mm}{-4.59bp}{-5bp}
\artfig{\includegraphics[page=33,width=\platewidth]{Art/Plates.pdf}}
\captext{\textbf{a,}~The first three principal components (PC1--3) of expression color eight sections of human dorsolateral prefrontal cortex. Orange marks assignments deeper than the reference and blue marks shallower assignments. The bar spans ten spot spacings. \textbf{b,}~White contours trace predicted layers on section 151671. Red, green and blue encode \textit{MBP}, \textit{CUX2} and \textit{PCP4}, respectively. We matched cluster colors to the reference by maximum overlap. L3 denotes L2/3 in Br5595. WM, white matter. \textbf{c,}~Counts by reference and predicted layer. Dark orange highlights the two shifts involving L4.}

\para{Tracing the cortical ribbon} For each anonymous section, the model saw expression maps, a coordinate grid and the names of the layers present. It returned the vertices of one polygon per class. With points on edges included, each labeled spot fell in exactly one polygon. Across eight sections, the mean adjusted Rand index (ARI) was 0.619 and the mean fraction of spots assigned the correct name was 0.768 (E6).

\para{A band displaced toward the surface} On section 151671, all 656 spots in the predicted L4 band belonged to L2/3. The model assigned all 245 reference L4 spots to L5. Agreement with the reference partition was lowest here (ARI 0.424), where $k$-means on the displayed features reached its highest ARI (0.700). The model's ARI reached 0.700 on neighboring section 151672.

\para{Individual spots} An outline assigns a layer to every spot in a section. Could the model locate a single spot using its own RNA profile and the expression patterns around it? We tested this on the same sections and in a third donor (\sgoto{28}--\sgoto{30}).

% --- S28 ---
\spage{28}{T14}{Two spots within layer 4, two different predictions}
\fitplate{179mm}{-4.59bp}{-7.85bp}
\artfig{\includegraphics[page=34,width=\platewidth]{Art/Plates.pdf}}
\captext{\textbf{a,}~Seven groups of three genes in section 151674, each with its own color scale. \textbf{b,}~Correct calls by input for 112 spots in Br8100 and 192 in the other two donors. In Br5292 and Br5595, the table and instructions were identical with and without a map. L3 includes L2/3 in Br5595. WM, white matter. \textbf{c,}~Counts by section and locations on section 151509. Green dots mark corrections, crosses mark new errors and rings mark errors with both inputs. \textbf{d,}~Circles mark the numbered L4 spots in \textbf{c}. Numbers refer to rows on input pages 4 (left) and 13 (right). We drew the individual \textit{RORB} and \textit{PCP4} maps after scoring.}

\para{Two locations within the same band} At both spots in \textbf{d}, all six nearest labeled neighbors also belonged to L4 (\sgoto{30}). From the table alone the model assigned both to L5. The section map helped it place spot 10 in L4. It still placed spot 2 in L5. Across section 151509, correct assignments rose from 13 to 25 of 28, the largest gain among the eight sections (\sgoto{29}).

\para{From marker levels to tissue structure} The table gave coordinates, local measurements and seven scores for each spot. For each score we averaged three smoothed, standardized gene signals and scaled the result from 0 to 100 between the first and 99th percentiles within a section. The maps placed each target among thousands of other spots. In \textbf{a}, for example, the \textit{MBP}, \textit{MOBP} and \textit{PLP1} signal outlines a wedge of white matter at lower left. The module containing \textit{CUX2} traces a curved band along the opposite edge.

% --- S29 ---
\spage{29}{T14}{Does a tissue map help identify a spot's layer?}
\para{Local expression} In donor Br8100, we sampled four spots per class in each of four sections. The model assigned 56 of 112 spots to the correct layer from eight local markers (\textit{MBP}, \textit{AQP4}, \textit{RORB}, \textit{HPCAL1}, \textit{PCP4}, \textit{TLE4}, \textit{FREM3} and \textit{CUX2}) and their means over each spot's six nearest neighbors. Adding coordinates and seven gene module scores brought the count to 72. Maps alongside this expanded table brought it to 80.

\subhead{Three views of the same 112 spots in Br8100}
\tabstart{lrrrrrr}
\tablabel{Section} & \tablabel{Local F1} & \tablabel{Table F1} & \tablabel{With map F1} & \tablabel{Local hits} & \tablabel{Table hits} & \tablabel{With map hits}\\
\midrule
151673 & 0.557 & 0.707 & 0.714 & 16 & 20 & 20\\
151674 & 0.471 & 0.596 & 0.747 & 13 & 17 & 21\\
151675 & 0.471 & 0.602 & 0.654 & 13 & 17 & 18\\
151676 & 0.478 & 0.643 & 0.750 & 14 & 18 & 21\\
\midrule
Br8100 & 0.494 & 0.637 & 0.716 & 56 & 72 & 80\\
\tabend
\tnote{Hits count correct assignments out of 28 per section. Local and expanded inputs grouped spots differently. Maps with the expanded table corrected 33 local errors and introduced nine. Relative to the expanded table alone they corrected 18 and introduced ten. Logistic regression with one Br8100 section held out at a time gave mean macro F1 of 0.581 with local data, 0.682 with modules and 0.678 with both.}

\para{Map ablation in two other donors} In Br5292 and Br5595 we sampled four spots per available class in each section. We held the instructions, tables and row order fixed across 16 pages and used a fresh session for each page in each condition. Removing the whole-section maps reduced correct assignments from 156 to 129 of 192 and mean macro F1 from 0.804 to 0.674.

\subhead{Layer assignments for the same 192 spots with and without maps}
\tabstart{lrrrrrrrr}
\tablabel{Section} & \tablabel{Spots} & \tablabel{Table} & \tablabel{With map} & \tablabel{Change} & \tablabel{Regression} & \tablabel{Module} & \tablabel{Polygon} & \tablabel{Hits, table to map}\\
\midrule
151507 & 28 & 0.821 & 0.891 & $+0.070$ & 0.462 & 0.609 & 0.819 & 23 to 25\\
151508 & 28 & 0.753 & 0.742 & $-0.011$ & 0.600 & 0.534 & 0.672 & 21 to 21\\
151509 & 28 & 0.446 & 0.892 & $+0.446$ & 0.650 & 0.670 & 0.728 & 13 to 25\\
151510 & 28 & 0.529 & 0.740 & $+0.211$ & 0.439 & 0.497 & 0.747 & 15 to 21\\
\midrule
151669 & 20 & 0.797 & 0.898 & $+0.102$ & 0.656 & 0.421 & 0.775 & 16 to 18\\
151670 & 20 & 0.613 & 0.628 & $+0.014$ & 0.714 & 0.522 & 0.744 & 12 to 13\\
151671 & 20 & 0.686 & 0.844 & $+0.159$ & 0.324 & 0.490 & 0.603 & 14 to 17\\
151672 & 20 & 0.747 & 0.799 & $+0.052$ & 0.573 & 0.574 & 0.848 & 15 to 16\\
\midrule
Br5292 & 112 & 0.637 & 0.816 & $+0.179$ & 0.538 & 0.577 & 0.741 & 72 to 92\\
Br5595 & 80 & 0.711 & 0.792 & $+0.082$ & 0.567 & 0.502 & 0.743 & 57 to 64\\
Both & 192 & 0.674 & 0.804 & $+0.130$ & 0.552 & 0.540 & 0.742 & 129 to 156\\
\tabend
\tnote{Scores are macro F1 by section. Change gives F1 with maps minus F1 with the table alone, calculated before rounding. Donor rows average four sections each. The final row averages all eight. Hits count correct assignments.}

\para{Other ways to locate a spot} Logistic regression used the 16 local values and seven module scores from 112 labeled Br8100 spots. For each target in the other donors we chose the most probable available class. The module rule assigned the class of the strongest module. From left to right on \sgoto{28}, the modules correspond to L4, WM, L1, L5, L2, L6 and L3. The polygon rule took the model's label for the spot from the outlines on \sgoto{27}.

% --- S30 ---
\spage{30}{T14}{Where do maps improve layer assignments?}
\para{The middle of the cortical ribbon} Layers 4 and 5 accounted for 14 of the 27 additional correct assignments in Br5292 and Br5595. The table alone placed six of the eight corrected L4 spots in L5 and seven of the nine corrected L5 spots in L6. It placed the other two in each layer too close to the surface.

\fitplate{170mm}{-0.25bp}{-5.08bp}
\artfig{\includegraphics[page=35,width=\platewidth]{Art/Plates.pdf}}
\mini{Rings mark 20 revised L4 and L5 assignments. Colors show reference layers. Numbers identify sections.}
\subhead{Changes by reference layer}
\tabstart{lrrrrrrr}
\tablabel{Reference} & \tablabel{Spots} & \tablabel{Table} & \tablabel{With map} & \tablabel{Both correct} & \tablabel{Gained} & \tablabel{Lost} & \tablabel{Both wrong}\\
\midrule
L1 & 16 & 10 & 14 & 10 & 4 & 0 & 2\\
L2 & 16 & 8 & 13 & 6 & 7 & 2 & 1\\
L3 & 16 & 8 & 9 & 7 & 2 & 1 & 6\\
L2/3 & 16 & 14 & 15 & 14 & 1 & 0 & 1\\
L4 & 32 & 16 & 23 & 15 & 8 & 1 & 8\\
L5 & 32 & 17 & 24 & 15 & 9 & 2 & 6\\
L6 & 32 & 28 & 29 & 27 & 2 & 1 & 2\\
White matter & 32 & 28 & 29 & 27 & 2 & 1 & 2\\
\midrule
All & 192 & 129 & 156 & 121 & 35 & 8 & 28\\
\tabend
\tnote{Br5292 has separate L1, L2 and L3 labels. Br5595 combines L2/3. The L3 column on \sgoto{28} pools L3 and L2/3. Table and With map count correct assignments. Gained counts corrections and Lost counts new errors.}

\subhead{Changes at layer boundaries and within layers}
\tabstart{lrrrrrrr}
\tablabel{Position} & \tablabel{Spots} & \tablabel{Table} & \tablabel{With map} & \tablabel{Both correct} & \tablabel{Gained} & \tablabel{Lost} & \tablabel{Both wrong}\\
\midrule
Boundary & 46 & 25 & 29 & 21 & 8 & 4 & 13\\
Interior & 146 & 104 & 127 & 100 & 27 & 4 & 15\\
\tabend
\tnote{We classified each target after sampling. At a boundary, at least one of the six nearest labeled neighbors belonged to a different layer. In the interior, all six shared the target's layer.}

\para{Distance from the reference layer} We ordered classes from the surface to white matter. With the table alone, 59 errors were one class away and four at least two classes away. With maps, all 36 errors were one class away. Of the 45 changed labels, two switched between incorrect classes.

\para{Weighting layers and sections} For each class we calculated F1 as $2TP/(2TP+FP+FN)$ from true positives, false positives and false negatives. We averaged across available classes within each section, then weighted sections equally. In section 151508 the number correct stayed fixed, yet the distribution of errors across classes changed macro F1.

\para{Variation across sections} Maps corrected 27 assignments within layers and eight at boundaries, with four new errors in each group. Macro F1 rose in seven of eight sections. Omitting one section at a time gave mean gains of 0.085 to 0.151. The smallest gain came after omitting 151509. The eight sections represent repeated samples from two donors.

% --- S31 ---
\spage{31}{T03}{Tracing cortical layers across a gap}
\fitplate{179mm}{-3.54bp}{-7.59bp}
\artfig{\includegraphics[page=36,width=\platewidth]{Art/Plates.pdf}}
\captext{\textbf{a,}~Unsmoothed expression in two sections of human prefrontal cortex from Br5292. Each marker shares a scale across sections. Bars span ten spot spacings. \textbf{b,}~A copy of section 151507 after rotation, scaling and translation. Dashes trace the original convex hull. RMSE, root mean squared displacement. \textbf{c,}~Black contours show moving layers over fixed layers for the two wider gaps in \textbf{d}. Counts give same-layer matches among labeled moving spots. WM, white matter. \textbf{d,}~Fractions of labeled moving spots whose nearest labeled partner shares their layer. Bars range from zero to one.}

\para{The two edges of the cortical ribbon} In both sections in \textbf{a}, \textit{MBP} is brightest near the lower left, along the white matter. A band of \textit{RELN} runs near the opposite edge. The model saw the four marker maps without layer labels and supplied a rotation about the grid center, a scale factor and shifts along both axes.

\para{Across the gap} The model moved section 151509 up by 127 grid units and rotated it $10.5^\circ$ counterclockwise. Of 4,788 labeled spots, 3,369 now matched the layer of their nearest neighbor in section 151508, up from 519. Requiring that neighbor to lie within two spot spacings gave a match rate of 59.2\% (\sgoto{32}).

\para{A known displacement} In the copy of section 151507, each spot has an exact counterpart. The model recovered the rotation to the nearest degree and reduced the RMSE from 109.6 to 2.1 grid units.

% --- S32 ---
\spage{32}{T03}{How closely do the layers align across sections?}
\para{Layer agreement} We paired each labeled spot in the moving section with its nearest labeled neighbor in the fixed section, including spots outside the overlap. Agreement is the fraction of pairs sharing a layer.

\subhead{Layer agreement in two donors}
\tabstart{llrrrrrrr}
\tablabel{Fixed} & \tablabel{Moving} & \tablabel{Spots} & \tablabel{Initial} & \tablabel{Center} & \tablabel{Grid} & \tablabel{LLM} & \tablabel{Near} & \tablabel{Near and same}\\
\midrule
151507 & 151508 & 4,381 & 0.722 & 0.773 & 0.837 & 0.871 & 0.996 & 0.868\\
151508 & 151509 & 4,788 & 0.108 & 0.207 & 0.381 & 0.704 & 0.788 & 0.592\\
151509 & 151510 & 4,595 & 0.764 & 0.823 & 0.898 & 0.850 & 1.000 & 0.850\\
\midrule
151669 & 151670 & 3,484 & 0.913 & 0.925 & 0.926 & 0.923 & 0.996 & 0.919\\
151670 & 151671 & 4,093 & 0.788 & 0.652 & 0.679 & 0.785 & 0.792 & 0.645\\
151671 & 151672 & 3,888 & 0.670 & 0.877 & 0.891 & 0.904 & 1.000 & 0.904\\
\midrule
\multicolumn{2}{l}{Mean over pairs} & & 0.661 & 0.709 & 0.769 & 0.839 & 0.929 & 0.796\\
\tabend
\tnote{The first three pairs are from Br5292 and the last three from Br5595. Center aligns tissue centroids. For the model, Near requires a partner within two spot spacings in the fixed section. Near and same also requires a shared layer. Both fractions include all labeled moving spots in the denominator.}

\para{Two gaps of similar width} Across the gap in Br5292, agreement rose by 0.595 with the model. In Br5595 it fell by 0.003. Mean gains for the model and grid search were 0.296 and 0.081 across the gaps and 0.120 and 0.121 across four adjacent pairs. Requiring proximity and a shared layer gave six-pair means of 0.632 before alignment, 0.759 for grid search and 0.796 for the model.

\subhead{Residual displacement in copies of the same section}
\tabstart{lrrrrrrr}
\tablabel{Copy} & \tablabel{Spots} & \tablabel{Initial} & \tablabel{Center} & \tablabel{Grid} & \tablabel{LLM} & \tablabel{Rotation} & \tablabel{Scale}\\
\midrule
151507 & 4,226 & 109.60 & 80.26 & 0.00042 & 2.14 & $18.0^\circ$ & 1.100\\
151508 & 4,384 & 66.78 & 56.25 & 0.00047 & 1.71 & $-11.1^\circ$ & 0.927\\
151509 & 4,789 & 138.61 & 124.66 & 0.00046 & 1.87 & $-27.1^\circ$ & 1.184\\
151669 & 3,661 & 127.90 & 123.55 & 0.00036 & 1.08 & $30.9^\circ$ & 1.126\\
151670 & 3,498 & 42.29 & 41.15 & 0.00026 & 0.52 & $-7.0^\circ$ & 0.894\\
151671 & 4,110 & 97.28 & 90.93 & 0.00037 & 2.04 & $-21.2^\circ$ & 1.065\\
\midrule
Mean & & 97.08 & 86.13 & 0.00039 & 1.56 & & \\
\tabend
\tnote{Initial through LLM give root mean squared displacement over all tissue spots in grid units (center $(500,500)$, longer side 700). The last two columns give the model's rotation (positive clockwise) and scale before translation.}

\para{Grid search} For sections and copies alike, we searched in $10^\circ$ steps and refined the fit locally on smoothed maps. Spot density carried half the weight and each marker on \sgoto{31} one eighth. We withheld layer labels. Grid search recovered the copies to within 0.001 grid units.

\subhead{Layer agreement by distance between sections}
\tabstart{lrrrr}
\tablabel{Method} & \tablabel{All six} & \tablabel{Adjacent pairs} & \tablabel{Across gaps} & \tablabel{Near and same}\\
\midrule
Language model & 0.8394 & 0.8869 & 0.7444 & 0.7964\\
Multiscale cross-correlation & 0.8142 & 0.8954 & 0.6517 & 0.7926\\
PASTE, spatial start & 0.6984 & 0.8388 & 0.4175 & 0.6794\\
PASTE, default start & 0.6337 & 0.7618 & 0.3774 & 0.6177\\
\tabend
\tnote{The first three columns measure layer agreement at any distance. We fit \doi{10.1038/s41592-022-01459-6}{PASTE} to binned four-gene profiles and scored the original spots (\hyperlink{Esheet38}{E38}). Iterative closest point registration averaged 0.7044 and four gene landmarks 0.7215.}

% --- S33 ---
\spage{33}{T16}{Which boundary follows the cortical layers?}
\fitplate{179mm}{-3.01bp}{-7.06bp}
\artfig{\includegraphics[page=37,width=\platewidth]{Art/Plates.pdf}}
\captext{\textbf{a,}~The model saw the first three principal components (PC1--3) of expression and a composite of \textit{MBP}, \textit{CUX2} and \textit{PCP4} for section 151508. We show the reference layers for comparison. WM, white matter. \textbf{b,}~Purple marks spots where a candidate map differs from the reference. Percentages use all labeled spots. \textbf{c,d,}~The smoother candidate (*) has the higher adjusted Rand index (ARI) in \textbf{c} and the lower ARI in \textbf{d}. Bold marks the higher ARI. Filled dots identify the model's choice. The shaded row corresponds to \textbf{b}.}

\para{A displaced boundary can still look smooth} We shifted the reference layers with smooth spatial fields. We linked each spot to its six nearest neighbors and measured the fraction of links joining spots with the same label. Within a pair, these fractions differed by less than 0.00014. By design, choosing the smoother map gave the higher ARI in eight of 16 comparisons.

\para{Two choices in section 151508} The purple bands in \textbf{b} trace strips of tissue assigned to the wrong layer. The model chose B in both comparisons. In \textbf{c}, B misplaced 11.5\% of spots and A only 3.7\%. In \textbf{d}, B misplaced 6.5\% and A 14.6\%.

\para{Across eight sections} The model chose the map closer to the reference by ARI in 13 of 16 comparisons, six in Br5292 and seven in Br5595. In seven of the 13, it chose the less smooth map.

% --- S34 ---
\spage{34}{T11}{Which gene best marks the cortical layers?}
\fitplate{179mm}{-2.22bp}{-5.75bp}
\artfig{\includegraphics[page=38,width=\platewidth]{Art/Plates.pdf}}
\captext{\textbf{a,}~\textit{LANCL2} and \textit{NELFB} each had a mean detection rate of 24.6\% in two discovery sections from Br8100. \textbf{b,}~Expression maps, reference layers and white matter (WM) in the first section from each test donor. Points show group means from unsmoothed expression. \textbf{c,}~Fraction of the standard deviation retained as the smoothing width increases in the discovery sections. The dotted line shows the shuffled reference. \textbf{d,}~Fraction of expression variance explained by tissue group ($\eta^2$) for all 16 gene--section combinations and the mean for each gene. \textbf{e,}~For detection and mean expression, axes give the difference between the left and right genes as a percentage of the right gene's value. \textbf{f,}~Each column shows one pair, grouped by discovery expression quartile. The ring in \textbf{e} and arrow in \textbf{f} mark the pair in \textbf{a}.}

\para{Two peaks at different depths} From the unnamed maps and smoothing curves, the model chose \textit{LANCL2}. In section 151507 its mean expression rose from 0.071 in layer 1 to 0.263 in layer 3. \textit{NELFB} peaked deeper in the cortex, in layer 5.

\para{A reversal between donors} Layers explained more variation in \textit{LANCL2} in three of the four sections from Br5292. All four sections from Br5595 favored \textit{NELFB}. Giving the donors equal weight put \textit{LANCL2} first. The absolute difference in pooled $\eta^2$ ranked 32nd of 64, from smallest to largest.

\para{Across all pairs} With maps and smoothing curves, the model chose the gene with higher pooled $\eta^2$ in 47 of 64 pairs. With marker maps and a total RNA map as context, it did so in 49 of 64 (\sgoto{35}, \hyperlink{Esheet64}{E64}).

% --- S35 ---
\spage{35}{T11}{Do layer patterns persist in other donors?}
\para{Three donors} In the prefrontal cortex atlas of \doi{10.1038/s41593-020-00787-0}{Maynard et al.}, sections 151673 and 151674 from Br8100 supplied the discovery maps. We tested on four sections each from Br5292 (17,985 labeled spots) and Br5595 (15,101). Tissue groups included white matter and the combined layer 2/3 in Br5595.

\para{Layer effects} For gene count $c$ and total spot count $t$, we used $\ln(1+10^4c/t)$. Within each test section, $\eta^2$ is the between-group sum of squares divided by the total sum of squares for unsmoothed expression. We averaged $\eta^2$ across sections within donors and weighted the two donors equally.

\subhead{Ranking 48 genes by the strength of their layer effects}
\tabstart{lrrrrr}
\tablabel{Discovery measure} & \tablabel{Br5292} & \tablabel{Br5595} & \tablabel{Pooled} & \tablabel{95\% interval} & \tablabel{Top ten}\\
\midrule
LLM, separate maps & 0.792 & 0.680 & 0.766 & 0.638--0.853 & 5\\
LLM, paired maps & 0.776 & 0.694 & 0.763 & 0.624--0.857 & 7\\
LLM, paired maps and curves & 0.780 & 0.739 & 0.786 & 0.669--0.863 & 6\\
Moran's $I$ & 0.785 & 0.640 & 0.749 & 0.601--0.856 & 6\\
$1-$Geary's $C$ & 0.792 & 0.622 & 0.745 & 0.590--0.853 & 6\\
Variation retained & 0.727 & 0.617 & 0.703 & 0.551--0.813 & 6\\
Mean expression & 0.849 & 0.830 & 0.849 & 0.757--0.916 & 7\\
Detection fraction & 0.823 & 0.822 & 0.825 & 0.700--0.917 & 7\\
\tabend
\tnote{Values are Spearman correlations with $\eta^2$. The interval refers to the pooled correlation. The last column counts genes in the top ten by both the discovery measure and pooled $\eta^2$.}

\para{Abundance predicts layer association} Mean expression alone gave the highest pooled correlation ($\rho=0.849$). Could spatial patterns distinguish genes of similar abundance? We matched 128 other genes into 64 disjoint pairs, 16 per expression quartile, using mean expression and detection fraction alone. For each measure the absolute log ratio was below 0.002 across discovery sections and below 0.010 in each.

\subhead{Choosing between two genes matched for abundance and detection}
\tabstart{lrrrrr}
\tablabel{Discovery measure} & \tablabel{Br5292} & \tablabel{Br5595} & \tablabel{Pooled} & \tablabel{Accuracy} & \tablabel{95\% interval}\\
\midrule
LLM, paired maps and curves & 45 & 40 & 47 & 0.734 & 0.625--0.844\\
Moran's $I$ & 41 & 44 & 49 & 0.766 & 0.672--0.859\\
Variation retained & 45 & 42 & 49 & 0.766 & 0.656--0.859\\
Mean expression & 31 & 36 & 35 & 0.547 & 0.422--0.656\\
Detection fraction & 30.5 & 32.5 & 29.5 & 0.461 & 0.344--0.578\\
\tabend
\tnote{Counts are out of 64, with half credit for ties. Detection fraction tied three times. Accuracy refers to pooled $\eta^2$. Both tables use 10,000 bootstrap samples of genes or intact pairs within expression groups.}

\para{Spatial variation} Maps on \sgoto{34} use Gaussian smoothing at 1.5 spot spacings. The curves show how much of the original standard deviation remained at 15 widths from one to eight spacings. Variation retained averages those ratios. Neighbor statistics use the six nearest spots. Each measure weights both discovery sections equally.

\para{Donor agreement} With maps and curves, the model chose the gene favored by both donors in 30 of the 39 pairs where they agreed. Where the donors differed, it chose the larger pooled effect in 17 of 25 pairs.

\para{Anatomical landmarks} With six marker maps and a total RNA map alongside the two unnamed genes, the model chose the stronger layer effect in 49 of 64 pairs. Moran's $I$ also identified 49, with different choices in 14 pairs (\hyperlink{Esheet64}{E64}).

% --- S36 ---
\spage{36}{T17}{Where do epithelial markers peak in a breast tumor?}
\fitplate{179mm}{-4.06bp}{-8.91bp}
\artfig{\includegraphics[page=39,width=\platewidth]{Art/Plates.pdf}}
\captext{\textbf{a,}~Each row shows 16 hematoxylin and eosin (H\&E) fields from one breast tumor, ordered by increasing mean expression of \textit{EPCAM} and \textit{KRT19}. Circles show the centers of the square images the model saw. Strips show the two-gene means for measured expression and model scores, standardized separately within each section. Color saturates at $\pm 2$ s.d. Boxes mark maxima. \textbf{b,}~For the three sections with $141 \times 141$ pixel images, the rightmost field appears at two resolutions. Numbers give the mean of the two marker scores on a 0--100 scale.}

\para{The epithelial peak} The model scored eight markers from H\&E alone, viewing eight windows at a time. We added patient identifiers and ordered the fields by expression for display. In P22, region 16 had both the highest measured epithelial signal and the highest predicted score. In P31, regions 6 and 12 tied for the highest score. Measured expression peaked in region 6.

\para{Image detail} In region 6 of P31, reducing the image to $25 \times 25$ pixels lowered the score from 91 to 82. Across the six tumors, the mean correlation between predicted and measured epithelial expression fell from 0.609 to 0.534. In P30 and P32, the smaller images gave higher correlations (\hyperlink{Esheet7}{E7}).

\para{Matching each field to RNA} In \href{https://www.ncbi.nlm.nih.gov/geo/query/acc.cgi?acc=GSE351843}{GSE351843}, a subseries of \href{https://www.ncbi.nlm.nih.gov/geo/query/acc.cgi?acc=GSE351850}{GSE351850}, window centers were at least seven capture spot spacings apart. We normalized counts to 10,000 per spot and applied $\log(1+x)$ before averaging over the 30--43 spots within 3.5 spot spacings of each center.

% --- S37 ---
\spage{37}{T05}{Which RNA profile belongs to this tumor field?}
\fitplate{179mm}{-3.27bp}{-12bp}
\artfig{\includegraphics[page=40,width=\platewidth]{Art/Plates.pdf}}
\captext{\textbf{a,}~Region 5 (blue) in breast tumor P02 and three alternatives (A--C). \textbf{b,}~Profiles A and D share 14 of their 15 most abundant genes. Shading marks the two that differ. \textbf{c,}~Eight expression modules, standardized within the section. \textbf{d,}~Profile D, from region 5, ranked last with gene lists and first with modules. Circles reveal the source fields. \textbf{e,}~Of 96 windows from six patients, both inputs matched 28 and neither matched 34. Triangles mark 26 matches with modules alone and eight with gene lists alone.}

\para{Region 5} Round clear spaces cross the field. Profile D has a higher adipose score than A ($0.57$ versus $-0.76$) and a lower stromal score ($-1.30$ versus $-0.20$). Only \textit{MT-ND4L} in D and \textit{KRT19} in A separate the lists.

\fitplate{170mm}{-0.75bp}{-6.15bp}
\artfig{\includegraphics[page=41,width=\platewidth]{Art/Plates.pdf}}
\mini{\textbf{f,}~First region by ID per patient matched only with modules (six patients) or gene lists (four), excluding \textbf{d}.}

\para{Four profiles per field} Candidates came from the same section and could recur across fields. With order fixed, the model matched 36 fields using lists and 54 using modules, with gains in five patients. Mean reciprocal rank rose from 0.628 to 0.741. Ridge regression trained on the other five patients matched 44 by cosine similarity and 46 by Euclidean distance (chance, 24).

\para{All 16 profiles per section} Cosine similarity to the four standardized marker-pair scores from T17 placed the correct profile in the top three for 48 of 96 windows.

% --- S38 ---
\spage{38}{T08}{What distinguishes a TLS from other aggregates?}
\fitplate{179mm}{-3.54bp}{-5.50bp}
\artfig{\includegraphics[page=42,width=\platewidth]{Art/Plates.pdf}}
\captext{\textbf{a,}~In four breast tumors, 37 sampled spots lay in tertiary lymphoid structures (TLS) and 37 in other lymphoid aggregates, according to \doi{10.5281/zenodo.18917100}{van der Leij and Swarbrick}. Nearby symbols overlap. Bars span ten array spacings. \textbf{b,}~Enlargements of the boxed fields in \textbf{a} show the first sampled site of each type per section. Points mark the center, the six nearest tissue spots and the next twelve. Below each image, dot colors show eight expression modules at the center and over neighborhoods of 7 and 19 spots including the center. Color saturates at $\pm 4$ s.d. HEV, high endothelial venule. \textbf{c,}~Model scores for TLS from expression alone and with hematoxylin and eosin (H\&E) images.}

\para{A reversal in P22} At the centers of the two sites in \textbf{b}, the follicle score was lower in the TLS than in the aggregate (0.17 versus 2.75). Across 19 spots it was higher (3.52 versus 1.66). With RNA and H\&E, the model scored the TLS 88 and the aggregate 9. In P32, the illustrated aggregate scored 79, above the TLS at 74.

\para{Variation among tumors} We sampled ten sites of each type in P22, P26 and P30. P32 supplied all seven available TLS spots and seven aggregate spots. With both inputs, the area under the receiver operating characteristic curve (AUROC) reached 0.960 in P30 and fell to 0.184 in P32, where the model often ranked aggregates above TLS sites.

\para{What histology added} Mean AUROC across the four patients was 0.663 with RNA alone and 0.677 with RNA and H\&E. With both inputs, ridge regression trained on the other five patients in the six-patient series averaged 0.611. On \hyperlink{Esheet24}{E24}--\hyperlink{Esheet25}{E25}, the model searched all six sections without a list of candidate sites.

% --- S39 ---
\spage{39}{T30}{How well does RNA locate CD3E in the tonsil?}
\fitplate{179mm}{-4.06bp}{-7bp}
\artfig{\includegraphics[page=43,width=\platewidth]{Art/Plates.pdf}}
\captext{\textbf{a,}~Human tonsil stained with hematoxylin and eosin (H\&E). Gold outlines mark eight regions, each with 12 blocks of 36 capture spots (3,456 spots total). Scale bar, 1~mm. We cropped the \href{https://www.10xgenomics.com/datasets/visium-cytassist-gene-and-protein-expression-library-of-human-tonsil-with-add-on-antibodies-h-e-6-5-mm-ffpe-2-standard}{10x Genomics image} and added outlines under \href{https://creativecommons.org/licenses/by/4.0/}{CC BY 4.0}. \textbf{b,}~Each dot represents the same block in all nine maps. Colors rank blocks within regions by mean antibody signal (top) or model predictions from 12 RNA measurements and sequencing depth, alone or with images. \textbf{c,}~Mean Spearman correlation across 24 region--protein pairs. Bars give 95\% intervals from 10,000 bootstrap samples of whole regions.}

\para{The T cell marker CD3E} Of the three blocks richest in CD3E in each region, the model identified 21 of 24 from RNA alone and 20 with H\&E. Across all 12 blocks per region, mean $\rho$ was 0.936 and 0.939, respectively. With both inputs, $\rho$ was 0.681 for CD20 and 0.204 for CD11c.

\para{Across three proteins} Adding H\&E raised mean $\rho$ from 0.590 to 0.608 (paired change, $+0.018$, 95\% interval, $-0.010$ to $+0.047$). The number of top-three blocks recovered fell from 46 to 42 of 72. With a tonsil overview, close-ups and 12 RNA maps, mean $\rho$ reached 0.625 (\hyperlink{Esheet64}{E64}).

\para{Transcript and protein ranks} Ranking by the corresponding transcript gave $\rho=0.666$. Ridge regression trained on 67 blocks in another section gave 0.503 with RNA and 0.515 with both inputs. \doi{10.1038/s41467-026-73114-z}{Wang et al.} also studied these 10x Genomics data.

% --- S40 ---
\spage{40}{T13}{Five patterns of RNA localization in one cell}
\fitplate{179mm}{-2.75bp}{-7.33bp}
\artfig{\includegraphics[page=44,width=\platewidth]{Art/Plates.pdf}}
\captext{\textbf{a,b,}~Each assay shows 15 cells at its own scale. Dots mark 22,475 RNA positions in 216 MERFISH cell--gene pairs and 2,010 in 164 seqFISH+ pairs. Colors indicate the reference pattern for each pair. Blue shading marks nuclei. Lines connect cell 10-0 to its enlargement. \textbf{c,}~The 1,279 RNA positions in that cell, separated into 15 gene maps drawn at a common scale. Black boxes indicate reference labels. Blue marks model scores of at least 50 out of 100.}

\para{Five molecules in the nucleus} In the enlarged cell, five \textit{SOD2} molecules lie inside the nuclear outline. The model gave nuclear localization a score of 95. In the same cell, 498 \textit{SRRM2} molecules extend across the nucleus and cytoplasm. For this gene, the highest score was 64 for no spatial bias.

\para{Two patterns in one map} Both \textit{FAM208B} and \textit{TNRC6A} transcripts occupy the cytoplasm and cluster along the nuclear edge. The model assigned both labels to each gene. For \textit{CHST3}, it recognized enrichment at the nuclear edge but also called nuclear localization, which the readers had left unmarked.

\para{Reading the dots and outlines} Each map showed one gene's RNA positions and the cell and nuclear contours from \doi{10.1186/s13059-024-03217-7}{Mah et al.} The model read ten shuffled maps per page without a visual guide. Gene names, assay names and reference colors appear only for display. We show the first MERFISH cell by numeric ID whose annotations span all five patterns. \sgoto{41} covers all 380 pairs.

% --- S41 ---
\spage{41}{T13}{Which RNA patterns are easiest to recognize?}
\para{One or two patterns per gene} At least two of three readers agreed on each of 403 annotations. All repeated records (22 in MERFISH and one in seqFISH+) carried identical labels. Of the 380 distinct cell--gene pairs, 365 carried one label and 15 carried two.

\subhead{Five patterns in RNA maps without a visual guide}
\tabstart{lrrrrrrrrr}
 & \multicolumn{4}{c}{\tablabel{MERFISH (216 pairs)}} & \multicolumn{4}{c}{\tablabel{seqFISH+ (164 pairs)}} & \tablabel{Both}\\
\cmidrule(lr){2-5}\cmidrule(lr){6-9}
\tablabel{Pattern} & \tablabel{Ref.} & \tablabel{Calls} & \tablabel{Hits} & \tablabel{$F_1$} & \tablabel{Ref.} & \tablabel{Calls} & \tablabel{Hits} & \tablabel{$F_1$} & \tablabel{$F_1$}\\
\midrule
Cell edge & 10 & 11 & 4 & 0.381 & 9 & 18 & 8 & 0.593 & 0.500\\
Cytoplasm & 31 & 40 & 25 & 0.704 & 125 & 103 & 95 & 0.833 & 0.803\\
No bias & 113 & 100 & 84 & 0.789 & 6 & 40 & 3 & 0.130 & 0.672\\
Nucleus & 34 & 65 & 34 & 0.687 & 6 & 16 & 6 & 0.545 & 0.661\\
Nuclear edge & 40 & 64 & 34 & 0.654 & 21 & 43 & 20 & 0.625 & 0.643\\
\midrule
Total or macro $F_1$ & 228 & 280 & 181 & 0.643 & 167 & 220 & 132 & 0.545 & 0.656\\
\tabend
\tnote{Ref. counts positive reference labels, Calls counts positive predictions and Hits counts matches. For each pattern, $F_1=2\,\mathrm{Hits}/(\mathrm{Ref.}+\mathrm{Calls})$. The last column pools both assays before scoring. Macro $F_1$ weights patterns equally.}

\para{Nuclear localization} The model recognized all 40 nuclear examples and assigned this label to 41 more pairs. Across 1,900 decisions, 500 scores reached the cutoff of 50, including two exactly at 50. These calls recovered 313 of 395 reference labels. The complete set matched for 202 pairs, including eight of the 15 with two labels.

\subhead{How much do distances and RNA counts reveal?}
\tabstart{lrrrrrr}
\tablabel{Method} & \tablabel{MERFISH} & \tablabel{seqFISH+} & \tablabel{Pooled} & \tablabel{Micro $F_1$} & \tablabel{AP} & \tablabel{Exact}\\
\midrule
LLM & 0.643 & 0.545 & 0.656 & 0.699 & 0.727 & 202\\
Geometry, balanced & 0.588 & 0.632 & 0.657 & 0.747 & 0.716 & 202\\
Geometry, unweighted & 0.618 & 0.682 & 0.696 & 0.782 & 0.736 & 257\\
Other assay for training & 0.490 & 0.509 & 0.560 & 0.607 & 0.585 & 119\\
Assay and RNA count & 0.305 & 0.196 & 0.445 & 0.503 & 0.376 & 102\\
Most frequent pattern & 0.137 & 0.173 & 0.291 & 0.614 & 0.304 & 236\\
\tabend
\tnote{The first three scores give macro $F_1$. Micro $F_1$ pools label decisions. AP averages precision over the recall curve for each pattern, then across patterns. Exact counts complete label sets recovered among 380 pairs.}

\para{Cell geometry} Logistic regression used distances to the cell and nuclear boundaries, the fraction of RNA inside the nucleus, clustering and spread. We held out one cell at a time and standardized features within each training fold. Both fits used $C=1$, with balanced or equal class weights. For transfer, we trained on one assay and scored the other.

\para{The prevalence of cytoplasmic RNA} Assigning every seqFISH+ map to the cytoplasm alone recovered 123 of 164 complete label sets but missed all four other patterns. The model identified 95 of 125 cytoplasmic examples and 20 of 21 instances of enrichment at the nuclear edge.

\para{Variation across cells} We resampled 15 cells per assay with replacement, keeping each cell's genes together. Across 5,000 draws, the central 95\% of model macro $F_1$ scores spanned 0.606--0.696. Counting repeated annotations at their recorded frequencies gave 0.660.

\para{A visual guide} With drawings of the five patterns at three RNA densities, $F_1$ rose from 0.500 to 0.591 at the cell edge and from 0.643 to 0.707 at the nuclear edge. Macro $F_1$ rose from 0.6557 to 0.7016 and exact matches from 202 to 228 (\hyperlink{Esheet64}{E64}).

% --- S42 ---
\spage{42}{T18}{Reconstructing five regions of the mouse brain}
\fitplate{179mm}{-3.27bp}{-9bp}
\artfig{\includegraphics[page=45,width=\platewidth]{Art/Plates.pdf}}
\captext{\textbf{a,}~Medial view of the Allen Mouse Brain Common Coordinate Framework v3 and three reconstructions from the same 17 coronal sections. Dots mark boundary voxel centers. The thalamus (blue) lies beneath the hippocampal formation (teal). Scores give mean Dice overlap for five internal regions across 112 withheld sections. At lower right, signed-distance interpolation assigns an absent region the negative of the image diagonal (mean Dice 0.8504). Assigning $-6$ voxels gives 0.8582 (\hyperlink{Esheet49}{E49}). \textbf{b,}~Oblique views from above, with a common scale within each column. Scale bars in \textbf{a,b}, 2~mm. \textbf{c,}~For each region, we show the withheld section with the largest atlas area. Gray marks overlap, orange missed tissue and blue excess tissue. Dice scores pool all withheld sections. AP, anteroposterior index.}
\para{Seven sections per gap} On the 100-$\mu$m grid of \doi{10.1016/j.cell.2020.04.007}{Wang et al.}, we retained one section every 0.8~mm. For each of 16 gaps, we supplied both flanking images, their positions and tables of occupied column ranges by row and region. The model drew the midpoint. Given both flanking sections and its own midpoint, it drew three more sections at a time, one side of the midpoint per request. These 32 requests supplied the remaining 96 sections.
\para{Cerebellar folds} The model reproduced the broad outline of the cerebellum. At AP~111, missed and excess tissue trace the finer folds along its upper edge and in the interior. Across all 112 withheld sections, Dice was 0.968 for the brain outline and averaged 0.858 for the five internal regions. The hybrid at upper right kept all 16 predicted midpoints and interpolated the remaining 96 sections, raising mean regional Dice to 0.867 (\sgoto{43}).

% --- S43 ---
\spage{43}{T18A}{Do predicted boundaries help fill gaps in the atlas?}
\para{Representing both hemispheres} Each entry in a $20\times57$ grid represented four adjacent dorsoventral voxels in one hemisphere and their four counterparts across the midline. We marked a region present if it occupied at least four of these eight voxels. We expanded the predicted column intervals, reflected them across the midline and clipped each region to the predicted brain outline.
\subhead{Anatomical overlap across all 112 withheld sections}
\tabstart{lrrrrrrr}
\tablabel{Method} & \tablabel{Brain} & \tablabel{OLF} & \tablabel{STR} & \tablabel{HPF} & \tablabel{TH} & \tablabel{CB} & \tablabel{Mean}\\
\midrule
Direct model & 0.968 & 0.847 & 0.858 & 0.866 & 0.866 & 0.854 & \textbf{0.858}\\
Hybrid & 0.969 & 0.853 & 0.869 & 0.873 & 0.881 & 0.862 & 0.867\\
Hybrid, images alone & 0.969 & 0.856 & 0.863 & 0.878 & 0.872 & 0.854 & 0.865\\
Signed distance & 0.969 & 0.848 & 0.847 & 0.829 & 0.889 & 0.838 & 0.850\\
Signed distance, empty $-6$ & 0.969 & 0.856 & 0.848 & 0.866 & 0.884 & 0.838 & 0.858\\
Nearest section & 0.955 & 0.819 & 0.807 & 0.835 & 0.817 & 0.798 & 0.815\\
\addlinespace
Hybrid, native anchors & 0.974 & 0.874 & 0.883 & 0.888 & 0.889 & 0.866 & 0.880\\
Images, native anchors & 0.974 & 0.876 & 0.877 & 0.892 & 0.880 & 0.859 & 0.877\\
Distance, native anchors & 0.978 & 0.880 & 0.857 & 0.852 & 0.887 & 0.809 & 0.857\\
\tabend
\tnote{For each mask, Dice is twice the shared voxel count divided by the sum of the two voxel counts, pooled across withheld sections. The mean weights olfactory areas (OLF), striatum (STR), hippocampal formation (HPF), thalamus (TH) and cerebellum (CB) equally. We scored each region separately. The direct model (bold) assigned two labels to 104 voxels. Native anchors retain the original resolution of the 17 input masks for interpolation.}
\para{Regions absent from a section} Signed-distance interpolation gave mean Dice 0.8504 when we assigned empty masks the negative of the image diagonal. Using $-6$ voxels raised hippocampal Dice from 0.829 to 0.866. Mean Dice then differed little between interpolation (0.85816) and direct prediction (0.85828). Omitting one 0.8-mm interval at a time reversed their order in eight of 16 comparisons.
\para{The contribution of 16 midpoints} To measure how the predicted midpoints affected neighboring sections, we scored only the other 96 sections. Using the model's 16 midpoints to guide signed-distance interpolation raised mean regional Dice from 0.854 to 0.874. Direct prediction gave 0.863. In the image-only ablation, we withheld the tables when the model drew the midpoints.
\subhead{Volume and surface distance across all 129 sections}
\tabstart{lrrrrrrr}
 & \multicolumn{2}{c}{\tablabel{Volume (mm$^3$)}} & \multicolumn{2}{c}{\tablabel{Bias (\%)}} & \multicolumn{3}{c}{\tablabel{Surface distance (mm)}}\\
\cmidrule(lr){2-3}\cmidrule(lr){4-5}\cmidrule(lr){6-8}
\tablabel{Region} & \tablabel{Atlas} & \tablabel{Direct} & \tablabel{Direct} & \tablabel{Hybrid} & \tablabel{Direct} & \tablabel{Hybrid} & \tablabel{Distance}\\
\midrule
Brain & 503.04 & 513.32 & $+2.0$ & $+2.1$ & 0.245 & 0.300 & 0.400\\
OLF & 46.10 & 50.15 & $+8.8$ & $+7.2$ & 0.316 & 0.361 & 0.444\\
STR & 45.06 & 49.05 & $+8.8$ & $+6.0$ & 0.224 & 0.224 & 0.283\\
HPF & 42.68 & 45.82 & $+7.4$ & $+2.2$ & 0.300 & 0.300 & 0.500\\
TH & 20.27 & 22.62 & $+11.6$ & $+5.6$ & 0.245 & 0.234 & 0.224\\
CB & 52.77 & 58.21 & $+10.3$ & $+7.4$ & 0.436 & 0.447 & 0.458\\
\tabend
\tnote{Bias is the percentage difference from atlas volume. For each boundary voxel we found the nearest boundary voxel in the other mask. Surface distance is the larger of the two directional 95th percentiles. Distance denotes signed-distance interpolation.}
\para{Regional volume} The model overestimated the volume of all five regions. The largest bias was in the thalamus ($+11.6\%$). The hybrid reduced the bias in every region. The cerebellum had the largest surface distance in both the direct and hybrid reconstructions (0.436 and 0.447~mm, \sgoto{42}).

% --- S44 ---
\spage{44}{T18B}{Where are the cells in a missing brain section?}
\para{Two MERFISH series} We used aligned coordinates from \doi{10.1038/s41586-023-06808-9}{Zhang et al.} for Zhuang-ABCA-1 and Zhuang-ABCA-2. The series cover mostly one hemisphere per mouse, with 147 and 66 coronal sections at nominal spacings of 0.1 and 0.2~mm, respectively. Section numbers retain gaps in the series.
\para{Predicting cell density} We withheld 15 sections per mouse. We specified each missing section's position and supplied maps and count tables for both flanking sections. The model estimated an integer cell count for each 0.5-mm square on a $16\times18$ grid.
\fitplate{170mm}{0.50bp}{-5.04bp}
\artfig{\includegraphics[page=46,width=\platewidth]{Art/Plates.pdf}}
\mini{Dots mark cells in withheld sections, with red at higher local density. Both rows share a scale and viewing angle.}
\subhead{Cell totals and spatial distributions in 30 withheld sections}
\tabstart{rrrrrrrrrr}
\multicolumn{5}{c}{\tablabel{Mouse 1}} & \multicolumn{5}{c}{\tablabel{Mouse 2}}\\
\cmidrule(lr){1-5}\cmidrule(lr){6-10}
 & \multicolumn{2}{c}{\tablabel{Cells}} & \multicolumn{2}{c}{\tablabel{JS distance}} &  & \multicolumn{2}{c}{\tablabel{Cells}} & \multicolumn{2}{c}{\tablabel{JS distance}}\\
\tablabel{Section} & \tablabel{Actual} & \tablabel{Model} & \tablabel{Model} & \tablabel{Linear} & \tablabel{Section} & \tablabel{Actual} & \tablabel{Model} & \tablabel{Model} & \tablabel{Linear}\\
\midrule
6 & 10,442 & 6,802 & 0.36330 & \textbf{0.34022} & 3 & 4,775 & 7,727 & \textbf{0.22633} & 0.32258\\
16 & 9,580 & 9,521 & 0.23992 & \textbf{0.20829} & 8 & 9,208 & 12,449 & \textbf{0.15826} & 0.17319\\
26 & 9,135 & 11,142 & \textbf{0.22894} & 0.27033 & 13 & 6,708 & 10,163 & \textbf{0.27971} & 0.29528\\
36 & 9,533 & 11,775 & \textbf{0.21901} & 0.27185 & 17 & 9,823 & 11,340 & \textbf{0.16342} & 0.24384\\
46 & 21,795 & 16,541 & \textbf{0.20594} & 0.22579 & 22 & 16,305 & 20,697 & \textbf{0.14064} & 0.16471\\
56 & 22,963 & 23,833 & \textbf{0.26779} & 0.27921 & 27 & 20,702 & 31,994 & \textbf{0.14855} & 0.17269\\
66 & 26,940 & 27,120 & \textbf{0.28106} & 0.28540 & 32 & 22,932 & 28,052 & \textbf{0.23675} & 0.23684\\
76 & 27,848 & 28,649 & \textbf{0.14746} & 0.14975 & 37 & 23,377 & 28,967 & \textbf{0.14291} & 0.15864\\
86 & 30,109 & 28,241 & \textbf{0.11995} & 0.13146 & 41 & 30,499 & 33,733 & 0.20130 & \textbf{0.19842}\\
96 & 28,442 & 25,710 & 0.13138 & \textbf{0.12901} & 46 & 18,874 & 27,948 & \textbf{0.20889} & 0.24119\\
106 & 27,169 & 22,821 & \textbf{0.15377} & 0.19295 & 51 & 17,703 & 26,078 & \textbf{0.16661} & 0.17977\\
116 & 19,003 & 19,116 & \textbf{0.23653} & 0.26306 & 56 & 12,602 & 23,660 & \textbf{0.19407} & 0.19539\\
126 & 20,175 & 17,914 & \textbf{0.24110} & 0.24337 & 61 & 23,092 & 22,417 & 0.38434 & \textbf{0.37368}\\
136 & 14,630 & 13,951 & \textbf{0.25763} & 0.25791 & 65 & 17,782 & 19,723 & \textbf{0.22906} & 0.25348\\
146 & 14,027 & 11,001 & 0.40927 & \textbf{0.39962} & 70 & 10,573 & 17,925 & \textbf{0.37757} & 0.37785\\
\midrule
All & 291,791 & 274,137 & \textbf{0.23354} & 0.24321 & All & 244,955 & 322,873 & \textbf{0.21723} & 0.23917\\
\tabend
\tnote{Jensen--Shannon (JS) distance compares the fractions of cells in each square. Bold marks the smaller distance. Linear interpolation weights flanking counts by section position. The last row sums counts and averages distances across 15 sections per mouse.}
\para{Sampling along the brain} In mouse 1 we retained sections 1, 11 and every tenth section through 141, then 150. In mouse 2 we divided the span from 1 to 73 into 15 equal intervals and took the section nearest each endpoint, giving gaps of 0.8--1.2~mm. We withheld the section nearest each midpoint, choosing the earlier section in a tie.
\para{Local differences} In mouse 1, linear interpolation gave a closer match in section 6. In section 36 the model reduced JS distance from 0.272 to 0.219. In section 3 of mouse 2, distance fell from 0.323 to 0.226 despite an overestimate of 2,952 cells. The model gave a closer spatial match in 11 sections of mouse 1 and 13 of mouse 2.

% --- S45 ---
\spage{45}{T18B}{A spatial match can mask a large error in cell count}
\para{Two sections in mouse 2} In section 56 the model predicted 23,660 cells, 87.7\% above the MERFISH count of 12,602. After normalization by section totals, JS distance was 0.194, below the mean of 0.217 for this mouse. In section 61 the count was only 2.9\% too low, yet the spatial error was the largest in this mouse (0.384).
\fitplate{170mm}{0.00bp}{-3.99bp}
\artfig{\includegraphics[page=47,width=\platewidth]{Art/Plates.pdf}}
\mini{Dots mark measured cells. Colors show interpolated counts or errors in 0.5-mm bins. Share error is predicted minus measured cell fraction in percentage points (pp). Lines mark the measured 0.2\% contour.}
\subhead{Cell counts and locations in 15 sections per mouse}
\tabstart{llrrrrrrr}
\tablabel{Mouse} & \tablabel{Method} & \tablabel{Dice} & \tablabel{Spearman} & \tablabel{Pearson} & \tablabel{Shift (mm)} & \tablabel{TV} & \tablabel{Bin MAE} & \tablabel{Total (\%)}\\
\midrule
1 & Model & 0.908 & 0.916 & 0.915 & 0.237 & 0.168 & 20.58 & 12.1\\
1 & Linear & 0.898 & 0.904 & 0.914 & 0.235 & 0.174 & 21.64 & 12.4\\
1 & Equal weights & 0.898 & 0.904 & 0.913 & 0.239 & 0.175 & 21.70 & 12.4\\
1 & Nearest & 0.903 & 0.904 & 0.881 & 0.241 & 0.198 & 24.31 & 15.6\\
\addlinespace
2 & Model & 0.905 & 0.917 & 0.915 & 0.269 & 0.163 & 27.51 & 37.9\\
2 & Linear & 0.888 & 0.903 & 0.909 & 0.273 & 0.175 & 27.89 & 38.1\\
2 & Equal weights & 0.886 & 0.903 & 0.909 & 0.280 & 0.175 & 28.00 & 39.4\\
2 & Nearest & 0.904 & 0.905 & 0.869 & 0.345 & 0.210 & 31.46 & 37.7\\
\tabend
\tnote{Values are means across sections. Dice measures overlap of bins with at least five cells. Correlations use all 288 bins. Shift is the distance between count-weighted centers. Total variation (TV) is half the sum of absolute differences in bin fractions. Bin MAE gives mean absolute error in cells per bin. Total gives absolute percentage error in the section count.}
\para{A tendency to overestimate cell number} The model overestimated totals in 14 of 15 sections in mouse 2 and six in mouse 1. Mean absolute percentage errors were 37.9\% and 12.1\%, respectively. In both mice the model gave higher Dice overlap of occupied bins than linear interpolation.
\subhead{How does the scale of interpolation affect spatial error?}
\tabstart{lrrlrrl}
 & \multicolumn{3}{c}{\tablabel{Mouse 1}} & \multicolumn{3}{c}{\tablabel{Mouse 2}}\\
\cmidrule(lr){2-4}\cmidrule(lr){5-7}
\tablabel{Interpolation} & \tablabel{JS} & \tablabel{Model lower} & \tablabel{Gap range} & \tablabel{JS} & \tablabel{Model lower} & \tablabel{Gap range}\\
\midrule
Counts & 0.2432 & 11 & 0.0039--0.0154 & 0.2392 & 13 & 0.0168--0.0260\\
Fractions & 0.2427 & 9 & 0.0035--0.0142 & 0.2360 & 12 & 0.0135--0.0230\\
Square root & 0.2390 & 11 & 0.0027--0.0082 & 0.2273 & 10 & 0.0057--0.0137\\
Fourth root & 0.2508 & 10 & 0.0098--0.0233 & 0.2320 & 10 & 0.0096--0.0194\\
Geometric mean & 0.2608 & 10 & 0.0183--0.0345 & 0.2435 & 10 & 0.0209--0.0317\\
\tabend
\tnote{JS is the square root of the base-2 Jensen--Shannon divergence, averaged over 15 sections. \textit{Model lower} counts sections with a smaller distance for the model. We omitted two successive test sections at a time and averaged the difference (interpolation minus model) over the other 13. Gap ranges span the 14 omissions per mouse.}
\para{Sparse bins} We interpolated counts, fractions or their roots by position, reversed any root transform and normalized. The geometric mean used a half-cell offset per bin. Square-root interpolation came closest to the model. Mean distance remained lower for the model after every omission.

% --- S46 ---
\spage{46}{T19}{The injured side carries most of the stress signal}
\fitplate{179mm}{-4.33bp}{-11.28bp}
\artfig{\includegraphics[page=48,width=\platewidth]{Art/Plates.pdf}}
\captext{\textbf{a,}~Cells in the regenerating axolotl telencephalon, colored by mean $\log(1+\mathrm{count})$ for \textit{ATF3}, \textit{TNC} and \textit{S100A10}. Percentages give the share of this signal on the injured side, right of the dashed line. \textbf{b,}~Days 2 and 20 flank predicted and measured maps for three withheld days. Each bin shows its share of cells or summed expression on a $16\times8$ grid. Each row shares a scale. The other groups comprise \textit{SOX2}, \textit{NES} and \textit{SLC1A3}, and \textit{DCX}, \textit{GAP43} and \textit{NPTX1}. \textbf{c,}~Measured and predicted shares on the injured side, colored as in \textbf{b}. \textbf{d,}~Jensen--Shannon (JS) distance averaged across four maps per day and the withheld days in each test. A withholds days 5, 10 and 15. B supplies day 10 as well as both endpoints. C predicts day 20 from the four earlier days. Density uses linearly estimated cell fractions for every map. Bold marks the lowest mean.}

\para{An asymmetric response} On day 5 after injury, the injured half contained 46.7\% of the cells and 64.3\% of the \textit{ATF3} group signal. The model predicted 48.8\% and 66.2\%, respectively. The excess signal relative to cell number persisted on days 10 and 15. Among the three withheld days, the predicted share peaked on day 5. The measured share peaked on day 10 at 68.9\%.

\para{Predicting the missing maps} In test A the model read maps and tables for days 2 and 20 and returned 128 weights for each intervening map, one map at a time. Across 12 maps, mean JS distance was 0.28415 for the model, 0.28386 for the endpoint mean and 0.28129 for a discrete Schrödinger bridge (\hyperlink{Esheet43}{E43}). Exchanging the day-5 and day-10 predictions lowered the model's mean distance to 0.2749 (\hyperlink{Esheet8}{E8}). The ordering task on \sgoto{8} and the animation on \sgoto{48} use all five measured sections.

% --- S47 ---
\spage{47}{T19}{Cell counts help locate changes in RNA during repair}
\para{Expression per cell} We expressed each bin's mean signal per cell as a percentage of the section mean for that gene group. On days 2 and 20, we added ten cells at the section mean to each bin before rounding to an integer. This pulled sparse bins toward 100. We scored against unadjusted measurements.
\para{Cell count ablation} We hid RNA on days 5, 10 and 15. The model predicted rates from the endpoints alone (E) or with counts for those days (H). For both, we multiplied rates by measured cell counts and normalized each $16\times8$ map before scoring. Three runs per group and condition gave 18 runs.
\fitplate{170mm}{0.25bp}{-3.91bp}
\artfig{\includegraphics[page=49,width=\platewidth]{Art/Plates.pdf}}
\mini{Dots show bin rates for 1,663 cells in 15 bins on day 5 and 1,495 cells in 18 bins on day 10. E and H average three runs each.}
\subhead{Jensen--Shannon distance by day and gene group}
\tabstart{rlrrrrrrr}
\tablabel{Day} & \tablabel{Group} & \tablabel{Flat} & \tablabel{Mean} & \tablabel{Linear} & \tablabel{Nearest} & \tablabel{E} & \tablabel{H} & \tablabel{E minus H}\\
\midrule
5 & \textit{ATF3} & 0.3140 & 0.2324 & 0.2533 & 0.2720 & 0.2207 & 0.2057 & $+0.0150$\\
  & \textit{SOX2} & 0.2064 & 0.1383 & 0.1653 & 0.1881 & 0.1528 & 0.1092 & $+0.0436$\\
  & \textit{DCX} & 0.0818 & 0.0665 & 0.0761 & 0.0840 & 0.0697 & 0.0655 & $+0.0042$\\
10 & \textit{ATF3} & 0.2907 & 0.2198 & 0.2198 & 0.2473 & 0.2025 & 0.2057 & $-0.0033$\\
   & \textit{SOX2} & 0.2030 & 0.1385 & 0.1378 & 0.1633 & 0.1362 & 0.1071 & $+0.0291$\\
   & \textit{DCX} & 0.1121 & 0.1001 & 0.0993 & 0.1007 & 0.1023 & 0.0987 & $+0.0036$\\
15 & \textit{ATF3} & 0.2607 & 0.2467 & 0.2451 & 0.2578 & 0.2460 & 0.2307 & $+0.0153$\\
   & \textit{SOX2} & 0.1470 & 0.1636 & 0.1603 & 0.1672 & 0.1629 & 0.1312 & $+0.0317$\\
   & \textit{DCX} & 0.0727 & 0.0847 & 0.0817 & 0.0848 & 0.0788 & 0.0710 & $+0.0078$\\
\midrule
 & All nine & 0.1876 & 0.1545 & 0.1599 & 0.1739 & 0.1524 & 0.1361 & $+0.0163$\\
\tabend
\tnote{Flat assigns 100 to every bin. Mean, Linear and Nearest use endpoint rates. E and H average three separately scored maps per row. Positive differences favor H. We calculated differences before rounding. Gene groups are defined on \sgoto{46}.}

\para{Locating RNA} Showing cell counts reduced distance for eight of nine maps and lowered the mean from 0.1524 to 0.1361. The largest decrease was for the \textit{SOX2} group on day 5 (0.1528 to 0.1092). Distance rose only for the \textit{ATF3} group on day 10, when its share on the injured side peaked.

\subhead{Do the predicted rates distinguish days 5, 10 and 15?}
\tabstart{lrrrrrr}
 & \multicolumn{3}{c}{\tablabel{E, endpoints}} & \multicolumn{3}{c}{\tablabel{H, endpoints and counts}}\\
\cmidrule(lr){2-4}\cmidrule(lr){5-7}
\tablabel{Run} & \tablabel{RMSE} & \tablabel{Rank} & \tablabel{Cosine} & \tablabel{RMSE} & \tablabel{Rank} & \tablabel{Cosine}\\
\midrule
1 & 42.01 & 2 & 0.150 & 38.38 & 1 & 0.434\\
2 & 41.11 & 2 & 0.164 & 37.90 & 1 & 0.421\\
3 & 41.49 & 2 & 0.165 & 37.15 & 1 & 0.441\\
Binwise median & 41.39 & 2 & 0.162 & 37.48 & 1 & 0.453\\
\tabend
\tnote{Rank places the true order among six by mean daily root mean squared error (RMSE) across groups and 83 bins with at least 20 cells on all three days. Cosine compares measured and predicted changes over both intervals.}

\para{Timing of expression changes} In all three runs, exchanging days 5 and 10 minimized error with endpoints alone. With counts, the true order ranked first each time. Using predicted cell distributions to score E gave mean distance 0.2964, close to 0.2980 for the nine RNA maps predicted directly in A (\sgoto{46}).

% --- S48 ---
\spage{48}{T19}{Connecting five snapshots of the regenerating forebrain}
\fitplate{179mm}{-2.23bp}{-5.65bp}
\artfig{\includegraphics[page=50,width=\platewidth]{Art/Plates.pdf}}
\captext{\textbf{a,}~Five axolotl forebrain sections from \doi{10.1126/science.abp9444}{Wei et al.} contain 46,189 cells. Colors group the published labels. Boxes mark the medial wall and outer rim (\sgoto{49}). \textbf{b,}~Frames halfway between successive measurements, labeled by the number of visible points. \textbf{c,}~Green marks branch origins and orange the last positions of points that exit during each interval. Gray shows the frame in \textbf{b}. \textbf{d,}~Paths in the four boxes in \textbf{c}. Pale points show the tissue at each split. Small dots along a path are 0.5 days apart.}

\para{Linking all five dates} Given all five measured sections, the model supplied displacements at 12 sites and a measure of progress every 0.1 day. Outside the two windows we applied these shifts and paired nearby points, allowing different labels. A change in color reflects the label at the destination. Within the windows the model proposed individual paths, including 102 of the 8,842 branches.

\para{What a branch represents} The day-15 section contained 227 more cells than the day-10 section. The animation connects these independent samples with 2,306 branches and 2,079 exits. Each proposed branch starts on a moving path.

% --- S49 ---
\spage{49}{T19}{A proposed branch at the outer rim}
\fitplate{179mm}{-2.47bp}{-5.55bp}
\artfig{\includegraphics[page=51,width=\platewidth]{Art/Plates.pdf}}
\captext{\textbf{a,}~Two moving windows on the injured side of the axolotl forebrain (\doi{10.1126/science.abp9444}{Wei et al.}, \sgoto{48}). The medial wall squares contain 80, 72, 82, 104 and 118 cells. At the outer rim we selected the 96 cells nearest each window center. \textbf{b,}~Proposed paths, with the rim enlarged 1.3-fold. Open circles mark starts. Filled circles mark measured destinations. \textbf{c,}~Enlargement of the dashed square in \textbf{b}. Numbers identify points within each section. \textbf{d,}~Five oblique views of the smaller square in \textbf{c} at uneven time intervals. Italics mark interpolated times. Gray lines join neighboring positions along each path.}

\para{From one measured position to two} The blue path connects point 36 on day 2 to point 37 on day 5. A green ring marks the proposed split on day 3.1. On day 3.2 the two points separate. The green path curves down to point 51 on day 5. The model proposed the timing and paths between the measured positions.

\para{Choosing the links} For each pair of successive sections, the model read maps and tables of positions and labels. We asked it to favor short moves and link 85--95\% of the smaller set where possible. It chose a moving origin, time and curvature for each branch. Across 936 measured positions in the two windows, the model proposed 658 links, 102 branches and 64 exits (\hyperlink{Esheet28}{E28}).

% --- S50 ---
\spage{50}{T21}{Where within a tissue sample is the RNA?}
\fitplate{179mm}{-3.54bp}{-7bp}
\artfig{\includegraphics[page=52,width=\platewidth]{Art/Plates.pdf}}
\captext{\textbf{a,}~Twelve bins per day in the regenerating axolotl telencephalon. Orange marks the densest sampled bin on each day. \textbf{b,}~Quadrants retain their positions within the orange bin. Values give percentages of its \textit{DCX} counts. \textbf{c,}~Fraction of squared error removed relative to an equal split. Lines show 95\% intervals from 5,000 bootstrap samples of whole bins within each day and cell-count group. \textbf{d,}~Adjacent spots on breast tumor sections stained with hematoxylin and eosin (H\&E). Columns show pairs ranked third, seventh and eleventh by combined unique molecular identifier (UMI) count. \textbf{e,}~Each row aligns with \textbf{d}. The model picked the higher spot for epithelial, stromal, immune and adipose RNA, from top to bottom. Black outlines mark the 18 pictured pairs.}
\para{Cell counts within a bin} From 46,189 cell positions mapped by \doi{10.1126/science.abp9444}{Wei et al.}, we identified bins with at least 20 cells and sampled three per cell-count quartile each day. For each gene, the model saw a $3\times3$ grid and divided the central bin's RNA total among four quadrants. Adding the cell count in each quadrant raised mean error reduction from 0.172 to 0.394 across five days and four genes. Multiplying local rates by cell counts gave a mean reduction of 0.366. The model gained most from counts for \textit{S100A10}, with error reduction rising from 0.270 to 0.701.
\para{Histology of neighboring spots} For 72 pairs of Visium spots (GSE351843 within GSE351850), the model saw the marked image and pooled counts. We scored the 166 of 288 comparisons with unequal measured counts, giving half credit for predicted ties. Across six patients, the mean fraction correct was 0.560 for the model, 0.551 for optical density and 0.598 for ridge regression trained on the other five patients.

% --- S51 ---
\spage{51}{T21C}{How do four cortical cells share a local RNA total?}
\fitplate{179mm}{-3.01bp}{-8.38bp}
\artfig{\includegraphics[page=53,width=\platewidth]{Art/Plates.pdf}}
\captext{\textbf{a,}~Each of 217 squares in mouse somatosensory cortex contains four cells. Blue marks 180 squares that retained the same four cells after duplicate positions were removed. Orange marks 37 squares that then met the four-cell criterion. \textbf{b,}~Four adjacent squares. Each dot represents the same cell across columns. Color gives its share of one gene's RNA in that square. Of three complete $2\times2$ fields, we show the one with the greatest distance between its closest cells. \textbf{c,}~For each gene, we summed squared count errors over all 217 squares and calculated the fractional reduction relative to an equal split. The mean weights genes equally.}
\para{One cell per position} Among 4,839 valid osmFISH records from \doi{10.1038/s41592-018-0175-z}{Codeluppi et al.}, 476 repeated a position, cell area and all 33 gene counts. Keeping the first record at each position left 4,363 cells. We rebuilt the grid of squares, each 40~$\mu$m on a side. The 217 four-cell squares supplied 868 test cells. The other 3,495 served as references.
\para{Allocating \textit{Plp1} transcripts} The model split each gene total among four cells. For \textit{Plp1}, using only cell positions and areas gave larger errors than an equal split (error reduction $-0.188$). With eight guide genes (\sgoto{52}), error reduction reached 0.489 for \textit{Plp1} and rose from 0.0640 to 0.4902 across all four genes.
\para{Reference profiles} Adding mean counts and detection rates by cell area for the 3,495 reference cells raised the mean reduction to 0.5179. The reduction increased for three genes and fell from 0.890 to 0.871 for \textit{Gad2}. Ridge regression trained on the same reference cells scored 0.5490. Training on four spatial bands and testing on the fifth gave 0.5436. With 29 guide genes, maps and reference means from 302 cells outside the local views, the model scored 0.5760 (\hyperlink{Esheet66}{E66}).

% --- S52 ---
\spage{52}{T22}{Which cells have detectable transcripts for each gene?}
\fitplate{179mm}{-4.33bp}{-5.50bp}
\artfig{\includegraphics[page=54,width=\platewidth]{Art/Plates.pdf}}
\captext{\textbf{a,}~For each gene, the top row marks cells with at least one transcript among 868 cells measured by osmFISH (\sgoto{51}). The next rows show predicted probabilities with eight guide genes (P) and with an added reference table (Q). Maps rotate the field on \sgoto{51} clockwise by $90^\circ$ and share a scale bar. \textbf{b,}~Detection rates by cell area in 3,495 other cells from the same section. \textbf{c,}~Area under the receiver operating characteristic curve (AUROC) measures how well each method ranks positive cells above negatives. We fit logistic regression to the reference cells. \textbf{d,}~The Brier score averages squared differences between probabilities and observed binary outcomes. Lower values indicate smaller errors.}
\para{Withholding the totals} We hid counts of \textit{Gad2}, \textit{Aldoc}, \textit{Plp1} and \textit{Tbr1}, including each square's totals. The model saw cell area and counts of \textit{Slc32a1}, \textit{Rorb}, \textit{Syt6}, \textit{Gfap}, \textit{Mfge8}, \textit{Sox10}, \textit{Pdgfra} and \textit{Hexb}. Input Q added mean counts and detection rates for four groups of reference cells defined by area. We restored coordinates after prediction to draw the maps.
\para{How often transcripts were detected} We detected \textit{Gad2} in 808 of 868 cells. Adding the reference table raised its mean predicted probability from 0.482 to 0.944, close to the observed fraction of 0.931. For \textit{Tbr1}, detected in 848 cells, the Brier score fell from 0.134 to 0.018. For \textit{Plp1}, mean predicted probability fell from 0.795 to 0.741, still above the observed 0.672.
\para{Ranking individual cells} Across the four genes, references raised mean AUROC from 0.7604 to 0.7821 and lowered the mean Brier score from 0.196 to 0.088. Cell area alone gave AUROC 0.7518. Logistic regression scored 0.7686 with spatial bands held out and 0.8024 with the 3,495 reference cells. With 29 guide genes, maps and detection rates from 302 cells outside the local views, the model scored 0.8116 (\hyperlink{Esheet66}{E66}).

% --- S53 ---
\spage{53}{T23}{Estimating blood cell fractions from pooled RNA}
\fitplate{179mm}{-4.12bp}{-5.75bp}
\artfig{\includegraphics[page=55,width=\platewidth]{Art/Plates.pdf}}
\captext{\textbf{a,}~Bars show unique molecular identifier (UMI) counts for 23 markers in the first two synthetic blood cell pools (\sgoto{13}). Dots show known and estimated cell counts. \textbf{b,}~Each symbol represents one of 30 pools per group. Stacks show how often each mean absolute error across the four cell fractions occurred, with and without references. Zero indicates all counts were correct. Larger Dirichlet concentration $\alpha$ favors more even mixtures. \textbf{c,}~Circle area counts pools with the same observed and estimated fractions. Dashed lines mark equality. Labels give Pearson correlations. \textbf{d,}~Root mean squared error (RMSE) by pool size and overall. LS, least squares. NNLS, nonnegative least squares.}

\para{A pool rich in helper T cells} We gave the model the pooled marker counts and the number of cells in each mixture. From markers alone it estimated 13 helper T cells in the 20-cell pool. Adding mean marker counts from 512 reference cells per population brought the estimate to 15. The model also correctly predicted two B cells, three natural killer cells and no monocytes. In the eight-cell example it counted one extra monocyte and one fewer B cell.

\para{Exact counts and fraction errors} With references, the model recovered all four counts in 27 of 60 eight-cell pools and 12 of 60 twenty-cell pools. Fraction errors were smaller in larger pools, where reassigning one cell shifts a fraction by five percentage points, compared with 12.5 in an eight-cell pool.

\para{Across 120 pools} Over all 480 fractions, RMSE was 0.0763 with markers alone, 0.0689 with references and 0.0852 for a Poisson fit given the same pool sizes. Adding references to the marker counts changed RMSE by $-0.0074$ (95\% bootstrap interval $-0.0147$ to $0.0002$, \hyperlink{Esheet9}{E9}).

% --- S54 ---
\spage{54}{T24}{Predicting surface CD19 when its RNA is scarce}
\fitplate{179mm}{-2.48bp}{-4.70bp}
\artfig{\includegraphics[page=56,width=\platewidth]{Art/Plates.pdf}}
\captext{\textbf{a,}~Each column shows one blood cell. Triangles mark detectable \textit{CD19} RNA. Rows compare measured antibody-derived tag (ADT) scores with estimates from normalized RNA levels for 36 genes and total depth, with or without eight references. Colors saturate at $-2$ and 4 reference standard deviations. \textbf{b,}~Dot area shows RNA scores for eight genes per reference and color shows eight ADT scores. \textbf{c,}~Spearman correlations across cells for each protein. \textbf{d,}~Predicted versus measured scores by RNA class. Dashed lines mark equality. \textbf{e,}~Mean correlation across proteins with 95\% intervals from 2,000 bootstrap resamples of cells within pages. Diamonds show within-class correlations weighted by class size.}

\para{A B cell signature} Only two cells had detectable \textit{CD19} RNA. Surface CD19 was strongest in B-like cells. Both B-like references (P5 and P6) had high CD19 and CD20 scores despite differences in \textit{MS4A1} RNA, which encodes CD20. With references, the model's correlation for CD19 rose from 0.105 to 0.531.

\para{Most agreement was between classes} We used paired measurements as in \doi{10.1038/nmeth.4380}{Stoeckius et al.} The references summarized 4,151 cells with RNA labels from one 10x Genomics library. Another supplied 51 T-like, nine NK-like, eight B-like and 28 myeloid-like cells. Adding references raised mean Spearman $\rho$ from 0.358 to 0.503 across cells (paired gain 0.145, 95\% interval 0.070 to 0.217) and from 0.039 to 0.061 within classes. Overall, the nearest reference gave 0.511, ridge regression 0.478 and each protein's transcript 0.377.

\para{Grouping the same cells} In separate paired comparisons, adding RNA and protein distributions from 4,158 reference cells lowered mean $\rho$ from 0.4963 to 0.4833 on pages of 16 cells and raised it from 0.5048 to 0.5253 on pages of 24 (E64).

% --- S55 ---
\spage{55}{T25}{Which RNA and protein profiles came from one cell?}
\fitplate{179mm}{-3.54bp}{-5.75bp}
\artfig{\includegraphics[page=57,width=\platewidth]{Art/Plates.pdf}}
\captext{\textbf{a,}~The model paired RNA rows 1--4 with antibody profiles A--D, using each letter once. Dot area shows RNA scores for eight of 36 genes. Color shows all eight antibody-derived tag (ADT) scores. Blue links are correct and orange links are errors. \textbf{b,}~Each point shows two measured ADT scores in reference standard deviations. Gray lines join true and assigned profiles for mismatched cells. Labels identify profiles in \textbf{a}. \textbf{c,}~Each point gives the number of correct matches in a quartet of one RNA class. Panels \textbf{a--c} use eight reference profiles from a second library. \textbf{d,}~Correct matches per 48 cells. Random one-to-one matching averages 12.}

\para{One B-like cell among four} In the mixed quartet G02, the model paired the cell expressing \textit{MS4A1} and \textit{CD79A} (row 2) with profile C, rich in CD19 and CD20. It also matched the other three cells. Among four natural killer-like cells in G01, it exchanged profiles B and D between rows 3 and 4.

\para{Distinguishing cells within a class} We examined the RNA--protein links described by \doi{10.1016/j.cell.2019.05.031}{Stuart et al.} using 96 other cells from the 10x Genomics test library on \sgoto{54}. With or without references, the model matched all 48 cells in mixed quartets and the same 26 of 48 within classes, resolving 16 of 24 quartets in full. Within classes, matching by each protein's transcript recovered 21 pairs and the nearest reference recovered 15.

\para{Where assignments differed} Without examples, the model matched 74 of 96 cells, as did ridge regression fitted to 4,158 pairs. Both matched 68, each alone matched six and both missed 16. They agreed on 77 partners, including nine shared errors (E49). With references, the model agreed with ridge on 79 partners. Removing genes encoding the proteins from the ridge fit raised its count from 74 to 75.

% --- S56 ---
\spage{56}{T26}{When does open chromatin predict RNA abundance?}
\fitplate{179mm}{-4.06bp}{-9.70bp}
\artfig{\includegraphics[page=58,width=\platewidth]{Art/Plates.pdf}}
\captext{\textbf{a,}~Each column compares local chromatin accessibility with predicted and measured RNA in 12 blood cell nuclei. Colors rank 16 groups per page for each gene, with eight pages per donor. The model read ATAC tables of peak depth and accessibility near 16 genes. \textbf{b,}~Ticks mark peaks. Shading distinguishes the proximal region within 2~kb of each transcription start site (TSS) interval from the flanks extending to 25~kb. The upper track shows donor 1. \textbf{c,}~Mean within-page Spearman correlations with RNA for proximal accessibility alone and the model with gene names. \textbf{d,}~Means across eight genes. Bars show 95\% intervals from 10,000 bootstrap resamples of pages. Ridge regression used 111 other groups from donor 1.}

\para{A myeloid marker and a B cell marker} Paired 10x Genomics measurements let us examine the link between chromatin and RNA studied by \doi{10.1016/j.cell.2019.05.031}{Stuart et al.} In donor 1, accessibility near the \textit{LST1} promoter had little association with \textit{LST1} RNA ($\rho=-0.009$). With all 16 loci, the model ranked groups by \textit{LST1} RNA with $\rho=0.625$. For \textit{MS4A1}, local accessibility tracked RNA more closely than the model did (0.756 versus 0.499).

\para{Gene names and other loci} In donor 2, one group with abundant \textit{LST1} RNA showed no proximal cuts at \textit{LST1} but had accessible \textit{S100A8} and \textit{FCER1G} loci (E40). Replacing names with codes at fixed values reduced mean $\rho$ from 0.513 to 0.417. Constant \textit{MS4A1} RNA on one page left 63 of 64 gene--page comparisons.

\para{Values and ranks} For the 128 groups in donor 1, mean $\rho$ was 0.594 with normalized values and 0.559 with percentiles. The corresponding ridge fits gave 0.545 and 0.560 in donor 1 and 0.511 and 0.517 in donor 2.

% --- S57 ---
\spage{57}{T27}{How do monocytes and T cells respond to interferon?}
\fitplate{179mm}{-2.75bp}{-18.38bp}
\artfig{\includegraphics[page=59,width=\platewidth]{Art/Plates.pdf}}
\captext{\textbf{a,}~The model estimated 128 changes in pooled log expression after interferon-$\beta$ stimulation across two cell types, 16 genes and four held-out donors. It saw control values and reference summaries with gene names hidden. \textbf{b,}~Gray dots give each donor's monocyte change minus the CD4 T cell change. Lines span four donors. Symbols show measured means and predictions with or without gene names. \textbf{c,}~For separate gene panels with names hidden, eight donors exchanged reference and test roles across two folds. Dashed lines in \textbf{a,c} mark equality. \textbf{d,}~Fraction of 640 estimates within each absolute error threshold. \textbf{e,}~Lines connect root mean squared errors (RMSEs) for the same 80 values per donor.}

\para{Two chemokines, opposite contrasts} In the study by \doi{10.1038/nbt.4042}{Kang et al.}, we compared stimulated and control pools from the same donor and cell type. The change in \textit{CCL8} expression was more positive in CD14-positive monocytes than in CD4 T cells in all four donors. For \textit{IL8}, the order reversed. With gene names hidden, the model identified the more positive change in 58 of 64 donor--gene pairs.

\para{Size of the response} For \textit{HBB} in donor 1, the model captured the sign of the difference but underestimated its magnitude ($-1.90$ against $-7.60$ measured). Across the 128 changes, RMSE was 0.694 for the model and 0.832 for the closest reference cell type.

\para{Sharing information across donors} With four donors held out per fold, the model estimated 40 changes per cell type per donor from 32 tables. Across 640 values, RMSE was 0.134 for the model, 0.170 for gene-wise ridge regression and 0.186 for the mean of the four reference cell types shown. A separate estimate using the target cell type in the four reference donors gave a lower error of 0.102.

% --- S58 ---
\spage{58}{T28}{Recognizing a perturbation across immune cells}
\fitplate{179mm}{-3.54bp}{-5.50bp}
\artfig{\includegraphics[page=60,width=\platewidth]{Art/Plates.pdf}}
\captext{\textbf{a,}~In each of 20 groups, the model matched four anonymous perturbations to four CD4 T cell responses. With or without eight paired examples, it resolved 14 groups in full. Groups follow the magnitude of the mean across three source cell types. \textbf{b,}~Both inputs gave 81.25\% accuracy over 80 records, a difference of 0 percentage points (95\% interval $-7.5$ to $+7.5$). Chance, 25\%. \textbf{c,}~With examples and no candidates, the model predicted 640 scores. Both tasks with examples included cell type means from 60 training records. Axes use the inverse hyperbolic sine with ticks in original units. \textbf{d,}~Lines pair root mean squared errors (RMSEs) over eight features per record, in group order from \textbf{a}. \textbf{e,}~Mean per-record RMSE and paired differences. Bars in \textbf{b,e} show 95\% intervals from 5,000 bootstrap resamples of whole groups.}

\para{Matching CD4 T cell responses} Each record from the training data of \doi{10.52202/079017-0650}{Sza{\l}ata et al.} described the response to one perturbation in CD8 T cells, natural killer cells and regulatory T cells. With or without references, the model matched 65 of 80 records to CD4 T cell profiles, with 63 correct matches in common and two unique to each input. Adding curves and sign strips for the same values gave 70 matches. In a shuffled comparison, the model matched 68 with or without plots (E64). The three-population mean gave 71 matches and ridge regression fitted to 60 records gave 56.

\para{Predicting the response without candidates} The model estimated eight signed scores of magnitude $-\log_{10}(P)$ per CD4 T cell profile. Its error was lower than that of the mean across source populations on 53 of 80 records. Mean per-record RMSE was 1.977 for the model and 2.215 for the source mean. Ridge regression gave 2.340 with eight examples and 2.014 with all 60 training records.

% --- S59 ---
\spage{59}{T31}{Which cell will divide in the next hour?}
\fitplate{176mm}{-0.50bp}{-7.20bp}
\artfig{\includegraphics[page=61,width=\platewidth]{Art/Plates.pdf}}
\captext{\textbf{a,b,}~Phase contrast (gray) and nuclear fluorescence (RFP, gold) of U87 cells A and B in pair 04-07 at $-120$, $-60$ and $-15$ min. \textbf{c,}~On the last image ($-15$ min), dots trace each cell at 15-min intervals from $-120$ min (blue) to 0 min (orange). Open circles mark neighbors. \textbf{d,}~Lineage records show cell outlines over the next hour. Scale bars, 25 pixels (\textbf{a,b}) and 50 pixels (\textbf{c,d}). \textbf{e,}~Each column shows six predictions for one pair, ordered by time within each field. Reversed rows exchange labels A and B. The Brier score is the mean squared probability error.}

\para{A change in nuclear shape} In the last image, the bright nuclear signal in B narrowed to a short bar. From microscopy and motion, the model assigned B a 99.5\% probability of division. Thirty minutes after that image, at $+15$ min, B gave rise to two tracks. A remained single for the full hour.

\para{Image ablation} Each pair contained one branching track and one that stayed single in the same field at the same time. The 60 pairs spanned 48 branching lineages. In the last two rows of \textbf{e}, we held instructions, paths, motion tables and groups of three pairs fixed (20 sessions per condition). The model identified 31/60 branching tracks without images and 51/60 (85\%) with images. Microscopy corrected 24 errors and introduced four. With both inputs, swapping labels preserved 58 choices and gave 51/60 in either order.

\para{Separate comparisons} Images alone in a different layout gave 46/60. Motion and neighborhood tables in six sessions of ten pairs gave 35/60. Ridge-penalized conditional logistic regression on 12 feature differences identified 36/60 branching tracks with one field held out at a time (E63).

\mini{We cropped and recolored \href{https://davislab.github.io/LFCT-dataset/u87.html}{20$\times$ U87} images and redrew annotations from \doi{10.5281/zenodo.20186357}{Gachloo et al., LFCT (2026)} under \href{https://creativecommons.org/licenses/by/4.0/}{CC BY 4.0}.}

% --- S60 ---
\spage{60}{Sources}{Single cells, clonal lineages and cell mixtures}
\subhead{Timing human endoderm and mouse embryo development}
In four studies, we estimated collection time from each cell's RNA profile (T02) and used recorded sampling times to identify genes whose expression tracked development (T12).

\tabstart{llll}
\tablabel{Study} & \tablabel{Accession} & \tablabel{Sample} & \tablabel{Cells and sampling times}\\
\midrule
\doi{10.1186/s13059-016-1033-x}{Chu et al.} & \href{https://www.ncbi.nlm.nih.gov/geo/query/acc.cgi?acc=GSE75748}{GSE75748} & Human H9 cells & 758 at 0, 12, 24, 36, 72 and 96~h\\
\doi{10.1038/s41467-020-14457-z}{Cuomo et al.} & \href{https://zenodo.org/records/3625024}{Zenodo 3625024} & Human iPSCs & 3,072 from 64 donors on days 0--3\\
\doi{10.1016/j.cell.2016.01.047}{Goolam et al.} & \href{https://www.ebi.ac.uk/biostudies/arrayexpress/studies/E-MTAB-3321}{E-MTAB-3321} & Mouse embryos & 123 across five stages\\
\doi{10.1126/science.1245316}{Deng et al.} & \href{https://www.ncbi.nlm.nih.gov/geo/query/acc.cgi?acc=GSE45719}{GSE45719} & Mouse embryos & 255 from 35 embryos across five stages\\
\tabend
\tnote{The mouse studies span the two-, four- and eight-cell stages, morula and blastocyst. iPSC, induced pluripotent stem cell.}

\para{Endoderm differentiation} In the H9 time course, we used 180 cells to choose a display for T02 and 578 to test it. For T12, three overlapping splits into groups of 379 cells gave 144 gene entries covering 140 symbols. The iPSC discovery and validation sets each comprised 1,536 cells from 32 donors, drawn from seven and eight experiments, respectively. T02 used 384 validation cells. T12 tested two panels of 96 genes.

\para{Preimplantation embryos} T02 ordered cells by stage in each study. In T12 the model ranked 96 genes from Goolam et al. by how closely their expression tracked stage. We evaluated that ranking in Deng et al.

\subhead{Cell identity, cycle phase, clonal fate and RNA processing}
\tabstart{llll}
\tablabel{Task} & \tablabel{Accession} & \tablabel{Measurement} & \tablabel{Samples}\\
\midrule
T06 & \href{https://www.ncbi.nlm.nih.gov/geo/query/acc.cgi?acc=GSE81608}{GSE81608} & Human islet RNA and cell labels & 96 cells per set from 17 donors\\
T07 & \href{https://www.ncbi.nlm.nih.gov/geo/query/acc.cgi?acc=GSE121265}{GSE121265} & Human iPSC RNA and FUCCI phase & Two sets of 96 cells, plus 144 (\hyperlink{Esheet41}{E41})\\
T09 & \href{https://www.ncbi.nlm.nih.gov/geo/query/acc.cgi?acc=GSM4185642}{GSM4185642} & Mouse blood progenitor RNA and clones & Two sets of 72 and 96 distinct clones\\
T10 & \href{https://www.ncbi.nlm.nih.gov/geo/query/acc.cgi?acc=GSE132188}{GSE132188} & Mouse pancreatic RNA at E15.5 & 48, 145, 144 and 159 cells (\hyperlink{Esheet14}{E14}, \hyperlink{Esheet60}{E60})\\
T10C & \href{https://db.cngb.org/stomics/datasets/STDS0000245/summary}{STDS0000245} & Mouse placental RNA at E8.5 & 96 bins in section S1\\
\tabend
\tnote{T06 (\doi{10.1016/j.cmet.2016.08.018}{Xin et al.}) and T07 (\doi{10.1101/gr.247759.118}{Hsiao et al.}) each used two distinct 96-cell samples from the same donors. In T07, each of six donors also supplied 24 other cells. FUCCI measures cell cycle phase by fluorescence. E, embryonic day.}

\para{Clonal fate} Barcodes from \doi{10.1126/science.aaw3381}{Weinreb et al.} linked day 2 progenitors to monocytes and neutrophils on days 4 and 6. T09 estimated the monocyte fraction. Ridge regression used 203 other clones.

\para{RNA processing} The \href{https://github.com/theislab/scvelo_notebooks/blob/master/data/Pancreas/endocrinogenesis_day15.h5ad}{scVelo release} of data from \doi{10.1242/dev.173849}{Bastidas-Ponce et al.} supplied spliced and unspliced counts for 3,696 cells. Shifts toward nearby $\alpha$ or $\beta$ cells served as proxies for RNA direction, with different neighborhood definitions for 145 and 159 cells (\sgoto{25} and E39). In the \doi{10.1038/s41421-024-00740-6}{placentation atlas}, we split counts within one section to test whether unspliced RNA enrichment recurred across eight genes.

\para{Blood mixtures, T06B and T23} Purified human \href{https://www.10xgenomics.com/datasets/cd-19-plus-b-cells-1-standard-1-1-0}{B cells}, \href{https://www.10xgenomics.com/datasets/cd-14-plus-monocytes-1-standard-1-1-0}{monocytes}, \href{https://www.10xgenomics.com/datasets/cd-4-plus-helper-t-cells-1-standard-1-1-0}{helper T cells} and \href{https://www.10xgenomics.com/datasets/cd-56-plus-natural-killer-cells-1-standard-1-1-0}{natural killer cells} came from \doi{10.1038/ncomms14049}{Zheng et al.} (10x Genomics, release 1.1.0). Each library supplied 512 reference and 64 test cells labeled by source. We pooled 1,680 other cells into 120 mixtures, 60 of eight cells and 60 of twenty.

\para{RNA localization, T13} \doi{10.1186/s13059-024-03217-7}{Mah et al.} provide \href{https://github.com/ckmah/bento-manuscript/tree/main/data/multilabel_annotations}{Bento consensus labels} for 15 cells per platform. Removing 23 duplicate records left 216 MERFISH and 164 seqFISH+ cell--gene pairs.

\para{Simulations} T10 sampled 12 states along each of four trajectories with known derivatives. T12 simulated 24 individuals and 128 genes, half with a time effect.

\mini{The Cuomo data and four 10x Genomics libraries carry a \href{https://creativecommons.org/licenses/by/4.0/}{CC BY 4.0} license. We selected cells and marker panels and pooled counts from these sources.}

% --- S61 ---
\spage{61}{Sources}{Tissue sections, regeneration and brain atlases}
\subhead{Layers of the human dorsolateral prefrontal cortex}
We linked Visium counts from \doi{10.1038/s41593-020-00787-0}{Maynard et al.} in \href{https://research.libd.org/spatialLIBD/}{spatialLIBD} to \href{https://github.com/LieberInstitute/HumanPilot/tree/master/10X}{HumanPilot spot positions} and \doi{10.5281/zenodo.7591162}{ADEPT layer labels} by section ID. Sections 151507--151510 (Br5292) and 151669--151672 (Br5595) contain 33,086 labeled spots. Sections 151673--151676 come from Br8100.

\tabstart{lll}
\tablabel{Task} & \tablabel{Question} & \tablabel{Sections, spots and genes}\\
\midrule
T03 & Section alignment & Six section pairs and six transformed copies of individual sections\\
T04 & Layer boundaries & Eight whole sections from Br5292 and Br5595\\
T11 & Spatial variation & 48 genes and 64 additional pairs matched by expression\\
T14 & Layer at each spot & 112 spots from Br8100, 112 from Br5292 and 80 from Br5595\\
T15 & Section order & Four sections each from Br5292 and Br5595, plus four from Br8100\\
T16 & Choice of layer map & Two pairs of altered maps for each of eight sections\\
\tabend
\tnote{T11 used sections 151673 and 151674 for discovery and all eight sections from the other donors for testing. The Br5595 annotations combine layers 2 and 3.}

\subhead{Histology and gene expression in six primary breast tumors}
We used spot counts, positions and H\&E crops from \href{https://www.ncbi.nlm.nih.gov/geo/query/acc.cgi?acc=GSE351843}{GSE351843}, the Visium subset of GSE351850. \doi{10.6019/S-BIAD3080}{S-BIAD3080} holds the high-resolution images. Using the \doi{10.5281/zenodo.18917100}{pathology annotations of van der Leij and Swarbrick}, we selected one section per patient with both tertiary lymphoid structures and other lymphoid aggregates.

\tabstart{lrrrrrrr}
\tablabel{Section} & \tablabel{\href{https://www.ncbi.nlm.nih.gov/geo/query/acc.cgi?acc=GSM10144988}{P02}} & \tablabel{\href{https://www.ncbi.nlm.nih.gov/geo/query/acc.cgi?acc=GSM10145008}{P22}} & \tablabel{\href{https://www.ncbi.nlm.nih.gov/geo/query/acc.cgi?acc=GSM10145012}{P26}} & \tablabel{\href{https://www.ncbi.nlm.nih.gov/geo/query/acc.cgi?acc=GSM10145017}{P30}} & \tablabel{\href{https://www.ncbi.nlm.nih.gov/geo/query/acc.cgi?acc=GSM10145018}{P31}} & \tablabel{\href{https://www.ncbi.nlm.nih.gov/geo/query/acc.cgi?acc=GSM10145019}{P32}} & \tablabel{Total}\\
\midrule
Spots in tissue & 4,992 & 4,939 & 9,732 & 11,361 & 4,693 & 12,951 & 48,668\\
Sites sampled per class & 10 & 10 & 10 & 10 & 10 & 7 & 57\\
Windows in T05 and T17 & 16 & 16 & 16 & 16 & 16 & 16 & 96\\
Adjacent spot pairs in T21B & 12 & 12 & 12 & 12 & 12 & 12 & 72\\
\tabend
\tnote{T05 matched each window to one of four RNA profiles. T17 predicted expression of eight genes in the same windows, covering 3,604 distinct spots. T21B divided pooled counts for four gene groups between neighboring spots.}

\tnote{The T08 site comparison used 37 spots per class from P22, P26, P30 and P32 (\sgoto{38}). The whole-section search on E24--E25 included all six patients.}
\subhead{Mapping cell density, transcripts and anatomical boundaries}
\para{Axolotl regeneration, T01, T19 and T21A} The \href{https://dbftp.genomics.cn/pub/SciRAID/stomics/STDS0000056/stomics/}{ARTISTA archive STDS0000056} of \doi{10.1126/science.abp9444}{Wei et al.} supplied 46,189 cells from five Stereo-seq sections of the telencephalon at 2, 5, 10, 15 and 20 days after injury. T01 ordered the sections. T19 used days 2 and 20 to predict cell density and three RNA maps per intervening day. T21A distributed counts for four genes from 60 coarse bins among 240 subregions.

\para{Mouse somatosensory cortex, T21C and T22} Removing 476 duplicate \href{https://linnarssonlab.org/osmFISH/availability/}{osmFISH records} from \doi{10.1038/s41592-018-0175-z}{Codeluppi et al.} left 4,363 distinct cell positions. Both tasks used 217 squares, each 40~$\mu$m on a side and containing four cells. The remaining 3,495 cells formed the reference pool.

\para{Mouse brain anatomy, T18A} The \href{https://download.alleninstitute.org/informatics-archive/current-release/mouse_ccf/annotation/ccf_2017/}{2017 Allen CCFv3 annotation} of \doi{10.1016/j.cell.2020.04.007}{Wang et al.} supplied 129 coronal planes spaced 100~$\mu$m apart. The model reconstructed regional boundaries in 112 planes from 17 visible planes.

\para{Mouse brain cell density, T18B and T20} Each MERFISH series from \doi{10.1038/s41586-023-06808-9}{Zhang et al.} covers mostly one hemisphere. The \href{https://allen-brain-cell-atlas.s3.us-west-2.amazonaws.com/releases/20230830/manifest.json}{August 30, 2023 release} of the Allen Brain Cell Atlas includes \href{https://alleninstitute.github.io/abc_atlas_access/descriptions/Zhuang-ABCA-1.html}{Zhuang-ABCA-1} (147 sections from one mouse) and \href{https://alleninstitute.github.io/abc_atlas_access/descriptions/Zhuang-ABCA-2.html}{Zhuang-ABCA-2} (66 from another). For each mouse, T18B used 16 sections to predict 15 density maps at known positions. T20 ordered the full series of shuffled maps.

\clearpage
\endgroup

%% file: further.tex
\clearpage
\begingroup
\normalfont\normalsize
\setcounter{page}{1}
\setlength{\multicolsep}{12pt plus 4pt minus 3pt}
\setlength{\columnsep}{10pt}
\newgeometry{left=30.5mm,right=30.5mm,top=44.5mm,bottom=43.5mm,headheight=22pt,headsep=5mm,footskip=10mm}
\definecolor{ink}{HTML}{000000}
\definecolor{acc}{HTML}{000000}
\definecolor{faint}{HTML}{BDCDD0}
\definecolor{note}{HTML}{000000}
\definecolor{wine}{HTML}{000000}
\hypersetup{linkcolor=acc,urlcolor=acc}
\setlength{\parindent}{0pt}
\setlength{\parskip}{1.65mm}
\setlength{\emergencystretch}{1.7em}
\widowpenalty=8000
\clubpenalty=8000
\hyphenpenalty=320
\raggedbottom
\newcommand{\parttag}{}
\newcommand{\thepartname}{}
\renewcommand{\thepage}{E\arabic{page}}
\setlength{\headwidth}{\textwidth}\pagestyle{fancy}
\fancyhf{}
\fancyhead[L]{\foliofont Further analyses}
\fancyhead[R]{\foliofont \thepartname}
\fancyfoot[L]{\foliofont \hyperlink{front}{Article}\quad \hyperlink{Ssheet2}{Task index}\quad \hyperlink{Esheet1}{Further analyses}\quad\hyperlink{datarecords}{Data sources}}
\fancyfoot[R]{\foliofont \thepage}
\renewcommand{\headrulewidth}{.48pt}
\renewcommand{\headrule}{\hbox to\headwidth{\color{black!28}\leaders\hrule height \headrulewidth\hfill}}
\newcommand{\spage}[3]{%
\clearpage\def\parttag{#2}%
\ifnum#1<2\def\thepartname{Contents}\else
\ifnum#1<10\def\thepartname{Additional comparisons}\else
\ifnum#1<17\def\thepartname{RNA direction and time}\else
\ifnum#1<19\def\thepartname{Data sources}\else
\ifnum#1<21\def\thepartname{Paired comparisons}\else
\ifnum#1<23\def\thepartname{Time courses in five studies}\else
\ifnum#1<24\def\thepartname{Registering brain sections}\else
\ifnum#1<26\def\thepartname{Lymphoid structures in tissue}\else
\ifnum#1<28\def\thepartname{Cell mixtures in cortex}\else
\ifnum#1<29\def\thepartname{Paths between sections}\else
\ifnum#1<30\def\thepartname{Data sources}\else
\ifnum#1<31\def\thepartname{Prediction across time}\else
\ifnum#1<33\def\thepartname{Spatial resolution in lung tissue}\else
\ifnum#1<37\def\thepartname{Method comparisons}\else
\ifnum#1<38\def\thepartname{Developmental time}\else
\ifnum#1<39\def\thepartname{Registration}\else
\ifnum#1<40\def\thepartname{RNA dynamics}\else
\ifnum#1<41\def\thepartname{Chromatin and expression}\else
\ifnum#1<42\def\thepartname{The cell cycle}\else
\ifnum#1<43\def\thepartname{Stages of repair}\else
\ifnum#1<44\def\thepartname{Prediction across time}\else
\ifnum#1<45\def\thepartname{Reading the same cells twice}\else
\ifnum#1<46\def\thepartname{Registration}\else
\ifnum#1<48\def\thepartname{RNA dynamics}\else
\ifnum#1<50\def\thepartname{Supplementary tables and comparisons}\else
\ifnum#1<56\def\thepartname{Tissues and cell behavior}\else
\ifnum#1<61\def\thepartname{RNA direction and model comparisons}\else
\ifnum#1<62\def\thepartname{Forecasting from live measurements}\else
\ifnum#1<63\def\thepartname{Single-cell RNA direction}\else
\ifnum#1<65\def\thepartname{How the input changed the answer}\else
\ifnum#1<66\def\thepartname{Methods for spatial prediction}\else
\ifnum#1<67\def\thepartname{RNA in mouse cortex}\else
\ifnum#1<68\def\thepartname{Single-cell RNA direction}\else
\ifnum#1<69\def\thepartname{Comparison across tasks}\else\def\thepartname{Five language models}%
\fi\fi\fi\fi\fi\fi\fi\fi\fi\fi\fi\fi\fi\fi\fi\fi\fi\fi\fi\fi\fi\fi\fi\fi\fi\fi\fi\fi\fi\fi\fi\fi\fi\fi
\typeout{SI-SOURCE-#1-PAGE-\arabic{page}}%
\pdfbookmark[1]{E#1. #3}{Eentry#1}\hypertarget{Esheet#1}{}%
\setlength{\parskip}{1.4mm}%
{\sffamily\bfseries\color{black}\fontsize{16}{19.4}\selectfont #3\hfill
{\color{black}\bfseries\itshape\fontsize{10.03}{11.0}\selectfont #2}\par}%
\vspace{.55mm}%
\color{ink}\fontsize{11.25}{15.43}\selectfont\ignorespaces}
% Keep each plate at its natural aspect ratio. Local optical adjustments move
% its empty border into the surrounding glue without masking any image or type.
\newcommand{\platewidth}{179mm}
\newcommand{\beforeplate}{0pt}
\newcommand{\afterplate}{0pt}
\newcommand{\fitplate}[3]{\ifdim#1>\linewidth\renewcommand{\platewidth}{\linewidth}\else\renewcommand{\platewidth}{#1}\fi\renewcommand{\beforeplate}{#2}\renewcommand{\afterplate}{#3}}
\newcommand{\artfig}[1]{\par\nobreak\vspace{\beforeplate}\noindent\makebox[\linewidth][c]{#1}\par\nobreak\vspace{\afterplate}}
\newcommand{\captext}[1]{\par\begingroup\fontsize{10.35}{13.35}\selectfont #1\par\endgroup\vspace{.6mm}{\color{faint}\hrule height .35pt}\relax\vspace{.65mm}}
\newcommand{\para}[1]{\par\noindent\textbf{\color{black}#1.}\enspace\ignorespaces}
\newcommand{\subhead}[1]{\par\addvspace{1.5mm}{\sffamily\bfseries\color{black}\fontsize{10.8}{13.1}\selectfont #1\par}\nopagebreak}
\newcommand{\callout}[1]{\par\addvspace{2.7mm}{\fontsize{11.8}{14.6}\selectfont\bfseries\color{black}#1\par}\addvspace{2.1mm}}
\newcommand{\doi}[2]{\href{https://doi.org/#1}{#2}}
\newcommand{\mini}[1]{\par\begingroup\fontsize{10.03}{12.4}\selectfont\color{note}#1\par\endgroup}
\renewcommand{\tnote}[1]{\mini{#1}}
\newcommand{\tablabel}[1]{{\bfseries\color{black}\fontsize{10.03}{11.82}\selectfont #1}}
\newcommand{\tabstart}[1]{\par\addvspace{.9mm}\begingroup\small\sffamily\fontsize{10.03}{11.82}\selectfont\renewcommand{\arraystretch}{1.135}\setlength{\tabcolsep}{1.75pt}\arrayrulecoloraux\noindent\begin{tabular*}{\linewidth}{@{\extracolsep{\fill}}#1@{}}\toprule}
\newcommand{\arrayrulecoloraux}{}
\newcommand{\tabend}{\bottomrule\end{tabular*}\par\endgroup}
\newcommand{\sgoto}[1]{\hyperlink{Esheet#1}{E#1}}
\newcommand{\contentslineitem}[3]{\noindent\hyperlink{Esheet#1}{{\sffamily\bfseries\color{black}#2}}\hfill #3\par}

\pdfbookmark[0]{Further analyses}{volumeE}

% --- E1 ---
\spage{1}{LLM2Bio}{Ablations and extended analyses}
{\raggedright\fontsize{20.7}{23.2}\selectfont\bfseries General-purpose multimodal LLMs directly tackle\\diverse spatiotemporal transcriptomics tasks\par}
{\setlength{\parskip}{.05mm}\fontsize{10.35}{11.1}\selectfont
\newcommand{\enotetopic}[2]{\subhead{\makebox[1.9em][l]{#1}#2}}
\renewcommand{\contentslineitem}[3]{\noindent\hspace*{1.9em}\hyperlink{Esheet#1}{\color{ink}#2}\hfill #3\par}
\enotetopic{1}{Study design and task index}
\noindent\hspace*{1.9em}\hyperlink{Ssheet1}{Supplementary Notes}\quad \hyperlink{Ssheet2}{Task index (S2--S4)}\quad \hyperlink{Ssheet5}{Study design (S5--S7)}\hfill\hyperlink{Esheet68}{All 38 tasks (E68)}\par
\enotetopic{2}{How data representation shapes the answer}
\contentslineitem{44}{Eight paired input ablations across seven tasks}{\sgoto{44}}
\contentslineitem{48}{Supplementary Tables 1 and 2}{\sgoto{48}}
\contentslineitem{63}{Paired inputs for 16 tasks in cell biology and tissue analysis}{\sgoto{63}--\sgoto{64}}
\enotetopic{3}{Cell identity, composition and the cell cycle}
\contentslineitem{3}{T07 \quad Phase estimates from RNA and reference profiles from other donors}{\sgoto{3}, \sgoto{41}}
\contentslineitem{9}{T23 \quad Cell fractions in blood mixtures and patches of mouse cortex}{\sgoto{9}, \sgoto{26}--\sgoto{27}}
\contentslineitem{51}{T35 \quad Double-positive events in immune cell sorting}{\sgoto{51}}
\enotetopic{4}{Differentiation, clonal fate and RNA dynamics}
\contentslineitem{4}{T02 \quad Progress toward endoderm in human embryonic and induced pluripotent stem cells}{\sgoto{4}, \sgoto{37}}
\contentslineitem{10}{T10 \quad Embryonic blood cells, the cell cycle and newly synthesized RNA}{\sgoto{10}--\sgoto{13}}
\contentslineitem{14}{T10 \quad Pancreatic differentiation, embryonic age and gene identity}{\sgoto{14}--\sgoto{16}, \sgoto{39}}
\contentslineitem{46}{T10 \quad Phase landmarks, RNA changes and comparisons with scVelo}{\sgoto{46}--\sgoto{47}, \sgoto{56}--\sgoto{60}}
\contentslineitem{62}{T10 \quad Single-cell RNA changes in projections and in the pancreatic atlas}{\sgoto{62}, \sgoto{67}}
\enotetopic{5}{Spatial organization within cells and tissues}
\contentslineitem{6}{T04 \quad Cortical layers traced from expression maps}{\sgoto{6}}
\contentslineitem{31}{T21 and T22 \quad RNA allocation and detection in lung and cortex}{\sgoto{31}--\sgoto{32}, \sgoto{66}}
\enotetopic{6}{Tumor pathology and lymphoid tissue}
\contentslineitem{7}{T17 \quad RNA predictions at two resolutions of breast tumor histology}{\sgoto{7}}
\contentslineitem{24}{T08 \quad Tertiary lymphoid structures in whole tumor sections}{\sgoto{24}--\sgoto{25}}
\contentslineitem{52}{T36 \quad PD-L1 and PD-1 across tonsil boundaries}{\sgoto{52}}
\enotetopic{7}{Linking RNA to proteins, chromatin and ions}
\contentslineitem{40}{T26 \quad RNA levels from open chromatin}{\sgoto{40}}
\contentslineitem{49}{T25 \quad Matching RNA to antibody profiles in blood cells}{\sgoto{49}}
\contentslineitem{55}{T39 \quad Ion gradients in mouse brain and human kidney tumors}{\sgoto{55}}
\enotetopic{8}{Section order and 3D brain reconstruction}
\contentslineitem{23}{T03 \quad Registration of displaced mouse brain sections}{\sgoto{23}}
\contentslineitem{38}{T03 \quad Cortical alignment across gaps and white matter landmarks}{\sgoto{38}, \sgoto{45}}
\enotetopic{9}{Cell and tissue dynamics in space and time}
\contentslineitem{2}{T01 \quad Stages of axolotl brain repair from cell positions and RNA maps}{\sgoto{2}, \sgoto{42}}
\contentslineitem{8}{T19 \quad Missing days of repair and paths between sections}{\sgoto{8}, \sgoto{28}, \sgoto{30}, \sgoto{43}}
\contentslineitem{21}{T19 \quad Missing time points in five Visium studies}{\sgoto{21}--\sgoto{22}}
\contentslineitem{50}{T34 \quad Nuclear motion and changes in the spatial distribution of RNA}{\sgoto{50}, \sgoto{61}}
\contentslineitem{53}{T37 \quad Forecasts for two fluorescent cell-cycle reporters}{\sgoto{53}}
\enotetopic{10}{Generalization across donors and studies}
\contentslineitem{5}{T12 \quad Genes that track differentiation in other donors}{\sgoto{5}}
\enotetopic{11}{Comparisons with other methods and models}
\contentslineitem{33}{Brain sections in time and space, including ion gradients (T39)}{9 tasks\qquad \sgoto{33}}
\contentslineitem{34}{Cell identity, timing and fate}{10 tasks\qquad \sgoto{34}}
\contentslineitem{35}{Molecular patterns in cells and tissues, including brain repair (T19)}{10 tasks\qquad \sgoto{35}}
\contentslineitem{36}{Cell mixtures and linked molecular measurements}{9 tasks\qquad \sgoto{36}}
\contentslineitem{54}{Methods for nuclear motion, cell sorting, reporter signals and molecular gradients}{\sgoto{54}, \sgoto{65}}
\contentslineitem{68}{Biological predictions and comparison methods across all 38 tasks}{\sgoto{68}}
\contentslineitem{69}{Five models read the same islet, cortical and endoderm profiles}{\sgoto{69}--\sgoto{70}}
\enotetopic{12}{Data sources and evaluation}
\contentslineitem{17}{Samples, assay pairings and spatial measurements}{\sgoto{17}--\sgoto{18}, \sgoto{29}}
\contentslineitem{19}{Paired predictions, figure data and paths between sections}{\sgoto{19}--\sgoto{20}}
\noindent\hspace*{1.9em}\hyperlink{datarecords}{Data source index}\hfill\hyperlink{Dsheet1}{D1}--\hyperlink{Dsheet4}{D4}\par
}

% --- E2 ---
\spage{2}{T01}{Which stages of brain repair are visible in cell positions?}

\para{The last section} In the five axolotl forebrain sections of \doi{10.1126/science.abp9444}{Wei et al.}, cell number rose at every sampling time after injury (\hyperlink{Ssheet8}{S8}). Even with exactly 6,500 cells per section, the model placed day 20 last in all 15 trials. It also placed both early sections (days 2 and 5) before both middle sections (days 10 and 15). All errors involved the order within these two pairs.

\subhead{Removing cell number as a cue}
\tabstart{rrrrrr}
\tablabel{Day} & \tablabel{Cells available} & \tablabel{Cells drawn} & \tablabel{Sampled (\%)} & \tablabel{Dot map (pixels)} & \tablabel{Silhouette (pixels)}\\
\midrule
2  & 7,668  & 6,500 & 84.8 & $342\times248$ & $254\times208$\\
5  & 8,106  & 6,500 & 80.2 & $356\times272$ & $262\times216$\\
10 & 9,436  & 6,500 & 68.9 & $352\times308$ & $250\times204$\\
15 & 9,663  & 6,500 & 67.3 & $364\times272$ & $258\times212$\\
20 & 11,316 & 6,500 & 57.4 & $392\times324$ & $262\times216$\\
\tabend
\tnote{We sampled cells uniformly without replacement, once per section. The last two columns give the width and height occupied by black pixels in the common-scale dot map and the equal-area silhouette. Each canvas measured $420\times348$ pixels.}

\para{Section dimensions} We drew the same sampled positions in three ways. At a common scale, the day 20 section still spanned the greatest width and height. To remove these differences, we also rescaled each axis independently to fit a $396\times324$ pixel rectangle. This preserved relative positions along each axis and changed the aspect ratio. We centered the maps and gave each cell one black pixel. When two cells coincided, we moved one to the nearest free pixel.

\para{Tissue outlines} The third view retained the outline and larger cavities. We filled the area within four pixels of each rescaled point, closed gaps with a disk of radius six pixels, removed patches smaller than 400 pixels and filled holes smaller than 240 pixels. We smoothed the edges with a Gaussian kernel (s.d. 2.5 pixels) and scaled each silhouette uniformly to a filled area of 38,000 pixels.

\subhead{Correctly ordered day pairs in five shuffles of each display}
\tabstart{lrrrrrrrr}
\tablabel{Display} & \tablabel{1} & \tablabel{2} & \tablabel{3} & \tablabel{4} & \tablabel{5} & \tablabel{Total} & \tablabel{Exact orders} & \tablabel{Agreement}\\
\midrule
Common scale  & 9 & 8 & 9 & 10 & 9  & 45/50 & 1/5 & 88\%\\
Matched extents & 9 & 9 & 10 & 9 & 10 & 47/50 & 2/5 & 90\%\\
Equal-area silhouette & 9 & 9 & 9 & 9 & 9 & 45/50 & 0/5 & 100\%\\
\tabend
\tnote{Columns 1--5 count correctly ordered pairs among the five lettered images in each shuffle. An exact order places all ten pairs correctly. For each of the ten pairs of shuffles, we asked how many day pairs kept their order. Agreement is the percentage over these 100 comparisons.}

\para{A reproducible reversal} The silhouettes for days 5 and 20 had the same width, height and area. The model distinguished them in every shuffle. Yet it placed day 5 before day 2 in all five, giving perfect agreement across shuffles and no fully correct sequence.

\para{Distinguishing nearby stages} With dots at a common scale, the model reversed days 2 and 5 three times and days 10 and 15 twice. With matched widths and heights, it reversed days 2 and 5 once and days 10 and 15 twice. The model also confused early stages when it saw maps of gene expression (\sgoto{42}).

% --- E3 ---
\spage{3}{T07}{Cell-cycle phase in human stem cells across donors}
\para{A cell in S phase} In cell 20170908-E02, the histone genes \textit{H4C5} and \textit{H4C3} and the S-phase marker group had positive scores. The G2 and mitotic marker groups had negative mean scores. Five genes placed the cell at 0.396 of a cycle. The expanded RNA panel gave 0.423. With eight phase-labeled profiles from five other donors, the model estimated 0.434. The hidden FUCCI fluorescence measurement gave 0.458.

\subhead{Histone expression and four marker groups near the G1/S transition}
\tabstart{lrrrrrr}
\tablabel{Profile} & \tablabel{\textit{H4C5}} & \tablabel{\textit{H4C3}} & \tablabel{G1/S} & \tablabel{S} & \tablabel{G2} & \tablabel{M}\\
\midrule
Prototype at 0.3125 & $-0.38$ & $-0.45$ & 0.63 & $-0.14$ & $-0.38$ & $-0.38$\\
Prototype at 0.4375 & 0.50 & 0.40 & 0.69 & 0.56 & $-0.58$ & $-0.65$\\
Prototype at 0.5625 & 0.42 & 0.44 & $-0.14$ & 0.43 & $-0.06$ & $-0.13$\\
Cell 20170908-E02 & 1.13 & 0.99 & 1.69 & 2.04 & $-0.82$ & $-0.85$\\
\tabend
\tnote{The cell came from donor NA19101. Entries are standardized RNA features. We show six of the 13 features and three of the eight reference profiles (prototypes). The closest prototype by Euclidean distance had phase 0.4375.}

\para{Phase references} For each test donor, we used all induced pluripotent stem cells from the other five donors to standardize the 13 RNA features on \hyperlink{Ssheet14}{S14}. We rounded each value to two decimals and averaged each feature within eight equal phase intervals. Each reference carried its interval midpoint. The model saw these profiles alongside 16 cells from the test donor and could assign any phase to each cell.

\subhead{Mean absolute error in fractions of a cycle}
\tabstart{lrrrrrrr}
 & \multicolumn{3}{c}{\tablabel{Language model}} & \multicolumn{2}{c}{\tablabel{Prototype rules}} & \multicolumn{2}{c}{\tablabel{Circular ridge}}\\
\cmidrule(lr){2-4}\cmidrule(lr){5-6}\cmidrule(lr){7-8}
\tablabel{Donor} & \tablabel{Five genes} & \tablabel{Panel} & \tablabel{Panel + examples} & \tablabel{Nearest} & \tablabel{Weighted} & \tablabel{Five genes} & \tablabel{Panel}\\
\midrule
NA18511 & 0.129 & 0.153 & 0.132 & 0.127 & 0.127 & 0.148 & 0.130\\
NA18855 & 0.184 & 0.180 & 0.169 & 0.194 & 0.164 & 0.133 & 0.150\\
NA18870 & 0.137 & 0.136 & 0.123 & 0.126 & 0.115 & 0.081 & 0.102\\
NA19098 & 0.155 & 0.138 & 0.117 & 0.164 & 0.132 & 0.129 & 0.112\\
NA19101 & 0.235 & 0.246 & 0.195 & 0.188 & 0.175 & 0.151 & 0.121\\
NA19160 & 0.188 & 0.195 & 0.186 & 0.183 & 0.203 & 0.210 & 0.213\\
\midrule
Mean error & 0.171 & 0.175 & 0.154 & 0.164 & 0.153 & 0.142 & 0.138\\
Within 0.1 & 40 & 43 & 45 & 48 & 49 & 54 & 50\\
\tabend
\tnote{We averaged over 16 cells per donor and weighted donors equally. The last row counts cells out of 96 within 0.1 cycles of their measured phase. The panel combines five genes with two summaries for each of four marker groups.}

\para{Across donors} Expanding the panel alone increased mean error from 0.171 to 0.175 cycles. Adding the eight references to the panel reduced error in each donor, with the largest reduction in NA19101 (0.246 to 0.195). Mean error was 0.154 cycles with the table of references and 0.153 with the same values also drawn on a clock (\sgoto{63}).

\para{Measuring phase} We converted the FUCCI angle $\theta$ to phase $t=(\theta/(2\pi)-0.25)\bmod 1$, with the G1/S and S/G2 boundaries near 0.375 and 0.55. For prediction $p$, error was the shorter of $|p-t|$ and $1-|p-t|$.

\para{Reference-based estimates} One rule took the nearest prototype. Another used the circular mean of the eight midpoints, weighting a prototype at Euclidean distance $d$ by $\exp(-d^2/2)$. Circular ridge regression fitted the sine and cosine of $2\pi t$ separately in the other five donors, with penalty 10 and an unpenalized intercept. The angle of the predicted pair gave the estimated phase.

% --- E4 ---
\spage{4}{T02}{Distinguishing 72 from 96 hours of H9 differentiation}

\para{The transition to endoderm} In the H9 embryonic stem cell series of \doi{10.1186/s13059-016-1033-x}{Chu et al.} (GSE75748, \hyperlink{Ssheet16}{S16}), the last two samples came from 72 and 96~h. For pairs of held-out cells drawn from these times, the model earned 62.15\% of the possible points with bars for individual genes and 81.13\% with smoothed summaries of four gene groups.

\para{Comparing RNA inputs} We sampled 30 cells at each of 0, 12, 24, 36, 72 and 96~h. The three groups of markers represented pluripotency, transition and endoderm. Splitting transition into primitive streak and mesendoderm gave four groups, each with two, four or eight markers. For percentile inputs, we ranked positive values within genes and assigned zero to undetected markers. Module summaries paired mean intensity with the fraction of markers detected in the cell.

\tabstart{lrrrrr}
\tablabel{Input for 180 cells} & \tablabel{Genes} & \tablabel{$\tau_b$} & \tablabel{All pairs (\%)} & \tablabel{Adjacent (\%)} & \tablabel{72 vs 96~h (\%)}\\
\midrule
Three-group percentile bars & 16 & 0.827 & 94.87 & 87.44 & 62.17\\
Four-group percentile bars & 16 & 0.829 & 95.00 & 87.71 & 62.06\\
Bars capped at the 99th percentile & 16 & 0.813 & 94.09 & 86.46 & 61.00\\
Percentile table & 16 & 0.834 & 95.22 & 88.27 & 59.50\\
Short percentile table & 8 & 0.797 & 93.26 & 84.14 & 52.72\\
Percentile modules & 32 & 0.840 & 95.56 & 88.07 & 61.44\\
Standardized modules & 32 & 0.820 & 94.41 & 86.77 & 59.11\\
Smoothed percentile modules & 32 & 0.889 & 97.94 & 93.81 & 71.11\\
Smoothed module heatmap & 32 & 0.880 & 97.61 & 93.02 & 69.28\\
Ranks within each cell, by module & 16 & 0.837 & 95.36 & 88.43 & 60.06\\
Smoothed three-group bars & 16 & 0.872 & 97.14 & 91.43 & 57.17\\
\midrule
Unlabeled, shuffled gene columns & 16 & 0.827 & 94.97 & 87.52 & 63.61\\
\tabend
\tnote{The 180 cells yielded 13,500 pairs from different times. Correct order earned one point and a tie earned half. Adjacent is the mean over the five successive intervals. The control heatmap in the last row omitted gene and stage names.}

\para{Choosing a representation} Smoothed percentile modules gave the highest Kendall $\tau_b$ among the 11 candidate inputs. We averaged each cell with its 14 nearest neighbors in 20 principal components of 1,500 variable genes across the series. We hid collection times during neighbor selection. Each cell retained its own detection fractions.

\tabstart{lrrrr}
\tablabel{Method for 578 held-out cells} & \tablabel{$\tau_b$} & \tablabel{All pairs (\%)} & \tablabel{Adjacent (\%)} & \tablabel{72 vs 96~h (\%)}\\
\midrule
Model, three-group bars & 0.727 & 90.35 & 86.72 & 62.15\\
Model, smoothed percentile modules & 0.850 & 97.09 & 95.42 & 81.13\\
Stage-weighted rule, smoothed modules & 0.841 & 96.98 & 93.30 & 83.66\\
First principal component & 0.700 & 89.14 & 70.00 & 41.64\\
Diffusion pseudotime, 15 neighbors & $-0.394$ & 27.99 & 38.72 & 19.54\\
Diffusion pseudotime, 30 neighbors & 0.868 & 98.53 & 97.66 & 91.22\\
Ridge regression fitted to 180 labeled cells & 0.870 & 98.60 & 96.79 & 90.62\\
\tabend
\tnote{The six collections contributed 62, 72, 36, 142, 108 and 158 held-out cells, giving 133,484 cross-time pairs. The stage rule averages 0, 30, 55 and 100 with weights equal to module intensities on a unit scale plus 0.02. The last four rows use the variable-gene projection. Diffusion pseudotime starts nearest the center of the lowest 5\% by endoderm minus pluripotency score.}

\para{Agreement across all six times} In the 578 held-out cells, the smoothed summaries increased $\tau_b$ over the three-group bars by 0.124 before rounding (95\% interval 0.101--0.148, 5,000 resamples within collection times). Diffusion pseudotime depended strongly on neighborhood size, with $\tau_b=-0.394$ at 15 neighbors and 0.868 at 30. Ridge regression used the known times of the 180 cells and reached 0.870.

% --- E5 ---
\spage{5}{T12}{Which day effects persist across donor groups?}
\para{Peaks on days 0 and 3} With gene names hidden, the model ranked \textit{THYN1} and \textit{SERINC5} first and second for variation by day during endoderm differentiation. In validation, \textit{THYN1} peaked on day 0 in all 32 donors and \textit{SERINC5} on day 3 in 28 (\hyperlink{Ssheet20}{S20}).

\para{Day effects} The 32 discovery donors came from seven experiments and the 32 validation donors from eight others. We sampled 24 genes per expression quartile in discovery, requiring unique symbols and detection in at least 10\% of pooled samples. For donor-centered expression $x_{id}$ in donor $i$ on day $d$, the fraction of variation explained by day was $32\sum_d\bar{x}_d^2/\sum_{i,d}x_{id}^2$, where $\bar{x}_d$ averages donors. We calculated this fraction separately in each group.

\tabstart{rlrrrr}
\tablabel{Model rank} & \tablabel{Gene} & \tablabel{Score (0--100)} & \tablabel{Discovery effect} & \tablabel{Validation effect} & \tablabel{Validation rank}\\
\midrule
1 & \textit{THYN1} & 85.0 & 0.854 & 0.824 & 1\\
2 & \textit{SERINC5} & 76.4 & 0.764 & 0.639 & 7\\
3 & \textit{PGAP2} & 74.3 & 0.748 & 0.757 & 2\\
4 & \textit{PHC1P1} & 73.9 & 0.745 & 0.709 & 3\\
5 & \textit{TAGLN2} & 73.4 & 0.734 & 0.626 & 8\\
6 & \textit{WDR12} & 72.6 & 0.726 & 0.705 & 4\\
7 & \textit{PRKAR1A} & 71.4 & 0.714 & 0.703 & 5\\
8 & \textit{USP11} & 64.6 & 0.653 & 0.614 & 10\\
9 & \textit{MARC1} & 64.5 & 0.645 & 0.554 & 14\\
10 & \textit{TRIM71} & 62.9 & 0.637 & 0.666 & 6\\
\midrule
15 & \textit{SRSF2} & 53.8 & 0.547 & 0.619 & 9\\
\tabend
\tnote{Panel 1 with pooled donor summaries. For \textit{THYN1}, centered validation means on days 0--3 were 0.340, 0.078, $-0.286$ and $-0.132$. Day and total sums of squares gave $7.05923/8.56699 \simeq 0.824$.}

\para{Nine shared genes} The model's top ten included \textit{MARC1} in place of \textit{SRSF2}. Across these 96 genes, Spearman's $\rho$ with the validation effect was 0.832 for donor summaries, 0.828 for centered plots and 0.823 for uncentered plots. They recovered nine, nine and seven of the top ten genes, respectively.

\para{Pooling cells by donor} We interleaved two panels of 96 genes in random order. The model saw pooled summaries, single-cell summaries or both. Single-cell tables gave daily means, standard deviations and detection rates. All rankings used the day effect on pooled validation counts as the target.

\tabstart{lrrrrrr}
 & \multicolumn{3}{c}{\tablabel{Panel 1, 96 genes}} & \multicolumn{3}{c}{\tablabel{Panel 2, 96 genes}}\\
\cmidrule(lr){2-4}\cmidrule(lr){5-7}
\tablabel{Discovery information} & \tablabel{$\rho$} & \tablabel{Top 10} & \tablabel{Top 20} & \tablabel{$\rho$} & \tablabel{Top 10} & \tablabel{Top 20}\\
\midrule
Model, pooled summaries & 0.837 & 9 & 18 & 0.809 & 8 & 15\\
Model, single-cell summaries & 0.868 & 8 & 18 & 0.844 & 8 & 15\\
Model, both summaries & 0.857 & 9 & 18 & 0.816 & 8 & 15\\
Day effect, pooled by donor & 0.828 & 9 & 18 & 0.808 & 8 & 15\\
Day effect, individual cells & 0.874 & 8 & 19 & 0.852 & 8 & 16\\
\tabend
\tnote{Top 10 and Top 20 count shared genes, splitting credit for ties. Both panels used the same 3,072 cells. From the model's four-decimal inputs, cell-level $\eta^2$ gave $\rho=0.8742$ and 0.8521, donor-blocked $F$ 0.8281 and 0.8076.}

\para{The second panel alone} For panel 2, the interleaved single-cell table gave $\rho=0.8437$ and eight of the top ten genes. Showing panel 2 separately with curves of the same daily means and detection rates alongside the table gave $\rho=0.8539$ and seven of the top ten (\sgoto{35}, \sgoto{64}).

\para{Other studies} In three overlapping H9 splits (379 cells per group), the model recovered ten, seven and nine of the top ten genes among 48. In mice, the model ranked 96 anonymous genes from Goolam et al. We scored against the fraction of cell-level variance explained by stage in Deng et al. (three of the top ten, $\rho=0.429$) (\hyperlink{Ssheet60}{S60}).

% --- E6 ---
\spage{6}{T04}{Tracing cortical layers from gene expression maps}
\para{A displaced layer} In section 151671 of human prefrontal cortex, the model assigned 656 spots to layer 4. All belonged to layer 2/3. It placed all 245 layer 4 spots in layer 5 (\hyperlink{Ssheet27}{S27}). The adjusted Rand index (ARI) for the model's outlines was 0.424 here and 0.700 in neighboring section 151672.

\subhead{Layer assignments across eight sections of dorsolateral prefrontal cortex}
\tabstart{lrrrrrrrrr}
\tablabel{Section} & \tablabel{Spots} & \tablabel{Named} & \tablabel{LLM} & \tablabel{$xy$} & \tablabel{PC30} & \tablabel{Panel} & \tablabel{Ward} & \tablabel{Panel+} & \tablabel{Ward+}\\
\midrule
151507 & 4,221 & 0.802 & 0.665 & 0.234 & 0.240 & 0.483 & 0.504 & 0.570 & 0.548\\
151508 & 4,381 & 0.724 & 0.571 & 0.213 & 0.229 & 0.379 & 0.483 & 0.518 & 0.518\\
151509 & 4,788 & 0.766 & 0.647 & 0.179 & 0.318 & 0.427 & 0.434 & 0.458 & 0.449\\
151510 & 4,595 & 0.836 & 0.707 & 0.100 & 0.215 & 0.417 & 0.353 & 0.467 & 0.409\\
\midrule
151669 & 3,636 & 0.795 & 0.628 & 0.202 & 0.099 & 0.362 & 0.536 & 0.374 & 0.565\\
151670 & 3,484 & 0.756 & 0.612 & 0.213 & 0.111 & 0.418 & 0.415 & 0.407 & 0.538\\
151671 & 4,093 & 0.637 & 0.424 & 0.215 & 0.180 & 0.700 & 0.546 & 0.676 & 0.649\\
151672 & 3,888 & 0.824 & 0.700 & 0.259 & 0.144 & 0.612 & 0.530 & 0.663 & 0.682\\
\midrule
Br5292 & 17,985 & 0.782 & 0.648 & 0.181 & 0.251 & 0.427 & 0.444 & 0.503 & 0.481\\
Br5595 & 15,101 & 0.753 & 0.591 & 0.222 & 0.133 & 0.523 & 0.507 & 0.530 & 0.609\\
Both & 33,086 & 0.768 & 0.619 & 0.202 & 0.192 & 0.475 & 0.475 & 0.516 & 0.545\\
\tabend
\tnote{Named gives the fraction of labeled spots assigned the correct name by the language model (LLM). The remaining columns give ARI, which measures agreement in grouping after correcting for chance, irrespective of layer names. We averaged four sections per donor and weighted donors equally.}

\para{Nine expression maps} Of 33,317 spots mapped and clustered, 33,086 had labels. We used the natural log of one plus counts per 10,000 at each spot. Maps showed the first three principal components of the 1,000 most variable genes and expression of \textit{MBP}, \textit{CUX2}, \textit{PCP4}, \textit{RELN}, \textit{RORB} and \textit{TLE4}. We used Gaussian smoothing (bandwidth 1.15 spot spacings) and scaled each channel from its first to 99th percentile per section.

\para{Grouping spots} We used seven classes for Br5292 and five for Br5595. We ran $k$-means with 20 starts on coordinates ($xy$), 30 unsmoothed components (PC30) or nine standardized channels (Panel, the planned comparison). Ward clustering merged groups connected in a symmetric six-neighbor graph. A plus sign marks a second Gaussian average over the 37 closest spots, including the center, with bandwidth two spot spacings. Adding standardized coordinates to the panel with weights 0.25, 0.5 or 1 gave mean ARIs of 0.480, 0.481 and 0.451 for $k$-means.

\para{Variation within a donor} In Br5595, the mean ARI was 0.609 for Ward+ and 0.591 for the model. The gap on section 151671 outweighed the smaller differences in the opposite direction on the other three sections.

\subhead{Spatial information for tracing layers, assigning spots and selecting genes}
\tabstart{llll}
\tablabel{Question} & \tablabel{Measure} & \tablabel{Language model} & \tablabel{Additional comparison}\\
\midrule
T04, layers & Mean ARI & 0.6192 & Curves, 0.5247. Spectral, 0.1693\\
T14, table & Mean macro F1 & 0.6739 & Linear discriminant analysis, 0.7300\\
T14, table with maps & Mean macro F1 & 0.8043 & With spatial features, 0.7621\\
T11, maps and curves & Correct pairs & 47/64 & $1-$Geary's $C$, 49/64\\
\tabend
\tnote{T04 used nine channels and spot coordinates. In T14 we fitted classifiers to 112 labeled Br8100 spots. The model saw no such labels. In T11 we selected the gene with lower Geary's $C$ on unsmoothed expression (\hyperlink{Ssheet35}{S35}).}

\para{Layer boundaries} In T14, spatial discriminant analysis and the model with maps each assigned 29 of 46 boundary spots correctly. Inside layers the counts were 120 and 127 of 146, respectively (\hyperlink{Ssheet30}{S30}).

% --- E7 ---
\spage{7}{T17}{Predicting RNA from breast tumors at two resolutions}
\para{Immune markers at two resolutions} Across six breast tumors, predictions for the mean expression of \textit{PTPRC} and \textit{CD3D} tracked local RNA levels more closely than predictions for any other marker pair. Mean Pearson correlation was 0.695 at the supplied resolution and 0.586 after reducing each field to $25\times25$ pixels.

\subhead{Expression of eight genes across 16 windows per patient}
\tabstart{lrrrrrr}
\tablabel{Patient} & \tablabel{Side (px)} & \tablabel{Full} & \tablabel{25 px} & \tablabel{Difference} & \tablabel{Positive} & \tablabel{Ridge}\\
\midrule
P02 & 141 & 0.521 & 0.281 & 0.241 & 8/8 & 0.331\\
P22 & 141 & 0.542 & 0.667 & $-0.126$ & 7/8 & 0.500\\
P26 & 65 & 0.569 & 0.361 & 0.208 & 7/8 & 0.597\\
P30 & 49 & 0.587 & 0.594 & $-0.007$ & 8/8 & 0.286\\
P31 & 141 & 0.775 & 0.520 & 0.256 & 8/8 & 0.627\\
P32 & 57 & 0.457 & 0.435 & 0.022 & 8/8 & 0.407\\
\midrule
All & -- & 0.575 & 0.476 & 0.099 & 46/48 & 0.458\\
\tabend
\tnote{Full uses the released hematoxylin and eosin (H\&E) windows, with side length in pixels (px). We computed Pearson's $r$ across windows per gene and averaged equally over genes and patients. Difference subtracts the 25-pixel score before rounding. Positive counts genes with $r>0$ at full resolution.}

\para{Resolution ablation} For the same genes, the model read each H\&E window at full resolution in one session and after downsampling and enlarging it for display in another (\hyperlink{Ssheet36}{S36}).

\para{Variation among patients} Full resolution gave higher mean correlations in four patients. P31 and P22 shared a window size of $141\times141$ pixels, with differences of $+0.256$ and $-0.126$. The central 95\% of mean differences across all $6^6=46{,}656$ ordered patient resamples with replacement spanned $-0.020$ to $0.204$. The exact two-sided sign-flip test gave $P=0.1875$.

\subhead{Correlations for pairs of markers from four tissue compartments}
\tabstart{lrrrrrrrr}
 & \multicolumn{2}{c}{\tablabel{Epithelial}} & \multicolumn{2}{c}{\tablabel{Stromal}} & \multicolumn{2}{c}{\tablabel{Immune}} & \multicolumn{2}{c}{\tablabel{Adipose}}\\
\cmidrule(lr){2-3}\cmidrule(lr){4-5}\cmidrule(lr){6-7}\cmidrule(lr){8-9}
\tablabel{Patient} & \tablabel{Full} & \tablabel{25 px} & \tablabel{Full} & \tablabel{25 px} & \tablabel{Full} & \tablabel{25 px} & \tablabel{Full} & \tablabel{25 px}\\
\midrule
P02 & 0.374 & $-0.074$ & 0.523 & 0.395 & 0.817 & 0.567 & 0.471 & 0.297\\
P22 & 0.858 & 0.787 & 0.708 & 0.605 & 0.611 & 0.825 & $-0.004$ & 0.545\\
P26 & 0.651 & 0.592 & $-0.116$ & $-0.574$ & 0.962 & 0.671 & 0.901 & 0.872\\
P30 & 0.457 & 0.515 & 0.293 & 0.359 & 0.928 & 0.865 & 0.699 & 0.677\\
P31 & 0.845 & 0.796 & 0.868 & 0.498 & 0.579 & 0.261 & 0.850 & 0.563\\
P32 & 0.466 & 0.591 & 0.532 & 0.449 & 0.271 & 0.327 & 0.902 & 0.354\\
\midrule
Mean & 0.609 & 0.534 & 0.468 & 0.289 & 0.695 & 0.586 & 0.637 & 0.551\\
\tabend
\tnote{Each entry correlates the predicted and measured two-gene means across windows. Marker pairs in column order are \textit{EPCAM} and \textit{KRT19}, \textit{COL1A1} and \textit{DCN}, \textit{PTPRC} and \textit{CD3D}, and \textit{ADIPOQ} and \textit{PLIN1}.}

\para{Marker specificity} At full resolution the four matched pairs gave a mean $r$ of 0.602. Pairing predictions for one compartment with measurements for another gave $-0.125$ across the twelve other combinations. The mean for matched pairs was higher in every patient.

\para{Spatial specificity} We permuted intact eight-gene predictions across the 16 windows per patient. None of 4,999 permutations reached the observed mean gene correlation at full resolution (one-sided $P=0.0002$).

\para{Image features} We fitted ridge regression to color and texture in five sections and predicted the sixth, standardizing features and targets within sections and setting $\alpha=100$. A model of 300 extremely randomized trees on the same features gave mean $r=0.485$. The language model read the images directly.

% --- E8 ---
\spage{8}{T19}{Which day best matches a predicted map of brain repair?}

\para{The injury response} On day 5 after axolotl forebrain injury, the injured half contained 46.7\% of cells and 64.3\% of the stress signal from the \textit{ATF3} group. From days 2 and 20, the model estimated 48.8\% and 66.2\%, respectively. It placed the peak share of the stress signal on day 5, five days before the measured peak (\hyperlink{Ssheet46}{S46}).

\para{Mapping the same relative positions} In the five ARTISTA sections used by \doi{10.1038/s41592-026-03010-3}{Peng et al.}, the dorsal side faces up and the injury faces right. We divided the span from the 0.5th to the 99.5th percentile along each axis into 16 columns and eight rows. Points beyond these limits entered edge bins.

\para{Four maps per section} For cell counts and for each of the \textit{ATF3}, \textit{SOX2} and \textit{DCX} groups, we divided the sum in each bin by the section total. The model saw images and tables of integer shares totaling 10,000 per map. It returned nonnegative weights for each hidden map. We normalized each prediction to unit mass and scored it against unrounded measurements.

\subhead{Spatial error on each hidden day}
\tabstart{llrrrrrr}
\tablabel{Test} & \tablabel{Days supplied} & \tablabel{Target} & \tablabel{LLM} & \tablabel{Mean} & \tablabel{Linear} & \tablabel{Nearest} & \tablabel{Density}\\
\midrule
A & 2, 20 & 5  & 0.2638 & 0.2477 & 0.2921 & 0.3365 & 0.2916\\
  &       & 10 & 0.2588 & 0.2728 & 0.2707 & 0.3119 & 0.2831\\
  &       & 15 & 0.3298 & 0.3311 & 0.3325 & 0.3667 & 0.3222\\
B & 2, 10, 20 & 5  & 0.2769 & 0.2418 & 0.2886 & 0.3365 & 0.2938\\
  &           & 15 & 0.3156 & 0.3180 & 0.3198 & 0.3495 & 0.3086\\
C & 2, 5, 10, 15 & 20 & 0.2778 & 0.2807 & 0.5029 & 0.3668 & 0.4881\\
\tabend
\tnote{Entries average four Jensen--Shannon distances, each the square root of the base-2 divergence. Lower values indicate closer matches. Mean averages all supplied maps. Nearest copies the closest day. Linear interpolates by elapsed time in A and B and extrapolates in C. Density uses the linear cell distribution for every channel.}

\para{Forecasting day 20} With only earlier sections available (C), the model gave a closer match than copying day 15 for all four maps. The mean of the earlier maps was closest for the \textit{DCX} group. Linear extrapolation extended the trend from days 10 to 15 by five days, clipped negative weights to zero and rescaled.

\subhead{Matching predictions from days 2 and 20 to the three intervening days (A)}
\tabstart{lrrr}
\tablabel{Prediction} & \tablabel{Measured day 5} & \tablabel{Measured day 10} & \tablabel{Measured day 15}\\
\midrule
Day 5  & 0.2638 & \textbf{0.2586} & 0.3387\\
Day 10 & \textbf{0.2363} & 0.2588 & 0.3238\\
Day 15 & 0.2446 & 0.2903 & \textbf{0.3298}\\
\tabend
\tnote{Each entry averages distances over four maps. Bold marks the assignment with the lowest mean distance when each measured day is used once.}

\para{Days 5 and 10 trade places} Swapping the first two predictions reduced mean distance from 0.2842 to 0.2749. The true assignment ranked fourth among six. Even the day 15 prediction lay closest to day 5 when considered alone. The prediction for day 10 matched day 5 more closely still.

\para{Dating RNA changes per cell} In a separate test (\hyperlink{Ssheet47}{S47}), the model saw cell counts and expression per cell on days 2 and 20. It predicted rates for the three intervening days with or without their measured cell counts. Without those counts, swapping days 5 and 10 gave the lowest rate error in all three readings. With the counts, the true order ranked first in all three.

\para{Other estimates from the endpoints} Optimal transport, a discrete Schr{\"o}dinger bridge and a two-way affine transform gave mean distances of 0.2981, 0.2813 and 0.2856 (\sgoto{43}). Each ranked the true assignment fourth. In the five Visium studies on \sgoto{21}--\sgoto{22}, the corresponding means were 0.07438, 0.07158 and 0.07288.

% --- E9 ---
\spage{9}{T23}{Counting four blood cell populations in a mixture}
\para{The size of a single error} Moving one cell between populations changes two fractions by 12.5 percentage points in an eight-cell pool and by five points in a twenty-cell pool. With reference profiles, the model recovered every count in 27 of 60 small pools and 12 of 60 large pools. Its errors in cell fractions were smaller in large pools at both levels of mixing (\hyperlink{Ssheet53}{S53}).

\para{Mixtures with known composition} We pooled 1,680 distinct cells from four purified human blood libraries, excluding the test and reference cells on \hyperlink{Ssheet13}{S13}. For each pool we drew four proportions from a symmetric Dirichlet distribution with concentration $\alpha$ per source. Larger $\alpha$ favors more even mixtures. We drew eight or twenty cells by multinomial sampling and summed counts for 23 markers. We scored against actual counts by source.

\para{What the reference supplied} Each page showed 12 pools, marker groups and the number of cells $n$ per pool. In the reference condition we added mean marker counts for 512 cells per source, rounded to three decimals. The model returned four integer counts summing to $n$ for each pool. Dividing by $n$ gave cell fractions.

\subhead{Errors in cell fractions and identification of the largest population}
\tabstart{lrrrrrrr}
 & \multicolumn{2}{c}{\tablabel{8 cells}} & \multicolumn{2}{c}{\tablabel{20 cells}} & \multicolumn{3}{c}{\tablabel{All pools}}\\
\cmidrule(lr){2-3}\cmidrule(lr){4-5}\cmidrule(lr){6-8}
\tablabel{Method} & \tablabel{$\alpha=0.5$} & \tablabel{$\alpha=3$} & \tablabel{$\alpha=0.5$} & \tablabel{$\alpha=3$} & \tablabel{RMSE} & \tablabel{MAE} & \tablabel{Top (\%)}\\
\midrule
LLM, markers & 0.0807 & 0.0968 & 0.0516 & 0.0689 & 0.0763 & 0.0439 & 85.0\\
LLM, with reference & 0.0740 & 0.0955 & 0.0443 & 0.0496 & 0.0689 & 0.0364 & 86.7\\
Equal fractions & 0.2846 & 0.2016 & 0.2705 & 0.1380 & 0.2312 & 0.1814 & 27.5\\
Marker totals & 0.1521 & 0.1572 & 0.1484 & 0.1148 & 0.1441 & 0.1026 & 72.5\\
Mean per marker & 0.1441 & 0.1494 & 0.1400 & 0.1064 & 0.1360 & 0.0970 & 73.3\\
Nonnegative LS & 0.1016 & 0.1112 & 0.0644 & 0.0756 & 0.0902 & 0.0617 & 84.2\\
\midrule
Calibrated markers & 0.1240 & 0.1152 & 0.1299 & 0.0896 & 0.1157 & 0.0826 & 84.2\\
Fixed $n$, LS & 0.1219 & 0.1399 & 0.0844 & 0.0886 & 0.1111 & 0.0737 & 80.0\\
Fixed $n$, Poisson & 0.0948 & 0.1084 & 0.0594 & 0.0692 & 0.0852 & 0.0558 & 80.0\\
Integer LS & 0.1291 & 0.1443 & 0.0842 & 0.0913 & 0.1150 & 0.0720 & 79.6\\
Integer Poisson & 0.0982 & 0.1141 & 0.0622 & 0.0716 & 0.0890 & 0.0526 & 81.7\\
\tabend
\tnote{Each design column gives root mean squared error (RMSE) over 30 pools. Overall RMSE and mean absolute error (MAE) use 480 fractions. Top scores the largest source, splitting credit for predicted ties and accepting any tied leader. LS, least squares.}

\para{Fitting the mixture} Calibration divides a source's marker total by the expected count per cell of that source. The four fits below it use the known pool size and minimize squared error or Poisson deviance. The integer fits search all nonnegative combinations summing to $n$.

\subhead{How often did the reference profiles reduce error?}
\tabstart{lrrrrr}
\tablabel{Reference-assisted LLM versus} & \tablabel{Lower} & \tablabel{Equal} & \tablabel{Higher} & \tablabel{$\Delta$RMSE} & \tablabel{95\% interval}\\
\midrule
LLM, markers & 42 & 59 & 19 & $-0.0074$ & $-0.0147$ to $0.0002$\\
Nonnegative LS & 86 & 1 & 33 & $-0.0213$ & $-0.0345$ to $-0.0083$\\
Fixed $n$, Poisson & 85 & 2 & 33 & $-0.0163$ & $-0.0281$ to $-0.0052$\\
\tabend
\tnote{Counts compare mean squared errors per pool. Differences give model RMSE with references minus comparator RMSE. Intervals use percentiles of 5,000 paired bootstrap resamples of pools within the four design groups.}

\para{Across blood populations} With references, Pearson correlations between predicted and observed fractions were 0.957 for B cells, 0.960 for monocytes, 0.941 for helper T cells and 0.964 for natural killer cells. The model recovered all four counts in 39 pools with references and 34 with markers alone. The paired interval for the change in RMSE included zero.

% --- E10 ---
\spage{10}{T10D/D2}{Can RNA resolve six hours of blood development?}
\fitplate{179mm}{-2.48bp}{-6.70bp}
\artfig{\includegraphics[page=62,width=\platewidth]{Art/Plates.pdf}}
\captext{\textbf{a,}~Blood populations among 7,016 mouse embryonic cells sampled at six ages over 30 hours. \textbf{b,}~Each line follows one gene in one population across independent embryo pools. Spliced RNA (S) is relative to the three-sample mean on a $\log_2$ scale. Color gives the predicted direction. Heavy lines highlight the first gene at each central age. \textbf{c,}~Triangles show predictions. Above the diagonal, measured S rose from $-6$ to $+6$~h. \textbf{d,e,}~Globin abundance and erythroid maturation in matched groups (\textbf{d}) and query cells (\textbf{e}). \textbf{f,}~One query per population. The upper row shows unspliced RNA (U) in six 40-gene modules. The lower row compares query S with earlier and later S on a separate scale. \textbf{g,}~Ribbons link choices with and without U.}

\para{Changes within a population} In the atlas of \doi{10.1038/s41586-019-0933-9}{Pijuan-Sala et al.}, all 63 cells at E7.25 were progenitors. By E8.5, erythroid group 3 alone accounted for most of the 3,021 cells. To predict which genes would rise within a population, the model read S and U for that population and four others of the same age. It identified 62 of 128 directions across eight age--population combinations. Around E7.5, for example, spliced \textit{Hsp90ab1} rose despite a predicted fall. The U/S ratio and regression through the origin each gave 64 correct.

\para{Identifying the later sample} For each of 96 queries we drew two groups from 720 other cells, one six hours earlier and one six hours later. Both groups supplied only S. Adding U to the query changed 42 choices, correcting 19 errors and introducing 23. Correct choices fell from 50 to 46 of 96.

% --- E11 ---
\spage{11}{T10E}{Pulse labeling helps resolve cell-cycle RNA changes}
\fitplate{179mm}{-2.75bp}{-7.06bp}
\artfig{\includegraphics[page=63,width=\platewidth]{Art/Plates.pdf}}
\captext{\textbf{a,}~The FUCCI cell-cycle reporter divides human RPE1 cells into ten sectors. Blue marks 750 input cells and orange 793 held-out cells. Radius separates dots. \textbf{b,}~Phase order reveals how spliced RNA (S) varies with unspliced (U) or pulse-labeled (L) RNA for the most variable input gene. \textbf{c,}~Rings mark predictions opposite to the measured change in S. \textbf{d,}~Profiles of 24 variable genes and their abundance-matched partners. Heavy lines show medians. \textbf{e,}~Lines connect paired genes, each with ten predictions. \textbf{f,}~Diamonds show agreement over 480 predictions per input. Bars give 95\% intervals from 10,000 bootstrap samples of gene pairs.}

\para{Direction at each phase} We used 30-, 45- and 60-minute pulses from \doi{10.1126/science.aax3072}{Battich et al.} For each unnamed gene, the model read ten shuffled phases from odd-numbered plates. On even-numbered plates we took S in the following phase minus S in the preceding phase, wrapping around the cycle.

\para{RNA measurements and presentation} From S and U tables the model identified 171 of 240 directions for variable genes and 116 of 240 for their partners. Plotting the same measurements raised the total from 287 to 293 of 480. Replacing U with L in the tables gave 317 correct.

\para{Alternative predictors} Predicting a rise throughout gave 274 correct. Subtracting S from U gave 289 with half credit for ties. Regression through the origin scored 293 of 480 and differed from the model's plot predictions on 52 calls. Deterministic \doi{10.1038/s41587-020-0591-3}{scVelo} fitted to each S and U table scored 264.

% --- E12 ---
\spage{12}{T10F}{Can unspliced RNA predict pulse labeling?}
\fitplate{179mm}{-3.01bp}{-6.27bp}
\artfig{\includegraphics[page=64,width=\platewidth]{Art/Plates.pdf}}
\captext{\textbf{a,}~Total UMIs per cell on a log scale after a 120-minute 5-ethynyluridine (EU) pulse. Each cohort contained 96 query cells. The model saw unlabeled spliced RNA (S) alone or with unlabeled unspliced RNA (U). We withheld labeled RNA (L) from both forms in query cells. \textbf{b,}~Each gene plot shows 96 cells colored by L, with counts per 10,000 molecules per layer. \textbf{c,}~Lines link predicted ranks for 16 cells to measured L ranks (center) for the first gene on page one. \textbf{d,}~Mean Spearman correlation per gene across six groups. \textbf{e,}~Change on adding U by plate or batch. \textbf{f,}~Mean changes and 95\% intervals from 50,000 paired bootstrap samples of pages.}

\para{A direct measure of new RNA} \doi{10.1126/science.aax3072}{Battich et al.} pulse-labeled newly synthesized RNA in human RPE1 cells and mouse intestinal organoids. Given 16 examples, the model ranked 16 query cells by each gene's share of the cell's labeled RNA. We averaged Spearman's $\rho$ across eight genes per page and then across six plates or batches per dataset.

\para{What unspliced RNA added} Adding U and its library depth improved agreement on all six RPE1 plates, raising mean $\rho$ from 0.160 to 0.259. In organoids, agreement rose in three batches and fell in three, with a mean change from 0.049 to 0.077. Across both datasets, mean $\rho$ rose from 0.105 to 0.168.

\para{Number of examples} Ridge regression on both layers with 16 examples gave 0.100 in RPE1 cells and 0.011 in organoids. The full training sets gave 0.339 and 0.062, respectively.

% --- E13 ---
\spage{13}{T10F2}{Does unspliced RNA carry cell-specific information?}
\fitplate{179mm}{-3.01bp}{-11.28bp}
\artfig{\includegraphics[page=65,width=\platewidth]{Art/Plates.pdf}}
\captext{\textbf{a,}~Matching 16 RPE1 cells per plate by unspliced library size gave 48 pairs across six plates. \textbf{b,}~Two cells on plate 05 exchange unspliced counts for eight genes while retaining their library depths. \textbf{c,}~Labeled RNA (L) against each cell's own or its partner's unlabeled unspliced RNA (U), in counts per 10,000 molecules per layer. Each plot shows all 96 cells. \textbf{d,}~Mean Spearman correlation between predicted and measured L ranks per gene. \textbf{e,}~Lines connect results for one plate. Black diamonds mark means. \textbf{f,}~Mean differences with 95\% intervals from 50,000 paired bootstrap samples of plates.}

\para{An ablation at fixed library depth} To separate the contribution of gene counts from that of sequencing depth, we showed unlabeled spliced RNA (S) and both library depths in every condition. We either omitted U, supplied the cell's own U or exchanged U counts within pairs before normalizing by the recipient's depth. We used the six plates from the two-hour pulse of \doi{10.1126/science.aax3072}{Battich et al.}, retaining the 16 examples per plate and four genes from E12. We tested four additional genes and 96 different query cells.

\para{Predicting the share of newly synthesized RNA} Mean rank correlation was 0.104 with S alone, 0.194 with the cell's own U added and 0.071 with its partner's U added. The cell's own U gave higher agreement than exchanged U on all six plates. The mean paired gain was 0.122 (95\% interval 0.067 to 0.187, two-sided plate permutation test, Holm-adjusted $P=0.094$ across three comparisons). The gain was 0.200 for the four shared genes and 0.045 for the four additional genes.

% --- E14 ---
\spage{14}{T10G/H}{Which pancreatic cells define the RNA direction?}
\fitplate{179mm}{-2.75bp}{-5.48bp}
\artfig{\includegraphics[page=66,width=\platewidth]{Art/Plates.pdf}}
\captext{\textbf{a,}~Spliced \textit{Chga} and \textit{Pcsk2} locate 289 pre-endocrine cells from \doi{10.1242/dev.173849}{Bastidas-Ponce et al.} For 23 cells spaced across this expression plot, arrows show two components of the model prediction and the shift toward nearby endocrine cells. Length distinguishes sources. One projected prediction was zero. \textbf{b,}~Spliced (S) and unspliced (U) RNA. \textbf{c,}~Mean eight-gene cosine before and after shuffling whole reference vectors within $\alpha$ or $\beta$ branches. \textbf{d,}~Input variants and regression controls. \textbf{e,}~Paired changes with 95\% intervals from 5,000 bootstrap samples of cells within branches.}

\para{Choosing endocrine neighbors} Each reference points from a cell's S profile to the local mean for the more frequent endocrine type. For 145 cells (G, S25), we counted $\alpha$ and $\beta$ cells among 30 neighbors. The ten nearest $\alpha$ or $\beta$ cells gave an alternative reference for G and the reference for 144 other cells (H). The 159-cell benchmark uses a separate gene set to identify neighbors (E39, E67).

\para{Adding eight markers} The model read S and U with structured instructions, developmental context and target gene names. Adding the markers changed mean cosine by $-0.001$ in G and $+0.027$ in H to 0.173 and 0.517, respectively. For G the change was $+0.014$ with the alternative reference. Predicting a rise in every gene gave 0.208 in G and 0.633 in H.

\para{Holding the starting cell fixed} Paired cosines exceeded those for shuffled vectors by 0.087 in G and 0.098 in H. Shuffling only destinations preserves each starting profile and changes vector lengths. The differences fell to 0.020 and 0.004, compared with 0.110 and 0.020 for the constant prediction.

% --- E15 ---
\spage{15}{T10I}{Insulin and glucagon RNA during pancreatic development}
\fitplate{179mm}{-3.54bp}{-6.54bp}
\artfig{\includegraphics[page=67,width=\platewidth]{Art/Plates.pdf}}
\captext{\textbf{a,}~Circle area indicates the number of mouse pancreatic nuclei. Gold marks E15.5 nuclei supplying spliced (S) and unspliced (U) RNA. Blue and green mark scoring samples. \textbf{b,}~Each arrow connects one group at two ages within a batch, starting at the dot. Axes show log-transformed \textit{Gcg} and \textit{Ins2} abundance. \textbf{c,}~Horizontal position gives the sum of two within-batch changes in S. Symbols mark predictions with group and gene names visible. \textbf{d,}~Of 80 changes in S per panel (ten groups by eight genes), 58 were positive in the hormone panel (Original), 32 in Markers and 46 in Matched. Zero predictions earn half credit.}

\para{A shared embryonic age} In the nuclear RNA study of \doi{10.1038/s41586-024-08453-2}{Klein et al.}, one batch spanned E14.5 to E15.5 and the other E15.5 to E16.5. We supplied pooled S and U profiles from 2,505 nuclei at E15.5. To score predictions, we reserved 1,681 and 834 other nuclei at that age and summed the changes in group means over the two intervals.

\para{Two hormone transcripts} Spliced \textit{Ins2} rose in all ten groups. Given group and gene names, the model predicted nine rises and one zero. It predicted only one rise for \textit{Gcg}, which rose in eight groups.

\para{Frequent increases} In the hormone panel, agreement rose from 45\% with names hidden to 60\% with names and 62.5\% with developmental context. Predicting a rise throughout gave 72.5\%. Weighting rises and falls equally gave 58.6\% with context and 50\% for the constant prediction.

% --- E16 ---
\spage{16}{T10K}{Which genes mark a recurring cell-cycle pattern?}
\fitplate{179mm}{-3.27bp}{-5.40bp}
\artfig{\includegraphics[page=68,width=\platewidth]{Art/Plates.pdf}}
\captext{\textbf{a,}~Spliced and unspliced counts for 1,595 genes in 1,543 RPE1 cells from \doi{10.1126/science.aax3072}{Battich et al.} Orange rings mark abundance matches for genes selected by the model (teal). \textbf{b,}~Change in relative spliced RNA in 842 held-out cells, measured as the following minus preceding FUCCI bin (scale $\pm2.5$). Eight bins span the cycle. \textbf{c,}~We centered each gene's 15- and 180-minute profiles, multiplied corresponding values and averaged over eight bins. Higher scores indicate recurrence. Bars give means for 24 genes per panel. Two panels select highly variable inputs before or after circular smoothing. \textbf{d,}~Color gives measured phase in human induced pluripotent stem cells. Shading marks errors within 0.1 cycles.}

\para{Selection by gene name} In three independent sessions the model ranked 32 genes from symbols and a study description. We combined the rankings and retained 24 genes, including \textit{CENPE}, \textit{TOP2A} and \textit{CDCA8}, the three with the largest cross-products. In 23 of 24 pairs the selected gene scored higher than its match. Mean scores were 0.241 and 0.022, respectively, versus 0.320 and 0.323 for selection by variability.

\para{Ordering eight phases} From anonymous spliced and unspliced RNA, the model recovered the directed cycle in 11 of 12 shuffled six-gene tables. A shortest tour recovered the cycle in nine. Adding gene names and eight markers brought both to 12. The model identified 495 of 576 directions across 72 genes.

\para{Phase in stem cells} In 888 cells from \doi{10.1101/gr.247759.118}{Hsiao et al.}, we found 23 selected genes and 22 matches. Ridge regression fitted on five donors predicted phase in the sixth. Mean circular errors across six held-out donors were 0.165 and 0.218 cycles, respectively. Five published markers gave 0.133.

% --- E17 ---
\spage{17}{Sources}{Linking RNA, proteins and chromatin in blood}
\subhead{Which measurements came from the same cell?}
In four 10x Genomics libraries of human peripheral blood mononuclear cells (PBMCs) or their nuclei, barcodes link RNA to surface proteins (T24, T25) or chromatin accessibility (T26). Counts below refer to filtered matrices.

\fitplate{170mm}{0.25bp}{-4.69bp}
\artfig{\includegraphics[page=69,width=\platewidth]{Art/Plates.pdf}}
\mini{T24 compares measured and predicted antibody signals in 96 cells. T25 pairs RNA and antibody profiles in 96 other cells. Orange marks errors. T26 pairs donor tracks by gene. T27 compares measured and predicted expression changes. T28 shows measured scores on the left and estimates on the right.}

\tabstart{llll}
\tablabel{Task} & \tablabel{10x Genomics release} & \tablabel{Barcodes} & \tablabel{Use in the study}\\
\midrule
T24, T25 & \href{https://www.10xgenomics.com/datasets/5-k-peripheral-blood-mononuclear-cells-pbm-cs-from-a-healthy-donor-with-cell-surface-proteins-v-3-chemistry-3-1-standard-3-1-0}{5k PBMCs, TotalSeq-B v3} & 5,247 cells & Reference profiles and regression fits\\
T24, T25 & \href{https://www.10xgenomics.com/datasets/5-k-peripheral-blood-mononuclear-cells-pbm-cs-from-a-healthy-donor-with-cell-surface-proteins-next-gem-3-1-standard-3-1-0}{5k PBMCs, TotalSeq-B Next GEM} & 5,527 cells & Two disjoint sets of 96 cells\\
T26 & \href{https://www.10xgenomics.com/datasets/pbmc-from-a-healthy-donor-no-cell-sorting-3-k-1-standard-2-0-0}{3k PBMCs, unsorted} & 3,009 nuclei & 128 test and 111 reference groups\\
T26 & \href{https://www.10xgenomics.com/datasets/10-k-human-pbm-cs-multiome-v-1-0-chromium-controller-1-standard-2-0-0}{10k PBMCs, Multiome v1.0} & 10,691 nuclei & 128 test groups from a second donor\\
\tabend
\tnote{10x Genomics released the first two libraries on 24 July 2019 (Cell Ranger 3.1.0) and the Multiome libraries on 3 May and 9 August 2021, respectively (Cell Ranger ARC 2.0.0).}

\para{Surface proteins, T24 and T25} The libraries pair RNA with antibody-derived tags as in \doi{10.1038/nmeth.4380}{Stoeckius et al.} Eight reference profiles came from 4,151 v3 cells with RNA class labels. In Next GEM cells, the model predicted eight tag scores from 36 genes and RNA depth (T24) or matched RNA and antibody profiles in 24 sets of four (T25). Within each task, we held the test cells fixed when removing examples.

\para{Open chromatin, T26} Each group contained the same 12 nuclei in both assays. From chromatin accessibility, the model ranked 16 groups per page by RNA abundance for each of eight genes. Ridge regression used 111 reference groups from donor 1 for both donors. These prediction and matching tasks draw on the \href{https://proceedings.mlr.press/v176/lance22a.html}{multimodal challenge of Lance et al.}

\subhead{Which responses recur across cell types?}
\para{Interferon response, T27} \doi{10.1038/nbt.4042}{Kang et al.} profiled eight donors in batch 2 of \href{https://ftp.ncbi.nlm.nih.gov/geo/series/GSE96nnn/GSE96583/suppl/}{GSE96583}. We matched distinct cells from \href{https://ftp.ncbi.nlm.nih.gov/geo/samples/GSM2560nnn/GSM2560248/suppl/}{control (GSM2560248)} and \href{https://ftp.ncbi.nlm.nih.gov/geo/samples/GSM2560nnn/GSM2560249/suppl/}{interferon-$\beta$ (GSM2560249)} pools by donor and cell type. One panel covered 16 genes in CD14-positive monocytes and CD4 T cells from four donors. For 40 genes per cell type, the eight donors exchanged test and reference roles across two folds.

\para{Perturbation signatures, T28} The \href{https://openproblems-bio.s3.us-east-2.amazonaws.com/public/neurips-2023-competition/2023-09-14_kaggle_upload/2023-09-12_de_by_cell_type_train.h5ad}{Open Problems training table} released on 14 September 2023 supplied 140 records with signed scores in CD8 T, natural killer, regulatory T and CD4 T cells. We used 60 as references and 80 to match and predict CD4 T cell scores. \doi{10.52202/079017-0650}{Sza{\l}ata et al.} deposited counts at \href{https://ftp.ncbi.nlm.nih.gov/geo/series/GSE279nnn/GSE279945/suppl/}{GSE279945} and linked sequencing data to \href{https://www.ncbi.nlm.nih.gov/bioproject/PRJNA1149320}{PRJNA1149320}.

\mini{The 10x Genomics libraries and Open Problems data carry \href{https://creativecommons.org/licenses/by/4.0/}{CC BY 4.0}. We grouped observations, normalized measurements and hid sample names. For T28 we split the training data, selected eight features, rounded scores and shuffled records.}

% --- E18 ---
\spage{18}{Sources}{Following blood clones, tissue regions and live cells}
\subhead{What links two observations?}
Heritable barcodes connect relatives across days. Capture positions align tissue assays. Microscopy tracks a cell between frames. The table identifies the unit shared across measurements.

\fitplate{170mm}{0.25bp}{-4.62bp}
\artfig{\includegraphics[page=70,width=\platewidth]{Art/Plates.pdf}}
\mini{T29 compares measured \textit{Ngp} expression (teal) with estimates per clone (orange). T30 links each 36-spot block to its CD3E rank. Each T32 row follows one nucleus. In T33 lines join earlier and later RNA records with the same pair identifier. Magenta marks pair 06.}

\tabstart{llll}
\tablabel{Task} & \tablabel{Data record} & \tablabel{Material} & \tablabel{Unit shared across measurements}\\
\midrule
T29 & \href{https://ftp.ncbi.nlm.nih.gov/geo/samples/GSM4185nnn/GSM4185642/suppl/}{GSM4185642} & Mouse blood progenitors & Clonal barcode, days 2 and 6\\
T30 & \href{https://www.10xgenomics.com/datasets/gene-protein-expression-library-of-human-tonsil-cytassist-ffpe-2-standard}{Visium A} and \href{https://www.10xgenomics.com/datasets/visium-cytassist-gene-and-protein-expression-library-of-human-tonsil-with-add-on-antibodies-h-e-6-5-mm-ffpe-2-standard}{Visium B} & Human tonsil & The same 36 spots in each block\\
T31 & \doi{10.5281/zenodo.20186357}{LFCT U87} & Human glioblastoma & Two tracks in the same field and frame\\
T32 & \doi{10.5281/zenodo.14774038}{Zenodo 14774038} & Human RPE1 cells & Three views of one tracked cell\\
T33 & \href{https://ftp.ncbi.nlm.nih.gov/geo/series/GSE141nnn/GSE141064/suppl/}{GSE141064} & Mouse adipose progenitors & Two RNA records per pair identifier\\
\tabend
\tnote{In the 20$\times$ U87 data from Gachloo et al., we paired 60 branching tracks with nearby controls (T31, S59).}

\para{Clonal expression, T29} \doi{10.1126/science.aaw3381}{Weinreb et al.} traced cultured blood progenitors by barcode. We linked metadata, genes and clones from \href{https://www.ncbi.nlm.nih.gov/geo/query/acc.cgi?acc=GSE140802}{GSE140802} to rounded, normalized values for 14 genes from the authors' \href{https://kleintools.hms.harvard.edu/tools/springViewer_1_6_dev.html?cgi-bin/client_datasets/SF_all/all_combined}{SPRING display}. GSM4185642 supplied 18 more genes at full precision for the 32-gene panel. Across 96 test clones, 160 day-2 cells had 1,154 relatives on day 6. Another 664 clones supplied reference summaries. Both panels supported predictions of mean day-6 expression for eight genes per clone.

\para{Local protein abundance, T30} 10x Genomics released two tonsil libraries with Space Ranger 2.1.0 on 15 May and 24 August 2023. Section A supplied 67 blocks for ridge regression. Section B, with extra antibodies, supplied 96 blocks in eight adjoining regions. We linked RNA, antibody signal and histology by capture position to rank blocks by protein within each region. \doi{10.1038/s41467-026-73114-z}{Wang et al.} also studied these sections.

\subhead{Time within a cell cycle or after induction}
\para{Progress between mitoses, T32} \doi{10.59275/j.melba.2026-84ea}{Salati et al.} recorded cells every five minutes. Among 358 complete control cycles, 262 reference tracks supplied six labeled examples. Each of the remaining 96 tracks supplied brightfield and histone H2B images at three times over two hours. Full tracks gave the fraction of the cycle elapsed. Each crop spans about 38.3~$\mu$m.

\para{Adipogenic induction, T33} \doi{10.1038/s41586-022-05046-9}{Chen et al.} confirmed eight pairs by barcode among 44 sequentially sampled cells. The GEO sample sheet and the \href{https://github.com/DeplanckeLab/Live-seq/blob/6633d4d468f56031ea197474e09921088d878512/data/meta.final.csv}{authors' annotation} list nine complete pairs in batch 9\_4 without identifying the eight. We scored all nine by recorded sampling order. Another 25 profiles from this batch supplied 12 pre-induction and 13 day-2 examples.

\mini{Images adapted under \href{https://creativecommons.org/licenses/by/4.0/}{CC BY 4.0}. We cropped and rearranged 10x Genomics tonsil fields and added block outlines. For images by L.-A. Leger, M. Leonardi, A. Salati, F. Naef and M. Weigert, we selected and rearranged frames, fixed intensity windows and displayed H2B in cyan.}

% --- E19 ---
\spage{19}{Paired comparisons}{Where do predictions differ across cells and tissues?}
\para{Two endocrine branches} In 145 pre-endocrine cells, the language model and scVelo each predicted an eight-gene direction from the same RNA measurements. Their relative agreement with the local reference varied by branch. The mean cosine difference (model minus scVelo) was $+0.0903$ in 68 cells with an $\alpha$ reference and $-0.0788$ in 77 with a $\beta$ reference (S25).

\para{Cortical depth} Adding a tissue map to the RNA table corrected 35 layer assignments and introduced eight errors across 192 spots. Two more spots changed from one incorrect layer to another. Layers 4 and 5 accounted for 14 of the 27 additional correct assignments. All 36 remaining errors fell in the adjacent class (S29--S30).

\subhead{Predictions paired on the same cells, spots or sections}
\tabstart{llrr}
\tablabel{Comparison} & \tablabel{Measure} & \tablabel{First} & \tablabel{Second}\\
\midrule
Islet markers, grouped and rearranged & Correct cells of 96 & 95 & 95\\
Direct and signed-distance reconstruction & Mean regional Dice & 0.85828 & 0.85816\\
Cortical table and table with map & Correct spots of 192 & 129 & 156\\
Expression bars and smoothed modules & Day 2 versus 3, \% & 66.0 & 77.8\\
Spliced and unspliced RNA, scVelo and LLM & Mean cosine & 0.17759 & 0.17810\\
\tabend
\tnote{Tied day orders earn half credit (S17). For the last row, scVelo and the large language model (LLM) used rounded measurements from 193 pancreatic cells. We scored the 145 pre-endocrine cells before projecting the vectors.}

\fitplate{179mm}{-2.75bp}{-5.18bp}
\artfig{\includegraphics[page=71,width=\platewidth]{Art/Plates.pdf}}
\captext{\textbf{a,}~Pancreatic UMAP colored by which prediction lay closer to the eight-gene reference, the model's in 78 cells and scVelo's in 67. \textbf{b,}~Dots show paired cosine differences. Diamonds mark means. \textbf{c,}~Pale bands show reference layers. Adding the map changed whether the prediction was correct at 43 of 192 spots.}

\para{Islet identity} One $\alpha$ cell expressed high levels of the pancreatic polypeptide cell markers \textit{SPOCK1} and \textit{SLC6A4}. The model assigned it to that group with either marker arrangement, as did a nearest-centroid classifier trained on other donors (S12).

\para{Brain anatomy} Across 112 hidden sections, the model traced the cerebellum more closely than signed-distance interpolation (Dice 0.854 versus 0.838). The ordering reversed in the thalamus (0.866 versus 0.884). Interpolation assigned absent regions a distance of $-6$ pixels (S43).

\para{Blood cell fate} For each of 96 clones, we subtracted the day-2 detection rate of seven neutrophil markers from that of seven monocyte markers. This difference tracked the monocyte fraction among later monocytes and neutrophils (Spearman's $\rho=0.385$, average ranks for ties). From summaries of all early cells, the model reached $\rho=0.444$ (S22).

% --- E20 ---
\spage{20}{T20, T10, T19}{Section order, RNA direction and paths through tissue}
\subhead{Linking predictions to biological measurements}
The examples below link predictions to measurements in individual cells, tissue sections and brain regions. S60--S61 identify the source studies.

\tabstart{llll}
\tablabel{Figure} & \tablabel{Identifiers} & \tablabel{Paired observations} & \tablabel{Example}\\
\midrule
1 & Mouse, trial, display ID & Predicted and anatomical ranks & S9--S10\\
1i & Model, task, reading & Answer and reference labels or order & E69--E70\\
2 & Cell, gene, input condition & Predicted and reference RNA changes & E60, E62\\
3 & Donor, section, spot & Two predictions and a layer label & S28--S30\\
4 & Patient, window, gene & Image score and measured RNA & S36--S37\\
5 & Animal, plane, spatial bin & Predicted and measured counts & S44--S45\\
6b & Cell, gene, input condition & RNA direction with and without names & E39\\
\tabend
\tnote{Each shuffle assigns a fresh display identifier to a section. In the first trial for mouse 1, labels 8 and 9 marked anatomical positions 137 and 6.}

\para{Order along the brain axis} In that trial the model reversed 53 of $147\times146/2=10{,}731$ section pairs, giving Kendall's $\tau=1-2(53/10{,}731)=0.9901$. Of the 146 consecutive pairs in the brain, 122 kept their order and 83 of these remained neighbors.

\para{Direction in gene expression space} Figures~2g,h and 6b show the same 159 pancreatic cells. In Fig.~2g,h we split the RNA counts in half. One half supplied the inputs. The other defined the shift toward the mean spliced RNA profile of nearby $\alpha$ or $\beta$ cells. In Fig.~6b we kept counts intact and varied only the gene labels. For 96 human RPE1 cells (Fig.~2i), we fitted expression curves in 472 other cells and evaluated their slopes at each query's hidden FUCCI phase (E57). Both comparisons score eight-gene vectors by cosine before projection.

\subhead{Proposed paths through five axolotl brain sections (Fig.~5g,h)}
The five independently sampled sections contain 46,189 cells (S48--S49). A continuing path links two measured positions. An exit ends a path and a branch starts a new path on a moving point. Together these paths describe one possible interpolation.

\tabstart{lrrrrrrr}
\tablabel{Days} & \tablabel{Start} & \tablabel{End} & \tablabel{Continuing} & \tablabel{Exits} & \tablabel{Branches} & \tablabel{In windows} & \tablabel{Elsewhere}\\
\midrule
2--5 & 7,668 & 8,106 & 6,480 & 1,188 & 1,626 & 13 & 1,613\\
5--10 & 8,106 & 9,436 & 7,535 & 571 & 1,901 & 25 & 1,876\\
10--15 & 9,436 & 9,663 & 7,357 & 2,079 & 2,306 & 34 & 2,272\\
15--20 & 9,663 & 11,316 & 8,307 & 1,356 & 3,009 & 30 & 2,979\\
\midrule
\textbf{All four} & --- & --- & \textbf{29,679} & \textbf{5,194} & \textbf{8,842} & \textbf{102} & \textbf{8,740}\\
\tabend
\tnote{The last two columns partition branches by location. Each intermediate section ends one interval and starts the next. Color changes indicate different labels at the two ends of a path.}

\para{A net increase of 227 cells} Between days 10 and 15, 7,357 paths continued, 2,079 exited and 2,306 branched off. Across the four intervals the model specified 658 links, 102 branches and 64 exits inside two windows. Elsewhere we applied its displacements and paired nearby points. One of the 34 branches in the windows leaves point 52 on day 11.2 and reaches point 77 on day 15 (\hyperlink{Esheet28}{E28}).

% --- E21 ---
\spage{21}{T19B}{Where does inflammation peak after injury?}
\fitplate{179mm}{-2.48bp}{-5.23bp}
\artfig{\includegraphics[page=72,width=\platewidth]{Art/Plates.pdf}}
\captext{\textbf{a,}~Mouse heart one day after infarction. We divided Visium spots into radial quarters, then split each by distance to the nearest vacant site, including internal gaps. Tied spots shared weight across boundaries so each region carried one sixteenth of the total. \textbf{b,}~From 16 regional means on days 1 and 7, the model estimated the two missing tables. \textbf{c,}~The 21 map pairs span seven withheld dates in five studies (17,104 spots in 12 sections). After scoring, we projected each pair of tables onto measured positions unseen by the model. Sections at each date share a table and are scaled to fit.}

\para{Day 5 in heart and muscle} The inflammatory gene sets shared six of eight genes, including \textit{S100a8} and \textit{S100a9}. Averaged across depths, expression peaked in the outermost quarter of the infarcted heart and the innermost quarter of the injured tibialis anterior. The model located both peaks, estimating 2.06 and 1.83 times the section mean, close to the measured 2.09 and 1.83.

\para{Location and timing} Across studies the model recovered 72.9\% of the four strongest regions per table and linear interpolation recovered 69.2\%. Between pairs of withheld dates, the model captured 26.0\% of the measured amplitude of change (\sgoto{22}).

% --- E22 ---
\spage{22}{T19B}{How much did regional expression change?}
\subhead{Predicting intermediate stages across five Visium studies}
For each of three gene sets per study, the model used the first and last regional profiles and the sampling dates to estimate expression at intervening stages. Fifteen responses yielded 21 tables across seven withheld dates, each with 16 regions, for 336 estimates.

\tabstart{lllrll}
\tablabel{Study} & \tablabel{Given} & \tablabel{Withheld} & \tablabel{Spots} & \tablabel{GEO series} & \tablabel{Source}\\
\midrule
Chick heart & E4, E14 & E7, E10 & 3,739 & \href{https://www.ncbi.nlm.nih.gov/geo/query/acc.cgi?acc=GSE149457}{GSE149457} & \doi{10.1038/s41467-021-21892-z}{Mantri et al.}\\
Infarcted heart & Days 1, 7 & Days 3, 5 & 3,601 & \href{https://www.ncbi.nlm.nih.gov/geo/query/acc.cgi?acc=GSE165857}{GSE165857} & \doi{10.1038/s41467-022-32284-2}{Jung et al.}\\
Ischemic brain & Days 1, 7 & Day 3 & 2,573 & \href{https://www.ncbi.nlm.nih.gov/geo/query/acc.cgi?acc=GSE233814}{GSE233814} & \doi{10.1073/pnas.2404203121}{Zucha et al.}\\
Tibialis anterior & Days 2, 7 & Day 5 & 1,011 & \href{https://www.ncbi.nlm.nih.gov/geo/query/acc.cgi?acc=GSE161318}{GSE161318} & \doi{10.1038/s42003-021-02810-x}{McKellar et al.}\\
Aging brain & 21 d, 28 mo & 12--15 wk & 6,180 & \href{https://www.ncbi.nlm.nih.gov/geo/query/acc.cgi?acc=GSE287202}{GSE287202} & \doi{10.3390/biology14060717}{Conacher et al.}\\
\tabend
\tnote{Counts cover 12 withheld sections from eight samples. The full series included 29 sections from 21 samples and 46,866 spots (\sgoto{29}). E, embryonic day. All studies except chick heart used mice. We used 94.5 days for adult mice and 852.25 days for mice aged 28 months.}

\subhead{How closely did the predicted distributions match the tissue?}
\tabstart{lrrrrr}
\tablabel{Study} & \tablabel{Tables} & \tablabel{LLM} & \tablabel{Linear} & \tablabel{Additive} & \tablabel{Uniform}\\
\midrule
Chick heart & 6 & 0.05329 & 0.05677 & 0.05463 & 0.05470\\
Infarcted heart & 6 & 0.10554 & 0.10695 & 0.09634 & 0.14578\\
Ischemic brain & 3 & 0.06594 & 0.06884 & 0.07162 & 0.14453\\
Tibialis anterior & 3 & 0.10478 & 0.10771 & 0.10231 & 0.15812\\
Aging brain & 3 & 0.03536 & 0.02657 & 0.02894 & 0.04635\\
\midrule
\textbf{Study mean} & 21 total & \textbf{0.07298} & \textbf{0.07337} & \textbf{0.07077} & \textbf{0.10989}\\
\tabend
\tnote{Each section contributed equally at a given time. We scaled tables to unit mass and calculated Jensen--Shannon distance (base 2, lower is closer), averaging tables within studies and weighting studies equally. Linear uses elapsed days. Additive sums the row and column means of the linear estimate, subtracts its overall mean, sets negatives to zero and rescales. Uniform gives all regions equal mass.}

The model and linear interpolation gave similar mean distances. Among these methods the additive estimate gave the closest match in the infarcted heart and injured leg muscle.

\subhead{Two dates in the developing chick heart and the infarcted mouse heart}
We swapped the two predicted dates for each gene set and recalculated distances to the measured profiles. Swapping increased the error for both methods in five of six pairs. The exception was chick heart matrix. Both methods underestimated the amplitude of change for all six gene sets.

\tabstart{llrrrr}
\tablabel{Study} & \tablabel{Gene set} & \tablabel{Measured} & \tablabel{LLM} & \tablabel{Linear} & \tablabel{Closest date pairing}\\
\midrule
Chick heart & Cell cycle & 13.43 & 1.89 & 2.47 & Intended\\
 & Cardiac muscle & 6.39 & 2.10 & 2.42 & Intended\\
 & Matrix & 16.68 & 4.17 & 5.66 & Swapped\\
Infarcted heart & Inflammation & 39.50 & 11.12 & 12.00 & Intended\\
 & Matrix & 26.26 & 7.15 & 9.61 & Intended\\
 & Contraction & 7.11 & 2.01 & 2.32 & Intended\\
\midrule
\textbf{Mean} & & \textbf{18.23} & \textbf{4.74} & \textbf{5.75} & 5 of 6 intended\\
\tabend
\tnote{Amplitude is the standard deviation across 16 regions of the change from the earlier to the later date, in percentage points of the section mean. We averaged amplitudes before taking ratios. The model recovered 26.0\% of the measured amplitude and linear interpolation 31.5\%. The last column applies to both methods. Gene sets share sections within studies.}

% --- E23 ---
\spage{23}{T03C}{Can cell density guide brain section alignment?}
\fitplate{179mm}{-2.75bp}{-7.69bp}
\artfig{\includegraphics[page=73,width=\platewidth]{Art/Plates.pdf}}
\captext{\textbf{a,}~Each stack shows 20 coronal sections from one mouse, colored by depth. The expanded depth axis preserves gaps. \textbf{b,}~Insets track the same 290 cells (magenta) among 31,253 in section 64. Values give mean error across the section. Scale bar, 1~mm. Insets, 0.96~mm wide. \textbf{c,}~Mean distance from original cell positions and percentage within 0.25~mm, with equal weight for each of 32 displaced sections. NCC, normalized cross-correlation. \textbf{d,}~Residual errors at original cell positions after alignment with maps and summaries. Lines separate blocks. Numbers identify sections.}

\para{Aligning neighbors to a fixed section} Within each of eight blocks of five consecutive sampled sections, we fixed the middle section and rotated, scaled and shifted its four neighbors, preserving section order (\sgoto{29}). The model proposed a rotation, scale and two shifts for each neighbor.

\para{The contribution of coordinate summaries} Across 884,723 cells, mean section error fell from 0.885 to 0.244~mm with density maps and spacing alone. Adding the mean and 10th, 50th and 90th percentiles on each axis reduced error to 0.232~mm and raised the fraction within 0.25~mm from 58.4\% to 62.7\%. NCC reached 0.220~mm and 66.0\%. NCC and the model with summaries each gave the closer alignment in 16 sections.

\para{Variation across the brain} With summaries, the model reduced displacement in 31 of 32 sections. Error fell from 1.588 to 0.047~mm in section 78 of mouse 1 and rose from 0.442 to 0.472~mm in section 40 of mouse 2.

\mini{Coordinates adapted from the Allen Brain Cell Atlas of \doi{10.1038/s41586-023-06808-9}{Zhang et al.} under \href{https://creativecommons.org/licenses/by/4.0/}{CC BY 4.0}.}

% --- E24 ---
\spage{24}{T08M}{Where are the lymphoid foci in a breast tumor?}
\fitplate{179mm}{-2.75bp}{-8.38bp}
\artfig{\includegraphics[page=74,width=\platewidth]{Art/Plates.pdf}}
\captext{\textbf{a,}~Each column shows one breast tumor section. Rings mark the largest connected cluster of Visium spots labeled as a tertiary lymphoid structure (TLS). Scale bars span ten spot spacings. \textbf{b,}~Colors show pathology labels. Teal outlines mark tiles the model scored at least 5 using hematoxylin and eosin (H\&E) images and four expression maps. \textbf{c,d,}~The H\&E grid and spot labels show the same field. Each square received one score. Fractions give the number of TLS spots covered by selected tiles out of all spots in the circled focus.}

\para{From selected sites to whole sections} Could the model find a TLS without a list of candidate sites (\hyperlink{Ssheet38}{S38})? We withheld pathology labels and asked it to score all 576 tiles in each of six sections.

\para{A smaller search area in P02} Adding histology to the expression maps narrowed the selection from 22 tiles to eight. Both selections covered 24 of 25 TLS spots. The smaller selection included 31 other immune-labeled spots, down from 105.

\para{Missed foci} In P22, the model using both inputs located 47 of 50 spots in the largest focus and 11 more in two smaller ones. In P26, it located three smaller foci and missed all 17 spots in the largest. Histology, expression and both together missed all seven TLS spots in P32 (\sgoto{25}).

% --- E25 ---
\spage{25}{T08M}{Histology narrows the search for lymphoid foci}
\subhead{Which foci remain visible when we remove one input?}
For each patient we supplied H\&E alone, four RNA maps alone or both in separate sessions. The maps showed B-cell, T-cell, follicular and lymphoid organization signatures. In each of 18 sessions the model scored every tile from 0 to 9. We selected tiles scoring at least 5.

\tabstart{lrrrrrrr}
\tablabel{Patient} & \tablabel{Scored spots} & \tablabel{TLS spots} & \tablabel{Tiles selected} & \tablabel{TLS spots covered} & \tablabel{AP, H\&E} & \tablabel{AP, RNA} & \tablabel{AP, both}\\
\midrule
P02 & 778 & 25 & 10/22/8 & 24/24/24 & 0.4550 & 0.3522 & 0.3932\\
P22 & 3,046 & 70 & 7/23/25 & 45/55/58 & 0.6418 & 0.5487 & 0.5179\\
P26 & 1,102 & 54 & 0/22/15 & 0/33/33 & 0.0955 & 0.2387 & 0.2553\\
P30 & 3,068 & 23 & 8/26/25 & 0/23/23 & 0.0244 & 0.0927 & 0.1175\\
P31 & 1,856 & 10 & 7/19/13 & 10/10/10 & 0.4250 & 0.2500 & 0.3125\\
P32 & 3,436 & 7 & 3/31/16 & 0/0/0 & 0.0136 & 0.0052 & 0.0045\\
\midrule
\textbf{All six} & \textbf{13,286} & \textbf{189} & \textbf{35/143/102} & \textbf{79/145/148} & \textbf{0.2759} & \textbf{0.2479} & \textbf{0.2668}\\
\tabend
\tnote{Triplets give counts for H\&E, RNA and both, in that order. The last row sums counts and averages patient scores. Average precision (AP) uses all score levels, grouping ties. Each spot inherits its tile's score. Of 40 tiles with TLS spots, 37 also had another immune label. We excluded 35,382 spots without immune labels.}

\para{The same ten foci in 41 fewer tiles} With RNA alone or both inputs, the model covered at least half the spots in the same 10 of 13 foci. H\&E alone covered three. The 89 tiles shared by the two searches using RNA contained 145 TLS spots. Adding H\&E removed 54 tiles with no TLS spots and added 13 tiles containing three more TLS spots, all in P22.

\subhead{Does the choice of control spots change the value of histology?}
\tabstart{lrrrr}
 & \multicolumn{2}{c}{\tablabel{All immune labels}} & \multicolumn{2}{c}{\tablabel{TLS and aggregates}}\\
\cmidrule(lr){2-3}\cmidrule(l){4-5}
\tablabel{Input or comparator} & \tablabel{AP} & \tablabel{Dice} & \tablabel{AP} & \tablabel{Dice}\\
\midrule
Model, H\&E & 0.2759 & 0.2545 & 0.5751 & 0.3853\\
Model, expression & 0.2479 & 0.1889 & 0.5240 & 0.5037\\
Model, both & 0.2668 & 0.2495 & 0.5137 & 0.5123\\
\midrule
All tiles selected & 0.0198 & 0.0384 & 0.3232 & 0.4348\\
H\&E darkness & 0.1488 & 0.1216 & 0.4311 & 0.1896\\
B-cell signature & 0.2841 & 0.1680 & 0.5637 & 0.4927\\
Mean of B-cell, follicular and organization signatures & 0.2734 & 0.1785 & 0.5734 & 0.4748\\
Logistic regression, H\&E & 0.0908 & 0.0912 & 0.3256 & 0.2301\\
Logistic regression, expression & 0.2380 & 0.1762 & 0.6049 & 0.4830\\
Logistic regression, both & 0.1575 & 0.1406 & 0.3985 & 0.2998\\
\tabend
\tnote{The 13,286 immune-labeled spots included 189 TLS spots, 670 other aggregate spots and 12,427 labeled \textit{lymphocytes present}. Only aggregates served as controls in the last two columns. Dice measures overlap at the 97th percentile for darkness and expression and at 0.5 for regression models trained on the other five patients.}

\para{Distinguishing TLS from other aggregates} In the prespecified comparison across all immune labels, adding histology to RNA raised AP in four of six patients (mean difference $+0.0189$, two-sided paired sign flip, $P=0.25$, all 64 sign patterns). Restricting controls to other aggregates changed the mean difference to $-0.0102$.

\mini{Six sections in \href{https://www.ncbi.nlm.nih.gov/geo/query/acc.cgi?acc=GSE351843}{GSE351843}, a subseries of \href{https://www.ncbi.nlm.nih.gov/geo/query/acc.cgi?acc=GSE351850}{GSE351850}, had both TLS and aggregate labels. All 13 foci overlap T08 image crops. The 74-site comparison on \hyperlink{Ssheet38}{S38} used four of the six patients. Pathology annotations from \doi{10.5281/zenodo.18917100}{van der Leij and Swarbrick}.}

% --- E26 ---
\spage{26}{T23B}{Mapping cell mixtures from pooled cortical RNA}
\fitplate{179mm}{-1.43bp}{-5.48bp}
\artfig{\includegraphics[page=75,width=\platewidth]{Art/Plates.pdf}}
\captext{\textbf{a,}~The osmFISH section from \doi{10.1038/s41592-018-0175-z}{Codeluppi et al.} spans mouse somatosensory cortex and adjacent tissue. A 125~$\mu$m gap containing 370 cells separates 1,245 reference cells from the test region. We excluded 24 cells in squares with fewer than six cells. \textbf{b,}~Colors mark the most abundant class in each of 120 test squares (2,724 cells, 125~$\mu$m per side). Maps compare published RNA-based labels, two model estimates and nonnegative least squares (NNLS). Disks show five class fractions in three squares. \textbf{c,}~Labels (left) and 33-gene estimates (right) share cell positions. Intensity shows fractions on a square-root scale. \textbf{d,}~Squares with the smallest error (i), most cells (ii) and largest error (iii).}

\para{Spatial patterns after shuffling} We pooled RNA within each square, shuffled the squares and withheld their coordinates. The model received gene totals and a cell count for each square, together with class profiles from the reference region. When we restored the positions, its estimates showed oligodendrocyte lineage cells concentrated near the top and pyramidal cells near the bottom.

\para{An overestimate of the pyramidal fraction} In square~i, 19 of 35 cells (54\%) belonged to the oligodendrocyte lineage. The model estimated 56\%. In square~iii, it assigned 52\% to pyramidal cells, although the published labels identified none. The 13 cells comprised five inhibitory cells, two oligodendrocyte lineage cells and six in the \textit{other} category.

\para{Agreement across the section} With 33 genes, the estimated and labeled fractions correlated most closely for oligodendrocyte lineage cells ($r=0.944$) and pyramidal cells ($r=0.937$). Astrocytes showed the weakest correlation ($r=0.719$, \sgoto{27}).

% --- E27 ---
\spage{27}{T23B}{Can eight genes resolve cortical cell mixtures?}
\subhead{Reducing the panel from 33 genes to eight in the same 120 squares}
The eight markers were \textit{Tbr1}, \textit{Rorb}, \textit{Gad2}, \textit{Slc32a1}, \textit{Sox10}, \textit{Plp1}, \textit{Aldoc} and \textit{Flt1}. Each panel covered eight pages of 15 shuffled squares. Each session used one page plus reference counts and mean expression for five cell classes. Squares held 6--55 cells (median 21.5).

\tabstart{lrrrrrr}
 & \multicolumn{3}{c}{\tablabel{33 genes}} & \multicolumn{3}{c}{\tablabel{8 genes}}\\
\cmidrule(lr){2-4}\cmidrule(l){5-7}
\tablabel{Method} & \tablabel{RMSE} & \tablabel{MAE} & \tablabel{Top class (\%)} & \tablabel{RMSE} & \tablabel{MAE} & \tablabel{Top class (\%)}\\
\midrule
\textbf{Language model} & \textbf{0.1023} & 0.0696 & 86.25 & \textbf{0.1139} & 0.0802 & 79.17\\
Nonnegative least squares & 0.1974 & 0.1307 & 73.33 & 0.1769 & 0.1191 & 75.00\\
Constrained ridge & 0.1664 & 0.1116 & 75.00 & 0.1915 & 0.1311 & 72.50\\
Total molecules per cell & 0.3034 & 0.2100 & 33.33 & 0.2673 & 0.1876 & 43.33\\
\midrule
\multicolumn{7}{l}{\textit{Alternative fits to the same expression tables}}\\
Poisson, fixed cell count & 0.1499 & 0.0993 & 80.83 & 0.1639 & 0.1073 & 75.83\\
Poisson, free depth & 0.1470 & 0.0979 & 80.83 & 0.1739 & 0.1150 & 72.50\\
Weighted least squares, nonnegative & 0.1393 & 0.0940 & 82.50 & 0.1793 & 0.1191 & 71.67\\
Huber regression & 0.1710 & 0.1061 & 74.17 & 0.1910 & 0.1233 & 72.50\\
\midrule
\multicolumn{7}{l}{\textit{Methods with 47 additional labeled reference squares}}\\
Supervised ridge & 0.1339 & 0.0881 & 80.00 & 0.1364 & 0.0959 & 81.67\\
Random forest & 0.1629 & 0.1159 & 69.17 & 0.1626 & 0.1160 & 74.17\\
\tabend
\tnote{Root mean squared error (RMSE) and mean absolute error (MAE) weight all 600 square--class fractions equally. Top class credits any tied leader in the labels and splits credit for tied predictions. RMSE was 0.2307 for equal shares, 0.2531 for reference frequencies and 0.2094 for cell count alone fitted on the 47 reference squares.}

\para{Cell classes on the smaller panel} Removing 25 genes improved estimates in 52 squares and raised overall RMSE by 0.0116 (central 95\% of paired resamples, $-0.0028$ to $+0.0311$). Accuracy for the dominant class was 79.17\%, compared with 81.67\% for ridge regression trained on 47 labeled squares. Inhibitory cells were the only class with a lower RMSE on the smaller panel.

\para{Comparison with nonnegative least squares} With 33 genes the model had lower RMSE in 99 of 120 squares and all eight spatial bands. The difference was $-0.0952$ ($-0.1105$ to $-0.0812$). For both comparisons we resampled bands of three adjacent rows 5,000 times, pairing methods or panels.

\subhead{How closely did estimates follow each cell class?}
\tabstart{lrrrrrr}
\tablabel{Cell class} & \tablabel{Cells} & \tablabel{Label (\%)} & \tablabel{LLM (\%)} & \tablabel{Pearson $r$} & \tablabel{RMSE, 33 genes} & \tablabel{RMSE, 8 genes}\\
\midrule
Pyramidal & 965 & 27.26 & 28.60 & 0.937 & 0.1031 & 0.1243\\
Inhibitory & 437 & 16.68 & 12.09 & 0.825 & 0.0997 & 0.0887\\
Oligodendrocyte lineage & 624 & 26.26 & 29.70 & 0.944 & 0.0975 & 0.1067\\
Astrocyte & 123 & 6.55 & 8.27 & 0.719 & 0.0979 & 0.1122\\
Other & 575 & 23.24 & 21.34 & 0.813 & 0.1125 & 0.1326\\
\tabend
\tnote{Counts pool 2,724 cells. Percentages average fractions across the 120 squares. Model means and correlations use 33 genes. Other includes hippocampal, vascular and immune cells.}

\para{Comparing squares with the same cell count} For each of 111 squares with a match, we substituted the prediction from every other square of the same cell count in turn. RMSE rose from 0.1028 to 0.2658 with 33 genes and from 0.1156 to 0.2608 with eight. Each square had equal weight.

% --- E28 ---
\spage{28}{T19}{Linking two sections of regenerating forebrain}
\fitplate{177mm}{-1.69bp}{-5.97bp}
\artfig{\includegraphics[page=76,width=\platewidth]{Art/Plates.pdf}}
\captext{\textbf{a,}~Axolotl forebrain (\doi{10.1126/science.abp9444}{Wei et al.}). Twelve arrows show shifts from day 10 (9,436 cells) to day 15 (9,663), colored by distance. \textbf{b,}~In the purple square outside both windows, a 33.4-unit shift leaves 4.0 units to the match. \textbf{c,}~Medial wall. Gray dots mark neighbors. Italics mark intermediate times. \textbf{d,}~A ring marks the split in the green boxes in \textbf{c}. Scale bars use plot units.}

\tabstart{>{\RaggedRight\arraybackslash}p{27mm}>{\RaggedRight\arraybackslash}p{56mm}>{\RaggedRight\arraybackslash}p{78mm}}
\tablabel{Step} & \tablabel{Model output} & \tablabel{How we drew each frame}\\
\midrule
Displacement & Twelve shifts and a progress value every 0.1 day & We averaged shifts with Gaussian weights and used progress to close the gap to the paired point.\\
Outside both windows & Regional shifts over the full interval & We ranked the 48 nearest points per target by distance and paired unused points regardless of label.\\
Medial wall, days 10--15 & 78 links, 26 branches and 4 exits (82 to 104 points) & Curves pass through the model's timed positions. Branches start on moving paths.\\
\tabend

\para{A possible path} The model saw five independent sections (days 2, 5, 10, 15 and 20, \hyperlink{Ssheet48}{S48}). In the \href{https://code2bioinformatics.github.io/LLM2Bio/#wall}{medial wall} and \href{https://code2bioinformatics.github.io/LLM2Bio/#whole}{whole section}, day-10 point 52 splits on day 11.2. The branches reach points 67 and 77 on day 15. We numbered each section separately.

% --- E29 ---
\spage{29}{Sources}{Tissue sampling for four spatial analyses}
\begingroup
\newcommand{\rpgse}[1]{\href{https://www.ncbi.nlm.nih.gov/geo/query/acc.cgi?acc=GSE#1}{GSE#1}}
\newcommand{\rpgsm}[1]{\href{https://www.ncbi.nlm.nih.gov/geo/query/acc.cgi?acc=GSM#1}{#1}}
Sampling units range from dates and serial sections to individual spots and groups of neighboring cells.

\subhead{T19B \quad Sampling dates for tissue development, repair and aging (\sgoto{21}--\sgoto{22})}
\tabstart{lllll}
\tablabel{Tissue and study} & \tablabel{GEO series} & \tablabel{First} & \tablabel{Withheld} & \tablabel{Last}\\
\midrule
\doi{10.1038/s41467-021-21892-z}{Chick heart, Mantri et al.} & \rpgse{149457} & \rpgsm{4502482} & \rpgsm{4502483}, \rpgsm{4502484} & \rpgsm{4502485}\\
\doi{10.1038/s41467-022-32284-2}{Infarcted heart, Jung et al.} & \rpgse{165857} & \rpgsm{5051464} & \rpgsm{5051465}, \rpgsm{5051466} & \rpgsm{5051467}\\
\doi{10.1073/pnas.2404203121}{Brain ischemia, Zucha et al.} & \rpgse{233814} & \rpgsm{7437222} & \rpgsm{7437223} & \rpgsm{7437224}, \rpgsm{7437225}\\
\doi{10.1038/s42003-021-02810-x}{Tibialis anterior, McKellar et al.} & \rpgse{161318} & \rpgsm{4904759} & \rpgsm{4904760} & \rpgsm{4904761}\\
\doi{10.3390/biology14060717}{Brain aging, Conacher et al.} & \rpgse{287202} & \rpgsm{8741265}, \rpgsm{8741266} & \rpgsm{8741263}, \rpgsm{8741264} & \rpgsm{8741261}, \rpgsm{8741262}\\
\tabend
\tnote{Prefix each number with GSM for its GEO accession. The last four studies used mice. Both heart studies withheld two successive dates. We treated 12--15 weeks as one time point.}

We normalized counts to 10,000 per spot, took $\ln(1+x)$ and averaged genes within each of three sets per study. We split spots into radial quartiles, then split each into quartiles by distance to the nearest vacant site, including internal gaps. The 16 regions carried equal spot weight. We set the section mean to 1,000 and averaged sections by date. The model saw the first and last profiles. We weighted studies equally in the mean Jensen--Shannon distance.

\subhead{T03C \quad Fixed sections in the two mouse brain series (\sgoto{23})}
The \href{https://allen-brain-cell-atlas.s3.us-west-2.amazonaws.com/releases/20230830/manifest.json}{30 August 2023 release} of the Allen Brain Cell Atlas from \doi{10.1038/s41586-023-06808-9}{Zhang et al.} supplied both MERFISH series, also used in T20. We took the middle 20 available coronal sections per series, preserving the published order and gaps in section numbers.

\tabstart{llll}
\tablabel{Atlas series} & \tablabel{Section numbers} & \tablabel{Fixed sections} & \tablabel{Sampling interval}\\
\midrule
\href{https://alleninstitute.github.io/abc_atlas_access/descriptions/Zhuang-ABCA-1.html}{Zhuang-ABCA-1} & 64--84, excluding 75 & 66, 71, 77, 82 & 100~$\mu$m\\
\href{https://alleninstitute.github.io/abc_atlas_access/descriptions/Zhuang-ABCA-2.html}{Zhuang-ABCA-2} & 25--47, excluding 29, 38, 43 & 27, 33, 39, 45 & 200~$\mu$m\\
\tabend
\tnote{We rotated the four neighbors of each fixed section by $8$--$30^\circ$ in either direction, scaled them by 0.90--1.10 and shifted each axis by up to 0.85~mm (PCG64 seed 4447101). We averaged distances to published cell positions in millimeters within sections, then across the 32 displaced sections. T18 tests reconstruction of missing planes.}

\subhead{T08M \quad Matching breast tumor pathology to Visium spots (\sgoto{24}--\sgoto{25})}
Visium subseries \rpgse{351843} of \rpgse{351850} includes 33 primary breast tumor sections, one per patient. Six sections had both tertiary lymphoid structures and other lymphoid aggregates. We matched the annotations of \doi{10.5281/zenodo.18917100}{van~der~Leij and Swarbrick} to capture positions by section and spot barcode.

\tabstart{lrrrrrr}
\tablabel{Patient} & \tablabel{P02} & \tablabel{P22} & \tablabel{P26} & \tablabel{P30} & \tablabel{P31} & \tablabel{P32}\\
\midrule
GEO sample (GSM) & \rpgsm{10144988} & \rpgsm{10145008} & \rpgsm{10145012} & \rpgsm{10145017} & \rpgsm{10145018} & \rpgsm{10145019}\\
Spots on tissue & 4,992 & 4,939 & 9,732 & 11,361 & 4,693 & 12,951\\
\tabend
\tnote{We aligned histology and RNA using GEO scale factors. Spots within each tile of a $24\times24$ grid shared one score. We calculated average precision over immune-labeled spots per patient and averaged across patients with equal weight.}

\subhead{T23B \quad Spatial separation of reference cells and test squares (\sgoto{26}--\sgoto{27})}
The \href{https://linnarssonlab.org/osmFISH/availability/}{osmFISH data} from \doi{10.1038/s41592-018-0175-z}{Codeluppi et al.} cover the mouse cortex section used in T21C and T22. Removing 476 duplicates from valid records in the \href{https://linnarssonlab.org/osmFISH/osmFISH_SScortex_mouse_all_cells.loom}{authors' loom file} left 4,363 cells. We converted coordinates at 0.065~$\mu$m per pixel. Cells with $x<500$~$\mu$m supplied reference profiles. Beyond a 125~$\mu$m gap we kept every 125~$\mu$m square containing at least six cell centers. The 120 squares held 2,724 cells. Each of the 600 fractions (five classes per square) carried equal weight in the root mean squared error.
\par\endgroup

% --- E30 ---
\spage{30}{T19C}{What can four sections reveal about a fifth?}
\fitplate{179mm}{-3.54bp}{-5.48bp}
\artfig{\includegraphics[page=77,width=\platewidth]{Art/Plates.pdf}}
\captext{\textbf{a,}~Cells in regenerating axolotl telencephalon (\doi{10.1126/science.abp9444}{Wei et al.}), with injury on the right. Color shows mean $\log(1+\mathrm{count})$ for \textit{DCX}, \textit{GAP43} and \textit{NPTX1}. \textbf{b,}~We withheld day 5, 10 or 15 in turn. For each channel the model read maps and tables for the other four dates and returned 128 weights. Circle area shows each bin's share of cells or summed gene scores (16 columns, eight rows). \textbf{c,}~The box marks the largest measured share for the \textit{DCX} group on day 15 (2.20\%, model 1.19\%). Colors show predicted minus measured shares in percentage points (pp) at measured cell positions.}

\tabstart{lrrrrr}
\tablabel{Method} & \tablabel{Day 5} & \tablabel{Day 10} & \tablabel{Day 15} & \tablabel{Mean JS} & \tablabel{Top 13 overlap}\\
\midrule
Four-day mean & 0.24165 & 0.25625 & 0.31209 & \textbf{0.26999} & \textbf{40.38\%}\\
LLM & 0.26752 & 0.27396 & 0.31564 & 0.28571 & 36.86\%\\
Local linear & 0.28862 & 0.28659 & 0.31976 & 0.29832 & 36.54\%\\
Piecewise cubic Hermite & 0.29724 & 0.29828 & 0.33328 & 0.30960 & 39.74\%\\
\tabend
\tnote{Daily scores average Jensen--Shannon (JS) distances over four channels of 128 bins each (base 2, lower is closer). The last column gives mean overlap of the top 13 bins. Local linear interpolation uses two flanking dates. All other methods use four.}

\para{Local peaks} With four dates, the model's overlap rose from 28.5\% with endpoints alone (\sgoto{43}) to 36.86\%, while mean JS distance rose from 0.28415 to 0.28571. The model came closer than local linear interpolation on 10 of 12 maps. The four-day mean gave the lowest daily distances. The model improved on it only for the \textit{DCX} group on day 15.

% --- E31 ---
\spage{31}{T21D}{Where does keratin RNA concentrate in lung tumors?}
\fitplate{179mm}{-1.69bp}{-7.85bp}
\artfig{\includegraphics[page=78,width=\platewidth]{Art/Plates.pdf}}
\captext{\textbf{a,}~Each of ten fields supplied 12 central squares, each 72~$\mu$m across with eight neighbors. Each quadrant measures 36~$\mu$m per side. \textbf{b,}~RNA counts pool all 120 centers. The \textit{Sites} column counts centers with detectable RNA for each marker group. \textbf{c,}~Disk area gives the mean share per quadrant from cell counts, matched immunofluorescence (IF) or the model (LLM). We reflected each square to place the strongest IF signal at upper left, averaging tied orientations. Each diagram averages 21--24 centers with positive RNA totals. $\Delta$ score compares the model with cell counts at the original positions. \textbf{d,}~Contributions of each marker group. \textbf{e,}~\textit{Full} marks centers with cells in all quadrants. \textit{Permuted} uses mean error over all 24 rearrangements per center.}

\para{From a tissue square to four quadrants} For each of five lung specimens, the model saw RNA totals by marker group and cell counts in a $3\times3$ neighborhood. For each quadrant of the central square it also saw cell counts, total cell area and fluorescence for pan-cytokeratin, CD45 and CD3. We asked it to divide each known RNA total among the quadrants.

\para{A keratin-rich corner} Across 24 squares in Lung~13, the model placed an average of 50\% of the \textit{KRT8}, \textit{KRT18} and \textit{KRT19} total in the quadrant with the strongest pan-cytokeratin signal. Cell counts assigned 32\% and fluorescence alone 60\%. Against measured quadrant counts, the keratin score rose from $-0.0966$ for cell counts to $0.8380$ for the model (\sgoto{32}).

\para{Immune markers varied by specimen} In Lung~13 the model also improved on cell counts for leukocyte and T-cell markers. In Lung~9 both immune marker groups had lower scores, even as the keratin score rose by 0.302.

% --- E32 ---
\spage{32}{T21D}{How much does cell density explain about RNA?}
\subhead{Reconstructing local RNA distributions in five lung tumors}
We used the first two fields of one section per specimen in the \href{https://brukerspatialbiology.com/products/cosmx-spatial-molecular-imager/ffpe-dataset/nsclc-ffpe-dataset/}{CosMx non-small-cell lung cancer dataset} (platform from \doi{10.1038/s41587-022-01483-z}{He et al.}). In each of ten sessions, the model saw one shuffled field without labeled examples. To obtain reference counts we assigned each segmented cell's RNA to the quadrant containing its center.

\tabstart{lrrrrrrr}
\tablabel{Specimen} & \tablabel{Cells} & \tablabel{Full centers} & \tablabel{Cell count} & \tablabel{Cell area} & \tablabel{Local rate} & \tablabel{LLM} & \tablabel{Gain}\\
\midrule
Lung 5 & 594 & 17 & 0.6509 & 0.6344 & 0.6952 & 0.7363 & $+0.0854$\\
Lung 6 & 579 & 23 & 0.3002 & 0.2824 & 0.2823 & 0.3742 & $+0.0740$\\
Lung 9 & 1,020 & 24 & 0.0719 & 0.2228 & 0.1181 & 0.1134 & $+0.0415$\\
Lung 12 & 541 & 20 & 0.4193 & 0.5073 & 0.4325 & 0.5542 & $+0.1349$\\
Lung 13 & 778 & 23 & 0.1950 & 0.1168 & 0.2635 & 0.5509 & $+0.3558$\\
\midrule
\textbf{All five} & \textbf{3,512} & \textbf{107} & \textbf{0.3275} & 0.3527 & 0.3583 & \textbf{0.4658} & \textbf{+0.1383}\\
\tabend
\tnote{Each specimen supplied 24 centers. The score is $1-\mathrm{SSE}_{\mathrm{method}}/\mathrm{SSE}_{\mathrm{equal}}$, summing squared errors across quadrants and centers per specimen and marker group. The last row sums counts and averages the 15 scores equally. Gain is model minus cell count before rounding. Local rate multiplies interpolated RNA per cell by quadrant cell count.}

\para{Epithelial markers accounted for most of the gain} Allocation by cell count reduced squared error by 32.75\% relative to equal shares. The model reduced it by 46.58\%. In Lung~9, cell area gave a higher score than the model (0.2228 versus 0.1134). Keratins showed the largest gain in each specimen, averaging 0.3918, compared with 0.0146 for leukocyte and 0.0085 for T-cell markers. Keratins contributed 94.4\% of the overall gain despite equal weighting of the three marker groups. Across all 3,125 paired resamples of five specimens, the central 95\% of overall gains ranged from 0.0633 to 0.2488.

\subhead{Do the predictions distinguish quadrants within the same square?}
\tabstart{lrrrrrr}
\tablabel{Method} & \tablabel{Score} & \tablabel{Score, full centers} & \tablabel{Share MAE} & \tablabel{Order (\%)} & \tablabel{Raw $r$} & \tablabel{Within $r$}\\
\midrule
Equal allocation & 0.0000 & 0.0000 & 0.1484 & 50.00 & 0.6990 & ---\\
Cell count & 0.3275 & 0.2474 & 0.1210 & 67.69 & 0.8012 & 0.5462\\
Cell area & 0.3527 & 0.2797 & 0.1187 & 68.94 & 0.8134 & 0.5668\\
Matched fluorescence & $-0.3170$ & $-0.6054$ & 0.1457 & 67.90 & 0.7463 & 0.5522\\
Cell count and fluorescence & 0.2732 & 0.1576 & 0.1225 & 70.13 & 0.7999 & 0.5912\\
Bilinear interpolation & 0.0642 & 0.0549 & 0.1456 & 58.71 & 0.7180 & 0.2627\\
Local rate & 0.3583 & 0.2854 & 0.1204 & 67.95 & 0.8091 & 0.5724\\
Ridge, count and area & 0.2207 & 0.1955 & 0.1361 & 68.49 & 0.7757 & 0.5195\\
Ridge, adding fluorescence & 0.2342 & 0.2044 & 0.1380 & 69.92 & 0.7817 & 0.5602\\
\midrule
\textbf{Language model} & \textbf{0.4658} & \textbf{0.4017} & \textbf{0.1097} & \textbf{70.75} & 0.8416 & \textbf{0.6737}\\
\tabend
\tnote{The second score uses only the 107 centers with cells in all quadrants. Mean absolute error (MAE) of shares excludes 11 zero totals. Order compares pairs with unequal counts and gives tied predictions half credit. Pearson correlations use counts before and after subtracting the center mean. Equal shares have no within-center variation. The mixed rule weights cell count and fluorescence equally. Ridge used quadrant labels from the other four specimens.}

\para{Separating location from abundance} Even an equal split gave a raw correlation of 0.6990 because it preserved the RNA total in each square. After subtracting each square's mean, the model retained a correlation of 0.6737. Its score fell to $-0.5600$ when we permuted quadrant assignments. Allocating RNA directly in proportion to fluorescence also gave higher error than equal shares (score $-0.3170$).

\mini{When all four displayed intensities were zero, the fluorescence rule used cell counts. This occurred in 3 centers for pan-cytokeratin, 4 for CD45 and 38 for CD3.}

% --- E33 ---
\spage{33}{9 tasks}{Brain sections in time and space}
\fitplate{179mm}{0bp}{-2bp}
\artfig{\includegraphics[page=79,width=\platewidth]{Art/Plates.pdf}}
\captext{T01 shows days 2 and 20 after injury. In T20, colors mark recorded depth in the predicted stack. We averaged two readings per mouse and weighted the mice equally. T18 sets signed distance to $-6$ voxels for an absent region. T39 shows histology and \textit{Snap25} RNA in mouse brain.}

\para{Two clues to order} Cell counts rose from 7,668 to 11,316 across the five axolotl sections. Sorting by count and reading density maps both recovered all three orders. In mouse brain, a high rank correlation still allowed neighboring sections to trade places (S9).

\para{Cortical landmarks} In T03, multiscale normalized cross-correlation used the same four genes as the model. Rigid PASTE scored 0.6337 with default initialization and 0.6984 with a spatial start. In T14, adding spatial features to linear discriminant analysis raised mean macro F1 from 0.7300 to 0.7621 with the same 112 labeled spots (\sgoto{6}). The model saw a section map without these labels.

\mini{T20 adapts the Allen Brain Cell Atlas of \doi{10.1038/s41586-023-06808-9}{Zhang et al.} T39 uses cropped maps from \doi{10.5281/zenodo.17246900}{Causer, SpaMTP}. Both use \href{https://creativecommons.org/licenses/by/4.0/}{CC BY 4.0}.}

% --- E34 ---
\spage{34}{10 tasks}{Cell identity, timing and fate}
\fitplate{179mm}{0bp}{-2bp}
\artfig{\includegraphics[page=80,width=\platewidth]{Art/Plates.pdf}}
\captext{MAE, mean absolute error. T09 and T37 plot predictions ($y$) against measurements ($x$). T37 uses nuclear means multiplied by 10,000 in acquisition 233, plotted as $\log_{10}(1+x)$. T29 compares squared errors of the model (vertical) and reference means (horizontal) on log scales. Diagonals mark equality. SSE is the sum of squared errors. In T10 (145 pancreatic cells), the LLM used gene names and an atlas. \doi{10.1038/s41587-020-0591-3}{scVelo} used anonymous tables or the full library (\sgoto{60}, \sgoto{67}).}

\para{Division in the next hour} On the same batches of U87 pairs, the model chose the branching track in 31 of 60 pairs from motion alone and 51 with three microscope views (\sgoto{63}). The last image preceded the cutoff by 15 minutes. In T32, Extra Trees used 262 labeled tracks and the model saw six examples.

\para{Two forecasts from early relatives} T09 ranks clones by the monocyte share among later monocytes and neutrophils. T29 predicts RNA levels four days ahead. Across eight genes, the predictions reduced squared error by 15.9\% relative to gene means from 664 other clones.

\mini{T31 shows a later branch redrawn from \doi{10.5281/zenodo.20186357}{Gachloo et al., LFCT}. T32 uses cropped and recolored H2B images from \doi{10.5281/zenodo.14774038}{Leger et al.} T37 replots data from \doi{10.5281/zenodo.8143826}{Heldring et al.} All three use \href{https://creativecommons.org/licenses/by/4.0/}{CC BY 4.0}.}

% --- E35 ---
\spage{35}{10 tasks}{Molecular patterns in cells and tissues}
\fitplate{179mm}{0bp}{-2bp}
\artfig{\includegraphics[page=81,width=\platewidth]{Art/Plates.pdf}}
\captext{H\&E denotes hematoxylin and eosin. T08 averages the area under the receiver operating characteristic curve (AUROC) across four patients. T30 shows measured CD3E ranks. T36 shows \textit{CD274} and \textit{PDCD1} RNA across one boundary (\sgoto{52}). T19 shows day 10 of axolotl brain repair. T34 shows a fly embryo at 7--8 h.}

\para{Signals across a boundary} In human tonsil, the model identified which orientation gave the larger product of PD-L1 on one side and PD-1 on the other at 100 of 128 boundaries. Seurat transferred protein levels from a reference section and recovered 98 orientations. Ridge regression with 12 RNA markers and six additional antibodies recovered 106.

\para{Time and place} In T12 we ranked 96 genes by variation across four days in 32 donors and tested the ranking in 32 others. In T19 we hid days 5, 10 and 15. Linear interpolation gave a mean Jensen--Shannon distance of 0.2984 over 12 maps. T34 compares RNA between two embryos. Mean cosine was 0.3348 on the first reading and averaged 0.2860 over two repeats (\sgoto{54}).

\mini{T30 and T36 use cropped and rearranged \href{https://www.10xgenomics.com/datasets/visium-cytassist-gene-and-protein-expression-library-of-human-tonsil-with-add-on-antibodies-h-e-6-5-mm-ffpe-2-standard}{10x Genomics human tonsil} data (\href{https://creativecommons.org/licenses/by/4.0/}{CC BY 4.0}). T34 adapts \doi{10.1016/j.cell.2024.10.011}{Spateo} data.}

% --- E36 ---
\spage{36}{9 tasks}{Cell mixtures and linked molecular measurements}
\fitplate{179mm}{0bp}{-2bp}
\artfig{\includegraphics[page=82,width=\platewidth]{Art/Plates.pdf}}
\captext{T21 measures the reduction in summed squared errors (SSE) relative to equal shares, averaged across genes. RMSE denotes root mean squared error. T35 shows detection rates (dot area) and mean counts (color) across sorting gates (\sgoto{51}). In T28 each column of four dots marks one quartet, with correct matches in teal and errors in orange.}

\para{Finding RNA in mouse cortex} The model divided each measured total among four cells (T21). With totals hidden, it predicted which cells contained detectable RNA (T22). Both tests used 868 cells and 302 reference cells. The images show counts of \textit{Gad2} and \textit{Aldoc} and detection of \textit{Plp1} (\sgoto{66}). In T22, cell area alone gave a mean area under the receiver operating characteristic curve of 0.7518.

\para{A choice among four cells} In T25, the model matched all 48 RNA profiles to the correct antibody profiles in mixed-class quartets and 26 of 48 within a single class. Ridge regression gave the same totals. The methods disagreed on 19 cells (\sgoto{49}).

\mini{In T27, the model saw four other cell types from four reference donors. The same cell type in those donors gave an RMSE of 0.1017.}

% --- E37 ---
\spage{37}{T02}{Distinguishing late stages of endoderm differentiation}
\fitplate{170mm}{-2.98bp}{-5.48bp}
\artfig{\includegraphics[page=83,width=\platewidth]{Art/Plates.pdf}}
\captext{\textbf{a,}~Cells from \doi{10.1038/s41467-020-14457-z}{Cuomo et al.} on two principal components (PCs), colored by day or rank. Gray dots show 1,152 other cells and stars the diffusion pseudotime (DPT) roots. \textbf{b,}~Cell ranks by day ($n=96$ each). Ties share the mean rank. \textbf{c,}~Mean gives the smoothed marker percentile and Freq. the percentage detected. Higher prediction scores indicate later stages. A and B are the first of 78 same-donor pairs in response order that the model, full DPT and PC1 ordered correctly and table DPT reversed.}

\para{Days 2 and 3} Cell B had fewer detectable mesendoderm markers than A (38\% versus 75\%) and a higher endoderm score. The model placed B later. It earned 7,166.5 of 9,216 points across these days against 5,055 for table DPT, accounting for 92.3\% of their overall difference.

\tabstart{llrrrr}
\tablabel{Method} & \tablabel{Input} & \tablabel{$\tau_b$} & \tablabel{All pairs (\%)} & \tablabel{Adjacent (\%)} & \tablabel{Days 2 vs 3 (\%)}\\
\midrule
Language model & Eight columns & 0.7671 & 93.79 & 89.92 & 77.76\\
Table DPT & Eight columns & 0.6877 & 89.65 & 82.07 & 54.85\\
Table DPT, rounded & Eight columns & 0.6975 & 89.68 & 82.15 & 55.10\\
Stage weights & Four means & 0.7521 & 93.37 & 89.74 & 80.90\\
Stage weights, rounded & Four means & 0.7605 & 93.36 & 89.72 & 80.89\\
\midrule
Full DPT & 20 PCs & 0.7649 & 94.11 & 90.64 & 83.78\\
PC1 & 1,500 variable genes & 0.7851 & 95.27 & 91.88 & 84.45\\
Ridge regression & 32 genes, labeled donors & 0.7395 & 92.64 & 86.99 & 72.57\\
\tabend
\tnote{Columns summarize 55,296 cross-day pairs, the mean over three adjacent intervals and the final interval. Ties earn half credit. Rounded scores use the model's 0--100 scale. Ridge used collection days from 32 other donors.}

\para{Choosing the DPT root} The model read 20 tables separately (S17). We pooled them for \doi{10.1038/nmeth.3971}{DPT} in \doi{10.1186/s13059-017-1382-0}{Scanpy} with 15 neighbors. Full DPT used all 1,536 cells from marker smoothing. Each root lay nearest the center of the lowest 5\% by endoderm minus pluripotency score, from table means or unsmoothed marker ranks, respectively. The model's $\tau_b$ exceeded table DPT by 0.0795 (95\% interval 0.0538--0.1125, 2,000 paired resamples of eight experiments). PC1 gave the highest $\tau_b$ (0.7851).

% --- E38 ---
\spage{38}{T03E}{Cortical layers across narrow and wide gaps}
\fitplate{170mm}{-1.10bp}{-5.60bp}
\artfig{\includegraphics[page=84,width=\platewidth]{Art/Plates.pdf}}
\captext{\textbf{a,}~Two of the four markers across the wider gap. The model nominated 12 genes before seeing expression. The first four detected in at least 1\% of spots supplied maps and centers (\sgoto{45}). \textbf{b,}~Layers after registration, with schematic depth. We scored all six pairs in both directions. The nearest labeled spot must share the layer and lie within two target spot spacings. *L2/3 in Br5595. \textbf{c,d,}~Pairwise alignment across the gap. Colors show agreement and proximity. Scores count same-layer matches at any distance. Bars span zero to one. Short section IDs omit 151.}

\para{Aligning four sections per donor} We rotated, scaled and shifted A, C and D. The model aligned all three to REF together. Normalized cross-correlation (NCC) aligned each separately. Mean agreement rose from 0.3685 to 0.7113 for the model and 0.6916 for NCC. For C--D in Br5292 the scores were 0.8099 and 0.5759. NCC gave higher donor means in Br5595 and Br8100. Without displacement, means across donors were 0.7759 and 0.7028. More starting angles gave NCC 0.6914 with displacement and 0.7028 without.

\subhead{Layer agreement for six independently aligned pairs from two donors (S32)}
\tabstart{lrrrrrr}
\tablabel{Method} & \tablabel{Br5292} & \tablabel{Br5595} & \tablabel{Adjacent} & \tablabel{Gap} & \tablabel{All six} & \tablabel{Near and same}\\
\midrule
PASTE 4 & 0.5534 & 0.7140 & 0.7618 & 0.3774 & 0.6337 & 0.6177\\
PASTE 4, spatial & 0.5923 & 0.8045 & 0.8388 & 0.4175 & 0.6984 & 0.6794\\
PASTE 256 & 0.5921 & 0.8076 & 0.8381 & 0.4232 & 0.6998 & 0.6809\\
PASTE 256, spatial & 0.5921 & 0.8075 & 0.8383 & 0.4229 & 0.6998 & 0.6811\\
NCC & 0.7498 & \textbf{0.8786} & \textbf{0.8954} & 0.6517 & 0.8142 & 0.7926\\
LLM & \textbf{0.8082} & 0.8707 & 0.8869 & \textbf{0.7444} & \textbf{0.8394} & \textbf{0.7964}\\
\tabend
\tnote{The model and NCC used \textit{MBP}, \textit{CUX2}, \textit{PCP4} and \textit{RELN}. \doi{10.1038/s41592-022-01459-6}{PASTE} used the same four genes or 256 variable genes per pair, with 201--250 bins per section and default or spatial initialization for rigid fits. All labeled moving spots count. Only the last column requires proximity. Bold marks column maxima.}

\mini{We redrew sections from \doi{10.1038/s41593-020-00787-0}{Maynard et al.} with layer labels from \doi{10.5281/zenodo.7591162}{Hu and Zhou} (\href{https://creativecommons.org/licenses/by/4.0/}{CC BY 4.0}).}

% --- E39 ---
\spage{39}{T10L}{Gene names change the predicted direction of insulin RNA}
\fitplate{179mm}{-1.60bp}{-5.13bp}
\artfig{\includegraphics[page=85,width=\platewidth]{Art/Plates.pdf}}
\captext{\textbf{a,b,}~UMAP of 3,696 \doi{10.1242/dev.173849}{mouse pancreatic cells} and smoothed spliced (S) and unspliced (U) RNA. Dashed lines show full-library \doi{10.1038/s41587-020-0591-3}{scVelo} fits. Gold in \textbf{b,c} marks 159 pre-endocrine cells. \textbf{c,}~Eight-gene directions projected with 30 neighbors. Numbers give mean cosines. The model saw eight extra markers. Deterministic scVelo used each page or the full library. \textbf{d,}~Maps show predicted changes for two hormone genes. Counts give rises among 159 cells. \textbf{e,}~Restoring 16 gene names at fixed S and row order raised cosine in 123 cells (teal) and lowered it in 36 (orange). \textbf{f,}~Reference shifts point toward the majority type among ten nearby $\alpha$ or $\beta$ cells, with ties assigned to $\alpha$. Reassignment averages destinations within branches at fixed starts. Splitting separates input and scoring counts and changes neighborhoods.}

\para{Rising insulin expression} The model predicted a rise in \textit{Ins2} in 8 cells with names hidden and 108 with names visible. The reference indicated 132 rises. Mean cosine rose on all six pages (two-sided sign flips by page, Holm-adjusted $P=0.125$ across four contrasts). Named S alone gave 0.568 for assigned destinations and 0.608 after reassignment. With stage cues, scores were 0.5918 on original counts and 0.5810 after splitting. Rescaled full-library scVelo gave 0.6041 and 0.5155, respectively.

% --- E40 ---
\spage{40}{T26b}{Gene identity helps predict RNA from open chromatin}
\fitplate{170mm}{-1.22bp}{-5.48bp}
\artfig{\includegraphics[page=86,width=\platewidth]{Art/Plates.pdf}}
\captext{\textbf{a,}~Five of 32 chromatin accessibility rows on page 6, with one column per group of 12 nuclei. Dot area indicates ATAC cuts per 100,000. Open circles mark zero. P extends 2~kb on either side of the transcription start site and F covers the remaining flank to 25~kb. Columns follow decreasing measured \textit{LST1} RNA. Numbers above identify input rows. Ties share the mean rank. \textbf{b,}~Dot area gives the absolute change in Spearman's $\rho$ across 16 groups per page. Teal marks gains with names. The cross denotes constant \textit{MS4A1} RNA. \textbf{c,}~Correlations averaged over eligible pages for each gene, then over eight genes. Bars show 95\% intervals from 10,000 paired bootstrap resamples of eight pages.}

\para{Two groups rich in \textit{LST1} RNA} On page 6, groups 15 and 2 had the most \textit{LST1} RNA. With gene codes, the model ranked them 15th and 16th. With names it ranked them first and second. Group 2 had accessible chromatin near \textit{S100A8} and \textit{FCER1G} despite having no proximal \textit{LST1} cuts. Group 12 had the strongest proximal \textit{LST1} signal and no detectable \textit{LST1} RNA. We show page 6 because it had the largest mean gain.

\para{Removing gene identities} In separate sessions we showed the model ATAC measurements for 128 groups from a second donor. We replaced the names of eight targets and eight other markers with codes, keeping group order fixed. Paired RNA supplied the reference ranks.

\para{Variation across genes} Names improved correlations on six of eight pages and in 38 of 63 gene--page pairs. Changes ranged from $-0.094$ for \textit{NKG7} to $+0.408$ for \textit{LST1}. Mean $\rho$ rose from 0.417 to 0.513 (gain 0.096, 95\% page bootstrap interval 0.022--0.172). Swapping conditions by page gave 16 of 256 differences at least this large in magnitude (two-sided $P=0.0625$).

\para{Predicting from related loci} Averaging accessibility percentiles for four related markers gave 0.491. Weighting that mean and the target locus equally gave 0.441. Ridge models trained on 111 paired groups from the first donor used sequencing depth and either log accessibility or its percentiles. They scored 0.511 and 0.517, respectively.

\tnote{We grouped and normalized 10x Genomics \href{https://www.10xgenomics.com/datasets/pbmc-from-a-healthy-donor-no-cell-sorting-3-k-1-standard-2-0-0}{3k unsorted} and \href{https://www.10xgenomics.com/datasets/10-k-human-pbm-cs-multiome-v-1-0-chromium-controller-1-standard-2-0-0}{10k PBMC Multiome} data under \href{https://creativecommons.org/licenses/by/4.0/}{CC BY 4.0}.}

% --- E41 ---
\spage{41}{T07C}{Phase references help locate cells in the cycle}
\fitplate{164mm}{-2.98bp}{-7.72bp}
\artfig{\includegraphics[page=87,width=\platewidth]{Art/Plates.pdf}}
\captext{\textbf{a,}~RNA levels by FUCCI phase, colored by approximate stage. \textbf{b,}~Phase increases clockwise from the top. Curves link FUCCI phase (outer ring) to the estimate (inner ring). Centers give mean circular errors. Black curves mark the smallest and largest errors with examples, 0.0003 and 0.4961 cycles. \textbf{c,}~At fixed RNA values, gene names were hidden (B) or shuffled (C). A plus sign marks eight reference profiles. Gray bands span errors up to 0.1 cycles, wrapping across zero.}

\para{Six donors} We set aside 192 cells (96 on S14 and E3) and sampled 24 induced pluripotent stem cells per donor from \doi{10.1101/gr.247759.118}{Hsiao et al.} For each donor we hid FUCCI and used the other five donors for RNA scaling and eight phase means (H--J).

\tabstart{lrrrlrrr}
\tablabel{Gene panel} & \tablabel{LLM} & \tablabel{$\leq$0.1 ($n$)} & \tablabel{Ridge} & \tablabel{Gene panel} & \tablabel{LLM} & \tablabel{$\leq$0.1 ($n$)} & \tablabel{Ridge}\\
\midrule
A\quad 21 genes from E16 & 0.185 & 55 & 0.153 & G\quad Five published genes & 0.173 & 57 & 0.135\\
B\quad A, names hidden & 0.203 & 48 & 0.153 & H\quad A with examples & 0.157 & 67 & 0.153\\
C\quad A, names shuffled & 0.249 & 25 & 0.153 & I\quad B with examples & 0.154 & 70 & 0.153\\
D\quad Abundance matches & 0.229 & 37 & 0.210 & J\quad G with examples & 0.140 & 77 & 0.135\\
E\quad High variation & 0.190 & 47 & 0.170 & K\quad A with stage cues & 0.179 & 59 & 0.153\\
F\quad Smoothed variation & 0.196 & 45 & 0.170 & L\quad Donor-trained selection & 0.169 & 56 & 0.174\\
\tabend
\tnote{Errors for the model and circular ridge are mean absolute distances in cycles. Counts give cells within 0.1 cycles. Distance weighting gave 0.1591 for H and 0.1405 for J. D--F use RPE1 ranks (E16). K adds stage cues. L and ridge use phase labels from the other five donors.}

\para{Adding phase references} Pairing the 21 genes with examples reduced error in every donor. Estimates moved closer to FUCCI in 83 cells and farther away in 61. Mean error fell by 0.0276 cycles (95\% interval 0.0209--0.0341, 10,000 paired donor resamples, Holm-adjusted $P=0.125$ across four planned comparisons).

\para{Five markers} Arranging five published genes and their reference profiles (J) in a circle reduced error from 0.1400 to 0.1369 cycles. Both layouts placed 77 cells within 0.1 cycles.

% --- E42 ---
\spage{42}{T01}{Ordering stages of forebrain repair from cell positions}
\fitplate{179mm}{-2.28bp}{-4.90bp}
\artfig{\includegraphics[page=88,width=\platewidth]{Art/Plates.pdf}}
\captext{\textbf{a,}~Regenerating axolotl telencephalon from \doi{10.1126/science.abp9444}{Wei et al.}, with the injury on the right. The first column maps 46,189 cells, one dot per cell. Numbers give section totals. Each expression column uses a common scale across days, recolored for display. \textbf{b,c,}~Letters identify the shuffled inputs in predicted order. Height gives the true day, revealed after scoring. Orange circles mark misplaced sections. Dashed lines show the correct order. The model saw all seven expression maps per day in \textbf{c}.}

\para{Separating early stages} The model ordered all 30 day pairs across three shuffles of the cell positions. Cell counts alone rose at every date. With 6,500 cells per section at a common scale, 45 of 50 pairs remained in order (\sgoto{2}). With expression maps, the model placed day 10 before days 2 and 5 in the second shuffle and reversed days 2 and 5 in the third, giving 27 of 30 correct pairs.

\para{Mapping local expression} We normalized each cell to 10,000 counts, took $\log(1+x)$ and averaged genes within each group. We divided the smoothed sum of these values by the cell count smoothed with the same Gaussian kernel. Each scale ends at the group's 99.5th percentile across sections.

% --- E43 ---
\spage{43}{T19}{Where does RNA accumulate during forebrain repair?}
\fitplate{170mm}{-1.60bp}{-5.33bp}
\artfig{\includegraphics[page=89,width=\platewidth]{Art/Plates.pdf}}
\captext{\textbf{a,}~\doi{10.1126/science.abp9444}{ARTISTA} inputs on days 2 and 20. Controls used the same rounded tables of eight rows and 16 columns. Gene groups follow Fig.~5d. \textbf{b,}~Cells at one scale, colored by the injury group mean $\log(1+\mathrm{count})$. \textbf{c,}~Bin shares on square-root color scales. Outlines mark bins at or above the indicated share. Percentages sum the eight columns right of the midline in \textbf{b}. \textbf{d,}~Scores across 12 maps. Bold marks the lowest mean Jensen--Shannon distances and highest top-13 overlap, splitting ties. Day rank places the true sequence among six orders.}

\para{The injured side} The model placed the peak \textit{ATF3} group share five days early (S46). Its distance was 0.3456 versus 0.3273 for the Schrödinger bridge. Cell count distances differed by 0.0004.

% --- E44 ---
\spage{44}{Seven tasks}{Which cues distinguish cells and tissue layers?}
\fitplate{170mm}{-3.23bp}{-9.73bp}
\artfig{\includegraphics[page=90,width=\platewidth]{Art/Plates.pdf}}
\captext{Arrows compare overall scores. Bars give changes for paired observations. Squares and circles show values for the first and second inputs. Smaller errors in \textbf{d,e} indicate improvement. \textbf{a,b,}~Gene names replaced codes in RNA and ATAC tables. In \textbf{b}, we averaged correlations across eligible pages of 16 groups (12 nuclei each), then over eight genes. \textbf{c,d,}~Dashed lines separate donors (192 spots) or mice (four moving sections per block). \textbf{e,}~Eight profiles from other donors supplemented 21 genes in 144 cells. \textbf{f,g,}~Two sets of 96 blood cells shared references. Shading in G19 marks the two changed assignments. \textbf{h,}~We converted spliced (S) and unspliced (U) RNA to percentiles.}

\para{RNA direction} For 159 pre-endocrine cells, gene names raised mean cosine on all six S pages (0.218 to 0.568). With S and U, percentiles lowered it on every page (0.472 to 0.321).

\para{Spatial context} Maps improved layer assignment in seven of eight sections. Coordinate summaries reduced registration error in five of eight mouse brain blocks.

\para{Protein abundance and cell identity} Only two cells had detectable \textit{CD19} RNA. Reference profiles raised $\rho$ for surface CD19 from 0.105 to 0.531 (S54). In the separate matching task, they changed two assignments in one quartet. Both remained incorrect, leaving 74 of 96 matches (\sgoto{49}).

% --- E45 ---
\spage{45}{T03E}{Following white matter across four cortical sections}
\fitplate{170mm}{-2.23bp}{-4.97bp}
\artfig{\includegraphics[page=91,width=\platewidth]{Art/Plates.pdf}}
\captext{\textbf{a,}~We independently rotated, scaled and shifted sections A, C and D of the graphical abstract. The model knew the order and wider REF--C gap. Coordinates give the mean spot position and four expression-weighted centers $(x,y)$ in plot units. Rings mark the center for each displayed gene. \textbf{b,}~We reserved layers L1--L6 and white matter (WM) for scoring. Percentages count nearby same-layer matches to REF. \textbf{c,}~Three transforms from one response. \textbf{d,}~Nearby same-layer matches among $n$ labeled source spots.}

\para{Selecting landmarks} Before seeing expression, the model ranked 12 distinct genes for human dorsolateral prefrontal cortex (Visium). Each occurred in at least 1\% of 47,681 spots across 12 sections. The four in \textbf{a} preceded \textit{HPCAL1}, \textit{SNAP25}, \textit{RORB}, \textit{GFAP}, \textit{CUX2}, \textit{CLDN5}, \textit{TLE4} and \textit{PLP1}. Each scale runs from zero to the pooled 99.5th percentile of $\log(1+\text{counts per 10,000})$.

\para{Tracking the \textit{MBP} band} A fresh session read all four sections. We applied $p'=o+sR_{\theta}(p-o)+(\Delta x,\Delta y)$ about $o=(500,500)$ on a 0--1,000 canvas with axes right and down. In A, a $30^\circ$ clockwise turn, scale 0.987 and shift moved the \textit{MBP} center from $(458.5,543.5)$ to $(486.7,528.7)$, near REF's $(486.4,520.6)$.

\para{From one section to another} The nearest labeled target had to share the layer within twice the target's median nearest-neighbor spacing. Agreement rose from 17.0\% to 61.4\% across 12 directions. A matched REF at 3,623/4,221 spots, versus 3,781/4,381 in reverse. The two displaced neighbors C and D reached 81.0\% on average. Pairwise normalized cross-correlation gave 48.0\% across all directions (\sgoto{38}).

\mini{We redrew \doi{10.1038/s41593-020-00787-0}{Maynard et al.} sections 151507--151510 (Br5292) with labels from \doi{10.5281/zenodo.7591162}{Hu and Zhou} (\href{https://creativecommons.org/licenses/by/4.0/}{CC BY 4.0}).}

% --- E46 ---
\spage{46}{T10}{Phase landmarks reveal falling RNA early in the cycle}
\fitplate{170mm}{-3.23bp}{-6.98bp}
\artfig{\includegraphics[page=92,width=\platewidth]{Art/Plates.pdf}}
\captext{\textbf{a,}~Fraction of RPE1 cells with negative RNA slopes or predicted falls in six equal intervals of the hidden FUCCI cycle. Shading marks the first interval for \textit{AURKB}. The model read named spliced (S) and unspliced (U) RNA without metabolic labels. A second view added eight ordered profiles and reordered cells. \textbf{b,}~Cosines with the eight-gene population slope. The 74 points above the diagonal favor the landmarks. \textbf{c,}~Circles mark plate means (07--10 from top, 24 cells each), lines their range and diamonds the overall mean. Zero calls earn half credit across 768 signs.}

\para{Seven early cells} All seven \textit{AURKB} slopes were negative. The model predicted seven rises without landmarks and seven falls with them. Mean cosine rose on every plate, from 0.371 to 0.634 overall.

\para{A population reference} In \doi{10.1126/science.aax3072}{Battich et al.} (GSE128365), 448 cells supplied landmarks and RNA scales. We used 472 other cells to fit periodic S curves for 30-, 45- and 60-minute pulses. Their mean slope at each test cell's FUCCI phase defined its reference. The model saw the first eight genes from E16 and four summaries of the other 16. The coverage screen included test cells.

\para{RNA layers and reference profiles} Distance and Gaussian weighting scored 0.682 and 0.687. Kernel ridge trained on 448 labeled cells gave 0.689. In 48 other cells with coded genes and eight profiles, S alone gave 0.557. Paired S and U gave 0.537 as a table and 0.470 as an image. Shuffling U gave 0.529 (\sgoto{59}).

\para{RNA kinetics} \doi{10.1038/s41587-020-0591-3}{scVelo} used 24 genes in 96 cells or 2,003 features in 1,071 cells, with 30 neighbors unless indicated. Only the total RNA control included metabolically labeled molecules. On standardized log-S, dynamical mode on the larger graph gave 0.135. Centering within plates gave $-0.003$ for that fit and 0.361 for the model without landmarks.

\mini{Unspliced \textit{AURKB} was constant in the 60-minute development group. We kept one test cell at the display cap.}

% --- E47 ---
\spage{47}{T10}{RNA direction in mouse stem cells depends on phase}
\fitplate{168mm}{-3.72bp}{-7bp}
\artfig{\includegraphics[page=93,width=\platewidth]{Art/Plates.pdf}}
\captext{\textbf{a,}~Each dot represents one mouse embryonic stem cell. Arrows compare means without and with mouse profiles. Each page showed 12 unlabeled cells, spliced (S) and unspliced (U) RNA for eight genes and four summaries of 16 others. We supplied no landmarks, eight human RPE1 profiles (\sgoto{46}) or three mouse gate means. \textbf{b,}~Bars show fractions by call. Rise and fall refer to the gate contrast. \textbf{c,}~Mean cosine by gate and across cells (All). Sign scores gene-level agreement (half credit for zero).}

\para{Opposite effects in G1} Mouse profiles raised mean cosine in G1 from $-0.108$ to 0.342. The model correctly called a fall in \textit{Top2a} in 26 of 34 cells, up from 14 without profiles. Correct calls for \textit{Pcna} fell from 20 to four. Predicting a decline in every gene gave 0.395 in G1 and $-0.531$ in S phase.

\para{Transfer between cell types} Across 96 cells, mean cosine was 0.070 without landmarks, 0.047 with human profiles and 0.207 with mouse profiles. Mouse profiles improved 53 predictions and worsened 43, with mean losses of 0.024 in S and 0.045 in G2/M.

\para{Direction within a gate} \doi{10.1038/nbt.3102}{Buettner et al.} sorted cells by DNA content (E-MTAB-2805). Of 279 cells reprocessed by \doi{10.1038/s41592-024-02471-8}{Lederer et al.}, 90 supplied scales and profiles and 93 supplied references. For each gate the reference direction was the next gate's mean standardized S minus the previous gate's mean (S phase minus G2/M for G1).

\para{Matching reference profiles} Nearest, distance-weighted and Gaussian matches to mouse profiles scored 0.115, 0.049 and 0.071. Human matches used one or three profiles per side. The known-gate control used development cells. With mouse profiles, the model exceeded ridge in 55 cells. With 90 labels, kernel ridge scored 0.163 and 15-neighbor averaging 0.160 (three ties scored zero).

\mini{Deterministic \doi{10.1038/s41587-020-0591-3}{scVelo} used $k$ neighbors and 24 genes in 96 cells or 2,005 genes in 186 cells. We retained all eight targets on the standardized log-S scale despite negative $R^2$ in every fit.}

% --- E48 ---
\spage{48}{Comparisons}{What do gene names, stains and tissue maps add?}
The same 192 cortical spots yielded 27 more correct layer assignments when the model could see the surrounding tissue. In the pancreas, naming the genes changed whether the model expected \textit{Ins2} RNA to rise or fall. These comparisons hold the biological targets fixed.

\subhead{Supplementary Table 1 \enspace Predictions for the same targets with two inputs}
\tabstart{llllrrl}
\tablabel{Question} & \tablabel{First view} & \tablabel{Second view} & \tablabel{Measure} & \tablabel{First} & \tablabel{Second} & \tablabel{Page}\\
\midrule
Islet identity & Top 20 transcripts & 32 markers & Correct of 96 & 53 & \textbf{95} & S12\\
Cycle progress & Brightfield & With H2B & Error (points) & 18.93 & \textbf{13.55} & S15\\
Endoderm stage & Marker bars & Marker modules & Kendall's $\tau_b$ & 0.729 & \textbf{0.767} & S17\\
RNA direction & Spliced RNA, codes & With gene names & Mean cosine & 0.218 & \textbf{0.568} & E39\\
Cortical layer & Marker table & With section maps & Correct of 192 & 129 & \textbf{156} & S28\\
RNA from ATAC & ATAC, codes & With gene names & Spearman's $\rho$ & 0.417 & \textbf{0.513} & E40\\
RNA across time & Endpoint rates & With cell counts & JS distance & 0.152 & \textbf{0.136} & S47\\
\tabend
\tnote{Bold marks the closer prediction. Cycle error is mean absolute error in percentage points. RNA direction uses a population reference for 159 pancreatic cells. ATAC measures chromatin accessibility. For three hidden dates, both scores use measured cell counts. Only the second input includes those counts. Smaller errors and Jensen--Shannon (JS) distances indicate closer agreement.}

\subhead{Supplementary Table 2 \enspace Predictions by the language model and comparison methods}
\tabstart{lll r l l}
\tablabel{Question} & \tablabel{Targets} & \tablabel{Measure} & \tablabel{LLM} & \tablabel{Comparison method and score} & \tablabel{Page}\\
\midrule
Development & 384 cells & Kendall's $\tau_b$ & 0.767 & Table DPT 0.688, full DPT 0.765 & E37\\
 & & & & First principal component 0.785 & E37\\
Anonymous S + U & 145 cells & Mean cosine & 0.1781 & scVelo 0.1776, full library 0.2958 & E60\\
Pancreas & 159 cells & Mean cosine & 0.5918 & Rescaled scVelo 0.6041 & E60\\
Split counts & 159 cells & Mean cosine & 0.5810 & Rescaled scVelo 0.5155 & E60\\
RPE1 & 96 cells & Mean cosine & 0.3710 & Deterministic scVelo 0.1165 & E57\\
Registration & 6 pairs & Same layer & 0.839 & Grid 0.769, NCC 0.814, PASTE 0.698 & E38\\
Joint alignment & 3 quartets & Near, same layer & 0.711 & NCC 0.692 & E38\\
Cell mixtures & 120 squares & Fraction RMSE & 0.102 & Nonnegative least squares 0.197 & E27\\
\tabend
\tnote{LLM, large language model. Table diffusion pseudotime (DPT) pooled the eight columns shown to the model. Full DPT used more cells and genes. The first principal component used 1,500 variable genes. For 145 pancreatic cells, scVelo used the same rounded spliced (S) and unspliced (U) RNA tables as the model or all 3,696 cells. For the other 159, it used the full library and rescaled each gene. The RPE1 input omitted phase examples. Normalized cross-correlation (NCC) aligned sections separately. PASTE used four genes, binned spots and spatial initialization. Lower root mean squared error (RMSE) indicates closer agreement.}

\para{Changing the evidence} Restoring gene names leaves the measured values intact. The islet panel changes which transcripts are shown. H2B fluorescence adds a signal from chromatin, and whole-section maps show how expression extends beyond each target's neighbors. In cortex, layers 4 and 5 accounted for 14 of the 27 additional correct calls (S30).

\para{Matching layers in space} In six section pairs, the nearest labeled spot had to share the source layer. In three quartets, it also had to lie within two target spot spacings. We scored every ordered pair, including pairs in which both sections moved (\sgoto{38} and \sgoto{45}).

\para{Separating counts in the pancreas} With stage cues, mean cosine for the model changed from 0.5918 to 0.5810 when different molecules supplied the input and reference. Rescaled scVelo changed from 0.6041 to 0.5155. Splitting also changed the neighborhoods for smoothing (\sgoto{60}). With an atlas of 3,392 other cells and different stage cues, mean cosine reached 0.6743 on unsplit counts (\sgoto{67}).

% --- E49 ---
\spage{49}{T25 and related tasks}{Matching blood cells within and across RNA classes}
\setlength{\parskip}{1.13mm}\fontsize{11.13}{15.10}\selectfont
Can surface proteins distinguish four blood cells with similar RNA profiles? The model matched all 48 cells in quartets spanning four RNA classes. When all four cells belonged to one class, it matched 26 of 48.

\fitplate{170mm}{0.00bp}{-8.73bp}
\artfig{\includegraphics[page=94,width=\platewidth]{Art/Plates.pdf}}
\captext{\textbf{a,b,}~Columns group four cells from different RNA classes (\textbf{a}) or one class (\textbf{b}). Rows follow the RNA table. Each antibody profile was used once. Circles give the partner (A--D) if both methods were correct. L or R marks a match by the model or ridge alone. For joint errors, $=$ and $\ne$ mark the same or different partners.}

\para{Resolving individual cells} The model saw no paired examples. Ridge regression trained on 4,158 cells from another library matched 48 mixed-class and 26 single-class cells. The methods chose the same partner for 77 cells, including 68 correct assignments. All 19 disagreements came from single-class quartets. Each method recovered six matches the other missed, and for seven cells they chose different wrong partners. The model solved 16 of 24 quartets in full and ridge solved 15.

\para{Adding references} Eight paired profiles changed the assignments for rows 2 and 4 of G19. Both remained incorrect. The model recovered the same 74 cells with the references (S55).

\subhead{Distinguishing cell types, neighboring sections and developmental stages}
\para{T06 \enspace Islet identity} The $\alpha$ cell GSM2159444 expressed the pancreatic polypeptide (PP) markers \textit{SPOCK1} and \textit{SLC6A4}. Given 32 ungrouped markers, the model and a nearest-centroid classifier trained on other donors called it a PP cell. Each identified the other 95 cells correctly (macro F1, 0.9896, S12).

\para{T15 \enspace Cortical neighbors} On the first shuffle for each donor, the model and grid matching recovered all four adjacent pairs. Both ordered Br5292 correctly and interchanged sections 151669 and 151670 in Br5595 (S11).

\para{T33 \enspace Adipogenic induction} The model identified the day-2 Live-seq profile in nine of nine pairs from a heatmap. Stage centroids, nearest neighbors ($k=1,5$) and ridge regression recovered all nine. Barcodes confirmed eight same-cell pairs in the source study (S19).

\subhead{RNA direction and reconstruction of missing tissue maps}
\tabstart{lllrr}
\tablabel{Test} & \tablabel{Measure} & \tablabel{Comparison method} & \tablabel{Model} & \tablabel{Comparator}\\
\midrule
T10\quad Pancreas & Mean cosine & scVelo, same tables & 0.178103 & 0.177591\\
T10\quad RPE1 & Mean cosine & Nearest profile by cosine & 0.633604 & 0.633553\\
T18\quad Brain atlas & Mean Dice & Signed distance, empty $-6$ & 0.858276 & 0.858159\\
T19\quad Forebrain & JS distance & Mean of endpoints & 0.284152 & 0.283859\\
\tabend
\tnote{Higher cosine or Dice and lower Jensen--Shannon (JS) distance indicate closer agreement. The pancreas comparison used 145 cells and deterministic scVelo (S25). T18 averages five regions over 112 hidden planes (S43). T19 covers four signals on days 5, 10 and 15 (\sgoto{35}, \sgoto{43}).}

\para{T10 \enspace Cell-cycle landmarks} With eight RPE1 profiles, the model tracked the population slope more closely than the nearest profile in 37 cells and less closely in 59. It called falling \textit{AURKB} in all seven cells in the first phase interval (\sgoto{46}).

% --- E50 ---
\spage{50}{T34}{Can local RNA reveal a direction in space?}
A simulation supplied a known direction. In embryos, we compared predictions with an RNA field fitted to mouse neural tissue and with nuclear motion recorded in living nematodes.

\fitplate{170mm}{0.00bp}{-7.97bp}
\artfig{\includegraphics[page=95,width=\platewidth]{Art/Plates.pdf}}
\captext{\textbf{a,}~First layered and radial neighborhoods at each noise level. Angles compare predicted and imposed directions in 3D. \textbf{b,}~Predictions and TopoVelo estimates for 48 regions among 10,432 spots in the brain and neural tube of one E9.0 mouse embryo. \textbf{c,}~Four-frame displacements in six \textit{C. elegans} embryos. Arrows in \textbf{a--c} have unit length before projection. \textbf{d,}~Frames $-4$ to 0 informed the forecast for nucleus E1-01 at frame $+4$.}

\tabstart{llrlr}
\tablabel{Reference} & \tablabel{Measure} & \tablabel{LLM} & \tablabel{Comparison} & \tablabel{Score}\\
\midrule
48 imposed directions & Cosine & 0.9570 & Local least squares & 0.9566\\
48 TopoVelo directions & Cosine & 0.0348 & Local projection & 0.0155\\
75 nuclear displacements & Cosine & 0.0983 & Six neighbors & 0.0701\\
83 nuclear endpoints & Error ($\mu$m) & 1.4422 & Ridge regression & 1.3542\\
\tabend
\tnote{Signed 3D cosine ranges from $-1$ (opposite) to 1 (aligned). Error is the mean distance to the observed endpoint. We weighted the six embryos equally and used nominal microscope spacing for lengths in \textbf{c,d} and the table.}

\para{RNA gradients} The model read spliced and unspliced counts for five genes at the center and spliced counts at eight neighbors. All 48 angles were acute (median, $10.0^\circ$). In mouse tissue, predictions from eight genes and a six-sector diagram formed acute angles with the fitted field in 23 of 48 regions.

\para{Nuclear motion} One of 84 nuclei divided. Eight moved less than $0.5\,\mu$m after registration and contributed only to endpoint error. Of 75 larger steps, 44 formed acute angles with the predictions. Keeping nuclei stationary gave a smaller mean error ($1.3557\,\mu$m) than the model.

\mini{We redrew the mouse \doi{10.6084/m9.figshare.28516139.v2}{RNA} and \doi{10.6084/m9.figshare.28516184.v1}{field} data of \doi{10.1038/s41587-025-02688-8}{Gu et al.} (\href{https://creativecommons.org/licenses/by/4.0/}{CC BY 4.0}) and added model predictions. Nuclear positions come from \href{https://epic.gs.washington.edu/}{EPIC} (Murray et al., \doi{10.1038/nmeth.1228}{Nature Methods} and \doi{10.1101/gr.131920.111}{Genome Research}).}

% --- E51 ---
\spage{51}{T35}{Can sparse RNA reveal a double-positive sorting gate?}
\fitplate{170mm}{-3.48bp}{-8.98bp}
\artfig{\includegraphics[page=96,width=\platewidth]{Art/Plates.pdf}}
\captext{\textbf{a,}~Mouse lymph node events sorted for T-cell receptor $\beta$ (TCR$\beta$), CD11c or both. Dot area gives the fraction with detectable RNA and color the mean count on a $\log(1+x)$ scale. Gray marks zeros. \textbf{b,}~Lines join matched pairs ordered by the score for the double positive. Red outlines mark higher scores for controls. Dashes mark 50\%. \textbf{c,}~AUROC compares all 576 positive--control combinations per replicate. Intervals span the middle 95\% of 10,000 bootstrap samples of matched pairs drawn within control gates.}

\para{Two marker groups} At a depth of 700 counts, 11 of 24 double positives in replicate 4 and 16 of 24 in replicate 2 had detectable RNA from both marker groups in \textbf{a}. We matched controls by library size and number of detected genes. After subsampling, the model saw 12 marker counts per event and gate means from 192 events in replicate 1. Four pages of 12 events kept matched partners apart.

\para{Ranking and detection} The model ranked the double positive higher in 22 of 24 pairs in each replicate. AUROC was 0.8932 in replicate 4 and 0.8837 in replicate 2. The gains over nearest centroid were 0.168 (paired 95\% interval, 0.059 to 0.280) and 0.047 ($-0.040$ to 0.150). At a 50\% cutoff, the model identified 10 positives and 24 controls in replicate 4 and 15 positives and 21 controls in replicate 2.

\para{Control gates} Replicate 2 shared a sequencing batch with replicate 1 and had only TCR$\beta$ controls (\sgoto{54}). Each plate carried one gate, so plate effects could contribute to the rankings. The sorting gate does not establish physical contact.

\mini{PIC-seq, PBS at 48 h. \doi{10.1038/s41587-020-0442-2}{Giladi et al.}, \href{https://www.ncbi.nlm.nih.gov/geo/query/acc.cgi?acc=GSE135382}{GSE135382}. A separate \doi{10.1038/s41587-022-01483-z}{CosMx lung tumor} analysis tested adjacency in segmented images. From RNA, the model paired cells sharing a boundary in 41 of 64 quartets across four specimens. RNA distance scored 41 points, including four half-credit ties.}

% --- E52 ---
\spage{52}{T36}{PD-L1 and PD-1 across human tonsil boundaries}
\fitplate{168mm}{0bp}{-3bp}
\artfig{\includegraphics[page=97,width=\platewidth]{Art/Plates.pdf}}
\captext{\textbf{a,}~Visium RNA counts per million on gene-specific log scales. \textbf{b,}~Arrows show measured direction in 128 disjoint windows as oriented for the model. Red marks disagreement with F. Right means AB exceeds BA. AB multiplies mean PD-L1 in Ai by mean PD-1 in Bi. BA swaps strips. \textbf{c,}~Numbers give each protein's share in each of four eight-spot strips. \textbf{d,}~Direction scores the larger product, with AUROC for AB exceeding BA. Inner compares AB plus BA with the sum for Ao and Bo. Ties earn half credit (\sgoto{65}). \textbf{e,}~Ribbon widths count windows between distinct RNA profiles. Color marks the measured PD-L1 side and the tip the PD-1 side. Numbers give direction scores by profile pair. Bars show the fraction earned.}

\para{Epithelial and B-cell markers} All 13 boundaries between \textit{KRT5} and B-cell profiles favored PD-L1 on the \textit{KRT5} side. RNA maps, a table and histology (F) identified 12. The arrows summarize protein co-abundance across multicellular spots.

\mini{10x Genomics Visium human tonsil, \href{https://www.10xgenomics.com/datasets/gene-protein-expression-library-of-human-tonsil-cytassist-ffpe-2-standard}{standard} and \href{https://www.10xgenomics.com/datasets/visium-cytassist-gene-and-protein-expression-library-of-human-tonsil-with-add-on-antibodies-h-e-6-5-mm-ffpe-2-standard}{add-on} sections. Cropped, reoriented and recolored under \href{https://creativecommons.org/licenses/by/4.0/}{CC BY 4.0}.}

% --- E53 ---
\spage{53}{T37}{When will two cell cycle reporters cross?}
\fitplate{159mm}{-1.98bp}{-7.97bp} \artfig{\includegraphics[page=98,width=\platewidth]{Art/Plates.pdf}}
\captext{\textbf{a,b,}~Brightfield and H2B images of RPE1 cells 1, 4 and 6 align with four hourly FUCCI readings per channel (A and B, 0--100). Shading marks the forecast. \textbf{c,}~MCF7 forecasts with available measurements. Axes show nuclear means multiplied by 10,000 on a $\log_{10}(1+x)$ scale. Complete required both follow-ups. History used only prior measurements for selection. \textbf{d,}~Mean absolute error (MAE) and root mean squared error (RMSE) for cells with both follow-ups ($n$ in parentheses). Bold marks minima in FUCCI units for RPE1 and scaled intensities for MCF7.}

\para{A close crossing} In RPE1 cell 6, the model expected A to lead at both hours. B still led at 1 h (69.6 versus 69.4), but A led by 29.9 points at 2 h. Adding images reduced the error for 16 cells and increased it for 16. MAE was 2.30 with the table alone and 2.44 with images.

\para{Cdt1 and Geminin} RPE1 scaling may use the full track. For MCF7 we used a fixed scale per frame. Each page showed four examples and four hourly readings for each of eight cells. Nearest neighbors and ridge used 262 RPE1 tracks or 863 MCF7 lineages from acquisition 230.

\para{Selection at time zero} On 32 complete tracks in acquisition 233, MAE was 94.79 for the model, 177.25 for the last reading and 101.74 for linear extrapolation (model minus linear, 95\% interval from four wells, $-13.14$ to 1.02). All 32 cells selected solely by history remained trackable. Here linear extrapolation gave the lowest MAE (144.72 versus 173.79). In 223, 29 of 32 cells selected by history remained at 1 h and 28 at 2 h (\sgoto{54}).

\para{Abrupt changes} In H4/Q1, Geminin fell from 6,264 to 1.1 in an hour. The forecast was 6,540. This cell contributed 59.8\% of the model's absolute error in the history sample from 233. In H7/Q7, Geminin rose from 4,140 to 5,788 in two hours, close to the forecast of 5,890. This cell accounted for 96.9\% of the net gain over carrying values forward in the history sample from 223.

\mini{We cropped frames from \doi{10.5281/zenodo.14774038}{Leger et al.} and replotted measurements from \doi{10.5281/zenodo.8143826}{Heldring et al.} Both sources use \href{https://creativecommons.org/licenses/by/4.0/}{CC BY 4.0}.}

% --- E54 ---
\spage{54}{T34, T35, T37}{RNA gradients, immune markers and cell cycles}
In fly embryos, ten gene maps raised the mean cosine for regional RNA changes from 0.0836 to 0.2860 over two repeat readings per format. Histograms without coordinates gave 0.2612 in one reading. After subtracting each gene's mean change across regions, maps and tables gave similar scores (0.0815 and 0.0861).

\subhead{T34 \quad Can RNA and nuclear positions predict change?}
\tabstart{llrlrlr}
\tablabel{Target ($n$)} & \tablabel{Measure} & \tablabel{LLM} & \tablabel{Method} & \tablabel{Score} & \tablabel{Alternative} & \tablabel{Score}\\
\midrule
Mouse field (48) & Cosine & \textbf{0.0348} & \doi{10.1038/s41592-024-02303-9}{CellRank 2} & $-0.1580$ & \doi{10.1038/s41587-020-0591-3}{scVelo} & $-0.1496$\\
Fly RNA (36) & Cosine & 0.2860 & scVelo, genes & $-0.1155$ & scVelo, XYZ & \textbf{0.3784}\\
Zebrafish (100) & Error ($\mu$m) & 2.3202 & \doi{10.1038/s41592-022-01507-1}{TrackMate} & 3.0725 & Mean slope & \textbf{2.2427}\\
Zebrafish (95) & Cosine & 0.5066 & TrackMate & 0.3636 & Mean slope & \textbf{0.5492}\\
\tabend

\tnote{Bold marks the highest cosine or lowest error per row. The mouse reference is a fitted TopoVelo field. Fly scores compare ten-gene vectors of spliced RNA changes between \href{https://github.com/aristoteleo/spateo-viewer/tree/4b9552b7f1e67df5532104ab538a2a6a553ff83c/stviewer/assets/dataset}{two embryos} at 7--8 and 8--9 h. Zebrafish error is distance to the observed position at 3 min in one movie. Cosine includes steps of at least 1\,$\mu$m.}

\para{Spatial information} In mouse neural tissue, the model saw eight genes and a diagram. CellRank and scVelo used 247 genes. CellRank scored higher with spatial moments and scVelo with supplied moments ($-0.1635$ with spatial moments). In flies, deterministic scVelo scored $-0.1155$ on a ten-gene graph. A 3D spatial graph gave 0.0781 on the log scale and 0.3784 with pooled velocities, above both the repeat mean and the first map reading (0.3348, \sgoto{61}). A residual from unspliced and spliced counts gave 0.1831.

\para{Nuclear motion} In zebrafish, withholding \textit{her1} from all six scans gave an error of 2.3474\,$\mu$m and cosine of 0.4878. TrackMate used its default filter on linked positions. Setting its radius to half the root mean square of past step lengths and averaging target and neighbor forecasts gave 2.3458\,$\mu$m and 0.5072. Averaging the two linear slopes gave the lowest error.

\subhead{T35 \quad How does the single-positive control gate affect ranking?}
\tabstart{llrrrr}
\tablabel{Replicate} & \tablabel{Control gate} & \tablabel{LLM} & \tablabel{Nearest centroid} & \tablabel{\doi{10.1016/j.cels.2018.11.005}{Scrublet}} & \tablabel{\doi{10.1016/j.cels.2019.03.003}{DoubletFinder}}\\
\midrule
4 & TCR$\beta$ or CD11c & \textbf{0.8932} & 0.7257 & 0.7934 & 0.6693\\
2 & TCR$\beta$ only & 0.8837 & 0.8368 & 0.5868 & \textbf{0.9358}\\
\tabend

\tnote{AUROC for 24 double positives and 24 controls per PIC-seq replicate (\sgoto{51}). Scrublet and DoubletFinder used all eligible raw profiles within each replicate. Bold marks the highest AUROC per row.}

DoubletFinder ranked double positives above TCR$\beta$ controls with similar AUROC in both replicates (0.9340 and 0.9358). Against CD11c controls in replicate 4, its AUROC was 0.4931.

\subhead{T37 \quad Two fluorescent signals one and two hours ahead}
\tabstart{lrrrrrrrr}
\tablabel{Selection} & \tablabel{$n$} & \tablabel{LLM} & \tablabel{Last} & \tablabel{Linear} & \tablabel{\doi{10.1287/mnsc.31.10.1237}{Holt}} & \tablabel{\doi{10.1038/344734a0}{Simplex}} & \tablabel{Change} & \tablabel{\doi{10.1098/rsta.1994.0106}{S-map}}\\
\midrule
Complete 233 & 32 & \textbf{94.79} & 177.25 & 101.74 & 104.99 & 208.89 & 121.94 & 144.86\\
Complete 223 & 32 & \textbf{71.92} & 80.31 & 85.59 & 82.64 & 81.54 & 74.69 & 86.45\\
History 233 & 32 & 173.79 & 223.54 & \textbf{144.72} & 166.52 & 216.73 & 181.28 & 249.19\\
History 223 & 28 & \textbf{38.78} & 71.06 & 52.45 & 55.31 & 55.58 & 51.24 & 53.76\\
\tabend

\tnote{Mean absolute error for MCF7 Cdt1 and Geminin, in units of nuclear mean intensity multiplied by 10,000. Complete required full follow-up at selection. History used only earlier observations. Both score cells observed at both hours. Bold marks minima.}

Last carries the final reading forward. Linear extrapolates the trend and Holt damps it. Simplex and S-map used 863 histories from acquisition 230. Change applies Simplex to increments. On the 32 complete tracks in each acquisition, the model improved on the last value for 22 cells in 233 and 21 in 223 (\sgoto{53}).

% --- E55 ---
\spage{55}{T39}{Which tissue block has the stronger ion signal?}
\fitplate{179mm}{-2.47bp}{-4.5bp}
\artfig{\includegraphics[page=99,width=\platewidth]{Art/Plates.pdf}}
\captext{\textbf{a,}~Mouse brain histology, mass spectrometry pixels and Visium RNA maps. Boxes mark the same seven pairs. Red triangles point to the destination block. \textbf{b,c,}~Both sets of three peaks use the same 61 pairs. In a separate region, we selected peaks by how well ridge regression predicted ion changes from RNA or by agreement between pixel subsets. One comparison added ten gene maps to summary statistics and four RNA-matched examples. A control averaged the four measured changes. \textbf{c,d,}~Lines join adjacent blocks at array positions. Larger dots mark stronger signals. Color counts correct choices in two readings with 73 examples in brain or the compact table in tumors. \textbf{e,f,}~Balanced accuracy averages recall for rises and falls in randomized pair order, weighting peaks, readings and patients equally. Dots in \textbf{f} follow the patient colors in \textbf{d}. Vertical marks give means.}

\para{Two sets of brain peaks} The compact table linked RNA changes in ten groups of six genes to ion signals. Adding all 73 examples raised balanced accuracy from 0.5947 to 0.6481 on the ridge-selected peaks and from 0.5524 to 0.6065 on the reliability-selected peaks. \doi{10.1038/s41592-021-01264-7}{Tangram} transferred intensities from absolute RNA profiles and scored 0.6312 and 0.5552, respectively. Averaging four examples gave 0.6166 on the reliability panel.

\para{An ion gradient in four tumors} Using patient R114 as reference, we tested the 48 largest RNA contrasts per clear cell renal carcinoma. The compact table scored 0.5776, all 103 examples 0.5722, \doi{10.1016/j.cell.2019.05.031}{Seurat} 0.5083 and Tangram 0.5023. For $m/z$ 195.051, compact scores ranged from 0.6389 to 0.7460.

\mini{Adapted from \doi{10.5281/zenodo.17246900}{Causer, SpaMTP} and \doi{10.5281/zenodo.14986870}{Tian, SpatialMETA} (\href{https://creativecommons.org/licenses/by/4.0/}{CC BY 4.0}). We cropped maps and restored pair orientations. The Y7 RNA denominator excludes 197 genes outside the panels.}

% --- E56 ---
\spage{56}{T10}{Which genes rise as a cell moves through its cycle?}
Both readings of the same RPE1 cell gave the right sign for seven genes and missed \textit{PCNA}. With eight ordered profiles, the model predicted larger rises in \textit{TOP2A} and \textit{AURKB}. The cosine rose from 0.5809 to 0.7747.

\fitplate{170mm}{0.00bp}{-3.98bp}
\artfig{\includegraphics[page=100,width=\platewidth]{Art/Plates.pdf}}
\captext{\textbf{a,}~Cell\_04238, plate 07. Set N showed spliced (S) and unspliced (U) RNA for eight named genes and four marker summaries. Set R added eight profiles ordered by phase. Ten units equal one standard deviation in the development set, with values clipped at $\pm30$. Bars show components of unit vectors. We fitted curves to 472 other cells and read the slopes at each test cell's hidden FUCCI phase. \textbf{b,}~One dot per cell per method. Circles identify the cell in \textbf{a}. Gaussian matching used the same eight profiles as R. Deterministic scVelo used 96 cells and 30 neighbors. \textbf{c,}~Each dot compares the same pancreatic cell before and after splitting counts. Diamonds mark the 52 cells for which the closer method changed.}

\subhead{Four prespecified comparisons in 159 mouse pancreatic cells}
\tabstart{lrrrr}
\tablabel{First input minus second} & \tablabel{Original} & \tablabel{First higher} & \tablabel{Split} & \tablabel{First higher}\\
\midrule
Percentiles minus mean scaling, S and U & $-0.1507$ & 34/159 & $-0.1666$ & 37/159\\
S alone minus S and U & $+0.0962$ & 112/159 & $+0.1357$ & 112/159\\
Gene names minus codes, S alone & $+0.3504$ & 123/159 & $+0.4187$ & 137/159\\
Gene names minus codes, S and U percentiles & $+0.0392$ & 84/159 & $+0.0558$ & 92/159\\
\tabend
\tnote{Columns give the mean difference in cosine and the number of cells with a higher cosine under the first input. We scored each prediction against the shift in S toward a nearby $\alpha$- or $\beta$-cell mean. The split used separate molecules for input and scoring and changed both the depth estimates and the neighborhoods used for smoothing.}

\para{Recognizing an endocrine branch} Stage and branching cues raised mean cosine over S alone by 0.0237 with original counts and 0.0133 with split counts. Panel \textbf{c} compares these predictions with rescaled scVelo fitted to 3,696 cells. After splitting, the LLM became the closer predictor in 36 cells and scVelo in 16.

\mini{E57--E60 give 87 comparisons in \doi{10.1126/science.aax3072}{RPE1}, mouse stem cells, \doi{10.1242/dev.173849}{mouse pancreas} and simulations, including \doi{10.1038/s41587-020-0591-3}{scVelo} fits.}

% --- E57 ---
\spage{57}{T10}{Reading RNA changes across the human cell cycle}
Which genes are gaining transcripts? For 96 RPE1 cells (Fig.~2i), we scored eight predicted changes against slopes at each cell's hidden FUCCI phase. We fitted the curves to 472 other cells.
\begingroup
\definecolor{pairedA}{HTML}{147F7D}
\definecolor{pairedB}{HTML}{AA607E}
\definecolor{pairedTie}{HTML}{C6D1D6}
\newcommand{\pairsign}[3]{\raisebox{.55pt}{\textcolor{pairedA}{\rule{#1mm}{4.2pt}}\textcolor{pairedTie}{\rule{#2mm}{4.2pt}}\textcolor{pairedB}{\rule{#3mm}{4.2pt}}}}
\tabstart{lrrcr}
\tablabel{Model input or comparison method} & \tablabel{Mean cosine} & \tablabel{Difference} & \tablabel{By cell} & \tablabel{LLM closer}\\
\midrule
\tablabel{LLM, named spliced and unspliced RNA} & \tablabel{0.3710} & & & \\
\enspace scVelo deterministic, 96 cells, $k=30$ & 0.1165 & $+$0.2546 & \pairsign{12.3958}{0.0000}{4.6042} & 70/96\\
\enspace scVelo stochastic, 96 cells, $k=30$ & 0.1181 & $+$0.2529 & \pairsign{12.3958}{0.0000}{4.6042} & 70/96\\
\enspace scVelo dynamical, 96 cells, $k=30$ & $-$0.2054 & $+$0.5765 & \pairsign{13.2812}{0.0000}{3.7188} & 75/96\\
\enspace scVelo deterministic, 96 cells, $k=10$ & 0.0370 & $+$0.3340 & \pairsign{13.1042}{0.0000}{3.8958} & 74/96\\
\enspace scVelo deterministic, 1,071 cells, $k=30$ & 0.0452 & $+$0.3258 & \pairsign{12.9271}{0.0000}{4.0729} & 73/96\\
\enspace scVelo stochastic, 1,071 cells, $k=30$ & 0.0276 & $+$0.3435 & \pairsign{12.9271}{0.0000}{4.0729} & 73/96\\
\enspace scVelo dynamical, 1,071 cells, $k=30$ & 0.1353 & $+$0.2358 & \pairsign{12.3958}{0.0000}{4.6042} & 70/96\\
\enspace scVelo deterministic, 1,071 cells, total RNA, $k=30$ & 0.1184 & $+$0.2526 & \pairsign{12.5729}{0.0000}{4.4271} & 71/96\\
\enspace All genes rising & 0.0944 & $+$0.2766 & \pairsign{11.8646}{0.0000}{5.1354} & 67/96\\
\enspace All genes falling & $-$0.0944 & $+$0.4654 & \pairsign{12.2188}{0.0000}{4.7812} & 69/96\\
\enspace Return to the mean & $-$0.0676 & $+$0.4386 & \pairsign{13.8125}{0.0000}{3.1875} & 78/96\\
\enspace U minus S & $-$0.0236 & $+$0.3946 & \pairsign{13.8125}{0.0000}{3.1875} & 78/96\\
\enspace Regression residuals from each 12-cell table & $-$0.0017 & $+$0.3728 & \pairsign{13.4583}{0.0000}{3.5417} & 76/96\\
\midrule
\tablabel{LLM, same RNA plus eight ordered profiles} & \tablabel{0.633604} & & & \\
\enspace LLM without ordered profiles & 0.3710 & $+$0.2626 & \pairsign{13.1042}{0.0000}{3.8958} & 74/96\\
\enspace Nearest profile by Euclidean distance & 0.6219 & $+$0.0117 & \pairsign{6.7292}{0.0000}{10.2708} & 38/96\\
\enspace Nearest profile by cosine & 0.633553 & $+$0.000051 & \pairsign{6.5521}{0.0000}{10.4479} & 37/96\\
\enspace Nearest profile by correlation & 0.6239 & $+$0.0097 & \pairsign{7.7917}{0.0000}{9.2083} & 44/96\\
\enspace Distance-weighted profiles & 0.6819 & $-$0.0483 & \pairsign{6.3750}{0.0000}{10.6250} & 36/96\\
\enspace Gaussian-weighted profiles & 0.6867 & $-$0.0531 & \pairsign{6.7292}{0.0000}{10.2708} & 38/96\\
\enspace Linear ridge regression, 448 cells & 0.6699 & $-$0.0363 & \pairsign{6.5521}{0.0000}{10.4479} & 37/96\\
\enspace Mean of 15 nearest neighbors among 448 cells & 0.6250 & $+$0.0086 & \pairsign{7.4375}{0.0000}{9.5625} & 42/96\\
\enspace Kernel ridge regression, 448 cells & 0.6887 & $-$0.0551 & \pairsign{6.3750}{0.0000}{10.6250} & 36/96\\
\tabend
\endgroup
\tnote{Each bold row gives the model's mean cosine with the eight-gene reference. Differences equal that mean minus each comparison mean, calculated before rounding. Teal marks cells with higher cosine for the model, plum for the comparator. The last column counts cells in teal.}
\para{Reading a cell without examples} Each table showed 12 cells, with spliced (S) and unspliced (U) RNA for eight named genes and four summaries of 16 other genes. For each cell, the model returned eight signed grades from $-4$ to $+4$. The four plate means were 0.300, 0.528, 0.223 and 0.434. Deterministic scVelo with 30 neighbors in the same 96 cells gave 0.070, 0.229, 0.042 and 0.125. The model's mean exceeded that of every scVelo fit on each plate.

\para{The effect of eight landmarks} We added eight phase profiles from 448 cells and reshuffled the queries. Gains in mean cosine ranged from 0.084 to 0.458 across plates. The predictions moved closer to the reference in 74 of 96 cells. Gaussian weighting of the same profiles gave 0.6867, and kernel ridge regression trained on all 448 cells gave 0.6887. E46 shows individual gene calls and E49 compares the nearest profile with the model.

\para{Putting scVelo on the same scale} scVelo used unrounded values for 24 genes in 96 cells or 2,003 features in 1,071 cells. Only the total RNA fit included metabolically labeled molecules. Here $k$ counts neighbors. For the 96-cell deterministic fit with $k=30$, we divided each residual by $(1+M_s)\sigma$, where $M_s$ is smoothed normalized S and $\sigma$ is the standard deviation of log-transformed S for that gene and pulse duration in the 448 cells.

% --- E58 ---
\spage{58}{T10}{Mouse profiles reveal a shift in G1}
The same 96 mouse embryonic stem cells appeared in three sets of tables. One gave spliced (S) and unspliced (U) RNA alone. We added three mouse profiles to the second set and eight human RPE1 profiles to the third. The largest change came in G1.
\begingroup
\definecolor{pairedA}{HTML}{147F7D}
\definecolor{pairedB}{HTML}{AA607E}
\definecolor{pairedTie}{HTML}{C6D1D6}
\newcommand{\pairsign}[3]{\raisebox{.55pt}{\textcolor{pairedA}{\rule{#1mm}{4.2pt}}\textcolor{pairedTie}{\rule{#2mm}{4.2pt}}\textcolor{pairedB}{\rule{#3mm}{4.2pt}}}}
\tabstart{lrrcr}
\tablabel{Model input or comparison method} & \tablabel{Mean cosine} & \tablabel{Difference} & \tablabel{By cell} & \tablabel{LLM closer}\\
\midrule
\tablabel{LLM, named S and U alone} & \tablabel{0.0696} & & & \\
\enspace All genes rising & $-$0.1281 & $+$0.1977 & \pairsign{10.9792}{0.0000}{6.0208} & 62/96\\
\enspace All genes falling & 0.1281 & $-$0.0584 & \pairsign{8.5000}{0.0000}{8.5000} & 48/96\\
\enspace Return to the mean & 0.0463 & $+$0.0233 & \pairsign{8.3229}{0.0000}{8.6771} & 47/96\\
\enspace U minus S & 0.0637 & $+$0.0059 & \pairsign{9.2083}{0.0000}{7.7917} & 52/96\\
\enspace Rule based on replication and mitosis markers & 0.0116 & $+$0.0580 & \pairsign{9.2083}{0.0000}{7.7917} & 52/96\\
\enspace Deterministic scVelo, 96 cells, 30 neighbors & $-$0.0315 & $+$0.1011 & \pairsign{9.7396}{0.0000}{7.2604} & 55/96\\
\enspace Deterministic scVelo, 96 cells, 10 neighbors & $-$0.0437 & $+$0.1134 & \pairsign{9.9167}{0.0000}{7.0833} & 56/96\\
\enspace Deterministic scVelo, 186 cells, 30 neighbors & $-$0.0310 & $+$0.1007 & \pairsign{9.3854}{0.0000}{7.6146} & 53/96\\
\midrule
\tablabel{LLM, S and U plus three mouse profiles} & \tablabel{0.2073} & & & \\
\enspace LLM without ordered profiles & 0.0696 & $+$0.1377 & \pairsign{9.3854}{0.0000}{7.6146} & 53/96\\
\enspace Nearest profile by Euclidean distance & 0.1146 & $+$0.0927 & \pairsign{9.2083}{0.0000}{7.7917} & 52/96\\
\enspace Nearest profile by cosine & 0.1446 & $+$0.0627 & \pairsign{9.0312}{0.0000}{7.9688} & 51/96\\
\enspace Nearest profile by correlation & 0.1409 & $+$0.0664 & \pairsign{8.8542}{0.0000}{8.1458} & 50/96\\
\enspace Distance-weighted profiles & 0.0493 & $+$0.1580 & \pairsign{10.8021}{0.0000}{6.1979} & 61/96\\
\enspace Gaussian-weighted profiles & 0.0714 & $+$0.1359 & \pairsign{10.8021}{0.0000}{6.1979} & 61/96\\
\enspace Linear ridge regression, 90 cells & 0.1696 & $+$0.0377 & \pairsign{9.7396}{0.0000}{7.2604} & 55/96\\
\enspace Mean of 15 nearest neighbors among 90 cells & 0.1597 & $+$0.0476 & \pairsign{8.1458}{0.0000}{8.8542} & 46/96\\
\enspace Kernel ridge regression, 90 cells & 0.1627 & $+$0.0447 & \pairsign{9.9167}{0.0000}{7.0833} & 56/96\\
\enspace Shrinkage discriminant analysis, 90 cells & 0.0972 & $+$0.1102 & \pairsign{9.7396}{0.0000}{7.2604} & 55/96\\
\midrule
\tablabel{LLM, S and U plus eight human profiles} & \tablabel{0.0472} & & & \\
\enspace Nearest profile, one step & 0.0930 & $-$0.0458 & \pairsign{7.9688}{0.0000}{9.0312} & 45/96\\
\enspace Nearest profile, three steps & 0.1246 & $-$0.0774 & \pairsign{7.2604}{0.0000}{9.7396} & 41/96\\
\enspace Distance weighting, one step & 0.0712 & $-$0.0240 & \pairsign{7.4375}{0.0000}{9.5625} & 42/96\\
\enspace Distance weighting, three steps & 0.0255 & $+$0.0217 & \pairsign{9.0312}{0.0000}{7.9688} & 51/96\\
\tabend
\endgroup
\tnote{Each bold row gives the model's mean cosine with the eight-gene reference. Differences equal that mean minus each comparison mean, calculated before rounding. Teal marks cells with higher cosine for the model, plum for the comparator. The last column counts cells in teal.}
\para{A reference for each phase} DNA content placed 34 cells in G1, 32 in S phase and 30 in G2/M. We used 90 other cells for the mouse profiles and a separate 93 for scoring. For each phase, we subtracted the preceding phase's mean standardized S from the following phase's mean. All G1 cells therefore shared the same reference, S phase minus G2/M (E47).

\para{Reading G1} With three mouse profiles, mean cosine rose from $-0.108$ to 0.342 in G1. The model recognized the fall in \textit{Top2a} in 26 of 34 cells, up from 14. Mean cosine fell by 0.024 in S phase and 0.045 in G2/M. Calling all eight genes down gave 0.395 in G1 and $-0.531$ in S phase.

\para{Matching phases} Each table gave eight named targets and four summaries of 16 genes for 12 cells. The human profiles span a cycle. One or three steps indicate how far to look on either side of a matched profile to calculate the change in S. Three mouse cells had five of their 15 nearest neighbors in each phase. We scored these at zero because the three equally weighted contrasts cancel.

\para{Fitting scVelo} We used 24 genes in 96 cells and 2,005 features in 186 cells. All eight targets had negative fit $R^2$ in each graph. We retained all eight.

% --- E59 ---
\spage{59}{T10}{Reading RNA changes without gene names}
In 48 other RPE1 cells, the model read eight ordered profiles and anonymous RNA values. We scored its answers against the slopes at each cell's hidden FUCCI phase. A separate simulation supplied exact derivatives.
\begingroup
\definecolor{pairedA}{HTML}{147F7D}
\definecolor{pairedB}{HTML}{AA607E}
\definecolor{pairedTie}{HTML}{C6D1D6}
\newcommand{\pairsign}[3]{\raisebox{.55pt}{\textcolor{pairedA}{\rule{#1mm}{4.2pt}}\textcolor{pairedTie}{\rule{#2mm}{4.2pt}}\textcolor{pairedB}{\rule{#3mm}{4.2pt}}}}
\tabstart{lrrcr}
\tablabel{Model input or comparison method} & \tablabel{Mean cosine} & \tablabel{Difference} & \tablabel{By cell} & \tablabel{LLM closer}\\
\midrule
\tablabel{LLM, spliced RNA (S) alone} & \tablabel{0.5572} & & & \\
\enspace Nearest profile & 0.5508 & $+$0.0064 & \pairsign{7.4375}{0.0000}{9.5625} & 21/48\\
\enspace Distance-weighted profiles & 0.5546 & $+$0.0026 & \pairsign{8.1458}{0.0000}{8.8542} & 23/48\\
\enspace Linear ridge regression, 448 cells & 0.3898 & $+$0.1674 & \pairsign{8.5000}{0.0000}{8.5000} & 24/48\\
\midrule
\tablabel{LLM, paired S and unspliced RNA (U)} & \tablabel{0.5370} & & & \\
\enspace Nearest profile & 0.4864 & $+$0.0507 & \pairsign{8.1458}{0.0000}{8.8542} & 23/48\\
\enspace Distance-weighted profiles & 0.5522 & $-$0.0152 & \pairsign{8.5000}{0.0000}{8.5000} & 24/48\\
\enspace Linear ridge regression, 448 cells & 0.4200 & $+$0.1170 & \pairsign{9.2083}{0.0000}{7.7917} & 26/48\\
\enspace scVelo deterministic, 48 cells, $k=7$ & $-$0.0094 & $+$0.5465 & \pairsign{14.5208}{0.0000}{2.4792} & 41/48\\
\enspace scVelo stochastic, 48 cells, $k=7$ & $-$0.0134 & $+$0.5505 & \pairsign{14.5208}{0.0000}{2.4792} & 41/48\\
\enspace scVelo deterministic, 48 cells, $k=30$ & 0.1772 & $+$0.3599 & \pairsign{13.8125}{0.0000}{3.1875} & 39/48\\
\enspace scVelo stochastic, 48 cells, $k=30$ & 0.1607 & $+$0.3764 & \pairsign{13.8125}{0.0000}{3.1875} & 39/48\\
\enspace scVelo deterministic, 496 cells, $k=22$ & 0.0539 & $+$0.4832 & \pairsign{14.1667}{0.0000}{2.8333} & 40/48\\
\enspace scVelo stochastic, 496 cells, $k=22$ & 0.0541 & $+$0.4829 & \pairsign{14.1667}{0.0000}{2.8333} & 40/48\\
\enspace scVelo deterministic, 496 cells, $k=30$ & 0.0620 & $+$0.4751 & \pairsign{13.8125}{0.0000}{3.1875} & 39/48\\
\enspace scVelo stochastic, 496 cells, $k=30$ & 0.0617 & $+$0.4753 & \pairsign{14.1667}{0.0000}{2.8333} & 40/48\\
\enspace scVelo deterministic, 1,071 cells, $k=30$ & 0.0909 & $+$0.4462 & \pairsign{14.1667}{0.0000}{2.8333} & 40/48\\
\enspace scVelo deterministic, 1,071 cells, total RNA, $k=30$ & 0.1579 & $+$0.3791 & \pairsign{14.5208}{0.0000}{2.4792} & 41/48\\
\midrule
\tablabel{LLM, S paired with U from another cell} & \tablabel{0.5294} & & & \\
\enspace Nearest profile & 0.3659 & $+$0.1634 & \pairsign{10.2708}{0.0000}{6.7292} & 29/48\\
\enspace Distance-weighted profiles & 0.5060 & $+$0.0234 & \pairsign{9.9167}{0.0000}{7.0833} & 28/48\\
\enspace Linear ridge regression, 448 cells & 0.4203 & $+$0.1090 & \pairsign{9.2083}{0.0000}{7.7917} & 26/48\\
\midrule
\tablabel{LLM, paired S and U as a color matrix} & \tablabel{0.4704} & & & \\
\enspace LLM reading the same values as a numeric table & 0.5370 & $-$0.0666 & \pairsign{7.0833}{1.0625}{8.8542} & 20/48\\
\midrule
\tablabel{LLM, 48 simulated cells with equilibrium profiles} & \tablabel{0.9175} & & & \\
\enspace Residual calibrated from the equilibrium profile & 0.9205 & $-$0.0030 & \pairsign{6.3750}{0.0000}{10.6250} & 18/48\\
\enspace Residual fitted to each 12-cell table & 0.9057 & $+$0.0118 & \pairsign{10.6250}{0.0000}{6.3750} & 30/48\\
\enspace Mean calibrated residual for each state in the table & 0.5541 & $+$0.3634 & \pairsign{16.6458}{0.0000}{0.3542} & 47/48\\
\tabend
\endgroup
\tnote{Each score is a mean cosine. We subtracted each comparison score from the bold LLM score before rounding. Teal marks a higher cosine for the bold row, plum for the comparison and gray a tie. The last column counts cells in teal.}
\para{What the model saw} Fluorescence phase in 448 other cells guided selection of eight targets and four additional genes. Each table showed 12 cells. For mismatched pairs, we shifted U by one cell within each plate and pulse duration. The scVelo graphs used $k$ neighbors and no ordered profiles.

\para{The same numbers in color} We printed each value on a colored tile. We shuffled rows separately for each display. The numeric table gave a higher mean cosine on all four plates. Three cells received identical predictions in both displays.

\para{A known equilibrium} Each simulated table included one equilibrium profile. Its U-to-S ratios calibrated the residuals. The model and the calibrated residual each recovered 343 of 384 signs and agreed on 383. For the one disagreement, the derivative was positive, the model gave $-0.04$ and the residual was zero. After centering predictions and references separately within state, mean cosines were 0.9188 and 0.9212, respectively.

% --- E60 ---
\spage{60}{T10}{Which way does pancreatic RNA change?}
For each of eight genes, we measured the shift from a pre-endocrine cell's spliced RNA (S) to the mean of nearby $\alpha$ or $\beta$ cells in the mouse pancreas. All cells came from the same developmental stage.
\begingroup
\definecolor{pairedA}{HTML}{147F7D}
\definecolor{pairedB}{HTML}{AA607E}
\definecolor{pairedTie}{HTML}{C6D1D6}
\newcommand{\pairsign}[3]{\raisebox{.55pt}{\textcolor{pairedA}{\rule{#1mm}{4.2pt}}\textcolor{pairedTie}{\rule{#2mm}{4.2pt}}\textcolor{pairedB}{\rule{#3mm}{4.2pt}}}}
\subhead{145 pre-endocrine cells with gene names hidden}
\tabstart{lrrcr}
\tablabel{Model input or comparison method} & \tablabel{Mean cosine} & \tablabel{Difference} & \tablabel{By cell} & \tablabel{LLM closer}\\
\midrule
\tablabel{LLM, anonymous S and unspliced RNA (U)} & \tablabel{0.1781} & & & \\
\enspace scVelo, same table & 0.1776 & $+$0.0005 & \pairsign{9.1448}{0.0000}{7.8552} & 78/145\\
\enspace scVelo, full library & 0.2958 & $-$0.1177 & \pairsign{5.0414}{0.0000}{11.9586} & 43/145\\
\enspace scVelo, full library, rescaled & 0.3509 & $-$0.1728 & \pairsign{4.4552}{0.0000}{12.5448} & 38/145\\
\enspace Stochastic scVelo, full library & 0.1002 & $+$0.0779 & \pairsign{10.7862}{0.0000}{6.2138} & 92/145\\
\enspace Regression, full library & 0.2442 & $-$0.0661 & \pairsign{5.5103}{0.0000}{11.4897} & 47/145\\
\enspace All genes rising & 0.2083 & $-$0.0302 & \pairsign{8.0897}{0.0000}{8.9103} & 69/145\\
\tabend
\tnote{The model and scVelo used the same rounded values for the first comparison (S24--S25). Full-library fits included all 3,696 cells. We used the eight target genes to find the 30 nearest neighbors. The more common of the two endocrine types among them supplied the reference.}

\subhead{159 other pre-endocrine cells with gene names visible}
\tabstart{lrrcrrrcr}
 & \multicolumn{4}{c}{\tablabel{Original counts}} & \multicolumn{4}{c}{\tablabel{Split counts}}\\
\cmidrule(lr){2-5}\cmidrule(l){6-9}
\tablabel{Input or comparator} & \tablabel{Cosine} & \tablabel{$\Delta$} & \tablabel{By cell} & \tablabel{Closer} & \tablabel{Cosine} & \tablabel{$\Delta$} & \tablabel{By cell} & \tablabel{Closer}\\
\midrule
\tablabel{LLM, named S and U} & \tablabel{0.4720} & & & & \tablabel{0.4320} & & & \\
\enspace scVelo, same table & 0.2250 & $+$0.2470 & \pairsign{13.4717}{0.0000}{3.5283} & 126/159 & 0.1849 & $+$0.2471 & \pairsign{13.6855}{0.0000}{3.3145} & 128/159\\
\enspace Regression, same table & 0.2258 & $+$0.2462 & \pairsign{14.3270}{0.0000}{2.6730} & 134/159 & 0.2069 & $+$0.2251 & \pairsign{14.6478}{0.0000}{2.3522} & 137/159\\
\enspace scVelo, full library & 0.5825 & $-$0.1105 & \pairsign{4.5975}{0.0000}{12.4025} & 43/159 & 0.5059 & $-$0.0739 & \pairsign{5.7736}{0.0000}{11.2264} & 54/159\\
\addlinespace[2.2pt]
\tablabel{LLM, S and U percentiles} & \tablabel{0.3213} & & & & \tablabel{0.2653} & & & \\
\enspace scVelo, same table & 0.0187 & $+$0.3026 & \pairsign{15.7170}{0.0000}{1.2830} & 147/159 & 0.0538 & $+$0.2115 & \pairsign{14.2201}{0.0000}{2.7799} & 133/159\\
\addlinespace[2.2pt]
\tablabel{LLM, S alone} & \tablabel{0.5682} & & & & \tablabel{0.5677} & & & \\
\enspace All genes rising & 0.5444 & $+$0.0237 & \pairsign{8.1258}{0.0000}{8.8742} & 76/159 & 0.5397 & $+$0.0280 & \pairsign{8.3396}{0.0000}{8.6604} & 78/159\\
\addlinespace[2.2pt]
\tablabel{LLM, S with stage cues} & \tablabel{0.5918} & & & & \tablabel{0.5810} & & & \\
\enspace scVelo, full library, rescaled & 0.6041 & $-$0.0122 & \pairsign{8.4465}{0.0000}{8.5535} & 79/159 & 0.5155 & $+$0.0656 & \pairsign{10.5849}{0.0000}{6.4151} & 99/159\\
\enspace Regression, full library, rescaled & 0.6354 & $-$0.0436 & \pairsign{7.5912}{0.0000}{9.4088} & 71/159 & 0.5572 & $+$0.0238 & \pairsign{10.4780}{0.0000}{6.5220} & 98/159\\
\tabend
\endgroup
\tnote{Both tables report mean cosines. Difference ($\Delta$) is the bold LLM mean minus the comparison mean before rounding. Teal marks a higher cosine for the LLM, plum for the comparator. Closer counts cells in teal. All scVelo fits were deterministic unless labeled stochastic. We rescaled fitted vectors where indicated by dividing each component by the gene's standard deviation in S.}

\para{Reading a branch} Each table of 26 or 27 cells showed eight targets and eight markers. Table fits used the eight target columns in each RNA layer. Percentiles replaced scaling to the gene mean. With stage cues, the model read S and a description of endocrine branching. Rescaled scVelo and regression used both layers. Both fits gave higher mean cosines than the model with original counts. After splitting, the model came closer than rescaled scVelo in 99 of the 159 cells, up from 79.

\para{Separating input from scoring} A separate gene set identified ten nearby $\alpha$ or $\beta$ cells per test cell. We used the more common type, choosing $\alpha$ in a tie. We assigned each molecule at random to the input or the reference, recalculated sequencing depth and smoothed pre-endocrine cells separately from other cells. E39 and E62 show the projected arrows. E67 adds an expression atlas.

% --- E61 ---
\spage{61}{T34}{Forecasting nuclear motion and RNA distribution}
From six scans of a zebrafish embryo, the model predicted a mean nuclear step of 1.88\,$\mu$m in 3 min. We observed 2.71\,$\mu$m.

\fitplate{173mm}{0.00bp}{-10.20bp}
\artfig{\includegraphics[page=101,width=\platewidth]{Art/Plates.pdf}}
\captext{\textbf{a,}~Steps of 100 nuclei from a common origin. Rings mark 2 and 4\,$\mu$m in $xy$. \textbf{b,}~MS2 intensity for 75 recorded \textit{her1} transcription spots. Dashes mark equality. \textbf{c,d,}~Fly tissues and spliced (S) and unspliced (U) counts in $xy$. NA marks empty libraries. \textbf{e,}~Four bands per tissue, inner to outer. Grades divide log$_2$ abundance changes at $\pm0.1$ and $\pm0.5$. \textbf{f,}~HeLa RNA fractions at 0, 1 and 2 h informed forecasts for 18 genes ordered by nuclear fraction at 2 h. For \textit{ATP2B4} (first), the fraction fell from 70\% to 63\% in a separate 6 h sample. The forecast was 61\%.}

\tabstart{llrlr}
\tablabel{Forecast} & \tablabel{Measure} & \tablabel{LLM} & \tablabel{Comparison} & \tablabel{Score}\\
\midrule
Nuclear position & 3D error ($\mu$m) & 2.3202 & TrackMate, target & 3.0725\\
Position without MS2 & 3D error ($\mu$m) & 2.3474 & TrackMate, two histories & 2.8561\\
Direction of motion & Cosine & 0.5066 & TrackMate, target & 0.3636\\
Recorded MS2 spot & Brier score & 0.1864 & Past spot frequency & 0.2692\\
Spot intensity & Mean absolute error & 8.0608 & Last reading & 7.9878\\
Fly RNA with maps & Ten-gene cosine & 0.3348 & LLM, table alone & 0.0579\\
HeLa RNA at 4 h & Distance & 0.0352 & Keep 2 h profile & 0.0242\\
HeLa RNA at 6 h & Distance & 0.0360 & Keep 2 h profile & 0.0608\\
\tabend

\tnote{Fly scores are first readings. Two repeats averaged 0.2860 with maps and 0.0836 without (\sgoto{54}). Motion cosine covers 95 steps of at least 1\,$\mu$m. Intensity is in $10^3$ a.u. Distance is Wasserstein-1 across four ordered zones divided by three.}

\para{Two histories} The model saw the target position and the mean of 12 neighbors, with or without MS2. We used TrackMate's default filter on the target or averaged both forecasts.

\para{A shared decline} We showed 12,967 cells at 7--8 h. We measured change from 12,950 other cells in that embryo to 24,326 cells in an 8--9 h embryo (Fig.~6c). \textit{Obp99a} fell in 34 of 36 regions. Maps raised correct calls from 13 to 31 for this gene, with three fewer correct calls across the other nine genes.

\mini{Sources include \doi{10.1016/j.cels.2026.101708}{Eck et al.} (zebrafish), \doi{10.1038/s41592-022-01507-1}{TrackMate 7}, \doi{10.1016/j.cell.2024.10.011}{Spateo} (fly) and \doi{10.1038/s41592-023-01829-8}{Ren et al.} (TEMPOmap).}

% --- E62 ---
\spage{62}{T10}{What can we read from a projected arrow?}
The arrows for pancreatic cell 21 look nearly parallel on the map. In eight genes, their cosines with the reference were 0.5734 for the model and 0.6334 for scVelo.

\fitplate{179mm}{-1.47bp}{-5.23bp}
\artfig{\includegraphics[page=102,width=\platewidth]{Art/Plates.pdf}}
\captext{\textbf{a,}~Gold marks 159 pre-endocrine cells. Using half A, the model read spliced RNA (S) with stage cues and scVelo used S and unspliced RNA (U). Half B gave the reference shift toward a nearby $\alpha$- or $\beta$-cell mean. The model came closer in 99 cells. EP, endocrine progenitor. \textbf{b,}~In 96 RPE1 cells, both used S and U. Teal marks higher cosine for the model (70), orange for deterministic scVelo (26). \textbf{c,}~For the circled cells, colors show the eight components of each unit vector. Cosines compare each prediction with the reference or FUCCI slope. Panels \textbf{a,b} give means.}

\para{Projecting the arrows} We drew equal-length arrows after scoring. In \textbf{a}, each follows \mbox{$\sum_j(c_j-\bar c)u_j$} over 14 neighbors. Here $c_j$ is the cosine with the change in S toward neighbor $j$ and $u_j$ is the unit step on the PC2--PC1 map. Fig.~2g uses the same weights on UMAP. In \textbf{b}, we scored against the population slope at the hidden FUCCI phase and projected onto the first two principal components of S.

\mini{Cell numbers follow Fig.~2g,i. E57 and E60 give the comparisons for each tissue.}

% --- E63 ---
\spage{63}{Eight tasks}{Which cell will divide next?}
One U87 track in pair 03-07 branched 15 minutes after the prediction cutoff. From two hours of movement, the model gave that cell a 28\% chance of dividing first. With three earlier views of each cell, its estimate rose to 92\%.

\subhead{Timing and fate from the same cells, clones or sections}
\tabstart{lllllrlr}
\tablabel{Task} & \tablabel{Outcome} & \tablabel{Sample} & \tablabel{Measure} & \tablabel{Input} & \tablabel{Score} & \tablabel{Paired input} & \tablabel{Score}\\
\midrule
T01 & Repair stage & 3 shuffles & Exact $\uparrow$ & RNA maps & 1/3 & Cell density maps & 3/3\\
T02 & Endoderm & 384 cells & $\tau_b$ $\uparrow$ & RNA modules & 0.7671 & Genes and day profiles & 0.7841\\
T07 & Cycle phase & 96 cells & MAE, turns $\downarrow$ & Phase table & 0.1536 & Table and clock & 0.1534\\
T09 & Monocyte share & 96 clones & $\rho$ $\uparrow$ & One early cell & 0.4340 & All early cells & 0.4442\\
T10 & RNA direction & 145 cells & Cosine $\uparrow$ & Spliced RNA & 0.2901 & Spliced RNA and atlas & 0.4470\\
T29 & Day-6 RNA & 96 clones & SSE gain $\uparrow$ & 14-gene means & 6.54\% & 32-gene cell profiles & 15.94\%\\
T31 & Division & 60 pairs & Correct $\uparrow$ & Motion & 31/60 & Motion and images & 51/60\\
T32 & Cycle progress & 96 tracks & MAE, pp $\downarrow$ & Three views & 13.5469 & Five views and history & 13.0395\\
\tabend
\tnote{Each row compares two model inputs on the same targets. Arrows indicate the favorable direction. $\tau_b$, Kendall rank correlation. $\rho$, Spearman rank correlation. MAE, mean absolute error. pp, percentage points. For comparisons with other methods across all 38 tasks, see \sgoto{33}--\sgoto{36} and \sgoto{68}.}

\para{Microscopy ablation} Each pair contained one track that branched within an hour. We held the instructions, paths, motion tables and groups of three pairs fixed. Showing phase contrast and nuclear fluorescence 120, 60 and 15 minutes before the cutoff corrected 24 errors and introduced four. Reversing the cell labels preserved 58 of 60 choices with images. A separate motion table with ten pairs per session gave 35/60. Logistic regression on motion and neighborhood features from other fields gave 36/60 (\hyperlink{Ssheet59}{S59}).

\para{Two cell-cycle clocks} In T07, mean error along the shorter arc to the measured phase was 0.1747 turns without phase references. With eight profiles from other donors, arranging the same 13 features from 32 genes around a clock made little difference. T32 measures elapsed time from one division to the next. The longer view included a close-up and radial profiles of brightfield and nuclear fluorescence over 25 frames.

\para{Ordering days} Cell counts rose at every time point in the five injured axolotl brain sections (T01). Counts alone recovered the order in all three shuffles. In T02, we supplemented eight RNA summaries with 32 gene measurements and four daily averages from 32 other donors. Accuracy for separating days 2 and 3 rose from 77.8\% to 82.4\%, counting ties as half correct. The first principal component of 1,500 variable genes gave $\tau_b=0.7851$.

\para{What a clone will produce} In T09, the model ranked mouse blood clones by the monocyte fraction among later monocytes and neutrophils. Only 29 clones had multiple day-2 cells. T29 asked for day-6 means of eight genes. Both inputs used all day-2 cells. Relative to gene means from 664 reference clones, the reduction in summed squared errors (SSE gain) was 6.54\% with clone means, 8.17\% with individual profiles and reference outcome distributions, and 15.94\% with 18 additional markers. The expanded panel revealed RNA in all 40 clones with no detections among the 14 markers. Compared with the 14-gene means, error fell in 61 of 96 clones and Pearson's $r$ for \textit{Ngp} rose from 0.407 to 0.442.

\para{Pancreatic RNA direction} In T10, we scored eight predicted changes against the shift toward nearby $\alpha$ or $\beta$ cells. Anonymous spliced and unspliced RNA gave a mean cosine of 0.1781. The table compares named spliced RNA for eight targets and eight markers with and without distributions and coexpression plots from 3,392 other cells. Adding unspliced RNA and phase plots to the atlas gave 0.2884. A separate analysis of 159 cells used a different neighborhood to define the reference (\sgoto{60}, \sgoto{67}).

% --- E64 ---
\spage{64}{Eight tasks}{Where in the cell is the RNA?}
An RNA cluster near a boundary can trace the edge of the nucleus or the edge of the cell. Alongside the measured RNA positions and outlines, we showed five schematic patterns at three dot densities (T13). With this guide, the model recovered the full set of labels for 228 of 380 cell--gene pairs, up from 202.

\subhead{Recognizing molecular patterns and matching measurements}
\tabstart{lllllrlr}
\tablabel{Task} & \tablabel{Outcome} & \tablabel{Sample} & \tablabel{Measure} & \tablabel{Input} & \tablabel{Score} & \tablabel{Paired input} & \tablabel{Score}\\
\midrule
T11 & Layer effect & 64 pairs & Correct & Maps and curves & 47/64 & Maps with markers & 49/64\\
T12 & Day effect & 96 genes & $\rho$ & Interleaved table & 0.8437 & Panel 2 with curves & 0.8539\\
T13 & RNA location & 380 pairs & Macro $F_1$ & RNA maps & 0.6557 & Maps and guide & 0.7016\\
T21 & RNA allocation & 217 bins & SSE gain & 29 guides and maps & 0.5185 & With count means & 0.5760\\
T22 & RNA detection & 868 cells & AUROC & 29 guides and maps & 0.7889 & With detection rates & 0.8116\\
T24 & Blood proteins & 96 cells & Mean $\rho$ & Eight profiles & 0.5048 & Profiles and atlas & 0.5253\\
T28 & Responses & 80 profiles & Correct & Signed values & 65/80 & Values and curves & 70/80\\
T30 & Tonsil proteins & 96 blocks & Mean $\rho$ & Block data & 0.6078 & With tissue maps & 0.6250\\
\tabend
\tnote{Both model inputs use the same evaluation sample in each row. Higher scores indicate closer agreement with the measurements or annotations. $\rho$, Spearman rank correlation. AUROC, area under the receiver operating characteristic curve. \sgoto{33}--\sgoto{36} and \sgoto{68} compare methods across all 38 tasks.}

\para{A guide to two boundaries} At a threshold of 50 out of 100, $F_1$ rose from 0.500 to 0.591 at the cell edge and from 0.643 to 0.707 at the nuclear edge. Macro $F_1$ weights all five patterns equally. In an ablation with identical shuffled maps and instructions, macro $F_1$ rose from 0.6503 to 0.6949 with the guide (95\% interval for the gain, 0.0052--0.0874, from 5,000 resamples of cells within assays). Logistic regression on geometric features scored 0.6964, holding out one of 30 cells at a time.

\para{Cortical layers across donors} In T11, we paired genes of similar abundance. Which gene tracked layers more closely across eight sections from two other donors? Multiscale maps with six anatomical markers and total RNA corrected five calls and introduced three errors relative to maps and smoothing curves. The model and Moran's $I$ each scored 49/64 but disagreed on 14 pairs. The two donors favored the same gene in 39 pairs.

\para{Genes that track differentiation} In T12, the curves traced mean expression and detection over four days using the same values as the table. We scored the second panel of 96 genes in 32 other donors. With curves, the model saw this panel separately. Its overall rank correlation rose, although it recovered seven of the ten strongest day effects, down from eight. The fraction of cell-level variance explained by day gave $\rho=0.8521$.

\para{Two questions in the same cells} T21 divided a known RNA total among four cells. T22 hid the totals and asked which cells contained at least one molecule. We added summaries from 302 other cells to the same maps and tables. \sgoto{66} gives the reduction in summed squared errors relative to equal shares (SSE gain) and the detection AUROC for each gene.

\para{Proteins in blood and tissue} In T24, the model read 36 RNA values per cell and eight reference profiles. Adding RNA--protein distributions from 4,158 cells in another library lowered mean $\rho$ across eight proteins from 0.4963 to 0.4833 on six pages of 16 cells. Regrouping them on four pages of 24 reversed this pattern (table). In T30, a tonsil overview, close-ups and 12 RNA maps supplemented block measurements and images. We averaged correlations over three proteins in eight regions of 12 blocks each. The corresponding transcripts alone gave 0.6664.

\para{Matching CD4 T cell responses} In T28, plotting the same values as curves and sign strips gave 16 fully matched quartets out of 20, up from 14. In a shuffled ablation, the model matched 68/80 profiles with or without plots. The mean across three source populations matched 71.

% --- E65 ---
\spage{65}{T36, T39}{Predicting protein and ion gradients from RNA}

\subhead{T36 \quad Which side of a tonsil boundary favors PD-L1 relative to PD-1?}
\tabstart{lrrlrr}
\tablabel{Input or method} & \tablabel{Direction} & \tablabel{Inner} & \tablabel{Method} & \tablabel{Direction} & \tablabel{Inner}\\
\midrule
LLM, gene maps & 95 & 67 & \doi{10.1016/j.cell.2019.05.031}{Seurat} & 98 & 65\\
LLM, maps, table and H\&E (F) & 100 & 72 & \doi{10.1038/s41467-021-21246-9}{CellChat}, trimean & 80.5 & 79\\
LLM, F and six proteins (P) & 100 & 86 & CellChat, 10\% trim & 81.5 & 77\\
LLM, P and reference statistics & 95 & 89 & \doi{10.1038/s41592-021-01358-2}{Squidpy} & 80.5 & 78\\
Logistic, RNA and H\&E & 92 & 65 & \doi{10.1038/s41596-020-0292-x}{CellPhoneDB} & 80.5 & 78\\
Two-gene product & 84.5 & 73 & \doi{10.1038/s41467-020-18873-z}{NATMI / Connectome} & 81.5 & 77\\
Ridge, RNA & 101 & 57 & \doi{10.1093/nar/gkaa183}{SingleCellSignalR} & 81.5 & 71\\
Ridge, six proteins & 92 & \textbf{97} & \doi{10.1038/s41556-024-01469-w}{LIANA+} & 80.5 & ---\\
Ridge, RNA and proteins & \textbf{106} & 86 & \doi{10.1038/s41592-022-01728-4}{COMMOT} & 79 & ---\\
\tabend

\tnote{Points for 128 windows in one section, 64 each in odd and even bands. Direction compares the two PD-L1 by PD-1 cross-products. Inner asks whether their sum is greater in the inner strips than in the outer strips (\sgoto{52}). Ties earn half credit. Bold marks maxima and dashes untested combinations.}

\para{Additional proteins} With 12 RNA maps, a table and histology (F), the model scored 100 for direction. Adding six antibody measurements (P) left this score unchanged and raised the inner enrichment score from 72 to 86. Seurat used 284 reference strips. LIANA+ supplied CellPhoneDB, NATMI and SingleCellSignalR scores.

\para{Protein distributions} We also asked for each protein's share across four strips using the same inputs as P. Mean total variation for PD-L1 and PD-1 was 0.1007 and 0.0465 for the model, 0.1097 and 0.0605 for Seurat and 0.0855 and 0.0529 for ridge using RNA and six antibodies. Smaller values indicate closer profiles.

\subhead{T39 \quad How does peak selection affect predictions for 61 mouse brain pairs?}
\tabstart{lrrrrrrrr}
\tablabel{Peaks} & \tablabel{Compact} & \tablabel{All 73} & \tablabel{Stats} & \tablabel{Maps} & \tablabel{Mean} & \tablabel{Ridge} & \tablabel{Seurat} & \tablabel{\doi{10.1038/s41592-021-01264-7}{Tangram}}\\
\midrule
Ridge-selected & 0.5947 & \textbf{0.6481} & 0.6056 & 0.6208 & 0.5955 & 0.6054 & 0.5919 & 0.6312\\
Reliability & 0.5524 & 0.6065 & 0.5945 & 0.5943 & \textbf{0.6166} & 0.5794 & 0.5639 & 0.5552\\
\tabend

\tnote{In a separate region, we chose three peaks by ridge performance and three by measurement reliability (\sgoto{55}). Compact supplies ten RNA changes and 30 associations. All 73 includes every measured reference pair. Stats adds summary statistics and four examples to Compact. Maps adds ten gene maps to Stats. Mean averages the four example changes.}

\subhead{T39 \quad Do RNA associations transfer across kidney tumors?}
\tabstart{lrrrrrrr}
\tablabel{Patient} & \tablabel{Compact} & \tablabel{All 103} & \tablabel{Dot product} & \tablabel{Ridge} & \tablabel{Four nearest} & \tablabel{Seurat} & \tablabel{Tangram}\\
\midrule
S15 & 0.5762 & 0.5580 & \textbf{0.5877} & 0.5666 & 0.5401 & 0.4976 & 0.5197\\
X49 & 0.5589 & 0.5768 & 0.5495 & 0.5540 & \textbf{0.6146} & 0.5519 & 0.5167\\
Y27 & \textbf{0.5674} & 0.5588 & 0.5453 & 0.5591 & 0.4960 & 0.4638 & 0.4628\\
Y7 & \textbf{0.6077} & 0.5953 & 0.5986 & 0.5427 & 0.5223 & 0.5198 & 0.5102\\
\midrule
Mean & \textbf{0.5776} & 0.5722 & 0.5703 & 0.5556 & 0.5433 & 0.5083 & 0.5023\\
\tabend

\tnote{Each patient supplied 48 pairs of blocks and three peaks. All 103 includes the compact table and every example from patient R114. Dot product uses the displayed associations. Seurat and Tangram transferred intensities using absolute block RNA profiles. Both ion tables report balanced accuracy, weighting directions, peaks and patients equally. Model scores average two readings. Bold marks maxima.}

\subhead{T36 \quad Separate tests of neural response direction}
\mini{For 60 and 126 \textit{C. elegans} neuron pairs, forecasts from \doi{10.1038/s41586-021-03778-8}{anatomy} gave AUROCs of 0.360 and 0.453 for \doi{10.1038/s41586-023-06683-4}{response direction}, versus 0.468 and 0.561 for chemical synapse counts. In \doi{10.1126/science.abj5861}{mouse visual cortex} (Allen Synaptic Physiology v2.1), 39 correct and 22 tied calls in 80 pairs, one per inferred donor, earned 62.5\% credit. A model using cell type and position earned 57.5\%.}

% --- E66 ---
\spage{66}{T21 and T22}{How do reference cells inform cortical RNA maps?}
With reference counts, the reduction in allocation error rose from 30.3\% to 46.1\% for \textit{Aldoc} and fell from 89.5\% to 88.4\% for \textit{Gad2}. With totals hidden, reference detection rates improved AUROC for all four genes.

\fitplate{179mm}{-1.00bp}{-5.10bp}
\artfig{\includegraphics[page=103,width=\platewidth]{Art/Plates.pdf}}
\captext{\textbf{a,}~Four cells per $40\times40\,\mu$m bin in mouse somatosensory cortex (osmFISH). \textbf{b,c,}~Measured and predicted counts in the four bins on \hyperlink{Ssheet51}{S51} (axes swapped) and all 217 bins. Color shows $\log(1+x)$ up to 64 molecules. \textbf{d,}~Absence (red), presence (teal) and detection scores (0--100). Scale bar as in \textbf{c}. Predictions use reference summaries.}

\tabstart{llrrrrr}
\tablabel{Task} & \tablabel{Input} & \tablabel{\textit{Gad2}} & \tablabel{\textit{Aldoc}} & \tablabel{\textit{Plp1}} & \tablabel{\textit{Tbr1}} & \tablabel{Mean}\\
\midrule
T21 & 8 guide genes & 0.89048 & 0.28373 & 0.48873 & 0.29768 & 0.49016\\
 & 29 guide genes & 0.91111 & 0.29513 & 0.58060 & 0.32740 & 0.52856\\
 & 29 guides and maps & 0.89533 & 0.30335 & 0.50958 & 0.36557 & 0.51846\\
 & 29 guides, maps and mean counts & 0.88360 & 0.46123 & 0.58919 & 0.36991 & 0.57598\\
\midrule
T22 & 8 guide genes & 0.70944 & 0.70885 & 0.72644 & 0.89676 & 0.76037\\
 & 29 guide genes & 0.71152 & 0.73933 & 0.75233 & 0.91751 & 0.78017\\
 & 29 guides and maps & 0.71115 & 0.74493 & 0.78801 & 0.91144 & 0.78888\\
 & 29 guides, maps and detection rates & 0.73058 & 0.77558 & 0.79671 & 0.94343 & 0.81157\\
\tabend
\tnote{T21 gives the fractional reduction in summed squared errors relative to equal shares of each bin total. T22 gives AUROC for detecting at least one molecule. Means weight genes equally. Maps extend beyond the 868 test cells. Reference summaries use 302 cells in the section at least $40\,\mu$m outside every local view (\hyperlink{Ssheet51}{S51}--\hyperlink{Ssheet52}{S52}).}

% --- E67 ---
\spage{67}{T10}{Which genes might rise together in the pancreas?}
The model read spliced RNA (S) for eight targets and eight markers in 159 pre-endocrine cells. With different stage cues and a coexpression atlas of 3,392 other cells, mean cosine rose from 0.5918 to 0.6743, with gains on all six pages.

\fitplate{179mm}{0bp}{-3bp}
\artfig{\includegraphics[page=104,width=\platewidth]{Art/Plates.pdf}}
\captext{\textbf{a,}~Gold marks the 159 cells. EP, endocrine progenitor. \textbf{b,}~Eight plots shown to the model. Blue gives the density of unlabeled cells from the same library. Orange marks 26 test cells. Axes start at zero on gene-specific square-root scales. \textbf{c,}~We scored eight-gene vectors before projection. Full-library scVelo used both RNA layers, with components rescaled by the standard deviation of S for each gene. \textbf{d,}~In cell 21, \textit{Pcsk2} stood at 45\% of its library mean. The model predicted its largest rise for this gene. Bars give unit vector components. \textbf{e,}~The model came closer to the reference than scVelo in 100 of these 159 cells and 94 of 145 other cells.}

\para{Adding unspliced RNA} We kept the atlas and S values fixed and added unspliced RNA and phase plots for each cell. Mean cosine fell from 0.6743 to 0.5316 in the 159 cells and from 0.4470 to 0.2884 in the other 145. Scores fell on all six pages in each group. Rescaled scVelo scored 0.6041 and 0.3509, respectively.

\mini{The reference points toward nearby $\alpha$ or $\beta$ cells (E60). We weighted 14 unit UMAP steps by centered cosines as in E62. Here we used original counts. Fig.~2g and E62 use split counts.}

% --- E68 ---
\spage{68}{38 tasks}{Biological predictions and comparison methods}
Each row summarizes one sample, outcome and primary comparator. We scored each input condition on the full sample. Where the accompanying data list several conditions, we report the best of these scores.
\begingroup
\setlength{\parskip}{0.5mm}
\par\noindent
{\sffamily\fontsize{10.03}{11.80}\selectfont\renewcommand{\arraystretch}{1.125}\setlength{\tabcolsep}{1.16pt}%
\begin{tabular*}{\linewidth}{@{\extracolsep{\fill}}llllrlrlr@{}}
\toprule
\textbf{Task} & \textbf{Question} & \textbf{Page} & \textbf{Measure} & \textbf{LLM} & \textbf{Comparator} & \textbf{Score} & \textbf{Alternative} & \textbf{Score}\\
\midrule
T01 & Repair stages & \sgoto{63} & Exact order & 1.0000 & Cell count & 1.0000 & --- & ---\\
T02 & Developmental time & \sgoto{63} & $\tau_b$ & 0.7841 & PC1 & 0.7851 & --- & ---\\
T03 & Cortical registration & \sgoto{33} & Layer match & 0.8394 & Grid search & 0.7686 & NCC & 0.8142\\
T04 & Tissue domains & \sgoto{33} & Mean ARI & 0.6192 & Smoothed Ward & 0.5448 & --- & ---\\
T05 & Image to RNA & \sgoto{35} & Accuracy & 0.5625 & Ridge & 0.4583 & Euclidean ridge & 0.4792\\
T06 & Islet identity & \sgoto{34} & Macro F1 & 0.9896 & Centroid & 0.9896 & --- & ---\\
T07 & Cell-cycle phase & \sgoto{63} & MAE, turns $\downarrow$ & 0.1534 & Circular ridge & 0.1379 & --- & ---\\
T08 & Immune structures & \sgoto{35} & AUROC & 0.6772 & Joint ridge & 0.6107 & RNA ridge & 0.6588\\
T09 & Clonal fate & \sgoto{63} & $\rho$ & 0.4442 & Ridge & 0.4007 & --- & ---\\
T10 & Spliced RNA + atlas & \sgoto{63} & Cosine & 0.4470 & scVelo per page & 0.1776 & Scaled scVelo & 0.3509\\
\midrule
T11 & Layer effects & \sgoto{64} & Accuracy & 0.7656 & Moran's $I$ & 0.7656 & --- & ---\\
T12 & Day effects & \sgoto{64} & $\rho$ & 0.8539 & Cell $\eta^2$ & 0.8521 & --- & ---\\
T13 & RNA location & \sgoto{64} & Macro F1 & 0.7016 & Geometry & 0.6964 & --- & ---\\
T14 & Cortical layer & \sgoto{33} & Macro F1 & 0.8043 & Logistic & 0.5522 & Spatial LDA & 0.7621\\
T15 & Adjacent sections & \sgoto{33} & Exact sets & 1.0000 & Grid match & 1.0000 & --- & ---\\
T16 & Map selection & \sgoto{33} & Accuracy & 0.8125 & Smoothness & 0.5000 & --- & ---\\
T17 & RNA from histology & \sgoto{35} & $r$ & 0.5754 & Extra Trees & 0.4848 & --- & ---\\
T18 & 3D reconstruction & \sgoto{33} & Dice & 0.8583 & Signed distance & 0.8582 & --- & ---\\
T19 & Intermediate days & \sgoto{35} & JS distance $\downarrow$ & 0.2842 & Endpoint mean & 0.2839 & Bridge & 0.2813\\
T20 & Brain section order & \sgoto{33} & $\tau$ & 0.9903 & Density path & 0.7332 & Other mouse & 0.7501\\
\midrule
T21 & RNA allocation & \sgoto{66} & SSE gain & 0.5760 & Blocked ridge & 0.5436 & Ridge + ref. & 0.5490\\
T22 & RNA detection & \sgoto{66} & AUROC & 0.8116 & Blocked logistic & 0.7686 & Logistic + ref. & 0.8024\\
T23 & Cell fractions & \sgoto{36} & RMSE $\downarrow$ & 0.0689 & Poisson & 0.0852 & --- & ---\\
T24 & Surface proteins & \sgoto{64} & $\rho$ & 0.5253 & Prototypes & 0.5105 & --- & ---\\
T25 & RNA--protein pairs & \sgoto{36} & Accuracy & 0.7708 & Ridge & 0.7708 & Ridge, no cognate RNA & 0.7813\\
T26 & Chromatin to RNA & \sgoto{36} & $\rho$ & 0.5935 & Scaled ridge & 0.5453 & Rank ridge & 0.5600\\
T27 & Cell responses & \sgoto{36} & RMSE $\downarrow$ & 0.1337 & Ridge & 0.1696 & Same cell type & 0.1017\\
T28 & Response matches & \sgoto{64} & Accuracy & 0.8750 & Source mean & 0.8875 & --- & ---\\
T29 & Clonal RNA & \sgoto{63} & SSE gain & 0.1594 & Ridge & 0.0939 & --- & ---\\
T30 & Tonsil proteins & \sgoto{64} & $\rho$ & 0.6250 & Cognate RNA & 0.6664 & --- & ---\\
\midrule
T31 & Track branching & \sgoto{63} & Accuracy & 0.8500 & Logistic, motion & 0.6000 & --- & ---\\
T32 & Cycle progress & \sgoto{63} & MAE, pp $\downarrow$ & 13.0395 & Extra Trees & 12.7098 & --- & ---\\
T33 & Live-seq stage & \sgoto{34} & Accuracy & 1.0000 & Centroid & 1.0000 & --- & ---\\
T34 & Fly RNA changes & \sgoto{61} & Cosine & 0.3348 & U/S residual & 0.1831 & scVelo, XYZ & 0.3784\\
T35 & Double-positive events & \sgoto{51} & AUROC & 0.8932 & Scrublet & 0.7934 & --- & ---\\
T36 & PD-L1--PD-1 orientation & \sgoto{52} & Accuracy & 0.7813 & Seurat & 0.7656 & 18-channel ridge & 0.8281\\
T37 & Future fluorescence & \sgoto{53} & MAE, scaled $\downarrow$ & 94.7917 & Linear trend & 101.7356 & --- & ---\\
T39 & Ion gradients & \sgoto{55} & Mean BA & 0.6481 & Tangram & 0.6312 & --- & ---\\
\bottomrule
\end{tabular*}\par}
\endgroup
\tnote{Arrows mark measures for which lower values are better. Dashes indicate no listed alternative. Methods differed in access to genes, coordinates or references (\sgoto{33}--\sgoto{36}, \sgoto{54}, \sgoto{65}). In T10, the LLM used named genes and an atlas. On identical anonymous tables, the LLM and scVelo scored 0.1781 and 0.1776, respectively. Scaled scVelo used the full library (\sgoto{60}). Reference directions differ for these 145 cells and the 159 on \sgoto{67}.}

\tnote{T34 uses the first map reading for 36 fly regions. Two further readings averaged 0.2860 (\sgoto{54}). T35 uses replicate 4 and T37 uses 32 complete tracks from acquisition 233. In T39, balanced accuracy (BA) averages two readings across 61 mouse brain pairs and three ion peaks chosen by ridge performance (\sgoto{65}).}

% --- E69 ---
\spage{69}{T06, T14, T02}{Cell type, tissue and time across five models}
\fitplate{179mm}{-1.3bp}{-3.2bp}
\artfig{\includegraphics[page=105,width=\platewidth]{Art/Plates.pdf}}
\captext{\textbf{a,}~The four most abundant genes in each human islet cell. Underlines mark hormone genes. \textbf{b,}~Eight regions of prefrontal cortex (\sgoto{70}). \textbf{c,}~Six profiles of endoderm differentiation. Shading marks the two genes that differ between 72 and 96 h. The models saw gene lists and numbers as text. We added labels, maps and times. \textbf{d,}~Dots score answers in repeat order (\hyperref[fig:1]{Fig.~1i}). \textit{Exact} requires all eight labels or the full order to be correct. Cells, Regions and Pairs count correct decisions across repeats, with 15 pairs per order. We averaged Kendall's $\tau$ over ten orders per model.}

\para{Three questions on fixed samples} Each model received two fixed English prompts ten times each, always with the same examples. One asked for islet cell types and the order of the six samples. The other asked which regions were gray or white matter. Both required letters alone and prohibited tools, files, web access and code. The 100 replies yielded 150 answers. Each of 50 joint replies paired the islet and time answers under one repeat number. We collected 50 cortical replies separately.

\para{Two pancreatic polypeptide cells} We sampled two cells per endocrine type from seven donors in total (\href{https://www.ncbi.nlm.nih.gov/geo/query/acc.cgi?acc=GSE81608}{GSE81608}). With hormone genes visible, \textit{PPY} ranked first in cell 1 and fourth in cell 5, behind \textit{TTR}, \textit{RNR2} and \textit{COX2}. Claude labeled cell 5 as an $\alpha$ cell six times. All five models identified the other seven cells every time, giving 394 correct labels out of 400.

\para{The last day of differentiation} We normalized each of 758 H9 cells (\href{https://www.ncbi.nlm.nih.gov/geo/query/acc.cgi?acc=GSE75748}{GSE75748}) to 10,000 counts, applied $\ln(1+x)$ and averaged expression by collection time. We scaled each gene to a maximum of 9, rounded to integers and shuffled the six profiles. All 50 answers placed the first four samples correctly. The profiles at 72 and 96 h had the smallest Euclidean distance after rounding. Only two genes distinguished them. \textit{SOX17} rose from 7 to 9 and \textit{CXCR4} fell from 9 to 6. Of 50 orders, 24 were exact and 26 reversed this pair.

\mini{We ran GPT-6.3-Astra in 20 fresh sessions at high reasoning effort. Investigators supplied the other model names and 40 individual replies. Four sets of ten identical replies were available as counts only (Luna, Claude and Gemini on cortex, Gemini on the joint prompt). Model icons from \href{https://github.com/lobehub/lobe-icons}{Lobe Icons} (MIT).}

% --- E70 ---
\spage{70}{T14}{Myelin and neuronal markers distinguish gray and white matter}
\fitplate{179mm}{-1.0bp}{-1.5bp}
\artfig{\includegraphics[page=106,width=\platewidth]{Art/Plates.pdf}}
\captext{\textbf{a,}~Four Visium sections of human dorsolateral prefrontal cortex from donor Br8100. Red dots mark the 152 sampled spots. Numbers beside the sections give the row order in the prompt. \textbf{b,c,}~Spot expression of \textit{MBP} and \textit{SNAP25}. Colors show $\ln(1+x)$ for $x$ counts per 10,000. Each gene shares one scale across sections, capped at its 99th percentile.}

\subhead{Pooled RNA counts per million in the eight regions}
\tabstart{lrrrrrrrl}
\tablabel{Region} & \tablabel{Section} & \tablabel{\textit{MBP}} & \tablabel{\textit{PLP1}} & \tablabel{\textit{MOBP}} & \tablabel{\textit{SNAP25}} & \tablabel{\textit{SYT1}} & \tablabel{\textit{SLC17A7}} & \tablabel{Tissue}\\
\midrule
1 & 151674 & 14730 & 10149 & 1319 & 1309 & 686 & 312 & White matter\\
2 & 151673 & 1477 & 846 & 102 & 3474 & 1559 & 825 & Gray matter\\
3 & 151674 & 1860 & 881 & 104 & 3714 & 1622 & 973 & Gray matter\\
4 & 151675 & 2832 & 1406 & 82 & 2649 & 1386 & 1161 & Gray matter\\
5 & 151675 & 12928 & 9362 & 980 & 1522 & 626 & 897 & White matter\\
6 & 151673 & 23851 & 15104 & 1942 & 876 & 155 & 309 & White matter\\
7 & 151676 & 22942 & 12895 & 1692 & 1114 & 536 & 640 & White matter\\
8 & 151676 & 1209 & 856 & 84 & 2837 & 957 & 621 & Gray matter\\
\tabend
\tnote{The models saw the six gene names and rounded counts per million. We added section numbers, maps and tissue labels.}

\para{Sampling each compartment} We grouped layers 1--6 as gray matter. A spot and its two rings of neighbors qualified if all 19 spots shared a tissue label. We randomly selected one region per compartment per section, pooled counts across spots and normalized by the total across all genes. We shuffled the rows once for all five models (\sgoto{69}).

\para{Myelin and neuronal RNA} The lowest white matter \textit{MBP} level was 4.6 times the highest in gray matter. \textit{PLP1} and \textit{MOBP} also separated the regions, as did \textit{SNAP25} and \textit{SYT1} in the opposite direction. Only \textit{SLC17A7} showed overlapping ranges. All 50 answers classified all eight regions correctly.

\mini{Sections 151673--151676 from \doi{10.1038/s41593-020-00787-0}{Maynard et al.} See \hyperlink{Dsheet1}{D1} for counts, spot coordinates and layer annotations.}

\clearpage
\endgroup

%% file: dataindex.tex
\clearpage
\begingroup
\normalfont\normalsize
\setcounter{page}{1}
\setlength{\multicolsep}{12pt plus 4pt minus 3pt}
\setlength{\columnsep}{10pt}
\newgeometry{left=30.5mm,right=30.5mm,top=44.5mm,bottom=43.5mm,headheight=22pt,headsep=5mm,footskip=10mm}
\definecolor{ink}{HTML}{000000}
\definecolor{acc}{HTML}{000000}
\definecolor{faint}{HTML}{BDCDD0}
\definecolor{note}{HTML}{000000}
\definecolor{wine}{HTML}{000000}
\hypersetup{linkcolor=acc,urlcolor=acc}
\setlength{\parindent}{0pt}
\setlength{\parskip}{0pt}
\setlength{\emergencystretch}{1.7em}
\widowpenalty=8000
\clubpenalty=8000
\hyphenpenalty=320
\raggedbottom
\newcommand{\parttag}{}
\newcommand{\thepartname}{}
\renewcommand{\thepage}{D\arabic{page}}
\setlength{\headwidth}{\textwidth}\pagestyle{fancy}
\fancyhf{}
\fancyhead[L]{\foliofont Data sources}
\fancyhead[R]{\foliofont \thepartname}
\fancyfoot[L]{\foliofont \hyperlink{front}{Article}\quad \hyperlink{Ssheet2}{Task index}\quad \hyperlink{Esheet1}{Further analyses}\quad\hyperlink{Esheet68}{Task scores}}
\fancyfoot[R]{\foliofont \thepage}
\renewcommand{\headrulewidth}{.48pt}
\renewcommand{\headrule}{\hbox to\headwidth{\color{black!28}\leaders\hrule height \headrulewidth\hfill}}

\newcommand{\datasubhead}[1]{%
 \par\addvspace{8pt}{\sffamily\bfseries\color{black}\fontsize{11.55}{13.5}\selectfont #1\par}
 \vspace{3pt}{\color{black!65}\hrule height .56pt}\vspace{3pt}}
\newcommand{\datarow}[4]{%
 \par\noindent\begin{minipage}[t]{.13\linewidth}\RaggedRight\sffamily\bfseries\fontsize{10.03}{12.8}\selectfont #1\end{minipage}\hfill
 \begin{minipage}[t]{.56\linewidth}\RaggedRight\fontsize{10.8}{13.5}\selectfont\textbf{#2.}\enspace #3\end{minipage}\hfill
 \begin{minipage}[t]{.275\linewidth}\RaggedRight\sffamily\fontsize{10.03}{12.6}\selectfont #4\end{minipage}\par
 \vspace{4.15pt}{\color{faint}\hrule height .3pt}\vspace{4.15pt}}
\pdfbookmark[0]{Data sources}{dataappendix}
\hypertarget{datarecords}{}
\def\thepartname{Tissue maps}
\pdfbookmark[1]{D1. Tissue sections and spatial atlases}{Dentry1}\hypertarget{Dsheet1}{}
{\sffamily\bfseries\color{black}\fontsize{16}{19.4}\selectfont Tissue sections and spatial atlases\par}
\vspace{6pt}{\color{note}\fontsize{10.45}{12.6}\selectfont Task numbers follow the \hyperlink{Ssheet2}{task index}. Dataset names open source records and page numbers lead to the analyses. The accompanying \texttt{Data-sources.csv} lists files and reuse terms.\par}
\datasubhead{Tissue sections, RNA profiles and histology}
\datarow{T01, T19, T21}{Axolotl brain}{ARTISTA mapped RNA in 46,189 telencephalic cells at 2, 5, 10, 15 and 20 days after injury.}{\href{https://dbftp.genomics.cn/pub/SciRAID/stomics/STDS0000056/stomics/}{\mbox{STDS0000056}}\par\vspace{2pt} \hyperlink{Ssheet8}{S8}\enspace \hyperlink{Ssheet46}{S46}\enspace \hyperlink{Ssheet50}{S50}\enspace \hyperlink{Ssheet61}{S61}\enspace \hyperlink{Esheet28}{E28}\enspace \hyperlink{Esheet30}{E30}}
\datarow{T03, T04, T11, T14, T15, T16}{Prefrontal cortex}{Human Visium sections 151507--151510 and 151669--151676 span three donors. The five models read regional RNA counts from sections 151673--151676 of Br8100.}{\href{https://research.libd.org/spatialLIBD/}{\mbox{spatialLIBD}}, \href{https://github.com/LieberInstitute/HumanPilot/tree/master/10X}{\mbox{HumanPilot}}\par\vspace{2pt} \hyperlink{Ssheet11}{S11}\enspace \hyperlink{Ssheet27}{S27}\enspace \hyperlink{Ssheet31}{S31}\enspace \hyperlink{Ssheet34}{S34}\enspace \hyperlink{Ssheet61}{S61}\par\vspace{1pt}\hyperlink{Esheet45}{E45}\enspace \hyperlink{Esheet69}{E69}\enspace \hyperlink{Esheet70}{E70}}
\datarow{T03, T04, T11, T14, T16}{Cortical layers}{We matched labels by section and spot barcode. For the five models, each Br8100 section contributed two 19-spot regions, one in gray matter and one in white matter.}{\href{https://doi.org/10.5281/zenodo.7591162}{\mbox{ADEPT layer files}}\par\vspace{2pt} \hyperlink{Ssheet29}{S29}\enspace \hyperlink{Ssheet33}{S33}\enspace \hyperlink{Ssheet61}{S61}\par\vspace{1pt}\hyperlink{Esheet45}{E45}\enspace \hyperlink{Esheet69}{E69}\enspace \hyperlink{Esheet70}{E70}}
\datarow{T21}{Cortical resolution}{Sections 151507, 151669 and 151673 paired RNA with H\&E images for comparisons of spot size, color scale and tissue context.}{\href{https://research.libd.org/spatialLIBD/}{\mbox{spatialLIBD}}, \href{https://github.com/LieberInstitute/HumanPilot/tree/master/10X}{\mbox{HumanPilot}}}
\datarow{T05, T08, T17, T21}{Breast tumors}{We linked Visium counts and histology to spot-level pathology labels in six primary tumors from patients P02, P22, P26, P30, P31 and P32.}{\href{https://www.ncbi.nlm.nih.gov/geo/query/acc.cgi?acc=GSE351843}{\mbox{GSE351843}}, \href{https://doi.org/10.5281/zenodo.18917100}{\mbox{Zenodo 18917100}}\par\vspace{2pt} \hyperlink{Ssheet36}{S36}\enspace \hyperlink{Ssheet37}{S37}\enspace \hyperlink{Ssheet38}{S38}\enspace \hyperlink{Ssheet50}{S50}\enspace \hyperlink{Ssheet61}{S61}\enspace \hyperlink{Esheet29}{E29}}
\datarow{T05, T08, T17, T21}{Matched H\&E scans}{The archive holds full scans. Our crops come from the corresponding GEO Space Ranger images.}{\href{https://doi.org/10.6019/S-BIAD3080}{\mbox{S-BIAD3080}}\par\vspace{2pt} \hyperlink{Ssheet61}{S61}\enspace \hyperlink{Esheet29}{E29}}
\datarow{T21, T35}{Lung tumors}{CosMx specimens 5, 6, 9, 12 and 13 supplied RNA and fluorescence. For cell contacts, specimen 5 served for development and the other four supplied test masks and RNA.}{\href{https://brukerspatialbiology.com/products/cosmx-spatial-molecular-imager/ffpe-dataset/nsclc-ffpe-dataset/}{\mbox{CosMx NSCLC}}, \href{https://nanostring-public-share.s3.us-west-2.amazonaws.com/SMI-Compressed/SMI-ReadMe.html}{\mbox{CosMx file guide}}\par\vspace{2pt} \hyperlink{Esheet31}{E31}\enspace \hyperlink{Esheet32}{E32}\enspace \hyperlink{Esheet51}{E51}}
\datasubhead{Mouse brain atlases and cell maps}
\datarow{T18}{Mouse brain anatomy}{Allen CCFv3 defines 129 coronal planes at 100~$\mu$m intervals. We used the regional hierarchy to score the 112 hidden planes.}{\href{https://download.alleninstitute.org/informatics-archive/current-release/mouse_ccf/annotation/ccf_2017/}{\mbox{CCFv3}}, \href{https://api.brain-map.org/api/v2/structure_graph_download/1.json}{\mbox{Structure graph 1}}\par\vspace{2pt} \hyperlink{Ssheet42}{S42}\enspace \hyperlink{Ssheet43}{S43}\enspace \hyperlink{Ssheet61}{S61}}
\datarow{T03, T18, T20}{Mouse hemispheres}{Two Allen Brain Cell Atlas MERFISH series, with 147 and 66 sections from separate mice, supported ordering, registration and density prediction.}{\href{https://alleninstitute.github.io/abc_atlas_access/descriptions/Zhuang-ABCA-1.html}{\mbox{Zhuang-ABCA-1}}, \href{https://alleninstitute.github.io/abc_atlas_access/descriptions/Zhuang-ABCA-2.html}{\mbox{Zhuang-ABCA-2}}\par\vspace{2pt} \hyperlink{Ssheet9}{S9}\enspace \hyperlink{Ssheet44}{S44}\enspace \hyperlink{Ssheet61}{S61}\enspace \hyperlink{Esheet23}{E23}\enspace \hyperlink{Esheet29}{E29}}
\datarow{T21, T22, T23}{Mouse somatosensory cortex}{We tested RNA allocation and detection in 217 four-cell squares 40~$\mu$m across and cell-type fractions in 120 squares 125~$\mu$m across.}{\href{https://linnarssonlab.org/osmFISH/availability/}{\mbox{osmFISH}}\par\vspace{2pt} \hyperlink{Ssheet51}{S51}\enspace \hyperlink{Ssheet52}{S52}\enspace \hyperlink{Esheet26}{E26}\enspace \hyperlink{Esheet29}{E29}\enspace \hyperlink{Esheet66}{E66}}
\datasubhead{Visium time courses with intervening dates withheld}
\datarow{T19}{Heart}{We withheld embryonic days 7 and 10 in chick heart and days 3 and 5 after infarction in mouse heart.}{\href{https://www.ncbi.nlm.nih.gov/geo/query/acc.cgi?acc=GSE149457}{\mbox{GSE149457}}, \href{https://www.ncbi.nlm.nih.gov/geo/query/acc.cgi?acc=GSE165857}{\mbox{GSE165857}}\par\vspace{2pt} \hyperlink{Esheet21}{E21}\enspace \hyperlink{Esheet22}{E22}\enspace \hyperlink{Esheet29}{E29}}
\datarow{T19}{Ischemia and repair}{We withheld day 3 after mouse brain ischemia and day 5 after injury to mouse tibialis anterior muscle.}{\href{https://www.ncbi.nlm.nih.gov/geo/query/acc.cgi?acc=GSE233814}{\mbox{GSE233814}}, \href{https://www.ncbi.nlm.nih.gov/geo/query/acc.cgi?acc=GSE161318}{\mbox{GSE161318}}\par\vspace{2pt} \hyperlink{Esheet21}{E21}\enspace \hyperlink{Esheet22}{E22}\enspace \hyperlink{Esheet29}{E29}}
\datarow{T19}{Brain aging}{We grouped two adult mouse brain samples at 12--15 weeks as one time point between 21 days and 28 months.}{\href{https://www.ncbi.nlm.nih.gov/geo/query/acc.cgi?acc=GSE287202}{\mbox{GSE287202}}\par\vspace{2pt} \hyperlink{Esheet21}{E21}\enspace \hyperlink{Esheet22}{E22}\enspace \hyperlink{Esheet29}{E29}}

\clearpage
\def\thepartname{Single-cell studies}
\pdfbookmark[1]{D2. Development, cell identity and RNA dynamics}{Dentry2}\hypertarget{Dsheet2}{}
{\sffamily\bfseries\color{black}\fontsize{16}{19.4}\selectfont Development, cell identity and RNA dynamics\par}
\vspace{6pt}{\color{note}\fontsize{10.45}{12.6}\selectfont Four studies supplied cells to order by time (T02) and genes to rank by their variation with time (T12).\par}
\datasubhead{Development, cell identity and lineage}
\datarow{T02, T12}{Human endoderm}{Five models ordered six-gene profiles averaged by time (0, 12, 24, 36, 72 and 96 h) across 758 H9 cells.}{\href{https://www.ncbi.nlm.nih.gov/geo/query/acc.cgi?acc=GSE75748}{\mbox{GSE75748}}\par\vspace{2pt} \hyperlink{Ssheet16}{S16}\enspace \hyperlink{Ssheet20}{S20}\enspace \hyperlink{Ssheet60}{S60}\enspace \hyperlink{Esheet4}{E4}\enspace \hyperlink{Esheet5}{E5}\enspace \hyperlink{Esheet69}{E69}}
\datarow{T02, T12}{Human iPSC differentiation}{Discovery and validation each included 1,536 cells from 32 donors sampled on days 0--3.}{\href{https://zenodo.org/records/3625024}{\mbox{Zenodo 3625024}}, \href{https://doi.org/10.1038/s41467-020-14457-z}{\mbox{Cuomo donor table}}\par\vspace{2pt} \hyperlink{Ssheet17}{S17}\enspace \hyperlink{Ssheet20}{S20}\enspace \hyperlink{Ssheet60}{S60}\enspace \hyperlink{Esheet5}{E5}\enspace \hyperlink{Esheet37}{E37}}
\datarow{T02, T12}{Mouse embryos}{Two studies sampled 123 and 255 cells across five stages from the two-cell embryo to the blastocyst.}{\href{https://www.ebi.ac.uk/biostudies/arrayexpress/studies/E-MTAB-3321}{\mbox{E-MTAB-3321}}, \href{https://www.ncbi.nlm.nih.gov/geo/query/acc.cgi?acc=GSE45719}{\mbox{GSE45719}}\par\vspace{2pt} \hyperlink{Ssheet18}{S18}\enspace \hyperlink{Ssheet20}{S20}\enspace \hyperlink{Ssheet60}{S60}\enspace \hyperlink{Esheet5}{E5}}
\datarow{T06}{Human islets}{Two sets each included 24 cells per endocrine type. Five models saw the four most abundant genes, including hormone genes, in eight cells from seven donors.}{\href{https://www.ncbi.nlm.nih.gov/geo/query/acc.cgi?acc=GSE81608}{\mbox{GSE81608}}, \href{https://ftp.ncbi.nlm.nih.gov/gene/DATA/GENE_INFO/Mammalia/Homo_sapiens.gene_info.gz}{\mbox{NCBI Gene}}\par\vspace{2pt} \hyperlink{Ssheet12}{S12}\enspace \hyperlink{Ssheet60}{S60}\enspace \hyperlink{Esheet69}{E69}}
\datarow{T07, T10}{Cell cycle}{The study paired RNA with FUCCI phase for 888 human iPSCs from six donors.}{\href{https://www.ncbi.nlm.nih.gov/geo/query/acc.cgi?acc=GSE121265}{\mbox{GSE121265}}\par\vspace{2pt} \hyperlink{Ssheet14}{S14}\enspace \hyperlink{Ssheet60}{S60}\enspace \hyperlink{Esheet3}{E3}\enspace \hyperlink{Esheet16}{E16}\enspace \hyperlink{Esheet41}{E41}}
\datarow{T10}{Gene symbols}{We checked the names of human cell cycle markers against the complete HGNC catalog.}{\href{https://storage.googleapis.com/public-download-files/hgnc/tsv/tsv/hgnc_complete_set.txt}{\mbox{HGNC gene symbols}}\par\vspace{2pt} \hyperlink{Esheet16}{E16}}
\datarow{T07}{RPE1 markers}{Gene ranks in RPE1 cells defined the abundance and variability controls in human iPSCs.}{\href{https://www.ncbi.nlm.nih.gov/geo/query/acc.cgi?acc=GSE128365}{\mbox{GSE128365}}\par\vspace{2pt} \hyperlink{Esheet16}{E16}\enspace \hyperlink{Esheet41}{E41}}
\datarow{T09, T29}{Mouse blood clones}{Barcodes linked day-2 cells to relatives on days 4 and 6. SPRING gave rounded values for 14 genes.}{\href{https://www.ncbi.nlm.nih.gov/geo/query/acc.cgi?acc=GSM4185642}{\mbox{GSM4185642}}, \href{https://kleintools.hms.harvard.edu/tools/springViewer_1_6_dev.html?cgi-bin/client_datasets/SF_all/all_combined}{\mbox{SPRING}}\par\vspace{2pt} \hyperlink{Ssheet21}{S21}\enspace \hyperlink{Ssheet22}{S22}\enspace \hyperlink{Ssheet23}{S23}\enspace \hyperlink{Esheet18}{E18}\enspace \hyperlink{Esheet63}{E63}}
\datarow{T29}{Extended panel}{The normalized matrix supplied 18 more genes at full precision for 1,046 day-2 cells.}{\href{https://ftp.ncbi.nlm.nih.gov/geo/samples/GSM4185nnn/GSM4185642/suppl/}{\mbox{GEO count matrix}}\par\vspace{2pt} \hyperlink{Esheet63}{E63}}
\datasubhead{Spliced, unspliced and newly synthesized RNA}
\datarow{T10}{Mouse pancreas}{We used full and split counts of spliced and unspliced RNA from 3,696 cells at E15.5.}{\href{https://www.ncbi.nlm.nih.gov/geo/query/acc.cgi?acc=GSE132188}{\mbox{GSE132188}}, \href{https://github.com/theislab/scvelo_notebooks/blob/master/data/Pancreas/endocrinogenesis_day15.h5ad}{\mbox{scVelo pancreas}}\par\vspace{2pt} \hyperlink{Ssheet25}{S25}\enspace \hyperlink{Esheet14}{E14}\enspace \hyperlink{Esheet39}{E39}\enspace \hyperlink{Esheet60}{E60}\enspace \hyperlink{Esheet62}{E62}\enspace \hyperlink{Esheet67}{E67}}
\datarow{T10}{Mouse placenta}{We split RNA counts from 13,631 positions in section S1 at E8.5 and tested 96 tiles.}{\href{https://db.cngb.org/stomics/datasets/STDS0000245/summary}{\mbox{STDS0000245}}\par\vspace{2pt} \hyperlink{Ssheet26}{S26}\enspace \hyperlink{Ssheet60}{S60}}
\datarow{T10}{Erythroid development}{The mouse gastrulation atlas linked spliced and unspliced RNA to embryo pools for 7,016 blood cells sampled every 6 h.}{\href{https://www.ebi.ac.uk/biostudies/arrayexpress/studies/E-MTAB-6967}{\mbox{E-MTAB-6967}}, \href{https://ndownloader.figshare.com/files/27686871}{\mbox{Figshare file 27686871}}\par\vspace{2pt} \hyperlink{Esheet10}{E10}}
\datarow{T10}{Mouse pancreatic nuclei}{Two batches spanned E14.5 to E15.5 and E15.5 to E16.5.}{\href{https://www.ncbi.nlm.nih.gov/geo/query/acc.cgi?acc=GSE275562}{\mbox{GSE275562}}, \href{https://doi.org/10.6084/m9.figshare.27198759.v1}{\mbox{Figshare 27198759}}\par\vspace{2pt} \hyperlink{Esheet15}{E15}}
\datarow{T10}{RPE1 cells and mouse intestinal organoids}{We compared RNA fractions across pulse lengths, plates and organoid batches to assess the direction of change in RNA abundance.}{\href{https://www.ncbi.nlm.nih.gov/geo/query/acc.cgi?acc=GSE128365}{\mbox{GSE128365}}, \href{https://ftp.ncbi.nlm.nih.gov/geo/series/GSE128nnn/GSE128365/suppl/}{\mbox{GSE128365 organoids}}\par\vspace{2pt} \hyperlink{Esheet11}{E11}\enspace \hyperlink{Esheet12}{E12}\enspace \hyperlink{Esheet13}{E13}\enspace \hyperlink{Esheet16}{E16}\enspace \hyperlink{Esheet46}{E46}\enspace \hyperlink{Esheet57}{E57}}
\datarow{T10}{Mouse stem cells}{Three DNA content gates defined the cycle stages of 279 embryonic stem cells.}{\href{https://www.ebi.ac.uk/biostudies/arrayexpress/studies/E-MTAB-2805}{\mbox{E-MTAB-2805}}, \href{https://doi.org/10.5281/zenodo.12517650}{\mbox{Zenodo 12517650}}\par\vspace{2pt} \hyperlink{Esheet47}{E47}\enspace \hyperlink{Esheet58}{E58}}
\datasubhead{Simulations with known RNA dynamics}
\datarow{T10, T12}{RNA profiles}{T10 used four 12-state trajectories with exact derivatives and a separate equilibrium test. In T12, 64 of 128 genes had time effects across four dates in 24 individuals.}{RNA simulations, Time effects\par\vspace{2pt} \hyperlink{Ssheet24}{S24}\enspace \hyperlink{Ssheet60}{S60}\enspace \hyperlink{Esheet59}{E59}}

\clearpage
\def\thepartname{Linked measurements}
\pdfbookmark[1]{D3. Molecular profiles linked by cell, tissue or treatment}{Dentry3}\hypertarget{Dsheet3}{}
{\sffamily\bfseries\color{black}\fontsize{16}{19.4}\selectfont Molecular profiles linked by cell, tissue or treatment\par}
\vspace{6pt}{\color{note}\fontsize{10.45}{12.6}\selectfont Cell barcodes pair RNA with antibody counts or chromatin accessibility. Tissue coordinates link RNA to histology, antibody signals and mass spectra.\par}
\datasubhead{Cell identity, RNA location and paired measurements}
\datarow{T06, T23}{Purified human blood}{Each of four 10x Genomics libraries supplied 512 reference and 64 test cells. We pooled 1,680 other cells into 120 mixtures of eight or twenty.}{\href{https://www.10xgenomics.com/datasets/cd-19-plus-b-cells-1-standard-1-1-0}{\mbox{B cells}}, \href{https://www.10xgenomics.com/datasets/cd-14-plus-monocytes-1-standard-1-1-0}{\mbox{Monocytes}}, \href{https://www.10xgenomics.com/datasets/cd-4-plus-helper-t-cells-1-standard-1-1-0}{\mbox{Helper T cells}}, \href{https://www.10xgenomics.com/datasets/cd-56-plus-natural-killer-cells-1-standard-1-1-0}{\mbox{NK cells}}\par\vspace{2pt} \hyperlink{Ssheet13}{S13}\enspace \hyperlink{Ssheet53}{S53}\enspace \hyperlink{Ssheet60}{S60}\enspace \hyperlink{Esheet9}{E9}}
\datarow{T13}{RNA localization}{Bento links transcript maps and cell outlines to consensus labels for 380 cell--gene pairs, 216 by MERFISH and 164 by seqFISH+.}{\href{https://github.com/ckmah/bento-manuscript/tree/main/data/multilabel_annotations}{\mbox{Bento annotations}}\par\vspace{2pt} \hyperlink{Ssheet40}{S40}\enspace \hyperlink{Ssheet41}{S41}\enspace \hyperlink{Ssheet60}{S60}\enspace \hyperlink{Esheet64}{E64}}
\datarow{T24, T25}{RNA and antibody references}{Ridge regression used 4,158 of 5,247 cells in the v3 library. Of these, 4,151 had RNA class labels and supplied eight profiles.}{\href{https://www.10xgenomics.com/datasets/5-k-peripheral-blood-mononuclear-cells-pbm-cs-from-a-healthy-donor-with-cell-surface-proteins-v-3-chemistry-3-1-standard-3-1-0}{\mbox{5k PBMC v3}}\par\vspace{2pt} \hyperlink{Ssheet54}{S54}\enspace \hyperlink{Ssheet55}{S55}\enspace \hyperlink{Esheet17}{E17}\enspace \hyperlink{Esheet49}{E49}}
\datarow{T24, T25}{Surface proteins}{Of 5,527 Next GEM cells, 96 supplied eight antibody signals per cell for prediction and 96 others supplied paired profiles for matching.}{\href{https://www.10xgenomics.com/datasets/5-k-peripheral-blood-mononuclear-cells-pbm-cs-from-a-healthy-donor-with-cell-surface-proteins-next-gem-3-1-standard-3-1-0}{\mbox{5k PBMC Next GEM}}\par\vspace{2pt} \hyperlink{Ssheet54}{S54}\enspace \hyperlink{Ssheet55}{S55}\enspace \hyperlink{Esheet17}{E17}\enspace \hyperlink{Esheet49}{E49}}
\datarow{T26}{Chromatin accessibility and RNA}{Two donors each supplied 128 test groups of 12 nuclei. All 111 reference groups came from the smaller library.}{\href{https://www.10xgenomics.com/datasets/pbmc-from-a-healthy-donor-no-cell-sorting-3-k-1-standard-2-0-0}{\mbox{PBMC Multiome 3k}}, \href{https://www.10xgenomics.com/datasets/10-k-human-pbm-cs-multiome-v-1-0-chromium-controller-1-standard-2-0-0}{\mbox{PBMC Multiome 10k}}\par\vspace{2pt} \hyperlink{Ssheet56}{S56}\enspace \hyperlink{Esheet17}{E17}\enspace \hyperlink{Esheet40}{E40}}
\datasubhead{Perturbation responses, tissue proteins and cell pairs}
\datarow{T27}{Interferon response}{We matched control and interferon-$\beta$ pools by donor and cell type for eight donors in batch 2.}{\href{https://www.ncbi.nlm.nih.gov/geo/query/acc.cgi?acc=GSE96583}{\mbox{GSE96583}}, \href{https://www.ncbi.nlm.nih.gov/geo/query/acc.cgi?acc=GSM2560248}{\mbox{GSM2560248}}, \href{https://www.ncbi.nlm.nih.gov/geo/query/acc.cgi?acc=GSM2560249}{\mbox{GSM2560249}}\par\vspace{2pt} \hyperlink{Ssheet57}{S57}\enspace \hyperlink{Esheet17}{E17}}
\datarow{T28}{Perturbation responses}{Of 140 complete noncontrol records across four cell types, we used 60 as references and 80 to test predictions in CD4 T cells.}{\href{https://openproblems-bio.s3.us-east-2.amazonaws.com/public/neurips-2023-competition/2023-09-14_kaggle_upload/2023-09-12_de_by_cell_type_train.h5ad}{\mbox{Open Problems 2023}}\par\vspace{2pt} \hyperlink{Ssheet58}{S58}\enspace \hyperlink{Esheet17}{E17}\enspace \hyperlink{Esheet64}{E64}}
\datarow{T30, T36}{Human tonsil references}{The standard Visium section supplied 67 tissue blocks for protein ranking and 284 strips for the PD-L1 and PD-1 analysis.}{\href{https://www.10xgenomics.com/datasets/gene-protein-expression-library-of-human-tonsil-cytassist-ffpe-2-standard}{\mbox{Visium standard}}\par\vspace{2pt} \hyperlink{Ssheet39}{S39}\enspace \hyperlink{Esheet18}{E18}\enspace \hyperlink{Esheet52}{E52}\enspace \hyperlink{Esheet65}{E65}}
\datarow{T30, T36}{Human tonsil tests}{The Visium section with extra antibodies and H\&E supplied 96 blocks of 36 spots and 128 disjoint windows, each with four strips of eight spots.}{\href{https://www.10xgenomics.com/datasets/visium-cytassist-gene-and-protein-expression-library-of-human-tonsil-with-add-on-antibodies-h-e-6-5-mm-ffpe-2-standard}{\mbox{Visium add-on}}\par\vspace{2pt} \hyperlink{Ssheet39}{S39}\enspace \hyperlink{Esheet18}{E18}\enspace \hyperlink{Esheet52}{E52}\enspace \hyperlink{Esheet65}{E65}}
\datarow{T35}{Mouse lymph nodes}{PIC-seq replicate 1 supplied 192 reference events. Replicates 4 and 2 each supplied 24 double-positive events and 24 matched controls.}{\href{https://www.ncbi.nlm.nih.gov/geo/query/acc.cgi?acc=GSE135382}{\mbox{GSE135382}}\par\vspace{2pt} \hyperlink{Esheet51}{E51}\enspace \hyperlink{Esheet54}{E54}}
\datarow{T33}{Live-seq}{Mouse adipose progenitors yielded nine RNA pairs by identifier. The source study confirmed eight by barcode.}{\href{https://www.ncbi.nlm.nih.gov/geo/query/acc.cgi?acc=GSE141064}{\mbox{GSE141064}}, \href{https://github.com/DeplanckeLab/Live-seq/blob/6633d4d468f56031ea197474e09921088d878512/data/meta.final.csv}{\mbox{Live-seq metadata}}\par\vspace{2pt} \hyperlink{Ssheet19}{S19}\enspace \hyperlink{Esheet18}{E18}\enspace \hyperlink{Esheet49}{E49}}
\datasubhead{Spatial RNA and mass spectrometry}
\datarow{T39}{Mouse brain}{Aligned Visium and MALDI maps supplied 73 reference and 61 test pairs of tissue blocks for two panels of three ion peaks.}{\href{https://doi.org/10.5281/zenodo.17246900}{\mbox{Zenodo 17246900}}\par\vspace{2pt} \hyperlink{Esheet55}{E55}\enspace \hyperlink{Esheet65}{E65}}
\datarow{T39}{Kidney tumors}{R114 supplied 103 reference pairs. We tested 48 block pairs per tumor in S15, X49, Y27 and Y7.}{\href{https://doi.org/10.5281/zenodo.14986870}{\mbox{Zenodo 14986870}}\par\vspace{2pt} \hyperlink{Esheet55}{E55}\enspace \hyperlink{Esheet65}{E65}}

\clearpage
\def\thepartname{Dynamics and connectivity}
\pdfbookmark[1]{D4. Live imaging, tissue dynamics and neural circuits}{Dentry4}\hypertarget{Dsheet4}{}
{\sffamily\bfseries\color{black}\fontsize{16}{19.4}\selectfont Live imaging, tissue dynamics and neural circuits\par}
\vspace{6pt}{\color{note}\fontsize{10.45}{12.6}\selectfont Live recordings track motion and fluorescence in the same cells. The RNA studies span developmental stages, pulse labeling and simulations with known directions.\par}
\datasubhead{Cell division, fluorescent reporters and nuclear motion}
\datarow{T31}{Glioblastoma cell division}{Phase contrast, nuclear fluorescence and lineage labels from four U87 fields at $20\times$ magnification yielded 60 matched pairs of tracks.}{\href{https://doi.org/10.5281/zenodo.20186357}{\mbox{LFCT U87}}\par\vspace{2pt} \hyperlink{Ssheet59}{S59}\enspace \hyperlink{Esheet18}{E18}\enspace \hyperlink{Esheet63}{E63}}
\datarow{T32, T37}{RPE1 microscopy}{Brightfield and H2B images covered 96 test and 262 reference tracks. A separate forecast used hourly FUCCI values from 32 cells.}{\href{https://doi.org/10.5281/zenodo.14774038}{\mbox{Zenodo 14774038}}\par\vspace{2pt} \hyperlink{Ssheet15}{S15}\enspace \hyperlink{Esheet18}{E18}\enspace \hyperlink{Esheet53}{E53}\enspace \hyperlink{Esheet63}{E63}}
\datarow{T37}{MCF7 reporters}{Acquisition 230 supplied 863 reference lineages. We forecast nuclear Cdt1 and Geminin intensities 1 and 2 h ahead in acquisitions 233 and 223.}{\href{https://doi.org/10.5281/zenodo.8143826}{\mbox{Zenodo 8143826}}, \href{https://doi.org/10.5281/zenodo.8143692}{\mbox{Zenodo 8143692}}\par\vspace{2pt} \hyperlink{Esheet53}{E53}\enspace \hyperlink{Esheet54}{E54}}
\datarow{T34}{Worm embryos}{Four \textit{C. elegans} movies served as development data. Six other movies supplied 84 nuclei for forecasts four frames ahead.}{\href{https://epic.gs.washington.edu/}{\mbox{EPIC}}\par\vspace{2pt} \hyperlink{Esheet50}{E50}}
\datarow{T34}{Zebrafish embryo}{Supplementary Data 2--4 from Eck and colleagues supplied one recording for 3-min forecasts of 100 nuclear positions and 75 \textit{her1} spot intensities.}{\href{https://www.ebi.ac.uk/biostudies/literature/studies/S-EPMC13522979}{\mbox{S-EPMC13522979}}\par\vspace{2pt} \hyperlink{Esheet54}{E54}\enspace \hyperlink{Esheet61}{E61}}
\datasubhead{RNA distributions and directions in three dimensions}
\datarow{T34}{Mouse neural tissue}{We compared directions inferred from RNA with a fitted TopoVelo field in 48 regions drawn from 10,432 spots at embryonic day 9.}{\href{https://doi.org/10.6084/m9.figshare.28516139.v2}{\mbox{Figshare 28516139}}, \href{https://doi.org/10.6084/m9.figshare.28516184.v1}{\mbox{Figshare 28516184}}\par\vspace{2pt} \hyperlink{Esheet50}{E50}\enspace \hyperlink{Esheet54}{E54}}
\datarow{T34}{Fly embryos}{We compared spliced RNA for ten genes across 36 matched regions in two embryos at 7--8 h and 8--9 h.}{\href{https://github.com/aristoteleo/spateo-viewer/tree/4b9552b7f1e67df5532104ab538a2a6a553ff83c/stviewer/assets/dataset}{\mbox{Spateo viewer}}\par\vspace{2pt} \hyperlink{Esheet54}{E54}\enspace \hyperlink{Esheet61}{E61}}
\datarow{T34}{HeLa cells}{We used TEMPOmap coordinates and segmentation masks to locate RNA for 18 genes after a 1-h pulse and chases of 0, 1, 2, 4 and 6 h.}{\href{https://doi.org/10.5281/zenodo.7803716}{\mbox{Zenodo 7803716}}\par\vspace{2pt} \hyperlink{Esheet61}{E61}}
\datarow{T34}{Labeled RNA}{Mouse intestinal organoids supplied four RNA fractions. Mouse brain sections GSM7946807 and GSM7946811 supplied spatial counts of RNA, including conversion-positive RNA.}{\href{https://ftp.ncbi.nlm.nih.gov/geo/series/GSE128nnn/GSE128365/suppl/}{\mbox{GSE128365 organoids}}, \href{https://www.ncbi.nlm.nih.gov/geo/query/acc.cgi?acc=GSE249403}{\mbox{GSE249403}}}
\datarow{T34}{Simulated directions}{Two 3D simulations, one with variable rates, gave 48 known directions. For five genes we provided spliced and unspliced counts at each center and spliced counts at eight neighbors.}{Spatial simulations\par\vspace{2pt} \hyperlink{Esheet50}{E50}}
\datasubhead{Neural connections and responses}
\datarow{T36}{Worm neural circuits}{For sets of 60 and 126 \textit{C. elegans} neuron pairs, we linked measured responses to connectomes 7 and 8, contact areas from map 8 and neuronal positions.}{\href{https://pmc-oa-opendata.s3.amazonaws.com/PMC10632145.1/41586_2023_6683_MOESM13_ESM.xls}{\mbox{Randi response data}}, \href{https://doi.org/10.1038/s41586-021-03778-8}{\mbox{Witvliet maps}}, \href{https://github.com/francescorandi/wormneuroatlas/tree/b2e13d88b670efcb3438aeacba2ad4bd6c383933/wormneuroatlas/data}{\mbox{WormNeuroAtlas}}\par\vspace{2pt} \hyperlink{Esheet65}{E65}}
\datarow{T36}{Mouse visual cortex}{The Allen Synaptic Physiology database supplied 80 pairs tested for synaptic transmission in both directions, one per inferred donor.}{\href{https://allen-synphys.s3-us-west-2.amazonaws.com/synphys_r2.1_small.sqlite}{\mbox{Allen SynPhys 2.1}}\par\vspace{2pt} \hyperlink{Esheet65}{E65}}

\clearpage
\endgroup

%% file: main.bbl
\begin{thebibliography}{999}

\bibitem{stahl} St{\aa}hl, P. L. et al. \href{https://doi.org/10.1126/science.aaf2403}{Visualization and analysis of gene expression in tissue sections by spatial transcriptomics}. \textit{Science} \textbf{353}, 78--82 (2016).

\bibitem{merfish} Chen, K. H., Boettiger, A. N., Moffitt, J. R., Wang, S. \& Zhuang, X. \href{https://doi.org/10.1126/science.aaa6090}{Spatially resolved, highly multiplexed RNA profiling in single cells}. \textit{Science} \textbf{348}, aaa6090 (2015).

\bibitem{zhang} Zhang, M. et al. \href{https://doi.org/10.1038/s41586-023-06808-9}{Molecularly defined and spatially resolved cell atlas of the whole mouse brain}. \textit{Nature} \textbf{624}, 343--354 (2023).

\bibitem{paste} Zeira, R., Land, M., Strzalkowski, A. \& Raphael, B. J. \href{https://doi.org/10.1038/s41592-022-01459-6}{Alignment and integration of spatial transcriptomics data}. \textit{Nat. Methods} \textbf{19}, 567--575 (2022).

\bibitem{stalign} Clifton, K. et al. \href{https://doi.org/10.1038/s41467-023-43915-7}{STalign: Alignment of spatial transcriptomics data using diffeomorphic metric mapping}. \textit{Nat. Commun.} \textbf{14}, 8123 (2023).

\bibitem{gpsa} Jones, A., Townes, F. W., Li, D. \& Engelhardt, B. E. \href{https://doi.org/10.1038/s41592-023-01972-2}{Alignment of spatial genomics data using deep Gaussian processes}. \textit{Nat. Methods} \textbf{20}, 1379--1387 (2023).

\bibitem{alignbench} Yan, Y. et al. \href{https://doi.org/10.1038/s43588-026-00977-z}{Benchmarking alignment methods for spatial transcriptomics data}. \textit{Nat. Comput. Sci.} \textbf{6}, 524--541 (2026).

\bibitem{geneformer} Theodoris, C. V. et al. \href{https://doi.org/10.1038/s41586-023-06139-9}{Transfer learning enables predictions in network biology}. \textit{Nature} \textbf{618}, 616--624 (2023).

\bibitem{scgpt} Cui, H. et al. \href{https://doi.org/10.1038/s41592-024-02201-0}{scGPT: toward building a foundation model for single-cell multi-omics using generative AI}. \textit{Nat. Methods} \textbf{21}, 1470--1480 (2024).

\bibitem{scfoundation} Hao, M. et al. \href{https://doi.org/10.1038/s41592-024-02305-7}{Large-scale foundation model on single-cell transcriptomics}. \textit{Nat. Methods} \textbf{21}, 1481--1491 (2024).

\bibitem{uce} Rosen, Y. et al. \href{https://doi.org/10.1038/s41586-026-10689-z}{Universal cell embedding provides a foundation model for cell biology}. \textit{Nature} \textbf{656}, 183--191 (2026).

\bibitem{scimilarity} Heimberg, G. et al. \href{https://doi.org/10.1038/s41586-024-08411-y}{A cell atlas foundation model for scalable search of similar human cells}. \textit{Nature} \textbf{638}, 1085--1094 (2025).

\bibitem{nicheformer} Tejada-Lapuerta, A. et al. \href{https://doi.org/10.1038/s41592-025-02814-z}{Nicheformer: a foundation model for single-cell and spatial omics}. \textit{Nat. Methods} \textbf{22}, 2525--2538 (2025).

\bibitem{novae} Blampey, Q. et al. \href{https://doi.org/10.1038/s41592-025-02899-6}{Novae: a graph-based foundation model for spatial transcriptomics data}. \textit{Nat. Methods} \textbf{22}, 2539--2550 (2025).

\bibitem{fusemap} He, Y. et al. \href{https://doi.org/10.1038/s41592-026-03322-4}{An agentic AI spatial molecular foundation model of the brain}. \textit{Nat. Methods} (2026).

\bibitem{voyager} Alber, S. et al. \href{https://doi.org/10.1038/s41592-026-03029-6}{CellVoyager: AI CompBio agent generates new insights by autonomously analyzing biological data}. \textit{Nat. Methods} \textbf{23}, 749--759 (2026).

\bibitem{biomni} Huang, K. et al. \href{https://doi.org/10.1126/science.adz4351}{Autonomous biomedical research with an artificial intelligence agent}. \textit{Science} \textbf{393}, eadz4351 (2026).

\bibitem{aligngap} Chen, Y. \& Hicks, S. C. Mind the alignment gap: a spatial transcriptomics benchmark for scientific coding agents. Preprint at \textit{bioRxiv} \href{https://doi.org/10.64898/2026.07.05.736638}{https://doi.org/\allowbreak 10.64898/\allowbreak 2026.\allowbreak 07.05.736638} (2026).

\bibitem{cassia} Xie, E. et al. \href{https://doi.org/10.1038/s41467-025-67084-x}{CASSIA: a multi-agent large language model for automated and interpretable cell annotation}. \textit{Nat. Commun.} \textbf{17}, 389 (2026).

\bibitem{genesetllm} Hu, M. et al. \href{https://doi.org/10.1038/s41592-024-02525-x}{Evaluation of large language models for discovery of gene set function}. \textit{Nat. Methods} \textbf{22}, 82--91 (2025).

\bibitem{gpt} Hou, W. \& Ji, Z. \href{https://doi.org/10.1038/s41592-024-02235-4}{Assessing GPT-4 for cell type annotation in single-cell RNA-seq analysis}. \textit{Nat. Methods} \textbf{21}, 1462--1465 (2024).

\bibitem{anndictionary} Crowley, G., Tabula Sapiens Consortium \& Quake, S. R. \href{https://doi.org/10.1038/s41467-025-64511-x}{Benchmarking cell type and gene set annotation by large language models with AnnDictionary}. \textit{Nat. Commun.} \textbf{16}, 9511 (2025).

\bibitem{celllens} Li, Y. et al. Cell-Lens: advancing LLM reasoning at single-cell resolution. Preprint at \textit{bioRxiv} \href{https://doi.org/10.64898/2026.09.19.752842}{https://doi.org/\allowbreak 10.64898/\allowbreak 2026.\allowbreak 09.19.752842} (2026).

\bibitem{yao} Yao, Z. et al. \href{https://doi.org/10.1038/s41586-023-06812-z}{A high-resolution transcriptomic and spatial atlas of cell types in the whole mouse brain}. \textit{Nature} \textbf{624}, 317--332 (2023).

\bibitem{wei} Wei, X. et al. \href{https://doi.org/10.1126/science.abp9444}{Single-cell Stereo-seq reveals induced progenitor cells involved in axolotl brain regeneration}. \textit{Science} \textbf{377}, eabp9444 (2022).

\bibitem{xin} Xin, Y. et al. \href{https://doi.org/10.1016/j.cmet.2016.08.018}{RNA sequencing of single human islet cells reveals type 2 diabetes genes}. \textit{Cell Metab.} \textbf{24}, 608--615 (2016).

\bibitem{singler} Aran, D. et al. \href{https://doi.org/10.1038/s41590-018-0276-y}{Reference-based analysis of lung single-cell sequencing reveals a transitional profibrotic macrophage}. \textit{Nat. Immunol.} \textbf{20}, 163--172 (2019).

\bibitem{celltypist} Dom{\'i}nguez Conde, C. et al. \href{https://doi.org/10.1126/science.abl5197}{Cross-tissue immune cell analysis reveals tissue-specific features in humans}. \textit{Science} \textbf{376}, eabl5197 (2022).

\bibitem{seg} Segerstolpe, {\AA}. et al. \href{https://doi.org/10.1016/j.cmet.2016.08.020}{Single-cell transcriptome profiling of human pancreatic islets in health and type 2 diabetes}. \textit{Cell Metab.} \textbf{24}, 593--607 (2016).

\bibitem{vangurp} van Gurp, L. et al. \href{https://doi.org/10.1038/s41467-022-29588-8}{Generation of human islet cell type-specific identity genesets}. \textit{Nat. Commun.} \textbf{13}, 2020 (2022).

\bibitem{pbmc} Zheng, G. X. Y. et al. \href{https://doi.org/10.1038/ncomms14049}{Massively parallel digital transcriptional profiling of single cells}. \textit{Nat. Commun.} \textbf{8}, 14049 (2017).

\bibitem{scrublet} Wolock, S. L., Lopez, R. \& Klein, A. M. \href{https://doi.org/10.1016/j.cels.2018.11.005}{Scrublet: Computational Identification of Cell Doublets in Single-Cell Transcriptomic Data}. \textit{Cell Syst.} \textbf{8}, 281--291.e9 (2019).

\bibitem{doubletfinder} McGinnis, C. S., Murrow, L. M. \& Gartner, Z. J. \href{https://doi.org/10.1016/j.cels.2019.03.003}{DoubletFinder: Doublet Detection in Single-Cell RNA Sequencing Data Using Artificial Nearest Neighbors}. \textit{Cell Syst.} \textbf{8}, 329--337.e4 (2019).

\bibitem{osm} Codeluppi, S. et al. \href{https://doi.org/10.1038/s41592-018-0175-z}{Spatial organization of the somatosensory cortex revealed by osmFISH}. \textit{Nat. Methods} \textbf{15}, 932--935 (2018).

\bibitem{citeprotein} Stoeckius, M. et al. \href{https://doi.org/10.1038/nmeth.4380}{Simultaneous epitope and transcriptome measurement in single cells}. \textit{Nat. Methods} \textbf{14}, 865--868 (2017).

\bibitem{stuart} Stuart, T. et al. \href{https://doi.org/10.1016/j.cell.2019.05.031}{Comprehensive integration of single-cell data}. \textit{Cell} \textbf{177}, 1888--1902.e21 (2019).

\bibitem{hao} Hao, Y. et al. \href{https://doi.org/10.1016/j.cell.2021.04.048}{Integrated analysis of multimodal single-cell data}. \textit{Cell} \textbf{184}, 3573--3587.e29 (2021).

\bibitem{totalvi} Gayoso, A. et al. \href{https://doi.org/10.1038/s41592-020-01050-x}{Joint probabilistic modeling of single-cell multi-omic data with totalVI}. \textit{Nat. Methods} \textbf{18}, 272--282 (2021).

\bibitem{maxfuse} Chen, S. et al. \href{https://doi.org/10.1038/s41587-023-01935-0}{Integration of spatial and single-cell data across modalities with weakly linked features}. \textit{Nat. Biotechnol.} \textbf{42}, 1096--1106 (2024).

\bibitem{spider} Chen, R., Zhou, J. \& Chen, B. \href{https://doi.org/10.1016/j.cels.2024.08.006}{Imputing abundance of over 2,500 surface proteins from single-cell transcriptomes with context-agnostic zero-shot deep ensembles}. \textit{Cell Syst.} \textbf{15}, 869--884.e6 (2024).

\bibitem{shareseq} Ma, S. et al. \href{https://doi.org/10.1016/j.cell.2020.09.056}{Chromatin Potential Identified by Shared Single-Cell Profiling of RNA and Chromatin}. \textit{Cell} \textbf{183}, 1103--1116.e20 (2020).

\bibitem{multivi} Ashuach, T. et al. \href{https://doi.org/10.1038/s41592-023-01909-9}{MultiVI: deep generative model for the integration of multimodal data}. \textit{Nat. Methods} \textbf{20}, 1222--1231 (2023).

\bibitem{kang} Kang, H. M. et al. \href{https://doi.org/10.1038/nbt.4042}{Multiplexed droplet single-cell RNA-sequencing using natural genetic variation}. \textit{Nat. Biotechnol.} \textbf{36}, 89--94 (2018).

\bibitem{fucciorigin} Sakaue-Sawano, A. et al. \href{https://doi.org/10.1016/j.cell.2007.12.033}{Visualizing Spatiotemporal Dynamics of Multicellular Cell-Cycle Progression}. \textit{Cell} \textbf{132}, 487--498 (2008).

\bibitem{cyclum} Liang, S., Wang, F., Han, J. \& Chen, K. \href{https://doi.org/10.1038/s41467-020-15295-9}{Latent periodic process inference from single-cell RNA-seq data}. \textit{Nat. Commun.} \textbf{11}, 1441 (2020).

\bibitem{fucci} Hsiao, C. J. et al. \href{https://doi.org/10.1101/gr.247759.118}{Characterizing and inferring quantitative cell cycle phase in single-cell RNA-seq data analysis}. \textit{Genome Res.} \textbf{30}, 611--621 (2020).

\bibitem{salati} Salati, A., Leger, L.-A., Leonardi, M., Weigert, M. \& Naef, F. \href{https://doi.org/10.59275/j.melba.2026-84ea}{Sequence models for continuous cell cycle stage prediction from brightfield images}. \textit{Mach. Learn. Biomed. Imaging} \textbf{2026}, 389--411 (2026).

\bibitem{leger} Leger, L.-A., Leonardi, M., Salati, A., Naef, F. \& Weigert, M. Time-lapse microscopy of cycling RPE1 cells with brightfield and H2B imaging, annotated with cell cycle states from integrated FUCCI intensities. \textit{Zenodo} \href{https://doi.org/10.5281/zenodo.14774038}{https://doi.org/\allowbreak 10.5281/\allowbreak zenodo.14774038} (2025).

\bibitem{monocle} Trapnell, C. et al. \href{https://doi.org/10.1038/nbt.2859}{The dynamics and regulators of cell fate decisions are revealed by pseudotemporal ordering of single cells}. \textit{Nat. Biotechnol.} \textbf{32}, 381--386 (2014).

\bibitem{trajectory} Saelens, W., Cannoodt, R., Todorov, H. \& Saeys, Y. \href{https://doi.org/10.1038/s41587-019-0071-9}{A comparison of single-cell trajectory inference methods}. \textit{Nat. Biotechnol.} \textbf{37}, 547--554 (2019).

\bibitem{palantir} Setty, M. et al. \href{https://doi.org/10.1038/s41587-019-0068-4}{Characterization of cell fate probabilities in single-cell data with Palantir}. \textit{Nat. Biotechnol.} \textbf{37}, 451--460 (2019).

\bibitem{chu} Chu, L.-F. et al. \href{https://doi.org/10.1186/s13059-016-1033-x}{Single-cell RNA-seq reveals novel regulators of human embryonic stem cell differentiation to definitive endoderm}. \textit{Genome Biol.} \textbf{17}, 173 (2016).

\bibitem{cuomo} Cuomo, A. S. E. et al. \href{https://doi.org/10.1038/s41467-020-14457-z}{Single-cell RNA-sequencing of differentiating iPS cells reveals dynamic genetic effects on gene expression}. \textit{Nat. Commun.} \textbf{11}, 810 (2020).

\bibitem{dpt} Haghverdi, L., B{\"u}ttner, M., Wolf, F. A., Buettner, F. \& Theis, F. J. \href{https://doi.org/10.1038/nmeth.3971}{Diffusion pseudotime robustly reconstructs lineage branching}. \textit{Nat. Methods} \textbf{13}, 845--848 (2016).

\bibitem{goolam} Goolam, M. et al. \href{https://doi.org/10.1016/j.cell.2016.01.047}{Heterogeneity in Oct4 and Sox2 targets biases cell fate in 4-cell mouse embryos}. \textit{Cell} \textbf{165}, 61--74 (2016).

\bibitem{deng} Deng, Q., Ramsk{\"o}ld, D., Reinius, B. \& Sandberg, R. \href{https://doi.org/10.1126/science.1245316}{Single-cell RNA-seq reveals dynamic, random monoallelic gene expression in mammalian cells}. \textit{Science} \textbf{343}, 193--196 (2014).

\bibitem{liveseq} Chen, W. et al. \href{https://doi.org/10.1038/s41586-022-05046-9}{Live-seq enables temporal transcriptomic recording of single cells}. \textit{Nature} \textbf{608}, 733--740 (2022).

\bibitem{scgestalt} Raj, B. et al. \href{https://doi.org/10.1038/nbt.4103}{Simultaneous single-cell profiling of lineages and cell types in the vertebrate brain}. \textit{Nat. Biotechnol.} \textbf{36}, 442--450 (2018).

\bibitem{clonal} Rodriguez-Fraticelli, A. E. et al. \href{https://doi.org/10.1038/nature25168}{Clonal analysis of lineage fate in native haematopoiesis}. \textit{Nature} \textbf{553}, 212--216 (2018).

\bibitem{weinreb} Weinreb, C., Rodriguez-Fraticelli, A., Camargo, F. D. \& Klein, A. M. \href{https://doi.org/10.1126/science.aaw3381}{Lineage tracing on transcriptional landscapes links state to fate during differentiation}. \textit{Science} \textbf{367}, eaaw3381 (2020).

\bibitem{velocity} La Manno, G. et al. \href{https://doi.org/10.1038/s41586-018-0414-6}{RNA velocity of single cells}. \textit{Nature} \textbf{560}, 494--498 (2018).

\bibitem{scvelo} Bergen, V., Lange, M., Peidli, S., Wolf, F. A. \& Theis, F. J. \href{https://doi.org/10.1038/s41587-020-0591-3}{Generalizing RNA velocity to transient cell states through dynamical modeling}. \textit{Nat. Biotechnol.} \textbf{38}, 1408--1414 (2020).

\bibitem{velovi} Gayoso, A. et al. \href{https://doi.org/10.1038/s41592-023-01994-w}{Deep generative modeling of transcriptional dynamics for RNA velocity analysis in single cells}. \textit{Nat. Methods} \textbf{21}, 50--59 (2024).

\bibitem{dynamo} Qiu, X. et al. \href{https://doi.org/10.1016/j.cell.2021.12.045}{Mapping transcriptomic vector fields of single cells}. \textit{Cell} \textbf{185}, 690--711.e45 (2022).

\bibitem{cellrank} Lange, M. et al. \href{https://doi.org/10.1038/s41592-021-01346-6}{CellRank for directed single-cell fate mapping}. \textit{Nat. Methods} \textbf{19}, 159--170 (2022).

\bibitem{pancreas} Bastidas-Ponce, A. et al. \href{https://doi.org/10.1242/dev.173849}{Comprehensive single cell mRNA profiling reveals a detailed roadmap for pancreatic endocrinogenesis}. \textit{Development} \textbf{146}, dev173849 (2019).

\bibitem{battich} Battich, N. et al. \href{https://doi.org/10.1126/science.aax3072}{Sequencing metabolically labeled transcripts in single cells reveals mRNA turnover strategies}. \textit{Science} \textbf{367}, 1151--1156 (2020).

\bibitem{bayesspace} Zhao, E. et al. \href{https://doi.org/10.1038/s41587-021-00935-2}{Spatial transcriptomics at subspot resolution with BayesSpace}. \textit{Nat. Biotechnol.} \textbf{39}, 1375--1384 (2021).

\bibitem{spagcn} Hu, J. et al. \href{https://doi.org/10.1038/s41592-021-01255-8}{SpaGCN: Integrating gene expression, spatial location and histology to identify spatial domains and spatially variable genes by graph convolutional network}. \textit{Nat. Methods} \textbf{18}, 1342--1351 (2021).

\bibitem{stagate} Dong, K. \& Zhang, S. \href{https://doi.org/10.1038/s41467-022-29439-6}{Deciphering spatial domains from spatially resolved transcriptomics with an adaptive graph attention auto-encoder}. \textit{Nat. Commun.} \textbf{13}, 1739 (2022).

\bibitem{graphst} Long, Y. et al. \href{https://doi.org/10.1038/s41467-023-36796-3}{Spatially informed clustering, integration, and deconvolution of spatial transcriptomics with GraphST}. \textit{Nat. Commun.} \textbf{14}, 1155 (2023).

\bibitem{maynard} Maynard, K. R. et al. \href{https://doi.org/10.1038/s41593-020-00787-0}{Transcriptome-scale spatial gene expression in the human dorsolateral prefrontal cortex}. \textit{Nat. Neurosci.} \textbf{24}, 425--436 (2021).

\bibitem{ari} Hubert, L. \& Arabie, P. \href{https://doi.org/10.1007/bf01908075}{Comparing partitions}. \textit{J. Classif.} \textbf{2}, 193--218 (1985).

\bibitem{staligner} Zhou, X., Dong, K. \& Zhang, S. \href{https://doi.org/10.1038/s43588-023-00528-w}{Integrating spatial transcriptomics data across different conditions, technologies and developmental stages}. \textit{Nat. Comput. Sci.} \textbf{3}, 894--906 (2023).

\bibitem{stgears} Xia, T. et al. \href{https://doi.org/10.1038/s41467-024-51935-0}{ST-GEARS: Advancing 3D downstream research through accurate spatial information recovery}. \textit{Nat. Commun.} \textbf{15}, 7806 (2024).

\bibitem{spacel} Xu, H. et al. \href{https://doi.org/10.1038/s41467-023-43220-3}{SPACEL: deep learning-based characterization of spatial transcriptome architectures}. \textit{Nat. Commun.} \textbf{14}, 7603 (2023).

\bibitem{lstar} Zhao, C. \& Ji, Z. \href{https://doi.org/10.1038/s41467-026-78923-w}{Visual LLM-guided consensus spatial domain detection with L-STAR}. \textit{Nat. Commun.} \textbf{17}, 12316 (2026).

\bibitem{spark} Sun, S., Zhu, J. \& Zhou, X. \href{https://doi.org/10.1038/s41592-019-0701-7}{Statistical analysis of spatial expression patterns for spatially resolved transcriptomic studies}. \textit{Nat. Methods} \textbf{17}, 193--200 (2020).

\bibitem{prost} Liang, Y. et al. \href{https://doi.org/10.1038/s41467-024-44835-w}{PROST: quantitative identification of spatially variable genes and domain detection in spatial transcriptomics}. \textit{Nat. Commun.} \textbf{15}, 600 (2024).

\bibitem{stnet} He, B. et al. \href{https://doi.org/10.1038/s41551-020-0578-x}{Integrating spatial gene expression and breast tumour morphology via deep learning}. \textit{Nat. Biomed. Eng.} \textbf{4}, 827--834 (2020).

\bibitem{ghist} Fu, X. et al. \href{https://doi.org/10.1038/s41592-025-02795-z}{Spatial gene expression at single-cell resolution from histology using deep learning with GHIST}. \textit{Nat. Methods} \textbf{22}, 1900--1910 (2025).

\bibitem{hisbench} Wang, C. et al. \href{https://doi.org/10.1038/s41467-025-56618-y}{Benchmarking the translational potential of spatial gene expression prediction from histology}. \textit{Nat. Commun.} \textbf{16}, 1544 (2025).

\bibitem{omiclip} Chen, W. et al. \href{https://doi.org/10.1038/s41592-025-02707-1}{A visual--omics foundation model to bridge histopathology with spatial transcriptomics}. \textit{Nat. Methods} \textbf{22}, 1568--1582 (2025).

\bibitem{ferberpath} Ferber, D. et al. \href{https://doi.org/10.1038/s41467-024-51465-9}{In-context learning enables multimodal large language models to classify cancer pathology images}. \textit{Nat. Commun.} \textbf{15}, 10104 (2024).

\bibitem{tls} van der Leij, S. \& Swarbrick, A. Spatial transcriptomics data for breast cancer TLS and HEV analysis. \textit{Zenodo} \href{https://doi.org/10.5281/zenodo.18917100}{https://doi.org/\allowbreak 10.5281/\allowbreak zenodo.18917100} (2026).

\bibitem{tonsil} Wang, H. et al. \href{https://doi.org/10.1038/s41467-026-73114-z}{DGAT: a dual-graph attention network for inferring spatial protein landscapes from transcriptomics}. \textit{Nat. Commun.} \textbf{17}, 6702 (2026).

\bibitem{bento} Mah, C. K. et al. \href{https://doi.org/10.1186/s13059-024-03217-7}{Bento: a toolkit for subcellular analysis of spatial transcriptomics data}. \textit{Genome Biol.} \textbf{25}, 82 (2024).

\bibitem{coda} Kiemen, A. L. et al. \href{https://doi.org/10.1038/s41592-022-01650-9}{CODA: quantitative 3D reconstruction of large tissues at cellular resolution}. \textit{Nat. Methods} \textbf{19}, 1490--1499 (2022).

\bibitem{spacemap} Han, R. et al. \href{https://doi.org/10.1038/s41592-026-03310-8}{Space-map: 3D single-cell atlas reconstruction from serial sections}. \textit{Nat. Methods} \textbf{23}, 2434--2443 (2026).

\bibitem{spateo} Qiu, X. et al. \href{https://doi.org/10.1016/j.cell.2024.10.011}{Spatiotemporal modeling of molecular holograms}. \textit{Cell} \textbf{187}, 7351--7373.e61 (2024).

\bibitem{allen} Wang, Q. et al. \href{https://doi.org/10.1016/j.cell.2020.04.007}{The Allen Mouse Brain Common Coordinate Framework: a 3D reference atlas}. \textit{Cell} \textbf{181}, 936--953.e20 (2020).

\bibitem{wot} Schiebinger, G. et al. \href{https://doi.org/10.1016/j.cell.2019.01.006}{Optimal-Transport Analysis of Single-Cell Gene Expression Identifies Developmental Trajectories in Reprogramming}. \textit{Cell} \textbf{176}, 928--943.e22 (2019).

\bibitem{moscot} Klein, D. et al. \href{https://doi.org/10.1038/s41586-024-08453-2}{Mapping cells through time and space with moscot}. \textit{Nature} \textbf{638}, 1065--1075 (2025).

\bibitem{tigon} Sha, Y., Qiu, Y., Zhou, P. \& Nie, Q. \href{https://doi.org/10.1038/s42256-023-00763-w}{Reconstructing growth and dynamic trajectories from single-cell transcriptomics data}. \textit{Nat. Mach. Intell.} \textbf{6}, 25--39 (2024).

\bibitem{peng} Peng, Q., Zhou, P. \& Li, T. \href{https://doi.org/10.1038/s41592-026-03010-3}{stVCR: spatiotemporal dynamics of single cells}. \textit{Nat. Methods} \textbf{23}, 542--553 (2026).

\bibitem{thor} Zhang, P. et al. \href{https://doi.org/10.1038/s41467-025-62593-1}{Thor: a platform for cell-level investigation of spatial transcriptomics and histology}. \textit{Nat. Commun.} \textbf{16}, 7178 (2025).

\bibitem{finest} Li, L. et al. \href{https://doi.org/10.1038/s41467-026-70528-7}{FineST: contrastive learning integrates histology and spatial transcriptomics for nuclei-resolved ligand-receptor analysis}. \textit{Nat. Commun.} \textbf{17}, 4645 (2026).

\bibitem{heart} Jung, S.-H. et al. \href{https://doi.org/10.1038/s41467-022-32284-2}{Spatiotemporal dynamics of macrophage heterogeneity and a potential function of Trem2$^{hi}$ macrophages in infarcted hearts}. \textit{Nat. Commun.} \textbf{13}, 4580 (2022).

\bibitem{muscle} McKellar, D. W. et al. \href{https://doi.org/10.1038/s42003-021-02810-x}{Large-scale integration of single-cell transcriptomic data captures transitional progenitor states in mouse skeletal muscle regeneration}. \textit{Commun. Biol.} \textbf{4}, 1280 (2021).

\bibitem{lfctdata} Gachloo, M. et al. LFCT: a benchmark dataset for low-frame-rate cell tracking in long-term live-cell microscopy. \textit{Zenodo} \href{https://doi.org/10.5281/zenodo.20186357}{https://doi.org/\allowbreak 10.5281/\allowbreak zenodo.20186357} (2026).

\bibitem{tangram} Biancalani, T. et al. \href{https://doi.org/10.1038/s41592-021-01264-7}{Deep learning and alignment of spatially resolved single-cell transcriptomes with Tangram}. \textit{Nat. Methods} \textbf{18}, 1352--1362 (2021).

\bibitem{captain} Ji, B. et al. \href{https://doi.org/10.1038/s41467-026-72882-y}{CAPTAIN: a multimodal foundation model pretrained on co-assayed single-cell RNA and protein}. \textit{Nat. Commun.} \textbf{17}, 6161 (2026).

\bibitem{epiagent} Chen, X. et al. \href{https://doi.org/10.1038/s41592-025-02822-z}{EpiAgent: foundation model for single-cell epigenomics}. \textit{Nat. Methods} \textbf{22}, 2316--2327 (2025).

\bibitem{cellwhisperer} Schaefer, M. et al. \href{https://doi.org/10.1038/s41587-025-02857-9}{Multimodal learning enables chat-based exploration of single-cell data}. \textit{Nat. Biotechnol.} \textbf{44}, 1722--1732 (2026).

\bibitem{biomedagent} Bu, D. et al. \href{https://doi.org/10.1038/s41551-026-01634-6}{Empowering AI data scientists using a multi-agent LLM framework with self-evolving capabilities for autonomous, tool-aware biomedical data analyses}. \textit{Nat. Biomed. Eng.} (2026).

\bibitem{robin} Ghareeb, A. E. et al. \href{https://doi.org/10.1038/s41586-026-10652-y}{A multi-agent system for automating scientific discovery}. \textit{Nature} \textbf{655}, 497--505 (2026).

\bibitem{scbasecount} Youngblut, N. D. et al. \href{https://doi.org/10.1016/j.cell.2026.08.025}{scBaseCount: An AI agent-curated, standardized, auto-updated single-cell data repository}. \textit{Cell} \textbf{189}, 5932--5944.e6 (2026).

\bibitem{hle2026} Center for AI Safety, Scale AI \& HLE Contributors Consortium. \href{https://doi.org/10.1038/s41586-025-09962-4}{A benchmark of expert-level academic questions to assess AI capabilities}. \textit{Nature} \textbf{649}, 1139--1146 (2026).

\bibitem{vishwanath2026} Vishwanath, K. et al. \href{https://doi.org/10.1038/s41591-026-04431-5}{General-purpose large language models outperform specialized clinical AI tools on medical benchmarks}. \textit{Nat. Med.} \textbf{32}, 2405--2409 (2026).

\bibitem{kondepudi2026} Kondepudi, A. et al. \href{https://doi.org/10.1038/s41591-026-04497-1}{Health system learning enables generalist neuroimaging models}. \textit{Nat. Med.} \textbf{32}, 2831--2837 (2026).

\bibitem{scanpy} Wolf, F. A., Angerer, P. \& Theis, F. J. \href{https://doi.org/10.1186/s13059-017-1382-0}{SCANPY: large-scale single-cell gene expression data analysis}. \textit{Genome Biol.} \textbf{19}, 15 (2018).

\end{thebibliography}
